\pdfoutput=1
\documentclass[10pt,letterpaper]{article}

\usepackage{aidevlab-preprint}

\graphicspath{{figures/}}

\newcommand{\DataN}{68,603}
\newcommand{\CountryN}{38}
\newcommand{\TestN}{13,132}
\newcommand{\JevRawRMSE}{19.35}
\newcommand{\JevCalRMSE}{18.17}
\newcommand{\JevRawR}{-0.055}
\newcommand{\JevCalR}{0.069}
\newcommand{\WithinR}{-0.055}
\newcommand{\WithinUnits}{943}
\newcommand{\SettlementN}{791,535}

\newcommand{\JevRidgeR}{0.482}
\newcommand{\JevRidgeRMSE}{13.55}
\newcommand{\JevRidgeMAE}{10.70}

\newcommand{\JevRidgeTrainN}{41,741}

\newcommand{\IwiPairN}{3,030}
\newcommand{\IwiTrainN}{41,518}
\newcommand{\IwiRawUnrestricted}{12.40}
\newcommand{\IwiRawGated}{13.24}

\newcommand{\IwiCombinedGated}{12.28}
\newcommand{\IwiReasoningFixedTrainN}{575}
\newcommand{\IwiReasoningFixedTestN}{207}
\newcommand{\IwiReasoningRandomTrainN}{800}
\newcommand{\IwiReasoningRandomTestN}{200}
\newcommand{\IwiRandomRepeats}{100}
\newcommand{\IwiRandomPairN}{13,654}
\newcommand{\IwiRandomTrainN}{54,613}

\newcommand{\DataInputN}{68,619}%
\newcommand{\DataExcludedN}{16}%
\newcommand{\DataYearMin}{1991}%
\newcommand{\DataYearMax}{2023}%
\newcommand{\PilotN}{400}%
\newcommand{\SpatialTrainN}{41,741}%
\newcommand{\SpatialCalibrationN}{6,030}%
\newcommand{\JevPilotNamesBrier}{0.8857}%
\newcommand{\JevPilotCoordinatesBrier}{0.9105}%
\newcommand{\JevPilotBrierDifference}{-0.0248}%
\newcommand{\JevPilotBrierLower}{-0.0397}%
\newcommand{\JevPilotBrierUpper}{-0.0100}%
\newcommand{\JevRawMeanError}{-10.48}%
\newcommand{\JevRawMAE}{14.46}%
\newcommand{\JevCalMAE}{15.11}%
\newcommand{\HistoricalRecordN}{68,560}%
\newcommand{\HistoricalClusterN}{68,161}%
\newcommand{\HistoricalAreaYearN}{3,051}%
\newcommand{\HistoricalChangeSkill}{-0.4065}%
\newcommand{\HistoricalChangeSign}{0.5375}%
\newcommand{\HistoricalWithinLower}{-0.1135}%
\newcommand{\HistoricalWithinUpper}{0.0031}%
\newcommand{\HistoricalRepeatMeanR}{-0.0549}%
\newcommand{\HistoricalFineR}{-0.0975}%
\newcommand{\HistoricalCoarseR}{0.0202}%
\newcommand{\JevSpatialRawWithinR}{0.182}%
\newcommand{\JevTemporalAreaN}{181}%
\newcommand{\JevSpatialCountryYearWithinR}{0.623}%
\newcommand{\IwiValidPairN}{68,267}%
\newcommand{\IwiReasoningSampleN}{1,000}%
\newcommand{\DirectRecordN}{617,427}%
\newcommand{\DirectCohortWords}{nine}%
\newcommand{\NemotronOffValidN}{65,429}%
\newcommand{\NemotronOnValidN}{63,368}%
\newcommand{\IwiUnrestrictedValidN}{68,536}%
\newcommand{\IwiUnrestrictedPageN}{63,375}%
\newcommand{\IwiUnrestrictedProvenanceN}{48,121}%
\newcommand{\IwiGatedValidN}{68,334}%
\newcommand{\IwiGatedPageN}{16,169}%
\newcommand{\IwiGatedProvenanceN}{10,359}%
\newcommand{\IwiUnexposedIdPairN}{10,992}%
\newcommand{\IwiOriginalPairN}{13,079}%
\newcommand{\IwiDevelopmentExposedN}{11,250}%
\newcommand{\SettlementEntityN}{791,811}%
\newcommand{\SettlementDuplicateN}{276}%
\newcommand{\SettlementNamedN}{324,192}%
\newcommand{\SettlementUnnamedN}{404,304}%
\newcommand{\SettlementAmbiguousN}{63,039}%
\newcommand{\ForecastRowN}{3,166,140}%
\newcommand{\ForecastCoordinateN}{467,343}%
\newcommand{\EoRandomCombinedR}{0.793}%
\newcommand{\EoSpatialCombinedR}{0.625}%
\newcommand{\EoShuffleLossR}{0.117}%
\newcommand{\EoConditionalAgentR}{0.00463}%
\newcommand{\EoConditionalAgentLower}{-0.00033}%
\newcommand{\EoConditionalAgentUpper}{0.00960}%
\newcommand{\EoTimingCountryWords}{five}%
\newcommand{\PriorApproxDhsN}{60,000}%
\newcommand{\PriorMedianCcaCosine}{0.60}%
\newcommand{\DirectValidRecordN}{608,377}%
\newcommand{\IwiRestrictedRandomMeanN}{3,000}%
\newcommand{\IwiRestrictedRandomOverlapN}{607}%
\newcommand{\EoRestrictedRandomMeanN}{2,845}%
\newcommand{\IwiReasoningCalibrationSampleN}{104}%
\newcommand{\IwiReasoningValidationSampleN}{114}%
\newcommand{\IwiLiveProvenanceMinPct}{40}%
\newcommand{\IwiLiveProvenanceMaxPct}{87}%
\newcommand{\IwiLiveEndProvenancePct}{87}%
\newcommand{\IwiFilteredEndProvenancePct}{46}%
\newcommand{\IwiRandomDirectMinR}{0.637}%
\newcommand{\IwiRandomDirectMaxR}{0.652}%
\newcommand{\IwiFilteredMinusPromptDifference}{+0.011}%
\newcommand{\IwiFilteredMinusPromptLow}{-0.290}%
\newcommand{\IwiFilteredMinusPromptHigh}{0.287}%
\newcommand{\IwiAnduloDirect}{38}%
\newcommand{\IwiAnduloRaw}{20.57}%
\newcommand{\IwiAnduloTemperature}{28.76}%
\newcommand{\IwiPanelEarlyPagePct}{2}%
\newcommand{\IwiPanelMiddlePagePct}{15}%
\newcommand{\IwiPanelLatePagePct}{43}%
\newcommand{\IwiPanelFilteredYearCorr}{0.542}%
\newcommand{\IwiPanelLiveYearCorr}{0.084}%
\newcommand{\IwiPanelFilteredPredictionCorr}{0.481}%
\newcommand{\IwiPanelFilteredChangeCorr}{0.251}%
\newcommand{\IwiPanelLiveRawCountryYearCorr}{0.409}%
\newcommand{\IwiPanelFilteredRawCountryYearCorr}{0.558}%
\newcommand{\IwiDatedFilteredPageN}{17,848}%
\newcommand{\IwiLaterInterviewYearPageN}{9,430}%
\newcommand{\IwiCodingFixtureN}{12}%
\newcommand{\IwiCodingFixturePassN}{12}%
\newcommand{\IwiJevTemperature}{4.90}%
\newcommand{\IwiJevModalConfidence}{0.13}%
\newcommand{\IwiJevHighConfidenceN}{23}%
\newcommand{\HistoricalFineAreaDisplayR}{-0.097}%
\newcommand{\HistoricalFineAreaN}{567}%
\newcommand{\HistoricalCoarseAreaDisplayR}{+0.020}%
\newcommand{\HistoricalCoarseAreaN}{1,330}%
\newcommand{\IwiJevLowMassPct}{88.7}%
\newcommand{\IwiJevTopMassPct}{1.1}%
\newcommand{\IwiJevBelowCutoffPct}{62.0}%
\newcommand{\IwiJevSixthCutoff}{35.7}%
\newcommand{\IwiJevRawCorr}{0.657}%
\newcommand{\IwiJevDebiasedR}{0.255}%
\newcommand{\IwiJevAffineR}{0.432}%
\newcommand{\IwiMapRefBase}{27.2}%
\newcommand{\IwiMapRawBase}{20.7}%
\newcommand{\IwiMapRefThirty}{31.3}%
\newcommand{\IwiMapRawThirty}{24.7}%
\newcommand{\IwiMapChangeThirty}{+4.0}%
\newcommand{\IwiMapDeclineThirty}{1.0}%
\newcommand{\IwiMapRefForty}{33.9}%
\newcommand{\IwiMapRawForty}{27.3}%
\newcommand{\IwiMapChangeForty}{+6.6}%
\newcommand{\IwiMapDeclineForty}{0.3}%
\newcommand{\IwiMapRefFifty}{34.7}%
\newcommand{\IwiMapRawFifty}{28.1}%
\newcommand{\IwiMapChangeFifty}{+7.4}%
\newcommand{\IwiMapDeclineFifty}{0.2}%
\newcommand{\IwiMapDirectFifty}{46.8}%
\newcommand{\IwiMapCoordinatePct}{66.5}%
\newcommand{\IwiMapOutsidePct}{1.9}%
\newcommand{\IwiMapOutsideN}{702}%

\newcommand{\MalariaUnits}{44,137}%
\newcommand{\MalariaCountries}{33}%
\newcommand{\MalariaYearMin}{2000}%
\newcommand{\MalariaYearMax}{2023}%
\newcommand{\MalariaYoffTarget}{2.56}%
\newcommand{\MalariaYoffGpt}{0.5}%
\newcommand{\MalariaYoffGlm}{0.3}%
\newcommand{\MalariaYoffKimi}{0.3}%
\newcommand{\MalariaReasoningSample}{1,000}%
\newcommand{\MalariaRandomRepeats}{100}%
\newcommand{\MalariaComparisonSample}{5,000}%
\newcommand{\MalariaValidPairs}{44,034}%
\newcommand{\MalariaAgentInvalid}{104}%
\newcommand{\MalariaDirectInvalid}{157}%
\newcommand{\MalariaYoffLive}{0.2}%
\newcommand{\MalariaUPagePercent}{59.1}%
\newcommand{\MalariaUAttemptN}{44,137}%
\newcommand{\MalariaUValidN}{44,038}%
\newcommand{\MalariaUPageN}{26,072}%
\newcommand{\MalariaYoffFiltered}{2.0}%
\newcommand{\MalariaGPagePercent}{15.6}%
\newcommand{\MalariaGAttemptN}{44,137}%
\newcommand{\MalariaGValidN}{44,132}%
\newcommand{\MalariaGPageN}{6,876}%
\newcommand{\MalariaDirectAAttemptN}{44,137}%
\newcommand{\MalariaDirectAValidN}{44,105}%
\newcommand{\MalariaDirectBAttemptN}{44,137}%
\newcommand{\MalariaDirectBValidN}{44,115}%
\newcommand{\MalariaDirectCAttemptN}{5,000}%
\newcommand{\MalariaDirectCValidN}{4,914}%
\newcommand{\MalariaDirectDAttemptN}{5,000}%
\newcommand{\MalariaDirectDValidN}{4,993}%
\newcommand{\MalariaDirectEAttemptN}{5,000}%
\newcommand{\MalariaDirectEValidN}{4,990}%
\newcommand{\MalariaSpatialTrainN}{24,961}%
\newcommand{\MalariaSpatialTestN}{2,583}%
\newcommand{\MalariaRandomTrainN}{33,060}%
\newcommand{\MalariaRandomTestN}{8,265}%
\newcommand{\MalariaForwardTrainN}{15,664}%
\newcommand{\MalariaForwardTestN}{926}%
\newcommand{\MalariaForwardCountries}{28}%
\newcommand{\MalariaReasonSpatialGeographyMae}{8.87}%
\newcommand{\MalariaReasonSpatialCountryYearMae}{8.98}%
\newcommand{\MalariaMainARandomMae}{7.59}%
\newcommand{\MalariaMainARandomR}{0.650}%
\newcommand{\MalariaMainASpatialMae}{7.59}%
\newcommand{\MalariaMainASpatialR}{0.703}%
\newcommand{\MalariaMainBRandomMae}{8.70}%
\newcommand{\MalariaMainBRandomR}{0.584}%
\newcommand{\MalariaMainBSpatialMae}{8.65}%
\newcommand{\MalariaMainBSpatialR}{0.633}%
\newcommand{\MalariaMainCRandomMae}{11.88}%
\newcommand{\MalariaMainCRandomR}{0.375}%
\newcommand{\MalariaMainCSpatialMae}{12.71}%
\newcommand{\MalariaMainCSpatialR}{0.372}%
\newcommand{\MalariaMainDRandomMae}{8.05}%
\newcommand{\MalariaMainDRandomR}{0.656}%
\newcommand{\MalariaMainDSpatialMae}{8.42}%
\newcommand{\MalariaMainDSpatialR}{0.673}%
\newcommand{\MalariaMainERandomMae}{9.35}%
\newcommand{\MalariaMainERandomR}{0.563}%
\newcommand{\MalariaMainESpatialMae}{9.62}%
\newcommand{\MalariaMainESpatialR}{0.590}%
\newcommand{\MalariaMainFRandomMae}{9.82}%
\newcommand{\MalariaMainFRandomR}{0.539}%
\newcommand{\MalariaMainFSpatialMae}{10.43}%
\newcommand{\MalariaMainFSpatialR}{0.566}%
\newcommand{\MalariaMainGRandomMae}{9.19}%
\newcommand{\MalariaMainGRandomR}{0.610}%
\newcommand{\MalariaMainGSpatialMae}{9.13}%
\newcommand{\MalariaMainGSpatialR}{0.650}%
\newcommand{\MalariaMainHRandomMae}{9.92}%
\newcommand{\MalariaMainHRandomR}{0.547}%
\newcommand{\MalariaMainHSpatialMae}{10.40}%
\newcommand{\MalariaMainHSpatialR}{0.563}%
\newcommand{\MalariaMainIRandomMae}{8.44}%
\newcommand{\MalariaMainIRandomR}{0.657}%
\newcommand{\MalariaMainISpatialMae}{8.60}%
\newcommand{\MalariaMainISpatialR}{0.683}%
\newcommand{\MalariaMainJRandomMae}{9.14}%
\newcommand{\MalariaMainJRandomR}{0.606}%
\newcommand{\MalariaMainJSpatialMae}{9.74}%
\newcommand{\MalariaMainJSpatialR}{0.614}%
\newcommand{\MalariaMainKRandomMae}{18.81}%
\newcommand{\MalariaMainKRandomR}{-0.605}%
\newcommand{\MalariaMainKSpatialMae}{18.95}%
\newcommand{\MalariaMainKSpatialR}{-0.365}%
\newcommand{\MalariaMainLRandomMae}{10.07}%
\newcommand{\MalariaMainLRandomR}{0.460}%
\newcommand{\MalariaMainLSpatialMae}{10.49}%
\newcommand{\MalariaMainLSpatialR}{0.494}%
\newcommand{\MalariaMainMRandomMae}{9.42}%
\newcommand{\MalariaMainMRandomR}{0.580}%
\newcommand{\MalariaMainMSpatialMae}{9.47}%
\newcommand{\MalariaMainMSpatialR}{0.607}%
\newcommand{\MalariaMainNRandomMae}{9.34}%
\newcommand{\MalariaMainNRandomR}{0.582}%
\newcommand{\MalariaMainNSpatialMae}{9.52}%
\newcommand{\MalariaMainNSpatialR}{0.603}%
\newcommand{\MalariaTransferAForwardMae}{15.24}%
\newcommand{\MalariaTransferAForwardR}{-0.505}%
\newcommand{\MalariaTransferBForwardMae}{9.79}%
\newcommand{\MalariaTransferBForwardR}{0.433}%
\newcommand{\MalariaTransferCForwardMae}{9.49}%
\newcommand{\MalariaTransferCForwardR}{0.451}%
\newcommand{\MalariaTransferDForwardMae}{9.92}%
\newcommand{\MalariaTransferDForwardR}{0.403}%
\newcommand{\MalariaTransferEForwardMae}{10.94}%
\newcommand{\MalariaTransferEForwardR}{0.301}%
\newcommand{\MalariaTransferFForwardMae}{10.54}%
\newcommand{\MalariaTransferFForwardR}{0.309}%
\newcommand{\MalariaTransferGForwardMae}{10.60}%
\newcommand{\MalariaTransferGForwardR}{0.289}%
\newcommand{\MalariaTransferHForwardMae}{10.92}%
\newcommand{\MalariaTransferHForwardR}{0.265}%
\newcommand{\MalariaTransferIForwardMae}{11.26}%
\newcommand{\MalariaTransferIForwardR}{0.311}%
\newcommand{\MalariaTransferJForwardMae}{9.53}%
\newcommand{\MalariaTransferJForwardR}{0.467}%
\newcommand{\MalariaTransferKForwardMae}{9.41}%
\newcommand{\MalariaTransferKForwardR}{0.502}%
\newcommand{\MalariaTransferLForwardMae}{10.64}%
\newcommand{\MalariaTransferLForwardR}{0.423}%
\newcommand{\MalariaTransferMForwardMae}{10.28}%
\newcommand{\MalariaTransferMForwardR}{0.462}%
\newcommand{\MalariaMatchedJevForwardRawMae}{12.42}%
\newcommand{\MalariaMatchedJevForwardRawR}{0.261}%
\newcommand{\MalariaMatchedJevForwardRidgeMae}{10.45}%
\newcommand{\MalariaMatchedJevForwardRidgeR}{0.419}%
\newcommand{\MalariaLiveMinusGptForwardDiff}{-0.09}%
\newcommand{\MalariaLiveMinusGptForwardLow}{-1.56}%
\newcommand{\MalariaLiveMinusGptForwardHigh}{1.16}%
\newcommand{\MalariaRawGptForwardRank}{2}%
\newcommand{\MalariaJevBinTrainPostCutoffN}{9,873}%
\newcommand{\MalariaJevBroadForwardTrainN}{25,928}%
\newcommand{\MalariaJevBroadForwardTestN}{4,369}%
\newcommand{\MalariaJevBroadCountryTrainN}{35,944}%
\newcommand{\MalariaJevBroadCountryTestN}{1,800}%
\newcommand{\MalariaJevCountryYearFineR}{0.80}%
\newcommand{\MalariaJevCountryYearCoarseR}{0.52}%
\newcommand{\MalariaJevGridMaxModelR}{0.240}%
\newcommand{\MalariaSenegalTestN}{356}%
\newcommand{\MalariaSenegalTarget}{2.87}%
\newcommand{\MalariaTrainGuineaTarget}{37.8}%
\newcommand{\MalariaTrainMauritaniaTarget}{2.0}%
\newcommand{\MalariaTrainGambiaTarget}{2.9}%
\newcommand{\MalariaSenegalEoLiveLargeMae}{20.76}%
\newcommand{\MalariaSenegalGptTextLargeMae}{20.15}%
\newcommand{\MalariaSenegalRawGptMean}{11.39}%
\newcommand{\MalariaSenegalRawGptMae}{8.73}%
\newcommand{\MalariaSenegalEoLiveSmallMae}{28.58}%
\newcommand{\MalariaSenegalGptTextSmallMae}{28.29}%
\newcommand{\MalariaSenegalEoLiveMaeIncrease}{7.8}%
\newcommand{\MalariaSenegalGptTextMaeIncrease}{8.1}%
\newcommand{\MalariaModelsARaw}{20.89}%
\newcommand{\MalariaModelsALarge}{12.22}%
\newcommand{\MalariaModelsASmall}{10.91}%
\newcommand{\MalariaModelsBRaw}{12.10}%
\newcommand{\MalariaModelsBLarge}{11.25}%
\newcommand{\MalariaModelsBSmall}{11.02}%
\newcommand{\MalariaModelsCRaw}{11.18}%
\newcommand{\MalariaModelsCLarge}{11.69}%
\newcommand{\MalariaModelsCSmall}{11.42}%
\newcommand{\MalariaModelsDRaw}{12.39}%
\newcommand{\MalariaModelsDLarge}{11.48}%
\newcommand{\MalariaModelsDSmall}{12.45}%
\newcommand{\MalariaModelsERaw}{12.40}%
\newcommand{\MalariaModelsELarge}{11.50}%
\newcommand{\MalariaModelsESmall}{11.55}%
\newcommand{\MalariaSampleTrainN}{2,992}%
\newcommand{\MalariaSampleTestN}{295}%
\newcommand{\MalariaReasonARandomLarge}{10.43}%
\newcommand{\MalariaReasonARandomSmall}{10.49}%
\newcommand{\MalariaReasonASpatialLarge}{11.92}%
\newcommand{\MalariaReasonASpatialSmall}{11.82}%
\newcommand{\MalariaReasonBRandomLarge}{10.56}%
\newcommand{\MalariaReasonBRandomSmall}{10.59}%
\newcommand{\MalariaReasonBSpatialLarge}{10.88}%
\newcommand{\MalariaReasonBSpatialSmall}{12.61}%
\newcommand{\MalariaReasonCRandomLarge}{10.27}%
\newcommand{\MalariaReasonCRandomSmall}{10.76}%
\newcommand{\MalariaReasonCSpatialLarge}{11.25}%
\newcommand{\MalariaReasonCSpatialSmall}{11.82}%
\newcommand{\MalariaReasonDRandomLarge}{10.17}%
\newcommand{\MalariaReasonDRandomSmall}{10.41}%
\newcommand{\MalariaReasonDSpatialLarge}{10.21}%
\newcommand{\MalariaReasonDSpatialSmall}{10.74}%
\newcommand{\MalariaReasonTrainN}{600}%
\newcommand{\MalariaReasonTestN}{55}%
\newcommand{\MalariaReasonRandomTrainN}{777}%
\newcommand{\MalariaReasonRandomTestN}{195}%
\newcommand{\MalariaTimingAEo}{+0.05}%
\newcommand{\MalariaTimingALarge}{+0.01}%
\newcommand{\MalariaTimingASmall}{-0.04}%
\newcommand{\MalariaTimingBEo}{-0.30}%
\newcommand{\MalariaTimingBLarge}{+0.11}%
\newcommand{\MalariaTimingBSmall}{+0.04}%
\newcommand{\MalariaTimingCEo}{+1.04}%
\newcommand{\MalariaTimingCLarge}{+0.11}%
\newcommand{\MalariaTimingCSmall}{+0.06}%
\newcommand{\MalariaTimingDEo}{+0.17}%
\newcommand{\MalariaTimingDLarge}{+0.17}%
\newcommand{\MalariaTimingDSmall}{+0.04}%
\newcommand{\MalariaTimingMaxMultimodalMae}{0.17}%
\newcommand{\MalariaShuffleAGptLarge}{+0.391}%
\newcommand{\MalariaShuffleAGptSmall}{+0.433}%
\newcommand{\MalariaShuffleAFullLarge}{+0.262}%
\newcommand{\MalariaShuffleAFullSmall}{+0.221}%
\newcommand{\MalariaShuffleBGptLarge}{+0.234}%
\newcommand{\MalariaShuffleBGptSmall}{+0.118}%
\newcommand{\MalariaShuffleBFullLarge}{+0.205}%
\newcommand{\MalariaShuffleBFullSmall}{+0.295}%
\newcommand{\MalariaShuffleCGptLarge}{+0.454}%
\newcommand{\MalariaShuffleCGptSmall}{+0.475}%
\newcommand{\MalariaShuffleCFullLarge}{+0.477}%
\newcommand{\MalariaShuffleCFullSmall}{+0.349}%
\newcommand{\MalariaShuffleDGptLarge}{+0.021}%
\newcommand{\MalariaShuffleDGptSmall}{+0.009}%
\newcommand{\MalariaShuffleDFullLarge}{-0.215}%
\newcommand{\MalariaShuffleDFullSmall}{-0.001}%
\newcommand{\MalariaShuffleEGptLarge}{+0.474}%
\newcommand{\MalariaShuffleEGptSmall}{+0.575}%
\newcommand{\MalariaShuffleEFullLarge}{-0.175}%
\newcommand{\MalariaShuffleEFullSmall}{+0.177}%
\newcommand{\MalariaShuffleFGptLarge}{+0.436}%
\newcommand{\MalariaShuffleFGptSmall}{-0.133}%
\newcommand{\MalariaShuffleFFullLarge}{+0.291}%
\newcommand{\MalariaShuffleFFullSmall}{-0.103}%
\newcommand{\MalariaShuffleGGptLarge}{+0.783}%
\newcommand{\MalariaShuffleGGptSmall}{+0.553}%
\newcommand{\MalariaShuffleGFullLarge}{-0.299}%
\newcommand{\MalariaShuffleGFullSmall}{+0.147}%
\newcommand{\MalariaShuffleHGptLarge}{-0.075}%
\newcommand{\MalariaShuffleHGptSmall}{+0.397}%
\newcommand{\MalariaShuffleHFullLarge}{-1.019}%
\newcommand{\MalariaShuffleHFullSmall}{-0.008}%
\newcommand{\MalariaContrastAMean}{+0.82}%
\newcommand{\MalariaContrastALow}{-0.07}%
\newcommand{\MalariaContrastAHigh}{+1.79}%
\newcommand{\MalariaContrastBMean}{-0.23}%
\newcommand{\MalariaContrastBLow}{-0.69}%
\newcommand{\MalariaContrastBHigh}{+0.22}%
\newcommand{\MalariaContrastCMean}{-8.46}%
\newcommand{\MalariaContrastCLow}{-10.46}%
\newcommand{\MalariaContrastCHigh}{-6.08}%

\newcommand{\MalariaJevTrainN}{26,632}%
\newcommand{\MalariaJevOrigTestN}{8,636}%
\newcommand{\MalariaJevConsTestN}{2,591}%
\newcommand{\MalariaJevTempT}{1.28}%
\newcommand{\MalariaJevRidgeAlpha}{10}%
\newcommand{\MalariaJevValNamesBrier}{0.8650}%
\newcommand{\MalariaJevValCoordsBrier}{0.8835}%
\newcommand{\MalariaJevOrigRawCbMae}{13.85}%
\newcommand{\MalariaJevOrigCalCbMae}{14.22}%
\newcommand{\MalariaJevOrigRidgeCbMae}{11.11}%
\newcommand{\MalariaJevOrigRawRmse}{16.58}%
\newcommand{\MalariaJevOrigCalRmse}{16.88}%
\newcommand{\MalariaJevOrigRidgeRmse}{15.12}%
\newcommand{\MalariaJevOrigRawMae}{13.64}%
\newcommand{\MalariaJevOrigCalMae}{14.03}%
\newcommand{\MalariaJevOrigRidgeMae}{11.00}%
\newcommand{\MalariaJevOrigRawR}{0.308}%
\newcommand{\MalariaJevOrigCalR}{0.283}%
\newcommand{\MalariaJevOrigRidgeR}{0.425}%
\newcommand{\MalariaJevOrigRawMe}{+3.73}%
\newcommand{\MalariaJevOrigCalMe}{+3.31}%
\newcommand{\MalariaJevOrigRidgeMe}{-0.20}%
\newcommand{\MalariaJevOrigRawBrier}{0.8741}%
\newcommand{\MalariaJevOrigCalBrier}{0.8715}%
\newcommand{\MalariaJevOrigRawLogLoss}{2.1665}%
\newcommand{\MalariaJevOrigCalLogLoss}{2.1589}%
\newcommand{\MalariaJevOrigRawEce}{0.0418}%
\newcommand{\MalariaJevOrigCalEce}{0.0174}%
\newcommand{\MalariaJevOrigRawCov}{0.8859}%
\newcommand{\MalariaJevOrigCalCov}{0.9059}%
\newcommand{\MalariaJevDeltaRidgeRawCbMae}{-2.74}%
\newcommand{\MalariaJevDeltaRidgeRawCbMaeLo}{-4.00}%
\newcommand{\MalariaJevDeltaRidgeRawCbMaeHi}{-1.66}%
\newcommand{\MalariaJevConsRawCbMae}{13.95}%
\newcommand{\MalariaJevConsRawR}{0.339}%
\newcommand{\MalariaJevConsRidgeCbMae}{11.46}%
\newcommand{\MalariaJevConsRidgeR}{0.451}%
\newcommand{\MalariaJevForwardRawCbMae}{13.00}%
\newcommand{\MalariaJevForwardRawR}{0.240}%
\newcommand{\MalariaJevForwardRidgeCbMae}{11.43}%
\newcommand{\MalariaJevForwardRidgeR}{0.320}%
\newcommand{\MalariaJevHeldCountryRawCbMae}{16.45}%
\newcommand{\MalariaJevHeldCountryRawR}{0.129}%
\newcommand{\MalariaJevHeldCountryRidgeCbMae}{15.75}%
\newcommand{\MalariaJevHeldCountryRidgeR}{0.175}%
\newcommand{\MalariaJevTempAreas}{41}%
\newcommand{\MalariaJevTempRawWithinR}{0.202}%
\newcommand{\MalariaJevTempRawLo}{-0.019}%
\newcommand{\MalariaJevTempRawHi}{0.280}%
\newcommand{\MalariaJevTempRawSkill}{0.138}%
\newcommand{\MalariaJevTempCalWithinR}{0.178}%
\newcommand{\MalariaJevTempCalLo}{0.016}%
\newcommand{\MalariaJevTempCalHi}{0.239}%
\newcommand{\MalariaJevTempCalSkill}{0.125}%
\newcommand{\MalariaJevTempRidgeWithinR}{0.154}%
\newcommand{\MalariaJevTempRidgeLo}{-0.172}%
\newcommand{\MalariaJevTempRidgeHi}{0.294}%
\newcommand{\MalariaJevTempRidgeSkill}{0.083}%
\newcommand{\MalariaJevTempCyWithinR}{0.677}%
\newcommand{\MalariaJevTempCyLo}{0.381}%
\newcommand{\MalariaJevTempCyHi}{0.800}%
\newcommand{\MalariaJevTempCySkill}{0.642}%
\newcommand{\MalariaJevMacroRawR}{-1.472}%
\newcommand{\MalariaJevMacroCalR}{-1.545}%
\newcommand{\MalariaJevMacroRidgeR}{-1.618}%
\newcommand{\MalariaJevNearTwoN}{555}%
\newcommand{\MalariaJevNearTwoRawRmse}{10.52}%
\newcommand{\MalariaJevNearTwoRawSkill}{0.064}%
\newcommand{\MalariaJevNearTwoCalRmse}{10.54}%
\newcommand{\MalariaJevNearTwoCalSkill}{0.061}%
\newcommand{\MalariaJevNearTwoRidgeRmse}{10.98}%
\newcommand{\MalariaJevNearTwoRidgeSkill}{-0.019}%
\newcommand{\MalariaJevNearFiveN}{1,176}%
\newcommand{\MalariaJevNearFiveRawRmse}{10.55}%
\newcommand{\MalariaJevNearFiveRawSkill}{-0.003}%
\newcommand{\MalariaJevNearFiveCalRmse}{10.49}%
\newcommand{\MalariaJevNearFiveCalSkill}{0.009}%
\newcommand{\MalariaJevNearFiveRidgeRmse}{11.12}%
\newcommand{\MalariaJevNearFiveRidgeSkill}{-0.112}%
\newcommand{\MalariaJevNearTenN}{1,729}%
\newcommand{\MalariaJevNearTenRawRmse}{10.86}%
\newcommand{\MalariaJevNearTenRawSkill}{0.006}%
\newcommand{\MalariaJevNearTenCalRmse}{10.80}%
\newcommand{\MalariaJevNearTenCalSkill}{0.016}%
\newcommand{\MalariaJevNearTenRidgeRmse}{11.42}%
\newcommand{\MalariaJevNearTenRidgeSkill}{-0.100}%
\newcommand{\MalariaJevProspYearA}{2024}%
\newcommand{\MalariaJevProspYearB}{2030}%
\newcommand{\MalariaJevProspYearD}{2050}%
\newcommand{\MalariaJevProspRows}{3,166,140}%
\newcommand{\MalariaJevProspRawA}{21.32}%
\newcommand{\MalariaJevProspRawB}{20.56}%
\newcommand{\MalariaJevProspRawC}{20.08}%
\newcommand{\MalariaJevProspRawD}{20.17}%
\newcommand{\MalariaJevProspRefA}{16.42}%
\newcommand{\MalariaJevProspRefB}{15.68}%
\newcommand{\MalariaJevProspRefC}{15.21}%
\newcommand{\MalariaJevProspRefD}{15.30}%
\newcommand{\MalariaJevProspDirA}{16.42}%
\newcommand{\MalariaJevProspDirB}{13.44}%
\newcommand{\MalariaJevProspDirC}{12.29}%
\newcommand{\MalariaJevProspDirD}{12.91}%
\newcommand{\MalariaJevProspOodA}{5.4}%
\newcommand{\MalariaJevProspOodD}{12.2}%

\newcommand{\OocIwiCountries}{38}%
\newcommand{\OocIwiTestN}{14,234}%
\newcommand{\OocIwiTrainMin}{27,512}%
\newcommand{\OocIwiTrainMax}{33,499}%
\newcommand{\OocMalariaCountries}{33}%
\newcommand{\OocMalariaTestN}{11,837}%
\newcommand{\OocMalariaTrainMin}{17,449}%
\newcommand{\OocMalariaTrainMax}{21,733}%
\newcommand{\OocIwiLandsatR}{0.502}%
\newcommand{\OocIwiLandsatRmse}{10.69}%
\newcommand{\OocIwiNightlightsR}{0.396}%
\newcommand{\OocIwiNightlightsRmse}{11.77}%
\newcommand{\OocIwiEoR}{0.535}%
\newcommand{\OocIwiEoRmse}{10.33}%
\newcommand{\OocIwiDirectR}{0.297}%
\newcommand{\OocIwiDirectRmse}{12.71}%
\newcommand{\OocIwiLiveR}{0.214}%
\newcommand{\OocIwiLiveRmse}{13.43}%
\newcommand{\OocIwiFilteredR}{0.208}%
\newcommand{\OocIwiFilteredRmse}{13.49}%
\newcommand{\OocIwiDirectLiveR}{0.326}%
\newcommand{\OocIwiDirectLiveRmse}{12.44}%
\newcommand{\OocIwiDirectFilteredR}{0.323}%
\newcommand{\OocIwiDirectFilteredRmse}{12.46}%
\newcommand{\OocIwiLandsatDirectLiveR}{0.565}%
\newcommand{\OocIwiLandsatDirectLiveRmse}{9.99}%
\newcommand{\OocIwiEoDirectR}{0.580}%
\newcommand{\OocIwiEoDirectRmse}{9.83}%
\newcommand{\OocIwiEoDirectLiveR}{0.578}%
\newcommand{\OocIwiEoDirectLiveRmse}{9.85}%
\newcommand{\OocIwiEoDirectFilteredR}{0.582}%
\newcommand{\OocIwiEoDirectFilteredRmse}{9.80}%
\newcommand{\OocIwiBestR}{0.582}%
\newcommand{\OocIwiTextLocation}{14.00}%
\newcommand{\OocIwiTextLiveJustification}{13.49}%
\newcommand{\OocIwiTextFilteredJustification}{13.39}%
\newcommand{\OocIwiTextLiveCombined}{13.40}%
\newcommand{\OocIwiTextFilteredCombined}{13.39}%
\newcommand{\OocMalariaBaselineMae}{17.62}%
\newcommand{\OocMalariaBaselineR}{-0.003}%
\newcommand{\OocMalariaEoGeographyMae}{14.51}%
\newcommand{\OocMalariaEoGeographyR}{0.164}%
\newcommand{\OocMalariaGptRawMae}{10.51}%
\newcommand{\OocMalariaGptRawR}{0.439}%
\newcommand{\OocMalariaLiveRawMae}{9.60}%
\newcommand{\OocMalariaLiveRawR}{0.550}%
\newcommand{\OocMalariaLiveCalibratedMae}{9.71}%
\newcommand{\OocMalariaLiveCalibratedR}{0.559}%
\newcommand{\OocMalariaFilteredRawMae}{10.33}%
\newcommand{\OocMalariaFilteredRawR}{0.531}%
\newcommand{\OocMalariaFilteredCalibratedMae}{10.12}%
\newcommand{\OocMalariaFilteredCalibratedR}{0.536}%
\newcommand{\OocMalariaEoLiveLargeMae}{13.07}%
\newcommand{\OocMalariaEoLiveLargeR}{0.338}%
\newcommand{\OocMalariaEoFilteredLargeMae}{13.07}%
\newcommand{\OocMalariaEoFilteredLargeR}{0.313}%
\newcommand{\OocMalariaGptTextLargeMae}{13.23}%
\newcommand{\OocMalariaGptTextLargeR}{0.326}%
\newcommand{\OocMalariaJevRawMae}{14.12}%
\newcommand{\OocMalariaJevRawR}{0.316}%
\newcommand{\OocMalariaJevRidgeMae}{11.82}%
\newcommand{\OocMalariaJevRidgeR}{0.402}%
\newcommand{\OocMalariaEoLiveLargeCv}{16.62}%
\newcommand{\OocMalariaGptTextLargeCv}{16.88}%
\newcommand{\OocMalariaEoLiveSmallMae}{13.77}%
\newcommand{\OocMalariaEoLiveSmallR}{0.250}%
\newcommand{\OocMalariaEoFilteredSmallMae}{13.04}%
\newcommand{\OocMalariaEoFilteredSmallR}{0.307}%
\newcommand{\OocMalariaGptTextSmallMae}{14.04}%
\newcommand{\OocMalariaGptTextSmallR}{0.265}%
\newcommand{\OocMalariaEoLiveSmallCv}{17.42}%
\newcommand{\OocMalariaGptTextSmallCv}{17.78}%
\newcommand{\OocMalariaGptRank}{5}%
\newcommand{\OocMalariaSenegalEoLiveShare}{34}%
\newcommand{\OocMalariaSenegalGptTextShare}{30}%
\newcommand{\OocMalariaLiveMinusGptDiff}{-0.80}%
\newcommand{\OocMalariaLiveMinusGptLow}{-1.69}%
\newcommand{\OocMalariaLiveMinusGptHigh}{0.02}%
\newcommand{\OocMalariaCalMinusRawDiff}{0.11}%
\newcommand{\OocMalariaCalMinusRawLow}{-0.23}%
\newcommand{\OocMalariaCalMinusRawHigh}{0.45}%

\newcommand{\AlignIwiSpatialEligible}{2,712}%
\newcommand{\AlignIwiForwardEligible}{5,012}%
\newcommand{\AlignIwiUnrAdjUcka}{0.014}%
\newcommand{\AlignIwiKimiAdjUcka}{0.026}%
\newcommand{\AlignIwiUnrAdjUckaNull}{0.005}%
\newcommand{\AlignIwiKimiAdjUckaNull}{0.008}%
\newcommand{\AlignIwiKimiAdjMknn}{0.026}%
\newcommand{\AlignIwiKimiAdjMknnNull}{0.019}%
\newcommand{\AlignIwiUnrAdjCca}{0.148}%
\newcommand{\AlignIwiKimiAdjCca}{0.172}%
\newcommand{\AlignIwiUnrAdjCcaNull}{0.099}%
\newcommand{\AlignIwiKimiAdjCcaNull}{0.100}%
\newcommand{\AlignMalUnrAdjProcRone}{0.15\%}%
\newcommand{\AlignIwiLocAdjProcRone}{1.05\%}%
\newcommand{\AlignMalGptForwardAdjCca}{0.201}%
\newcommand{\AlignMalLocForwardAdjCca}{0.193}%
\newcommand{\AlignMalGptForwardKernelN}{955}%
\newcommand{\AlignMalGptForwardKernelObs}{0.0326}%
\newcommand{\AlignMalGptForwardKernelNull}{0.0289}%
\newcommand{\AlignMalGptForwardKernelTail}{0.04}%
\newcommand{\AlignTxtN}{201}%
\newcommand{\AlignTxtJustAdjProcRone}{92.79\%}%
\newcommand{\AlignTxtJustAdjProcRoneNull}{0.59\%}%
\newcommand{\AlignTxtJustAdjUcka}{0.591}%
\newcommand{\AlignTxtJustAdjCca}{0.830}%
\newcommand{\AlignTxtReasAdjProcRone}{31.59\%}%
\newcommand{\AlignTxtReasAdjUcka}{0.131}%
\newcommand{\AutoAlignPrimaryAARawValueA}{2,712}%
\newcommand{\AutoAlignPrimaryAARawValueB}{904}%
\newcommand{\AutoAlignPrimaryAARawValueC}{2,712}%
\newcommand{\AutoAlignPrimaryAARawValueD}{1.20}%
\newcommand{\AutoAlignPrimaryAARawValueE}{0.88}%
\newcommand{\AutoAlignPrimaryAARawValueF}{0.038}%
\newcommand{\AutoAlignPrimaryAARawValueG}{0.033}%
\newcommand{\AutoAlignPrimaryAARawValueH}{0.075}%
\newcommand{\AutoAlignPrimaryAARawValueI}{0.061}%
\newcommand{\AutoAlignPrimaryAARawValueJ}{0.334}%
\newcommand{\AutoAlignPrimaryAARawValueK}{0.287}%
\newcommand{\AutoAlignPrimaryAAAdjustedValueA}{2,712}%
\newcommand{\AutoAlignPrimaryAAAdjustedValueB}{912}%
\newcommand{\AutoAlignPrimaryAAAdjustedValueC}{2,712}%
\newcommand{\AutoAlignPrimaryAAAdjustedValueD}{0.70}%
\newcommand{\AutoAlignPrimaryAAAdjustedValueE}{0.28}%
\newcommand{\AutoAlignPrimaryAAAdjustedValueF}{0.026}%
\newcommand{\AutoAlignPrimaryAAAdjustedValueG}{0.019}%
\newcommand{\AutoAlignPrimaryAAAdjustedValueH}{0.026}%
\newcommand{\AutoAlignPrimaryAAAdjustedValueI}{0.008}%
\newcommand{\AutoAlignPrimaryAAAdjustedValueJ}{0.172}%
\newcommand{\AutoAlignPrimaryAAAdjustedValueK}{0.100}%
\newcommand{\AutoAlignPrimaryABRawValueA}{2,712}%
\newcommand{\AutoAlignPrimaryABRawValueB}{904}%
\newcommand{\AutoAlignPrimaryABRawValueC}{2,712}%
\newcommand{\AutoAlignPrimaryABRawValueD}{0.75}%
\newcommand{\AutoAlignPrimaryABRawValueE}{0.65}%
\newcommand{\AutoAlignPrimaryABRawValueF}{0.036}%
\newcommand{\AutoAlignPrimaryABRawValueG}{0.029}%
\newcommand{\AutoAlignPrimaryABRawValueH}{0.066}%
\newcommand{\AutoAlignPrimaryABRawValueI}{0.056}%
\newcommand{\AutoAlignPrimaryABRawValueJ}{0.309}%
\newcommand{\AutoAlignPrimaryABRawValueK}{0.275}%
\newcommand{\AutoAlignPrimaryABAdjustedValueA}{2,712}%
\newcommand{\AutoAlignPrimaryABAdjustedValueB}{912}%
\newcommand{\AutoAlignPrimaryABAdjustedValueC}{2,712}%
\newcommand{\AutoAlignPrimaryABAdjustedValueD}{0.60}%
\newcommand{\AutoAlignPrimaryABAdjustedValueE}{0.25}%
\newcommand{\AutoAlignPrimaryABAdjustedValueF}{0.022}%
\newcommand{\AutoAlignPrimaryABAdjustedValueG}{0.017}%
\newcommand{\AutoAlignPrimaryABAdjustedValueH}{0.014}%
\newcommand{\AutoAlignPrimaryABAdjustedValueI}{0.005}%
\newcommand{\AutoAlignPrimaryABAdjustedValueJ}{0.148}%
\newcommand{\AutoAlignPrimaryABAdjustedValueK}{0.099}%
\newcommand{\AutoAlignPrimaryACRawValueA}{2,712}%
\newcommand{\AutoAlignPrimaryACRawValueB}{904}%
\newcommand{\AutoAlignPrimaryACRawValueC}{2,712}%
\newcommand{\AutoAlignPrimaryACRawValueD}{1.30}%
\newcommand{\AutoAlignPrimaryACRawValueE}{0.69}%
\newcommand{\AutoAlignPrimaryACRawValueF}{0.030}%
\newcommand{\AutoAlignPrimaryACRawValueG}{0.029}%
\newcommand{\AutoAlignPrimaryACRawValueH}{0.058}%
\newcommand{\AutoAlignPrimaryACRawValueI}{0.052}%
\newcommand{\AutoAlignPrimaryACRawValueJ}{0.314}%
\newcommand{\AutoAlignPrimaryACRawValueK}{0.282}%
\newcommand{\AutoAlignPrimaryACAdjustedValueA}{2,712}%
\newcommand{\AutoAlignPrimaryACAdjustedValueB}{912}%
\newcommand{\AutoAlignPrimaryACAdjustedValueC}{2,712}%
\newcommand{\AutoAlignPrimaryACAdjustedValueD}{0.35}%
\newcommand{\AutoAlignPrimaryACAdjustedValueE}{0.25}%
\newcommand{\AutoAlignPrimaryACAdjustedValueF}{0.020}%
\newcommand{\AutoAlignPrimaryACAdjustedValueG}{0.016}%
\newcommand{\AutoAlignPrimaryACAdjustedValueH}{0.012}%
\newcommand{\AutoAlignPrimaryACAdjustedValueI}{0.005}%
\newcommand{\AutoAlignPrimaryACAdjustedValueJ}{0.150}%
\newcommand{\AutoAlignPrimaryACAdjustedValueK}{0.097}%
\newcommand{\AutoAlignPrimaryADRawValueA}{2,712}%
\newcommand{\AutoAlignPrimaryADRawValueB}{904}%
\newcommand{\AutoAlignPrimaryADRawValueC}{2,712}%
\newcommand{\AutoAlignPrimaryADRawValueD}{1.25}%
\newcommand{\AutoAlignPrimaryADRawValueE}{1.11}%
\newcommand{\AutoAlignPrimaryADRawValueF}{0.058}%
\newcommand{\AutoAlignPrimaryADRawValueG}{0.051}%
\newcommand{\AutoAlignPrimaryADRawValueH}{0.136}%
\newcommand{\AutoAlignPrimaryADRawValueI}{0.131}%
\newcommand{\AutoAlignPrimaryADRawValueJ}{0.398}%
\newcommand{\AutoAlignPrimaryADRawValueK}{0.355}%
\newcommand{\AutoAlignPrimaryADAdjustedValueA}{2,712}%
\newcommand{\AutoAlignPrimaryADAdjustedValueB}{912}%
\newcommand{\AutoAlignPrimaryADAdjustedValueC}{2,712}%
\newcommand{\AutoAlignPrimaryADAdjustedValueD}{1.05}%
\newcommand{\AutoAlignPrimaryADAdjustedValueE}{0.36}%
\newcommand{\AutoAlignPrimaryADAdjustedValueF}{0.046}%
\newcommand{\AutoAlignPrimaryADAdjustedValueG}{0.033}%
\newcommand{\AutoAlignPrimaryADAdjustedValueH}{0.047}%
\newcommand{\AutoAlignPrimaryADAdjustedValueI}{0.030}%
\newcommand{\AutoAlignPrimaryADAdjustedValueJ}{0.251}%
\newcommand{\AutoAlignPrimaryADAdjustedValueK}{0.170}%
\newcommand{\AutoAlignPrimaryBARawValueA}{5,012}%
\newcommand{\AutoAlignPrimaryBARawValueB}{959}%
\newcommand{\AutoAlignPrimaryBARawValueC}{959}%
\newcommand{\AutoAlignPrimaryBARawValueD}{0.50}%
\newcommand{\AutoAlignPrimaryBARawValueE}{0.27}%
\newcommand{\AutoAlignPrimaryBARawValueF}{0.040}%
\newcommand{\AutoAlignPrimaryBARawValueG}{0.031}%
\newcommand{\AutoAlignPrimaryBARawValueH}{0.109}%
\newcommand{\AutoAlignPrimaryBARawValueI}{0.088}%
\newcommand{\AutoAlignPrimaryBARawValueJ}{0.284}%
\newcommand{\AutoAlignPrimaryBARawValueK}{0.243}%
\newcommand{\AutoAlignPrimaryBAAdjustedValueA}{5,012}%
\newcommand{\AutoAlignPrimaryBAAdjustedValueB}{946}%
\newcommand{\AutoAlignPrimaryBAAdjustedValueC}{946}%
\newcommand{\AutoAlignPrimaryBAAdjustedValueD}{0.55}%
\newcommand{\AutoAlignPrimaryBAAdjustedValueE}{0.19}%
\newcommand{\AutoAlignPrimaryBAAdjustedValueF}{0.055}%
\newcommand{\AutoAlignPrimaryBAAdjustedValueG}{0.037}%
\newcommand{\AutoAlignPrimaryBAAdjustedValueH}{0.133}%
\newcommand{\AutoAlignPrimaryBAAdjustedValueI}{0.115}%
\newcommand{\AutoAlignPrimaryBAAdjustedValueJ}{0.213}%
\newcommand{\AutoAlignPrimaryBAAdjustedValueK}{0.141}%
\newcommand{\AutoAlignPrimaryBBRawValueA}{5,012}%
\newcommand{\AutoAlignPrimaryBBRawValueB}{959}%
\newcommand{\AutoAlignPrimaryBBRawValueC}{959}%
\newcommand{\AutoAlignPrimaryBBRawValueD}{0.15}%
\newcommand{\AutoAlignPrimaryBBRawValueE}{0.26}%
\newcommand{\AutoAlignPrimaryBBRawValueF}{0.032}%
\newcommand{\AutoAlignPrimaryBBRawValueG}{0.027}%
\newcommand{\AutoAlignPrimaryBBRawValueH}{0.088}%
\newcommand{\AutoAlignPrimaryBBRawValueI}{0.077}%
\newcommand{\AutoAlignPrimaryBBRawValueJ}{0.269}%
\newcommand{\AutoAlignPrimaryBBRawValueK}{0.243}%
\newcommand{\AutoAlignPrimaryBBAdjustedValueA}{5,012}%
\newcommand{\AutoAlignPrimaryBBAdjustedValueB}{946}%
\newcommand{\AutoAlignPrimaryBBAdjustedValueC}{946}%
\newcommand{\AutoAlignPrimaryBBAdjustedValueD}{0.60}%
\newcommand{\AutoAlignPrimaryBBAdjustedValueE}{0.24}%
\newcommand{\AutoAlignPrimaryBBAdjustedValueF}{0.045}%
\newcommand{\AutoAlignPrimaryBBAdjustedValueG}{0.034}%
\newcommand{\AutoAlignPrimaryBBAdjustedValueH}{0.091}%
\newcommand{\AutoAlignPrimaryBBAdjustedValueI}{0.080}%
\newcommand{\AutoAlignPrimaryBBAdjustedValueJ}{0.160}%
\newcommand{\AutoAlignPrimaryBBAdjustedValueK}{0.114}%
\newcommand{\AutoAlignPrimaryBCRawValueA}{5,012}%
\newcommand{\AutoAlignPrimaryBCRawValueB}{959}%
\newcommand{\AutoAlignPrimaryBCRawValueC}{959}%
\newcommand{\AutoAlignPrimaryBCRawValueD}{0.45}%
\newcommand{\AutoAlignPrimaryBCRawValueE}{0.24}%
\newcommand{\AutoAlignPrimaryBCRawValueF}{0.030}%
\newcommand{\AutoAlignPrimaryBCRawValueG}{0.026}%
\newcommand{\AutoAlignPrimaryBCRawValueH}{0.087}%
\newcommand{\AutoAlignPrimaryBCRawValueI}{0.074}%
\newcommand{\AutoAlignPrimaryBCRawValueJ}{0.277}%
\newcommand{\AutoAlignPrimaryBCRawValueK}{0.251}%
\newcommand{\AutoAlignPrimaryBCAdjustedValueA}{5,012}%
\newcommand{\AutoAlignPrimaryBCAdjustedValueB}{946}%
\newcommand{\AutoAlignPrimaryBCAdjustedValueC}{946}%
\newcommand{\AutoAlignPrimaryBCAdjustedValueD}{0.20}%
\newcommand{\AutoAlignPrimaryBCAdjustedValueE}{0.23}%
\newcommand{\AutoAlignPrimaryBCAdjustedValueF}{0.045}%
\newcommand{\AutoAlignPrimaryBCAdjustedValueG}{0.033}%
\newcommand{\AutoAlignPrimaryBCAdjustedValueH}{0.093}%
\newcommand{\AutoAlignPrimaryBCAdjustedValueI}{0.077}%
\newcommand{\AutoAlignPrimaryBCAdjustedValueJ}{0.170}%
\newcommand{\AutoAlignPrimaryBCAdjustedValueK}{0.122}%
\newcommand{\AutoAlignPrimaryBDRawValueA}{5,012}%
\newcommand{\AutoAlignPrimaryBDRawValueB}{959}%
\newcommand{\AutoAlignPrimaryBDRawValueC}{959}%
\newcommand{\AutoAlignPrimaryBDRawValueD}{0.65}%
\newcommand{\AutoAlignPrimaryBDRawValueE}{0.36}%
\newcommand{\AutoAlignPrimaryBDRawValueF}{0.047}%
\newcommand{\AutoAlignPrimaryBDRawValueG}{0.037}%
\newcommand{\AutoAlignPrimaryBDRawValueH}{0.090}%
\newcommand{\AutoAlignPrimaryBDRawValueI}{0.087}%
\newcommand{\AutoAlignPrimaryBDRawValueJ}{0.282}%
\newcommand{\AutoAlignPrimaryBDRawValueK}{0.255}%
\newcommand{\AutoAlignPrimaryBDAdjustedValueA}{5,012}%
\newcommand{\AutoAlignPrimaryBDAdjustedValueB}{946}%
\newcommand{\AutoAlignPrimaryBDAdjustedValueC}{946}%
\newcommand{\AutoAlignPrimaryBDAdjustedValueD}{0.50}%
\newcommand{\AutoAlignPrimaryBDAdjustedValueE}{0.31}%
\newcommand{\AutoAlignPrimaryBDAdjustedValueF}{0.081}%
\newcommand{\AutoAlignPrimaryBDAdjustedValueG}{0.051}%
\newcommand{\AutoAlignPrimaryBDAdjustedValueH}{0.180}%
\newcommand{\AutoAlignPrimaryBDAdjustedValueI}{0.161}%
\newcommand{\AutoAlignPrimaryBDAdjustedValueJ}{0.241}%
\newcommand{\AutoAlignPrimaryBDAdjustedValueK}{0.190}%
\newcommand{\AutoAlignPrimaryCARawValueA}{2,412}%
\newcommand{\AutoAlignPrimaryCARawValueB}{919}%
\newcommand{\AutoAlignPrimaryCARawValueC}{2,412}%
\newcommand{\AutoAlignPrimaryCARawValueD}{1.65}%
\newcommand{\AutoAlignPrimaryCARawValueE}{0.87}%
\newcommand{\AutoAlignPrimaryCARawValueF}{0.033}%
\newcommand{\AutoAlignPrimaryCARawValueG}{0.030}%
\newcommand{\AutoAlignPrimaryCARawValueH}{0.044}%
\newcommand{\AutoAlignPrimaryCARawValueI}{0.039}%
\newcommand{\AutoAlignPrimaryCARawValueJ}{0.336}%
\newcommand{\AutoAlignPrimaryCARawValueK}{0.274}%
\newcommand{\AutoAlignPrimaryCAAdjustedValueA}{2,412}%
\newcommand{\AutoAlignPrimaryCAAdjustedValueB}{923}%
\newcommand{\AutoAlignPrimaryCAAdjustedValueC}{2,412}%
\newcommand{\AutoAlignPrimaryCAAdjustedValueD}{0.60}%
\newcommand{\AutoAlignPrimaryCAAdjustedValueE}{0.26}%
\newcommand{\AutoAlignPrimaryCAAdjustedValueF}{0.022}%
\newcommand{\AutoAlignPrimaryCAAdjustedValueG}{0.014}%
\newcommand{\AutoAlignPrimaryCAAdjustedValueH}{0.016}%
\newcommand{\AutoAlignPrimaryCAAdjustedValueI}{0.003}%
\newcommand{\AutoAlignPrimaryCAAdjustedValueJ}{0.172}%
\newcommand{\AutoAlignPrimaryCAAdjustedValueK}{0.078}%
\newcommand{\AutoAlignPrimaryCBRawValueA}{2,406}%
\newcommand{\AutoAlignPrimaryCBRawValueB}{931}%
\newcommand{\AutoAlignPrimaryCBRawValueC}{2,406}%
\newcommand{\AutoAlignPrimaryCBRawValueD}{1.15}%
\newcommand{\AutoAlignPrimaryCBRawValueE}{0.89}%
\newcommand{\AutoAlignPrimaryCBRawValueF}{0.028}%
\newcommand{\AutoAlignPrimaryCBRawValueG}{0.026}%
\newcommand{\AutoAlignPrimaryCBRawValueH}{0.039}%
\newcommand{\AutoAlignPrimaryCBRawValueI}{0.036}%
\newcommand{\AutoAlignPrimaryCBRawValueJ}{0.296}%
\newcommand{\AutoAlignPrimaryCBRawValueK}{0.260}%
\newcommand{\AutoAlignPrimaryCBAdjustedValueA}{2,406}%
\newcommand{\AutoAlignPrimaryCBAdjustedValueB}{917}%
\newcommand{\AutoAlignPrimaryCBAdjustedValueC}{2,406}%
\newcommand{\AutoAlignPrimaryCBAdjustedValueD}{0.15}%
\newcommand{\AutoAlignPrimaryCBAdjustedValueE}{0.21}%
\newcommand{\AutoAlignPrimaryCBAdjustedValueF}{0.018}%
\newcommand{\AutoAlignPrimaryCBAdjustedValueG}{0.014}%
\newcommand{\AutoAlignPrimaryCBAdjustedValueH}{0.005}%
\newcommand{\AutoAlignPrimaryCBAdjustedValueI}{0.001}%
\newcommand{\AutoAlignPrimaryCBAdjustedValueJ}{0.132}%
\newcommand{\AutoAlignPrimaryCBAdjustedValueK}{0.078}%
\newcommand{\AutoAlignPrimaryCCRawValueA}{2,413}%
\newcommand{\AutoAlignPrimaryCCRawValueB}{913}%
\newcommand{\AutoAlignPrimaryCCRawValueC}{2,413}%
\newcommand{\AutoAlignPrimaryCCRawValueD}{0.70}%
\newcommand{\AutoAlignPrimaryCCRawValueE}{0.57}%
\newcommand{\AutoAlignPrimaryCCRawValueF}{0.026}%
\newcommand{\AutoAlignPrimaryCCRawValueG}{0.023}%
\newcommand{\AutoAlignPrimaryCCRawValueH}{0.037}%
\newcommand{\AutoAlignPrimaryCCRawValueI}{0.034}%
\newcommand{\AutoAlignPrimaryCCRawValueJ}{0.301}%
\newcommand{\AutoAlignPrimaryCCRawValueK}{0.258}%
\newcommand{\AutoAlignPrimaryCCAdjustedValueA}{2,413}%
\newcommand{\AutoAlignPrimaryCCAdjustedValueB}{917}%
\newcommand{\AutoAlignPrimaryCCAdjustedValueC}{2,413}%
\newcommand{\AutoAlignPrimaryCCAdjustedValueD}{0.45}%
\newcommand{\AutoAlignPrimaryCCAdjustedValueE}{0.14}%
\newcommand{\AutoAlignPrimaryCCAdjustedValueF}{0.015}%
\newcommand{\AutoAlignPrimaryCCAdjustedValueG}{0.013}%
\newcommand{\AutoAlignPrimaryCCAdjustedValueH}{0.005}%
\newcommand{\AutoAlignPrimaryCCAdjustedValueI}{0.001}%
\newcommand{\AutoAlignPrimaryCCAdjustedValueJ}{0.124}%
\newcommand{\AutoAlignPrimaryCCAdjustedValueK}{0.063}%
\newcommand{\AutoAlignPrimaryCDRawValueA}{2,413}%
\newcommand{\AutoAlignPrimaryCDRawValueB}{913}%
\newcommand{\AutoAlignPrimaryCDRawValueC}{2,413}%
\newcommand{\AutoAlignPrimaryCDRawValueD}{1.90}%
\newcommand{\AutoAlignPrimaryCDRawValueE}{1.27}%
\newcommand{\AutoAlignPrimaryCDRawValueF}{0.047}%
\newcommand{\AutoAlignPrimaryCDRawValueG}{0.041}%
\newcommand{\AutoAlignPrimaryCDRawValueH}{0.153}%
\newcommand{\AutoAlignPrimaryCDRawValueI}{0.147}%
\newcommand{\AutoAlignPrimaryCDRawValueJ}{0.390}%
\newcommand{\AutoAlignPrimaryCDRawValueK}{0.329}%
\newcommand{\AutoAlignPrimaryCDAdjustedValueA}{2,413}%
\newcommand{\AutoAlignPrimaryCDAdjustedValueB}{917}%
\newcommand{\AutoAlignPrimaryCDAdjustedValueC}{2,413}%
\newcommand{\AutoAlignPrimaryCDAdjustedValueD}{0.95}%
\newcommand{\AutoAlignPrimaryCDAdjustedValueE}{0.51}%
\newcommand{\AutoAlignPrimaryCDAdjustedValueF}{0.040}%
\newcommand{\AutoAlignPrimaryCDAdjustedValueG}{0.028}%
\newcommand{\AutoAlignPrimaryCDAdjustedValueH}{0.033}%
\newcommand{\AutoAlignPrimaryCDAdjustedValueI}{0.022}%
\newcommand{\AutoAlignPrimaryCDAdjustedValueJ}{0.249}%
\newcommand{\AutoAlignPrimaryCDAdjustedValueK}{0.154}%
\newcommand{\AutoAlignPrimaryDARawValueA}{4,300}%
\newcommand{\AutoAlignPrimaryDARawValueB}{947}%
\newcommand{\AutoAlignPrimaryDARawValueC}{947}%
\newcommand{\AutoAlignPrimaryDARawValueD}{0.50}%
\newcommand{\AutoAlignPrimaryDARawValueE}{0.35}%
\newcommand{\AutoAlignPrimaryDARawValueF}{0.036}%
\newcommand{\AutoAlignPrimaryDARawValueG}{0.028}%
\newcommand{\AutoAlignPrimaryDARawValueH}{0.029}%
\newcommand{\AutoAlignPrimaryDARawValueI}{0.026}%
\newcommand{\AutoAlignPrimaryDARawValueJ}{0.299}%
\newcommand{\AutoAlignPrimaryDARawValueK}{0.237}%
\newcommand{\AutoAlignPrimaryDAAdjustedValueA}{4,300}%
\newcommand{\AutoAlignPrimaryDAAdjustedValueB}{955}%
\newcommand{\AutoAlignPrimaryDAAdjustedValueC}{955}%
\newcommand{\AutoAlignPrimaryDAAdjustedValueD}{0.25}%
\newcommand{\AutoAlignPrimaryDAAdjustedValueE}{0.16}%
\newcommand{\AutoAlignPrimaryDAAdjustedValueF}{0.035}%
\newcommand{\AutoAlignPrimaryDAAdjustedValueG}{0.027}%
\newcommand{\AutoAlignPrimaryDAAdjustedValueH}{0.033}%
\newcommand{\AutoAlignPrimaryDAAdjustedValueI}{0.029}%
\newcommand{\AutoAlignPrimaryDAAdjustedValueJ}{0.201}%
\newcommand{\AutoAlignPrimaryDAAdjustedValueK}{0.106}%
\newcommand{\AutoAlignPrimaryDBRawValueA}{4,284}%
\newcommand{\AutoAlignPrimaryDBRawValueB}{958}%
\newcommand{\AutoAlignPrimaryDBRawValueC}{958}%
\newcommand{\AutoAlignPrimaryDBRawValueD}{0.20}%
\newcommand{\AutoAlignPrimaryDBRawValueE}{0.26}%
\newcommand{\AutoAlignPrimaryDBRawValueF}{0.028}%
\newcommand{\AutoAlignPrimaryDBRawValueG}{0.025}%
\newcommand{\AutoAlignPrimaryDBRawValueH}{0.022}%
\newcommand{\AutoAlignPrimaryDBRawValueI}{0.019}%
\newcommand{\AutoAlignPrimaryDBRawValueJ}{0.266}%
\newcommand{\AutoAlignPrimaryDBRawValueK}{0.228}%
\newcommand{\AutoAlignPrimaryDBAdjustedValueA}{4,284}%
\newcommand{\AutoAlignPrimaryDBAdjustedValueB}{953}%
\newcommand{\AutoAlignPrimaryDBAdjustedValueC}{953}%
\newcommand{\AutoAlignPrimaryDBAdjustedValueD}{0.30}%
\newcommand{\AutoAlignPrimaryDBAdjustedValueE}{0.17}%
\newcommand{\AutoAlignPrimaryDBAdjustedValueF}{0.035}%
\newcommand{\AutoAlignPrimaryDBAdjustedValueG}{0.029}%
\newcommand{\AutoAlignPrimaryDBAdjustedValueH}{0.019}%
\newcommand{\AutoAlignPrimaryDBAdjustedValueI}{0.013}%
\newcommand{\AutoAlignPrimaryDBAdjustedValueJ}{0.159}%
\newcommand{\AutoAlignPrimaryDBAdjustedValueK}{0.097}%
\newcommand{\AutoAlignPrimaryDCRawValueA}{4,299}%
\newcommand{\AutoAlignPrimaryDCRawValueB}{956}%
\newcommand{\AutoAlignPrimaryDCRawValueC}{956}%
\newcommand{\AutoAlignPrimaryDCRawValueD}{0.20}%
\newcommand{\AutoAlignPrimaryDCRawValueE}{0.23}%
\newcommand{\AutoAlignPrimaryDCRawValueF}{0.027}%
\newcommand{\AutoAlignPrimaryDCRawValueG}{0.025}%
\newcommand{\AutoAlignPrimaryDCRawValueH}{0.027}%
\newcommand{\AutoAlignPrimaryDCRawValueI}{0.026}%
\newcommand{\AutoAlignPrimaryDCRawValueJ}{0.257}%
\newcommand{\AutoAlignPrimaryDCRawValueK}{0.218}%
\newcommand{\AutoAlignPrimaryDCAdjustedValueA}{4,299}%
\newcommand{\AutoAlignPrimaryDCAdjustedValueB}{961}%
\newcommand{\AutoAlignPrimaryDCAdjustedValueC}{961}%
\newcommand{\AutoAlignPrimaryDCAdjustedValueD}{0.30}%
\newcommand{\AutoAlignPrimaryDCAdjustedValueE}{0.18}%
\newcommand{\AutoAlignPrimaryDCAdjustedValueF}{0.030}%
\newcommand{\AutoAlignPrimaryDCAdjustedValueG}{0.026}%
\newcommand{\AutoAlignPrimaryDCAdjustedValueH}{0.020}%
\newcommand{\AutoAlignPrimaryDCAdjustedValueI}{0.015}%
\newcommand{\AutoAlignPrimaryDCAdjustedValueJ}{0.131}%
\newcommand{\AutoAlignPrimaryDCAdjustedValueK}{0.071}%
\newcommand{\AutoAlignPrimaryDDRawValueA}{4,301}%
\newcommand{\AutoAlignPrimaryDDRawValueB}{954}%
\newcommand{\AutoAlignPrimaryDDRawValueC}{954}%
\newcommand{\AutoAlignPrimaryDDRawValueD}{0.70}%
\newcommand{\AutoAlignPrimaryDDRawValueE}{0.44}%
\newcommand{\AutoAlignPrimaryDDRawValueF}{0.040}%
\newcommand{\AutoAlignPrimaryDDRawValueG}{0.030}%
\newcommand{\AutoAlignPrimaryDDRawValueH}{0.042}%
\newcommand{\AutoAlignPrimaryDDRawValueI}{0.040}%
\newcommand{\AutoAlignPrimaryDDRawValueJ}{0.264}%
\newcommand{\AutoAlignPrimaryDDRawValueK}{0.220}%
\newcommand{\AutoAlignPrimaryDDAdjustedValueA}{4,301}%
\newcommand{\AutoAlignPrimaryDDAdjustedValueB}{955}%
\newcommand{\AutoAlignPrimaryDDAdjustedValueC}{955}%
\newcommand{\AutoAlignPrimaryDDAdjustedValueD}{0.60}%
\newcommand{\AutoAlignPrimaryDDAdjustedValueE}{0.32}%
\newcommand{\AutoAlignPrimaryDDAdjustedValueF}{0.070}%
\newcommand{\AutoAlignPrimaryDDAdjustedValueG}{0.048}%
\newcommand{\AutoAlignPrimaryDDAdjustedValueH}{0.054}%
\newcommand{\AutoAlignPrimaryDDAdjustedValueI}{0.051}%
\newcommand{\AutoAlignPrimaryDDAdjustedValueJ}{0.193}%
\newcommand{\AutoAlignPrimaryDDAdjustedValueK}{0.129}%
\newcommand{\AutoAlignSecondaryAARawValueA}{201}%
\newcommand{\AutoAlignSecondaryAARawValueB}{201}%
\newcommand{\AutoAlignSecondaryAARawValueC}{201}%
\newcommand{\AutoAlignSecondaryAARawValueD}{93.53}%
\newcommand{\AutoAlignSecondaryAARawValueE}{0.96}%
\newcommand{\AutoAlignSecondaryAARawValueF}{0.623}%
\newcommand{\AutoAlignSecondaryAARawValueG}{0.384}%
\newcommand{\AutoAlignSecondaryAARawValueH}{0.800}%
\newcommand{\AutoAlignSecondaryAARawValueI}{0.412}%
\newcommand{\AutoAlignSecondaryAARawValueJ}{0.906}%
\newcommand{\AutoAlignSecondaryAARawValueK}{0.434}%
\newcommand{\AutoAlignSecondaryAAAdjustedValueA}{201}%
\newcommand{\AutoAlignSecondaryAAAdjustedValueB}{201}%
\newcommand{\AutoAlignSecondaryAAAdjustedValueC}{201}%
\newcommand{\AutoAlignSecondaryAAAdjustedValueD}{92.79}%
\newcommand{\AutoAlignSecondaryAAAdjustedValueE}{0.59}%
\newcommand{\AutoAlignSecondaryAAAdjustedValueF}{0.378}%
\newcommand{\AutoAlignSecondaryAAAdjustedValueG}{0.058}%
\newcommand{\AutoAlignSecondaryAAAdjustedValueH}{0.591}%
\newcommand{\AutoAlignSecondaryAAAdjustedValueI}{0.012}%
\newcommand{\AutoAlignSecondaryAAAdjustedValueJ}{0.830}%
\newcommand{\AutoAlignSecondaryAAAdjustedValueK}{0.046}%
\newcommand{\AutoAlignSecondaryABRawValueA}{201}%
\newcommand{\AutoAlignSecondaryABRawValueB}{201}%
\newcommand{\AutoAlignSecondaryABRawValueC}{201}%
\newcommand{\AutoAlignSecondaryABRawValueD}{58.96}%
\newcommand{\AutoAlignSecondaryABRawValueE}{5.77}%
\newcommand{\AutoAlignSecondaryABRawValueF}{0.266}%
\newcommand{\AutoAlignSecondaryABRawValueG}{0.234}%
\newcommand{\AutoAlignSecondaryABRawValueH}{0.239}%
\newcommand{\AutoAlignSecondaryABRawValueI}{0.187}%
\newcommand{\AutoAlignSecondaryABRawValueJ}{0.771}%
\newcommand{\AutoAlignSecondaryABRawValueK}{0.561}%
\newcommand{\AutoAlignSecondaryABAdjustedValueA}{201}%
\newcommand{\AutoAlignSecondaryABAdjustedValueB}{201}%
\newcommand{\AutoAlignSecondaryABAdjustedValueC}{201}%
\newcommand{\AutoAlignSecondaryABAdjustedValueD}{31.59}%
\newcommand{\AutoAlignSecondaryABAdjustedValueE}{0.63}%
\newcommand{\AutoAlignSecondaryABAdjustedValueF}{0.101}%
\newcommand{\AutoAlignSecondaryABAdjustedValueG}{0.056}%
\newcommand{\AutoAlignSecondaryABAdjustedValueH}{0.131}%
\newcommand{\AutoAlignSecondaryABAdjustedValueI}{0.003}%
\newcommand{\AutoAlignSecondaryABAdjustedValueJ}{0.428}%
\newcommand{\AutoAlignSecondaryABAdjustedValueK}{0.023}%
\newcommand{\AutoAlignSecondaryACRawValueA}{201}%
\newcommand{\AutoAlignSecondaryACRawValueB}{201}%
\newcommand{\AutoAlignSecondaryACRawValueC}{201}%
\newcommand{\AutoAlignSecondaryACRawValueD}{95.02}%
\newcommand{\AutoAlignSecondaryACRawValueE}{0.85}%
\newcommand{\AutoAlignSecondaryACRawValueF}{0.581}%
\newcommand{\AutoAlignSecondaryACRawValueG}{0.357}%
\newcommand{\AutoAlignSecondaryACRawValueH}{0.759}%
\newcommand{\AutoAlignSecondaryACRawValueI}{0.389}%
\newcommand{\AutoAlignSecondaryACRawValueJ}{0.876}%
\newcommand{\AutoAlignSecondaryACRawValueK}{0.375}%
\newcommand{\AutoAlignSecondaryACAdjustedValueA}{201}%
\newcommand{\AutoAlignSecondaryACAdjustedValueB}{201}%
\newcommand{\AutoAlignSecondaryACAdjustedValueC}{201}%
\newcommand{\AutoAlignSecondaryACAdjustedValueD}{94.03}%
\newcommand{\AutoAlignSecondaryACAdjustedValueE}{0.62}%
\newcommand{\AutoAlignSecondaryACAdjustedValueF}{0.324}%
\newcommand{\AutoAlignSecondaryACAdjustedValueG}{0.063}%
\newcommand{\AutoAlignSecondaryACAdjustedValueH}{0.545}%
\newcommand{\AutoAlignSecondaryACAdjustedValueI}{0.017}%
\newcommand{\AutoAlignSecondaryACAdjustedValueJ}{0.805}%
\newcommand{\AutoAlignSecondaryACAdjustedValueK}{0.040}%
\newcommand{\AutoAlignSecondaryADRawValueA}{201}%
\newcommand{\AutoAlignSecondaryADRawValueB}{201}%
\newcommand{\AutoAlignSecondaryADRawValueC}{201}%
\newcommand{\AutoAlignSecondaryADRawValueD}{67.41}%
\newcommand{\AutoAlignSecondaryADRawValueE}{4.48}%
\newcommand{\AutoAlignSecondaryADRawValueF}{0.253}%
\newcommand{\AutoAlignSecondaryADRawValueG}{0.235}%
\newcommand{\AutoAlignSecondaryADRawValueH}{0.254}%
\newcommand{\AutoAlignSecondaryADRawValueI}{0.194}%
\newcommand{\AutoAlignSecondaryADRawValueJ}{0.802}%
\newcommand{\AutoAlignSecondaryADRawValueK}{0.548}%
\newcommand{\AutoAlignSecondaryADAdjustedValueA}{201}%
\newcommand{\AutoAlignSecondaryADAdjustedValueB}{201}%
\newcommand{\AutoAlignSecondaryADAdjustedValueC}{201}%
\newcommand{\AutoAlignSecondaryADAdjustedValueD}{53.48}%
\newcommand{\AutoAlignSecondaryADAdjustedValueE}{1.22}%
\newcommand{\AutoAlignSecondaryADAdjustedValueF}{0.108}%
\newcommand{\AutoAlignSecondaryADAdjustedValueG}{0.059}%
\newcommand{\AutoAlignSecondaryADAdjustedValueH}{0.155}%
\newcommand{\AutoAlignSecondaryADAdjustedValueI}{0.003}%
\newcommand{\AutoAlignSecondaryADAdjustedValueJ}{0.554}%
\newcommand{\AutoAlignSecondaryADAdjustedValueK}{0.037}%
\newcommand{\AutoAlignSecondaryBARawValueA}{2,412}%
\newcommand{\AutoAlignSecondaryBARawValueB}{919}%
\newcommand{\AutoAlignSecondaryBARawValueC}{2,412}%
\newcommand{\AutoAlignSecondaryBARawValueD}{1.35}%
\newcommand{\AutoAlignSecondaryBARawValueE}{0.87}%
\newcommand{\AutoAlignSecondaryBARawValueF}{0.034}%
\newcommand{\AutoAlignSecondaryBARawValueG}{0.029}%
\newcommand{\AutoAlignSecondaryBARawValueH}{0.045}%
\newcommand{\AutoAlignSecondaryBARawValueI}{0.039}%
\newcommand{\AutoAlignSecondaryBARawValueJ}{0.332}%
\newcommand{\AutoAlignSecondaryBARawValueK}{0.271}%
\newcommand{\AutoAlignSecondaryBAAdjustedValueA}{2,412}%
\newcommand{\AutoAlignSecondaryBAAdjustedValueB}{923}%
\newcommand{\AutoAlignSecondaryBAAdjustedValueC}{2,412}%
\newcommand{\AutoAlignSecondaryBAAdjustedValueD}{0.60}%
\newcommand{\AutoAlignSecondaryBAAdjustedValueE}{0.27}%
\newcommand{\AutoAlignSecondaryBAAdjustedValueF}{0.020}%
\newcommand{\AutoAlignSecondaryBAAdjustedValueG}{0.014}%
\newcommand{\AutoAlignSecondaryBAAdjustedValueH}{0.012}%
\newcommand{\AutoAlignSecondaryBAAdjustedValueI}{0.002}%
\newcommand{\AutoAlignSecondaryBAAdjustedValueJ}{0.175}%
\newcommand{\AutoAlignSecondaryBAAdjustedValueK}{0.076}%
\newcommand{\AutoAlignSecondaryBBRawValueA}{2,406}%
\newcommand{\AutoAlignSecondaryBBRawValueB}{931}%
\newcommand{\AutoAlignSecondaryBBRawValueC}{2,406}%
\newcommand{\AutoAlignSecondaryBBRawValueD}{1.20}%
\newcommand{\AutoAlignSecondaryBBRawValueE}{0.72}%
\newcommand{\AutoAlignSecondaryBBRawValueF}{0.029}%
\newcommand{\AutoAlignSecondaryBBRawValueG}{0.024}%
\newcommand{\AutoAlignSecondaryBBRawValueH}{0.036}%
\newcommand{\AutoAlignSecondaryBBRawValueI}{0.036}%
\newcommand{\AutoAlignSecondaryBBRawValueJ}{0.280}%
\newcommand{\AutoAlignSecondaryBBRawValueK}{0.248}%
\newcommand{\AutoAlignSecondaryBBAdjustedValueA}{2,406}%
\newcommand{\AutoAlignSecondaryBBAdjustedValueB}{917}%
\newcommand{\AutoAlignSecondaryBBAdjustedValueC}{2,406}%
\newcommand{\AutoAlignSecondaryBBAdjustedValueD}{0.40}%
\newcommand{\AutoAlignSecondaryBBAdjustedValueE}{0.23}%
\newcommand{\AutoAlignSecondaryBBAdjustedValueF}{0.018}%
\newcommand{\AutoAlignSecondaryBBAdjustedValueG}{0.014}%
\newcommand{\AutoAlignSecondaryBBAdjustedValueH}{0.003}%
\newcommand{\AutoAlignSecondaryBBAdjustedValueI}{0.002}%
\newcommand{\AutoAlignSecondaryBBAdjustedValueJ}{0.124}%
\newcommand{\AutoAlignSecondaryBBAdjustedValueK}{0.076}%
\newcommand{\AutoAlignSecondaryBCRawValueA}{2,413}%
\newcommand{\AutoAlignSecondaryBCRawValueB}{913}%
\newcommand{\AutoAlignSecondaryBCRawValueC}{2,413}%
\newcommand{\AutoAlignSecondaryBCRawValueD}{0.95}%
\newcommand{\AutoAlignSecondaryBCRawValueE}{0.57}%
\newcommand{\AutoAlignSecondaryBCRawValueF}{0.026}%
\newcommand{\AutoAlignSecondaryBCRawValueG}{0.023}%
\newcommand{\AutoAlignSecondaryBCRawValueH}{0.034}%
\newcommand{\AutoAlignSecondaryBCRawValueI}{0.033}%
\newcommand{\AutoAlignSecondaryBCRawValueJ}{0.292}%
\newcommand{\AutoAlignSecondaryBCRawValueK}{0.256}%
\newcommand{\AutoAlignSecondaryBCAdjustedValueA}{2,413}%
\newcommand{\AutoAlignSecondaryBCAdjustedValueB}{917}%
\newcommand{\AutoAlignSecondaryBCAdjustedValueC}{2,413}%
\newcommand{\AutoAlignSecondaryBCAdjustedValueD}{0.30}%
\newcommand{\AutoAlignSecondaryBCAdjustedValueE}{0.15}%
\newcommand{\AutoAlignSecondaryBCAdjustedValueF}{0.015}%
\newcommand{\AutoAlignSecondaryBCAdjustedValueG}{0.013}%
\newcommand{\AutoAlignSecondaryBCAdjustedValueH}{0.004}%
\newcommand{\AutoAlignSecondaryBCAdjustedValueI}{0.001}%
\newcommand{\AutoAlignSecondaryBCAdjustedValueJ}{0.126}%
\newcommand{\AutoAlignSecondaryBCAdjustedValueK}{0.066}%
\newcommand{\AutoAlignSecondaryBDRawValueA}{2,413}%
\newcommand{\AutoAlignSecondaryBDRawValueB}{913}%
\newcommand{\AutoAlignSecondaryBDRawValueC}{2,413}%
\newcommand{\AutoAlignSecondaryBDRawValueD}{1.55}%
\newcommand{\AutoAlignSecondaryBDRawValueE}{1.02}%
\newcommand{\AutoAlignSecondaryBDRawValueF}{0.038}%
\newcommand{\AutoAlignSecondaryBDRawValueG}{0.033}%
\newcommand{\AutoAlignSecondaryBDRawValueH}{0.078}%
\newcommand{\AutoAlignSecondaryBDRawValueI}{0.075}%
\newcommand{\AutoAlignSecondaryBDRawValueJ}{0.348}%
\newcommand{\AutoAlignSecondaryBDRawValueK}{0.311}%
\newcommand{\AutoAlignSecondaryBDAdjustedValueA}{2,413}%
\newcommand{\AutoAlignSecondaryBDAdjustedValueB}{917}%
\newcommand{\AutoAlignSecondaryBDAdjustedValueC}{2,413}%
\newcommand{\AutoAlignSecondaryBDAdjustedValueD}{0.30}%
\newcommand{\AutoAlignSecondaryBDAdjustedValueE}{0.27}%
\newcommand{\AutoAlignSecondaryBDAdjustedValueF}{0.031}%
\newcommand{\AutoAlignSecondaryBDAdjustedValueG}{0.022}%
\newcommand{\AutoAlignSecondaryBDAdjustedValueH}{0.015}%
\newcommand{\AutoAlignSecondaryBDAdjustedValueI}{0.007}%
\newcommand{\AutoAlignSecondaryBDAdjustedValueJ}{0.208}%
\newcommand{\AutoAlignSecondaryBDAdjustedValueK}{0.132}%
\newcommand{\AutoAlignSecondaryCARawValueA}{4,300}%
\newcommand{\AutoAlignSecondaryCARawValueB}{947}%
\newcommand{\AutoAlignSecondaryCARawValueC}{947}%
\newcommand{\AutoAlignSecondaryCARawValueD}{0.30}%
\newcommand{\AutoAlignSecondaryCARawValueE}{0.33}%
\newcommand{\AutoAlignSecondaryCARawValueF}{0.036}%
\newcommand{\AutoAlignSecondaryCARawValueG}{0.028}%
\newcommand{\AutoAlignSecondaryCARawValueH}{0.031}%
\newcommand{\AutoAlignSecondaryCARawValueI}{0.026}%
\newcommand{\AutoAlignSecondaryCARawValueJ}{0.278}%
\newcommand{\AutoAlignSecondaryCARawValueK}{0.218}%
\newcommand{\AutoAlignSecondaryCAAdjustedValueA}{4,300}%
\newcommand{\AutoAlignSecondaryCAAdjustedValueB}{955}%
\newcommand{\AutoAlignSecondaryCAAdjustedValueC}{955}%
\newcommand{\AutoAlignSecondaryCAAdjustedValueD}{0.60}%
\newcommand{\AutoAlignSecondaryCAAdjustedValueE}{0.13}%
\newcommand{\AutoAlignSecondaryCAAdjustedValueF}{0.038}%
\newcommand{\AutoAlignSecondaryCAAdjustedValueG}{0.027}%
\newcommand{\AutoAlignSecondaryCAAdjustedValueH}{0.024}%
\newcommand{\AutoAlignSecondaryCAAdjustedValueI}{0.023}%
\newcommand{\AutoAlignSecondaryCAAdjustedValueJ}{0.135}%
\newcommand{\AutoAlignSecondaryCAAdjustedValueK}{0.047}%
\newcommand{\AutoAlignSecondaryCBRawValueA}{4,284}%
\newcommand{\AutoAlignSecondaryCBRawValueB}{958}%
\newcommand{\AutoAlignSecondaryCBRawValueC}{958}%
\newcommand{\AutoAlignSecondaryCBRawValueD}{0.15}%
\newcommand{\AutoAlignSecondaryCBRawValueE}{0.29}%
\newcommand{\AutoAlignSecondaryCBRawValueF}{0.025}%
\newcommand{\AutoAlignSecondaryCBRawValueG}{0.024}%
\newcommand{\AutoAlignSecondaryCBRawValueH}{0.019}%
\newcommand{\AutoAlignSecondaryCBRawValueI}{0.016}%
\newcommand{\AutoAlignSecondaryCBRawValueJ}{0.227}%
\newcommand{\AutoAlignSecondaryCBRawValueK}{0.191}%
\newcommand{\AutoAlignSecondaryCBAdjustedValueA}{4,284}%
\newcommand{\AutoAlignSecondaryCBAdjustedValueB}{953}%
\newcommand{\AutoAlignSecondaryCBAdjustedValueC}{953}%
\newcommand{\AutoAlignSecondaryCBAdjustedValueD}{0.15}%
\newcommand{\AutoAlignSecondaryCBAdjustedValueE}{0.15}%
\newcommand{\AutoAlignSecondaryCBAdjustedValueF}{0.036}%
\newcommand{\AutoAlignSecondaryCBAdjustedValueG}{0.029}%
\newcommand{\AutoAlignSecondaryCBAdjustedValueH}{0.014}%
\newcommand{\AutoAlignSecondaryCBAdjustedValueI}{0.013}%
\newcommand{\AutoAlignSecondaryCBAdjustedValueJ}{0.071}%
\newcommand{\AutoAlignSecondaryCBAdjustedValueK}{0.022}%
\newcommand{\AutoAlignSecondaryCCRawValueA}{4,299}%
\newcommand{\AutoAlignSecondaryCCRawValueB}{956}%
\newcommand{\AutoAlignSecondaryCCRawValueC}{956}%
\newcommand{\AutoAlignSecondaryCCRawValueD}{0.40}%
\newcommand{\AutoAlignSecondaryCCRawValueE}{0.24}%
\newcommand{\AutoAlignSecondaryCCRawValueF}{0.025}%
\newcommand{\AutoAlignSecondaryCCRawValueG}{0.024}%
\newcommand{\AutoAlignSecondaryCCRawValueH}{0.024}%
\newcommand{\AutoAlignSecondaryCCRawValueI}{0.024}%
\newcommand{\AutoAlignSecondaryCCRawValueJ}{0.231}%
\newcommand{\AutoAlignSecondaryCCRawValueK}{0.201}%
\newcommand{\AutoAlignSecondaryCCAdjustedValueA}{4,299}%
\newcommand{\AutoAlignSecondaryCCAdjustedValueB}{961}%
\newcommand{\AutoAlignSecondaryCCAdjustedValueC}{961}%
\newcommand{\AutoAlignSecondaryCCAdjustedValueD}{0.45}%
\newcommand{\AutoAlignSecondaryCCAdjustedValueE}{0.14}%
\newcommand{\AutoAlignSecondaryCCAdjustedValueF}{0.029}%
\newcommand{\AutoAlignSecondaryCCAdjustedValueG}{0.026}%
\newcommand{\AutoAlignSecondaryCCAdjustedValueH}{0.012}%
\newcommand{\AutoAlignSecondaryCCAdjustedValueI}{0.011}%
\newcommand{\AutoAlignSecondaryCCAdjustedValueJ}{0.064}%
\newcommand{\AutoAlignSecondaryCCAdjustedValueK}{0.017}%
\newcommand{\AutoAlignSecondaryCDRawValueA}{4,301}%
\newcommand{\AutoAlignSecondaryCDRawValueB}{954}%
\newcommand{\AutoAlignSecondaryCDRawValueC}{954}%
\newcommand{\AutoAlignSecondaryCDRawValueD}{0.45}%
\newcommand{\AutoAlignSecondaryCDRawValueE}{0.28}%
\newcommand{\AutoAlignSecondaryCDRawValueF}{0.035}%
\newcommand{\AutoAlignSecondaryCDRawValueG}{0.028}%
\newcommand{\AutoAlignSecondaryCDRawValueH}{0.036}%
\newcommand{\AutoAlignSecondaryCDRawValueI}{0.032}%
\newcommand{\AutoAlignSecondaryCDRawValueJ}{0.268}%
\newcommand{\AutoAlignSecondaryCDRawValueK}{0.224}%
\newcommand{\AutoAlignSecondaryCDAdjustedValueA}{4,301}%
\newcommand{\AutoAlignSecondaryCDAdjustedValueB}{955}%
\newcommand{\AutoAlignSecondaryCDAdjustedValueC}{955}%
\newcommand{\AutoAlignSecondaryCDAdjustedValueD}{0.25}%
\newcommand{\AutoAlignSecondaryCDAdjustedValueE}{0.19}%
\newcommand{\AutoAlignSecondaryCDAdjustedValueF}{0.056}%
\newcommand{\AutoAlignSecondaryCDAdjustedValueG}{0.039}%
\newcommand{\AutoAlignSecondaryCDAdjustedValueH}{0.040}%
\newcommand{\AutoAlignSecondaryCDAdjustedValueI}{0.033}%
\newcommand{\AutoAlignSecondaryCDAdjustedValueJ}{0.101}%
\newcommand{\AutoAlignSecondaryCDAdjustedValueK}{0.032}%

\newcommand{\IwiGlmReasPostPct}{5.7}%
\newcommand{\IwiKimiReasPostPct}{11.4}%
\newcommand{\IwiPooledReasN}{2,000}%
\newcommand{\IwiPooledReasPostN}{171}%
\newcommand{\IwiPooledReasPostPct}{8.6}%
\newcommand{\IwiPooledJustPostN}{54}%
\newcommand{\IwiPooledJustPostPct}{2.7}%
\newcommand{\MalGlmReasPostPct}{71.4}%
\newcommand{\MalKimiReasPostPct}{21.2}%
\newcommand{\MalPooledReasN}{1,982}%
\newcommand{\MalPooledReasPostPct}{46.1}%
\newcommand{\MalPooledJustPostPct}{5.7}%
\newcommand{\AutoIwiRandomResultsValueG}{0.451}%
\newcommand{\AutoIwiRandomResultsValueH}{14.15}%
\newcommand{\AutoIwiRandomResultsValueI}{0.450}%
\newcommand{\AutoIwiRandomResultsValueJ}{14.17}%
\newcommand{\AutoIwiRandomResultsValueK}{0.471}%
\newcommand{\AutoIwiRandomResultsValueL}{13.90}%
\newcommand{\AutoIwiRandomResultsValueM}{0.456}%
\newcommand{\AutoIwiRandomResultsValueN}{14.09}%
\newcommand{\AutoIwiRandomResultsValueO}{0.593}%
\newcommand{\AutoIwiRandomResultsValueP}{12.19}%
\newcommand{\AutoIwiRandomResultsValueQ}{0.611}%
\newcommand{\AutoIwiRandomResultsValueR}{11.92}%
\newcommand{\AutoIwiRandomResultsValueS}{0.532}%
\newcommand{\AutoIwiRandomResultsValueT}{13.07}%
\newcommand{\AutoIwiRandomResultsValueU}{0.087}%
\newcommand{\AutoIwiRandomResultsValueV}{18.26}%
\newcommand{\AutoIwiRandomResultsValueW}{0.633}%
\newcommand{\AutoIwiRandomResultsValueX}{11.58}%
\newcommand{\AutoIwiRandomResultsValueY}{0.618}%
\newcommand{\AutoIwiRandomResultsValueZ}{11.81}%
\newcommand{\AutoIwiRandomResultsValueAA}{0.681}%
\newcommand{\AutoIwiRandomResultsValueAB}{10.79}%
\newcommand{\AutoIwiRandomResultsValueAC}{0.673}%
\newcommand{\AutoIwiRandomResultsValueAD}{10.92}%
\newcommand{\AutoIwiRandomResultsValueAE}{100}%
\newcommand{\AutoIwiRandomResultsValueAF}{0.633}%
\newcommand{\AutoIwiRandomResultsValueAJ}{11.58}%
\newcommand{\AutoIwiRandomResultsValueAM}{0.618}%
\newcommand{\AutoIwiRandomResultsValueAQ}{11.81}%
\newcommand{\AutoIwiRandomResultsValueAT}{0.24}%
\newcommand{\AutoIwiRandomResultsValueAU}{0.15}%
\newcommand{\AutoIwiRandomResultsValueAV}{0.35}%
\newcommand{\AutoIwiRandomResultsValueAW}{0.622}%
\newcommand{\AutoIwiRandomResultsValueAX}{11.75}%
\newcommand{\AutoIwiRandomResultsValueAY}{-0.18}%
\newcommand{\AutoIwiRandomResultsValueAZ}{-0.29}%
\newcommand{\AutoIwiRandomResultsValueBA}{-0.08}%
\newcommand{\AutoIwiRandomResultsValueBB}{0.681}%
\newcommand{\AutoIwiRandomResultsValueBC}{10.79}%
\newcommand{\AutoIwiRandomResultsValueBJ}{92.4}%
\newcommand{\AutoIwiRandomResultsValueBM}{0.381}%
\newcommand{\AutoIwiRandomResultsValueBN}{0.338}%
\newcommand{\AutoIwiRandomResultsValueBO}{11.81}%
\newcommand{\AutoIwiRandomResultsValueBP}{12.22}%
\newcommand{\AutoIwiRandomResultsValueBQ}{0.639}%
\newcommand{\AutoIwiRandomResultsValueBR}{11.48}%
\newcommand{\AutoIwiRandomResultsValueBS}{0.630}%
\newcommand{\AutoIwiRandomResultsValueBT}{0.648}%
\newcommand{\AutoIwiRandomResultsValueBU}{0.649}%
\newcommand{\AutoIwiRandomResultsValueBV}{11.32}%
\newcommand{\AutoIwiRandomResultsValueBW}{0.640}%
\newcommand{\AutoIwiRandomResultsValueBX}{0.658}%
\newcommand{\AutoIwiRandomResultsValueBY}{0.637}%
\newcommand{\AutoIwiRandomResultsValueBZ}{11.51}%
\newcommand{\AutoIwiRandomResultsValueCA}{0.628}%
\newcommand{\AutoIwiRandomResultsValueCB}{0.647}%
\newcommand{\AutoIwiRandomResultsValueCC}{0.644}%
\newcommand{\AutoIwiRandomResultsValueCD}{11.41}%
\newcommand{\AutoIwiRandomResultsValueCE}{0.633}%
\newcommand{\AutoIwiRandomResultsValueCF}{0.653}%
\newcommand{\AutoIwiRandomResultsValueCG}{0.652}%
\newcommand{\AutoIwiRandomResultsValueCH}{11.27}%
\newcommand{\AutoIwiRandomResultsValueCI}{0.643}%
\newcommand{\AutoIwiRandomResultsValueCJ}{0.660}%
\newcommand{\AutoIwiRandomResultsValueCK}{0.652}%
\newcommand{\AutoIwiRandomResultsValueCL}{11.27}%
\newcommand{\AutoIwiRandomResultsValueCM}{0.643}%
\newcommand{\AutoIwiRandomResultsValueCN}{0.661}%
\newcommand{\AutoIwiRandomResultsValueCO}{0.606}%
\newcommand{\AutoIwiRandomResultsValueCP}{11.92}%
\newcommand{\AutoIwiRandomResultsValueCQ}{0.633}%
\newcommand{\AutoIwiRandomResultsValueCR}{11.58}%
\newcommand{\AutoIwiRandomResultsValueCS}{0.668}%
\newcommand{\AutoIwiRandomResultsValueCT}{10.95}%
\newcommand{\AutoIwiRandomResultsValueCU}{0.649}%
\newcommand{\AutoIwiRandomResultsValueCV}{11.32}%
\newcommand{\AutoIwiRandomResultsValueCW}{0.697}%
\newcommand{\AutoIwiRandomResultsValueCX}{10.46}%
\newcommand{\AutoIwiRandomResultsValueCY}{0.681}%
\newcommand{\AutoIwiRandomResultsValueCZ}{10.79}%
\newcommand{\AutoIwiRandomResultsValueDA}{0.772}%
\newcommand{\AutoIwiRandomResultsValueDB}{9.04}%
\newcommand{\AutoIwiRandomResultsValueDC}{1,536}%
\newcommand{\AutoIwiRandomResultsValueDD}{256}%

\newcommand{\AutoIwiResultsValueB}{0.258}%
\newcommand{\AutoIwiResultsValueC}{12.40}%
\newcommand{\AutoIwiResultsValueD}{0.155}%
\newcommand{\AutoIwiResultsValueE}{13.24}%
\newcommand{\AutoIwiResultsValueF}{0.84}%
\newcommand{\AutoIwiResultsValueG}{0.59}%
\newcommand{\AutoIwiResultsValueH}{1.11}%
\newcommand{\AutoIwiResultsValueI}{0.196}%
\newcommand{\AutoIwiResultsValueJ}{12.92}%
\newcommand{\AutoIwiResultsValueK}{0.111}%
\newcommand{\AutoIwiResultsValueL}{13.59}%
\newcommand{\AutoIwiResultsValueM}{0.67}%
\newcommand{\AutoIwiResultsValueN}{0.39}%
\newcommand{\AutoIwiResultsValueO}{0.95}%
\newcommand{\AutoIwiResultsValueP}{0.272}%
\newcommand{\AutoIwiResultsValueQ}{12.29}%
\newcommand{\AutoIwiResultsValueR}{0.265}%
\newcommand{\AutoIwiResultsValueS}{12.35}%
\newcommand{\AutoIwiResultsValueT}{0.07}%
\newcommand{\AutoIwiResultsValueU}{-0.20}%
\newcommand{\AutoIwiResultsValueV}{0.33}%
\newcommand{\AutoIwiResultsValueW}{0.190}%
\newcommand{\AutoIwiResultsValueX}{12.97}%
\newcommand{\AutoIwiResultsValueY}{-0.435}%
\newcommand{\AutoIwiResultsValueZ}{17.26}%
\newcommand{\AutoIwiResultsValueAA}{4.29}%
\newcommand{\AutoIwiResultsValueAB}{3.89}%
\newcommand{\AutoIwiResultsValueAC}{4.66}%
\newcommand{\AutoIwiResultsValueAD}{0.339}%
\newcommand{\AutoIwiResultsValueAE}{11.72}%
\newcommand{\AutoIwiResultsValueAF}{0.273}%
\newcommand{\AutoIwiResultsValueAG}{12.28}%
\newcommand{\AutoIwiResultsValueAH}{0.56}%
\newcommand{\AutoIwiResultsValueAI}{0.32}%
\newcommand{\AutoIwiResultsValueAJ}{0.82}%
\newcommand{\AutoIwiResultsValueAK}{0.397}%
\newcommand{\AutoIwiResultsValueAL}{11.19}%
\newcommand{\AutoIwiResultsValueAM}{0.368}%
\newcommand{\AutoIwiResultsValueAN}{11.45}%
\newcommand{\AutoIwiResultsValueAO}{0.27}%
\newcommand{\AutoIwiResultsValueAP}{0.13}%
\newcommand{\AutoIwiResultsValueAQ}{0.41}%
\newcommand{\AutoIwiResultsValueAR}{3,030}%
\newcommand{\AutoIwiResultsValueAS}{41,518}%
\newcommand{\AutoIwiResultsValueBE}{0.339}%
\newcommand{\AutoIwiResultsValueBF}{-0.69}%
\newcommand{\AutoIwiResultsValueBQ}{0.273}%
\newcommand{\AutoIwiResultsValueBR}{-0.96}%
\newcommand{\AutoIwiResultsValueBV}{0.397}%
\newcommand{\AutoIwiResultsValueBW}{11.19}%
\newcommand{\AutoIwiResultsValueCB}{13.78}%
\newcommand{\AutoIwiResultsValueCC}{13.66}%
\newcommand{\AutoIwiResultsValueCD}{12.89}%
\newcommand{\AutoIwiResultsValueCE}{12.27}%
\newcommand{\AutoIwiResultsValueCF}{0.55}%
\newcommand{\AutoIwiResultsValueCH}{-0.84}%
\newcommand{\AutoIwiResultsValueCI}{-0.29}%
\newcommand{\AutoIwiResultsValueCJ}{-1.57}%
\newcommand{\AutoIwiResultsValueCK}{0.12}%
\newcommand{\AutoIwiResultsValueCL}{-1.97}%
\newcommand{\AutoIwiResultsValueCM}{0.05}%

\newcommand{\AutoIwiMultimodalValueA}{384}%
\newcommand{\AutoIwiMultimodalValueB}{512}%
\newcommand{\AutoIwiMultimodalValueC}{61,976}%
\newcommand{\AutoIwiMultimodalValueH}{37,686}%
\newcommand{\AutoIwiMultimodalValueI}{2,916}%
\newcommand{\AutoIwiMultimodalValueL}{0.720}%
\newcommand{\AutoIwiMultimodalValueM}{10.18}%
\newcommand{\AutoIwiMultimodalValueN}{0.477}%
\newcommand{\AutoIwiMultimodalValueO}{10.50}%
\newcommand{\AutoIwiMultimodalValueP}{0.657}%
\newcommand{\AutoIwiMultimodalValueQ}{11.27}%
\newcommand{\AutoIwiMultimodalValueR}{0.390}%
\newcommand{\AutoIwiMultimodalValueS}{11.34}%
\newcommand{\AutoIwiMultimodalValueT}{0.747}%
\newcommand{\AutoIwiMultimodalValueU}{9.68}%
\newcommand{\AutoIwiMultimodalValueV}{0.529}%
\newcommand{\AutoIwiMultimodalValueW}{9.96}%
\newcommand{\AutoIwiMultimodalValueX}{0.655}%
\newcommand{\AutoIwiMultimodalValueY}{11.30}%
\newcommand{\AutoIwiMultimodalValueZ}{0.337}%
\newcommand{\AutoIwiMultimodalValueAA}{11.82}%
\newcommand{\AutoIwiMultimodalValueAB}{0.638}%
\newcommand{\AutoIwiMultimodalValueAC}{11.57}%
\newcommand{\AutoIwiMultimodalValueAD}{0.347}%
\newcommand{\AutoIwiMultimodalValueAE}{11.73}%
\newcommand{\AutoIwiMultimodalValueAF}{0.622}%
\newcommand{\AutoIwiMultimodalValueAG}{11.82}%
\newcommand{\AutoIwiMultimodalValueAH}{0.277}%
\newcommand{\AutoIwiMultimodalValueAI}{12.34}%
\newcommand{\AutoIwiMultimodalValueAJ}{0.685}%
\newcommand{\AutoIwiMultimodalValueAK}{10.80}%
\newcommand{\AutoIwiMultimodalValueAL}{0.402}%
\newcommand{\AutoIwiMultimodalValueAM}{11.22}%
\newcommand{\AutoIwiMultimodalValueAN}{0.677}%
\newcommand{\AutoIwiMultimodalValueAO}{10.93}%
\newcommand{\AutoIwiMultimodalValueAP}{0.371}%
\newcommand{\AutoIwiMultimodalValueAQ}{11.51}%
\newcommand{\AutoIwiMultimodalValueAR}{0.783}%
\newcommand{\AutoIwiMultimodalValueAS}{8.96}%
\newcommand{\AutoIwiMultimodalValueAT}{0.605}%
\newcommand{\AutoIwiMultimodalValueAU}{9.12}%
\newcommand{\AutoIwiMultimodalValueAV}{0.786}%
\newcommand{\AutoIwiMultimodalValueAW}{8.90}%
\newcommand{\AutoIwiMultimodalValueAX}{0.605}%
\newcommand{\AutoIwiMultimodalValueAY}{9.12}%
\newcommand{\AutoIwiMultimodalValueAZ}{0.793}%
\newcommand{\AutoIwiMultimodalValueBA}{8.75}%
\newcommand{\AutoIwiMultimodalValueBB}{0.625}%
\newcommand{\AutoIwiMultimodalValueBC}{8.89}%
\newcommand{\AutoIwiMultimodalValueBD}{0.789}%
\newcommand{\AutoIwiMultimodalValueBE}{8.83}%
\newcommand{\AutoIwiMultimodalValueBF}{0.608}%
\newcommand{\AutoIwiMultimodalValueBG}{9.08}%
\newcommand{\AutoIwiMultimodalValueBI}{+0.109}%
\newcommand{\AutoIwiMultimodalValueBK}{0.103}%
\newcommand{\AutoIwiMultimodalValueBL}{0.114}%
\newcommand{\AutoIwiMultimodalValueBM}{+0.223}%
\newcommand{\AutoIwiMultimodalValueBO}{0.189}%
\newcommand{\AutoIwiMultimodalValueBP}{0.262}%
\newcommand{\AutoIwiMultimodalValueBQ}{+0.007}%
\newcommand{\AutoIwiMultimodalValueBU}{+0.020}%
\newcommand{\AutoIwiMultimodalValueBY}{+0.003}%
\newcommand{\AutoIwiMultimodalValueCC}{+0.003}%
\newcommand{\AutoIwiMultimodalValueCG}{+0.001}%
\newcommand{\AutoIwiMultimodalValueCR}{0.783}%
\newcommand{\AutoIwiMultimodalValueCT}{0.772}%
\newcommand{\AutoIwiMultimodalValueCV}{+0.0033}%
\newcommand{\AutoIwiMultimodalValueCW}{+0.0023}%
\newcommand{\AutoIwiMultimodalValueCX}{+0.0046}%
\newcommand{\AutoIwiMultimodalValueCY}{-0.0153}%
\newcommand{\AutoIwiMultimodalAppendixValueA}{0.484}%
\newcommand{\AutoIwiMultimodalAppendixValueB}{11.26}%
\newcommand{\AutoIwiMultimodalAppendixValueE}{0.392}%
\newcommand{\AutoIwiMultimodalAppendixValueF}{12.23}%
\newcommand{\AutoIwiMultimodalAppendixValueI}{0.545}%
\newcommand{\AutoIwiMultimodalAppendixValueJ}{10.58}%
\newcommand{\AutoIwiMultimodalAppendixValueM}{0.339}%
\newcommand{\AutoIwiMultimodalAppendixValueN}{12.75}%
\newcommand{\AutoIwiMultimodalAppendixValueQ}{0.383}%
\newcommand{\AutoIwiMultimodalAppendixValueR}{12.32}%
\newcommand{\AutoIwiMultimodalAppendixValueU}{0.320}%
\newcommand{\AutoIwiMultimodalAppendixValueV}{12.94}%
\newcommand{\AutoIwiMultimodalAppendixValueY}{0.412}%
\newcommand{\AutoIwiMultimodalAppendixValueZ}{12.02}%
\newcommand{\AutoIwiMultimodalAppendixValueAC}{0.387}%
\newcommand{\AutoIwiMultimodalAppendixValueAD}{12.28}%
\newcommand{\AutoIwiMultimodalAppendixValueAG}{0.597}%
\newcommand{\AutoIwiMultimodalAppendixValueAH}{9.96}%
\newcommand{\AutoIwiMultimodalAppendixValueAK}{0.595}%
\newcommand{\AutoIwiMultimodalAppendixValueAL}{9.98}%
\newcommand{\AutoIwiMultimodalAppendixValueAO}{0.614}%
\newcommand{\AutoIwiMultimodalAppendixValueAP}{9.75}%
\newcommand{\AutoIwiMultimodalAppendixValueAS}{0.602}%
\newcommand{\AutoIwiMultimodalAppendixValueAT}{9.90}%
\newcommand{\AutoIwiMultimodalAppendixValueAW}{25,552}%
\newcommand{\AutoIwiMultimodalAppendixValueAX}{1,018}%
\newcommand{\AutoIwiMultimodalAppendixValueBA}{1}%
\newcommand{\AutoIwiMultimodalAppendixValueBB}{9}%
\newcommand{\AutoIwiMultimodalAppendixValueBC}{23}%
\newcommand{\AutoIwiMultimodalAppendixValueBD}{13.3}%
\newcommand{\AutoIwiMultimodalAppendixValueBE}{1}%
\newcommand{\AutoIwiMultimodalAppendixValueBF}{1}%
\newcommand{\AutoIwiMultimodalAppendixValueBG}{4}%
\newcommand{\AutoIwiMultimodalAppendixValueBH}{0.0}%
\newcommand{\AutoIwiMultimodalAppendixValueBI}{99}%
\newcommand{\AutoIwiMultimodalAppendixValueBJ}{0.581}%
\newcommand{\AutoIwiMultimodalAppendixValueBK}{9.80}%
\newcommand{\AutoIwiMultimodalAppendixValueBL}{0.529}%
\newcommand{\AutoIwiMultimodalAppendixValueBM}{9.96}%
\newcommand{\AutoIwiMultimodalAppendixValueBN}{0.411}%
\newcommand{\AutoIwiMultimodalAppendixValueBO}{11.62}%
\newcommand{\AutoIwiMultimodalAppendixValueBP}{0.337}%
\newcommand{\AutoIwiMultimodalAppendixValueBQ}{11.82}%
\newcommand{\AutoIwiMultimodalAppendixValueBR}{0.464}%
\newcommand{\AutoIwiMultimodalAppendixValueBS}{11.09}%
\newcommand{\AutoIwiMultimodalAppendixValueBT}{0.402}%
\newcommand{\AutoIwiMultimodalAppendixValueBU}{11.22}%
\newcommand{\AutoIwiMultimodalAppendixValueBV}{0.444}%
\newcommand{\AutoIwiMultimodalAppendixValueBW}{11.29}%
\newcommand{\AutoIwiMultimodalAppendixValueBX}{0.371}%
\newcommand{\AutoIwiMultimodalAppendixValueBY}{11.51}%
\newcommand{\AutoIwiMultimodalAppendixValueBZ}{0.657}%
\newcommand{\AutoIwiMultimodalAppendixValueCA}{8.86}%
\newcommand{\AutoIwiMultimodalAppendixValueCB}{0.605}%
\newcommand{\AutoIwiMultimodalAppendixValueCC}{9.12}%
\newcommand{\AutoIwiMultimodalAppendixValueCD}{0.669}%
\newcommand{\AutoIwiMultimodalAppendixValueCE}{8.71}%
\newcommand{\AutoIwiMultimodalAppendixValueCF}{0.625}%
\newcommand{\AutoIwiMultimodalAppendixValueCG}{8.89}%
\newcommand{\AutoIwiMultimodalAppendixValueCH}{0.660}%
\newcommand{\AutoIwiMultimodalAppendixValueCI}{8.83}%
\newcommand{\AutoIwiMultimodalAppendixValueCJ}{0.608}%
\newcommand{\AutoIwiMultimodalAppendixValueCK}{9.08}%
\newcommand{\AutoIwiMultimodalAppendixValueEP}{15,630}%
\newcommand{\AutoIwiMultimodalAppendixValueEQ}{853}%
\newcommand{\AutoIwiMultimodalAppendixValueFT}{23,470}%
\newcommand{\AutoIwiMultimodalAppendixValueFU}{1,262}%
\newcommand{\AutoIwiMultimodalAppendixValueGX}{95}%
\newcommand{\AutoIwiMultimodalAppendixValueGY}{95}%
\newcommand{\AutoIwiMultimodalAppendixValueGZ}{+0.0090}%
\newcommand{\AutoIwiMultimodalAppendixValueHA}{0.0049}%
\newcommand{\AutoIwiMultimodalAppendixValueHB}{0.0129}%
\newcommand{\AutoIwiMultimodalAppendixValueHC}{-0.184}%
\newcommand{\AutoIwiMultimodalAppendixValueHD}{-0.264}%
\newcommand{\AutoIwiMultimodalAppendixValueHE}{-0.101}%
\newcommand{\AutoIwiMultimodalAppendixValueHF}{+0.0045}%
\newcommand{\AutoIwiMultimodalAppendixValueHG}{0.0011}%
\newcommand{\AutoIwiMultimodalAppendixValueHH}{0.0076}%
\newcommand{\AutoIwiMultimodalAppendixValueHI}{-0.101}%
\newcommand{\AutoIwiMultimodalAppendixValueHJ}{-0.167}%
\newcommand{\AutoIwiMultimodalAppendixValueHK}{-0.025}%
\newcommand{\AutoIwiMultimodalAppendixValueHL}{+0.0033}%
\newcommand{\AutoIwiMultimodalAppendixValueHM}{0.0007}%
\newcommand{\AutoIwiMultimodalAppendixValueHN}{0.0060}%
\newcommand{\AutoIwiMultimodalAppendixValueHO}{-0.073}%
\newcommand{\AutoIwiMultimodalAppendixValueHP}{-0.132}%
\newcommand{\AutoIwiMultimodalAppendixValueHQ}{-0.016}%
\newcommand{\AutoIwiMultimodalAppendixValueHR}{+0.0036}%
\newcommand{\AutoIwiMultimodalAppendixValueHS}{0.0011}%
\newcommand{\AutoIwiMultimodalAppendixValueHT}{0.0063}%
\newcommand{\AutoIwiMultimodalAppendixValueHU}{-0.080}%
\newcommand{\AutoIwiMultimodalAppendixValueHV}{-0.139}%
\newcommand{\AutoIwiMultimodalAppendixValueHW}{-0.026}%
\newcommand{\AutoIwiMultimodalAppendixValueHX}{+0.0211}%
\newcommand{\AutoIwiMultimodalAppendixValueHY}{0.0051}%
\newcommand{\AutoIwiMultimodalAppendixValueHZ}{0.0369}%
\newcommand{\AutoIwiMultimodalAppendixValueIA}{-0.239}%
\newcommand{\AutoIwiMultimodalAppendixValueIB}{-0.416}%
\newcommand{\AutoIwiMultimodalAppendixValueIC}{-0.057}%
\newcommand{\AutoIwiMultimodalAppendixValueID}{+0.0073}%
\newcommand{\AutoIwiMultimodalAppendixValueIE}{-0.0026}%
\newcommand{\AutoIwiMultimodalAppendixValueIF}{0.0176}%
\newcommand{\AutoIwiMultimodalAppendixValueIG}{-0.090}%
\newcommand{\AutoIwiMultimodalAppendixValueIH}{-0.220}%
\newcommand{\AutoIwiMultimodalAppendixValueII}{0.033}%
\newcommand{\AutoIwiMultimodalAppendixValueIJ}{+0.0023}%
\newcommand{\AutoIwiMultimodalAppendixValueIK}{-0.0065}%
\newcommand{\AutoIwiMultimodalAppendixValueIL}{0.0119}%
\newcommand{\AutoIwiMultimodalAppendixValueIM}{-0.029}%
\newcommand{\AutoIwiMultimodalAppendixValueIN}{-0.150}%
\newcommand{\AutoIwiMultimodalAppendixValueIO}{0.082}%
\newcommand{\AutoIwiMultimodalAppendixValueIP}{+0.0049}%
\newcommand{\AutoIwiMultimodalAppendixValueIQ}{-0.0043}%
\newcommand{\AutoIwiMultimodalAppendixValueIR}{0.0146}%
\newcommand{\AutoIwiMultimodalAppendixValueIS}{-0.061}%
\newcommand{\AutoIwiMultimodalAppendixValueIT}{-0.183}%
\newcommand{\AutoIwiMultimodalAppendixValueIU}{0.052}%
\newcommand{\AutoIwiMultimodalAppendixValueIV}{+0.0142}%
\newcommand{\AutoIwiMultimodalAppendixValueIW}{-0.0095}%
\newcommand{\AutoIwiMultimodalAppendixValueIX}{0.0356}%
\newcommand{\AutoIwiMultimodalAppendixValueIY}{-0.172}%
\newcommand{\AutoIwiMultimodalAppendixValueIZ}{-0.413}%
\newcommand{\AutoIwiMultimodalAppendixValueJA}{0.117}%
\newcommand{\AutoIwiMultimodalAppendixValueJB}{+0.0064}%
\newcommand{\AutoIwiMultimodalAppendixValueJC}{-0.0059}%
\newcommand{\AutoIwiMultimodalAppendixValueJD}{0.0182}%
\newcommand{\AutoIwiMultimodalAppendixValueJE}{-0.081}%
\newcommand{\AutoIwiMultimodalAppendixValueJF}{-0.227}%
\newcommand{\AutoIwiMultimodalAppendixValueJG}{0.075}%
\newcommand{\AutoIwiMultimodalAppendixValueJH}{+0.0046}%
\newcommand{\AutoIwiMultimodalAppendixValueJI}{-0.0066}%
\newcommand{\AutoIwiMultimodalAppendixValueJJ}{0.0160}%
\newcommand{\AutoIwiMultimodalAppendixValueJK}{-0.059}%
\newcommand{\AutoIwiMultimodalAppendixValueJL}{-0.199}%
\newcommand{\AutoIwiMultimodalAppendixValueJM}{0.086}%
\newcommand{\AutoIwiMultimodalAppendixValueJN}{+0.0061}%
\newcommand{\AutoIwiMultimodalAppendixValueJO}{-0.0058}%
\newcommand{\AutoIwiMultimodalAppendixValueJP}{0.0174}%
\newcommand{\AutoIwiMultimodalAppendixValueJQ}{-0.077}%
\newcommand{\AutoIwiMultimodalAppendixValueJR}{-0.216}%
\newcommand{\AutoIwiMultimodalAppendixValueJS}{0.074}%
\newcommand{\AutoIwiMultimodalAppendixValueJT}{-0.0184}%
\newcommand{\AutoIwiMultimodalAppendixValueJU}{+0.201}%
\newcommand{\AutoIwiMultimodalAppendixValueJV}{-0.0219}%
\newcommand{\AutoIwiMultimodalAppendixValueJW}{+0.246}%
\newcommand{\AutoIwiMultimodalAppendixValueJX}{-0.0153}%
\newcommand{\AutoIwiMultimodalAppendixValueJY}{+0.171}%
\newcommand{\AutoIwiMultimodalAppendixValueJZ}{-0.0174}%
\newcommand{\AutoIwiMultimodalAppendixValueKA}{+0.195}%
\newcommand{\AutoIwiMultimodalAppendixValueKB}{100}%
\newcommand{\AutoIwiMultimodalAppendixValueKC}{95}%
\newcommand{\AutoIwiMultimodalAppendixValueKE}{5}%
\newcommand{\AutoIwiMultimodalAppendixValueKG}{0.554}%
\newcommand{\AutoIwiMultimodalAppendixValueKH}{9.82}%
\newcommand{\AutoIwiMultimodalAppendixValueKI}{0.553}%
\newcommand{\AutoIwiMultimodalAppendixValueKJ}{10.52}%
\newcommand{\AutoIwiMultimodalAppendixValueKK}{0.362}%
\newcommand{\AutoIwiMultimodalAppendixValueKL}{11.75}%
\newcommand{\AutoIwiMultimodalAppendixValueKM}{0.349}%
\newcommand{\AutoIwiMultimodalAppendixValueKN}{12.69}%
\newcommand{\AutoIwiMultimodalAppendixValueKO}{0.426}%
\newcommand{\AutoIwiMultimodalAppendixValueKP}{11.14}%
\newcommand{\AutoIwiMultimodalAppendixValueKQ}{0.424}%
\newcommand{\AutoIwiMultimodalAppendixValueKR}{11.94}%
\newcommand{\AutoIwiMultimodalAppendixValueKS}{0.396}%
\newcommand{\AutoIwiMultimodalAppendixValueKT}{11.43}%
\newcommand{\AutoIwiMultimodalAppendixValueKU}{0.391}%
\newcommand{\AutoIwiMultimodalAppendixValueKV}{12.28}%
\newcommand{\AutoIwiMultimodalAppendixValueKW}{0.627}%
\newcommand{\AutoIwiMultimodalAppendixValueKX}{8.98}%
\newcommand{\AutoIwiMultimodalAppendixValueKY}{0.610}%
\newcommand{\AutoIwiMultimodalAppendixValueKZ}{9.82}%
\newcommand{\AutoIwiMultimodalAppendixValueLA}{0.647}%
\newcommand{\AutoIwiMultimodalAppendixValueLB}{8.74}%
\newcommand{\AutoIwiMultimodalAppendixValueLC}{0.631}%
\newcommand{\AutoIwiMultimodalAppendixValueLD}{9.56}%
\newcommand{\AutoIwiMultimodalAppendixValueLE}{0.631}%
\newcommand{\AutoIwiMultimodalAppendixValueLF}{8.93}%
\newcommand{\AutoIwiMultimodalAppendixValueLG}{0.618}%
\newcommand{\AutoIwiMultimodalAppendixValueLH}{9.72}%
\newcommand{\AutoIwiMultimodalAppendixValueLI}{0.787}%
\newcommand{\AutoIwiMultimodalAppendixValueLJ}{8.87}%
\newcommand{\AutoIwiMultimodalAppendixValueLK}{0.611}%
\newcommand{\AutoIwiMultimodalAppendixValueLL}{9.05}%
\newcommand{\AutoIwiMultimodalAppendixValueLM}{0.794}%
\newcommand{\AutoIwiMultimodalAppendixValueLN}{8.73}%
\newcommand{\AutoIwiMultimodalAppendixValueLO}{0.629}%
\newcommand{\AutoIwiMultimodalAppendixValueLP}{8.83}%
\newcommand{\AutoIwiMultimodalAppendixValueLQ}{0.790}%
\newcommand{\AutoIwiMultimodalAppendixValueLR}{8.81}%
\newcommand{\AutoIwiMultimodalAppendixValueLS}{0.612}%
\newcommand{\AutoIwiMultimodalAppendixValueLT}{9.04}%
\newcommand{\AutoIwiMultimodalAppendixValueLU}{0.788}%
\newcommand{\AutoIwiMultimodalAppendixValueLV}{8.87}%
\newcommand{\AutoIwiMultimodalAppendixValueLW}{0.610}%
\newcommand{\AutoIwiMultimodalAppendixValueLX}{9.07}%
\newcommand{\AutoIwiMultimodalAppendixValueLY}{0.794}%
\newcommand{\AutoIwiMultimodalAppendixValueLZ}{8.73}%
\newcommand{\AutoIwiMultimodalAppendixValueMA}{0.627}%
\newcommand{\AutoIwiMultimodalAppendixValueMB}{8.86}%
\newcommand{\AutoIwiMultimodalAppendixValueMC}{0.790}%
\newcommand{\AutoIwiMultimodalAppendixValueMD}{8.82}%
\newcommand{\AutoIwiMultimodalAppendixValueME}{0.612}%
\newcommand{\AutoIwiMultimodalAppendixValueMF}{9.04}%
\newcommand{\AutoIwiMultimodalAppendixValueMG}{0.804}%
\newcommand{\AutoIwiMultimodalAppendixValueMH}{8.53}%
\newcommand{\AutoIwiMultimodalAppendixValueMI}{0.636}%
\newcommand{\AutoIwiMultimodalAppendixValueMJ}{8.75}%
\newcommand{\AutoIwiMultimodalAppendixValueMK}{0.805}%
\newcommand{\AutoIwiMultimodalAppendixValueML}{8.50}%
\newcommand{\AutoIwiMultimodalAppendixValueMM}{0.641}%
\newcommand{\AutoIwiMultimodalAppendixValueMN}{8.70}%
\newcommand{\AutoIwiMultimodalAppendixValueMO}{0.804}%
\newcommand{\AutoIwiMultimodalAppendixValueMP}{8.52}%
\newcommand{\AutoIwiMultimodalAppendixValueMQ}{0.631}%
\newcommand{\AutoIwiMultimodalAppendixValueMR}{8.81}%
\newcommand{\AutoIwiMultimodalAppendixValueMS}{-0.145}%
\newcommand{\AutoIwiMultimodalAppendixValueMT}{-0.135}%
\newcommand{\AutoIwiMultimodalAppendixValueMU}{-0.135}%
\newcommand{\AutoIwiMultimodalAppendixValueMV}{11,881}%
\newcommand{\AutoIwiMultimodalAppendixValueMW}{-0.069}%
\newcommand{\AutoIwiMultimodalAppendixValueMX}{-0.062}%
\newcommand{\AutoIwiMultimodalAppendixValueMY}{-0.062}%
\newcommand{\AutoIwiMultimodalAppendixValueMZ}{11,881}%
\newcommand{\AutoIwiMultimodalAppendixValueNA}{-0.155}%
\newcommand{\AutoIwiMultimodalAppendixValueNB}{-0.144}%
\newcommand{\AutoIwiMultimodalAppendixValueNC}{-0.146}%
\newcommand{\AutoIwiMultimodalAppendixValueND}{2,623}%
\newcommand{\AutoIwiMultimodalAppendixValueNE}{-0.132}%
\newcommand{\AutoIwiMultimodalAppendixValueNF}{-0.117}%
\newcommand{\AutoIwiMultimodalAppendixValueNG}{-0.122}%
\newcommand{\AutoIwiMultimodalAppendixValueNH}{2,623}%
\newcommand{\AutoIwiMultimodalAppendixValueNI}{100}%
\newcommand{\AutoIwiMultimodalAppendixValueNJ}{99}%
\newcommand{\AutoIwiTemporalResultsValueB}{121}%
\newcommand{\AutoIwiTemporalResultsValueC}{0.138}%
\newcommand{\AutoIwiTemporalResultsValueE}{0.038}%
\newcommand{\AutoIwiTemporalResultsValueF}{0.241}%
\newcommand{\AutoIwiTemporalResultsValueG}{373}%
\newcommand{\AutoIwiTemporalResultsValueH}{16.17}%
\newcommand{\AutoIwiTemporalResultsValueI}{14.66}%
\newcommand{\AutoIwiTemporalResultsValueU}{121}%
\newcommand{\AutoIwiTemporalResultsValueV}{0.115}%
\newcommand{\AutoIwiTemporalResultsValueW}{-0.051}%
\newcommand{\AutoIwiTemporalResultsValueX}{0.254}%
\newcommand{\AutoIwiTemporalResultsValueY}{121}%
\newcommand{\AutoIwiTemporalResultsValueZ}{0.253}%
\newcommand{\AutoIwiTemporalResultsValueAA}{0.132}%
\newcommand{\AutoIwiTemporalResultsValueAB}{0.351}%
\newcommand{\AutoIwiTemporalResultsValueAC}{121}%
\newcommand{\AutoIwiTemporalResultsValueAD}{0.381}%
\newcommand{\AutoIwiTemporalResultsValueAE}{0.289}%
\newcommand{\AutoIwiTemporalResultsValueAF}{0.474}%
\newcommand{\AutoIwiTemporalResultsValueAG}{121}%
\newcommand{\AutoIwiTemporalResultsValueAH}{0.389}%
\newcommand{\AutoIwiTemporalResultsValueAI}{0.283}%
\newcommand{\AutoIwiTemporalResultsValueAJ}{0.487}%
\newcommand{\AutoIwiTemporalResultsValueAK}{121}%
\newcommand{\AutoIwiTemporalResultsValueAL}{0.609}%
\newcommand{\AutoIwiTemporalResultsValueAM}{0.534}%
\newcommand{\AutoIwiTemporalResultsValueAN}{0.680}%

\newcommand{\AutoIwiCodingResultsValueA}{9,281}%
\newcommand{\AutoIwiCodingResultsValueB}{9,283}%
\newcommand{\AutoIwiCodingResultsValueC}{2}%
\newcommand{\AutoIwiCodingResultsValueI}{299}%
\newcommand{\AutoIwiCodingResultsValueJ}{299}%
\newcommand{\AutoIwiCodingResultsValueK}{0.123}%
\newcommand{\AutoIwiCodingResultsValueL}{0.006}%
\newcommand{\AutoIwiCodingResultsValueM}{0.010}%
\newcommand{\AutoIwiCodingResultsValueN}{996}%
\newcommand{\AutoIwiCodingResultsValueO}{996}%
\newcommand{\AutoIwiCodingResultsValueP}{0.028}%
\newcommand{\AutoIwiCodingResultsValueQ}{0.002}%
\newcommand{\AutoIwiCodingResultsValueR}{0.214}%
\newcommand{\AutoIwiCodingResultsValueS}{986}%
\newcommand{\AutoIwiCodingResultsValueT}{988}%
\newcommand{\AutoIwiCodingResultsValueU}{0.904}%
\newcommand{\AutoIwiCodingResultsValueV}{0.134}%
\newcommand{\AutoIwiCodingResultsValueW}{0.243}%
\newcommand{\AutoIwiCodingResultsValueX}{1,000}%
\newcommand{\AutoIwiCodingResultsValueY}{1,000}%
\newcommand{\AutoIwiCodingResultsValueZ}{0.338}%
\newcommand{\AutoIwiCodingResultsValueAA}{0.159}%
\newcommand{\AutoIwiCodingResultsValueAB}{0.401}%
\newcommand{\AutoIwiCodingResultsValueAC}{1,000}%
\newcommand{\AutoIwiCodingResultsValueAD}{1,000}%
\newcommand{\AutoIwiCodingResultsValueAE}{0.037}%
\newcommand{\AutoIwiCodingResultsValueAF}{0.009}%
\newcommand{\AutoIwiCodingResultsValueAG}{0.317}%
\newcommand{\AutoIwiCodingResultsValueAH}{1,000}%
\newcommand{\AutoIwiCodingResultsValueAI}{1,000}%
\newcommand{\AutoIwiCodingResultsValueAJ}{0.039}%
\newcommand{\AutoIwiCodingResultsValueAK}{0.011}%
\newcommand{\AutoIwiCodingResultsValueAL}{0.396}%
\newcommand{\AutoIwiCodingResultsValueAM}{1,000}%
\newcommand{\AutoIwiCodingResultsValueAN}{1,000}%
\newcommand{\AutoIwiCodingResultsValueAO}{0.110}%
\newcommand{\AutoIwiCodingResultsValueAP}{0.043}%
\newcommand{\AutoIwiCodingResultsValueAQ}{0.867}%
\newcommand{\AutoIwiCodingResultsValueAR}{1,000}%
\newcommand{\AutoIwiCodingResultsValueAS}{1,000}%
\newcommand{\AutoIwiCodingResultsValueAT}{0.046}%
\newcommand{\AutoIwiCodingResultsValueAU}{0.019}%
\newcommand{\AutoIwiCodingResultsValueAV}{0.240}%
\newcommand{\AutoIwiCodingResultsValueAW}{1,000}%
\newcommand{\AutoIwiCodingResultsValueAX}{1,000}%
\newcommand{\AutoIwiCodingResultsValueAY}{0.065}%
\newcommand{\AutoIwiCodingResultsValueAZ}{0.031}%
\newcommand{\AutoIwiCodingResultsValueBA}{0.210}%
\newcommand{\AutoIwiCodingResultsValueBB}{1,000}%
\newcommand{\AutoIwiCodingResultsValueBC}{1,000}%
\newcommand{\AutoIwiCodingResultsValueBD}{0.096}%
\newcommand{\AutoIwiCodingResultsValueBE}{0.033}%
\newcommand{\AutoIwiCodingResultsValueBF}{0.856}%

\newcommand{\AutoIwiRobustnessValueA}{11.75}%
\newcommand{\AutoIwiRobustnessValueB}{12.27}%
\newcommand{\AutoIwiRobustnessValueC}{12.12}%
\newcommand{\AutoIwiRobustnessValueD}{12.13}%
\newcommand{\AutoIwiRobustnessValueE}{12.68}%
\newcommand{\AutoIwiRobustnessValueG}{12.19}%
\newcommand{\AutoIwiRobustnessValueH}{12.29}%
\newcommand{\AutoIwiRobustnessValueI}{12.27}%
\newcommand{\AutoIwiRobustnessValueJ}{12.31}%
\newcommand{\AutoIwiRobustnessValueK}{12.83}%
\newcommand{\AutoIwiRobustnessValueM}{11.92}%
\newcommand{\AutoIwiRobustnessValueN}{12.35}%
\newcommand{\AutoIwiRobustnessValueO}{12.10}%
\newcommand{\AutoIwiRobustnessValueP}{12.10}%
\newcommand{\AutoIwiRobustnessValueQ}{12.94}%
\newcommand{\AutoIwiRobustnessValueS}{11.58}%
\newcommand{\AutoIwiRobustnessValueT}{11.72}%
\newcommand{\AutoIwiRobustnessValueU}{11.67}%
\newcommand{\AutoIwiRobustnessValueV}{11.69}%
\newcommand{\AutoIwiRobustnessValueW}{12.33}%
\newcommand{\AutoIwiRobustnessValueY}{11.81}%
\newcommand{\AutoIwiRobustnessValueZ}{12.28}%
\newcommand{\AutoIwiRobustnessValueAA}{12.05}%
\newcommand{\AutoIwiRobustnessValueAB}{12.05}%
\newcommand{\AutoIwiRobustnessValueAC}{12.85}%
\newcommand{\AutoIwiRobustnessValueAE}{100}%
\newcommand{\AutoIwiRobustnessValueAF}{2015}%
\newcommand{\AutoIwiRobustnessValueAG}{41,518}%
\newcommand{\AutoIwiRobustnessValueAH}{38}%
\newcommand{\AutoIwiRobustnessValueAI}{32.83}%
\newcommand{\AutoIwiRobustnessValueAJ}{19.21}%
\newcommand{\AutoIwiRobustnessValueAK}{2011.4}%
\newcommand{\AutoIwiRobustnessValueAL}{3,030}%
\newcommand{\AutoIwiRobustnessValueAM}{37}%
\newcommand{\AutoIwiRobustnessValueAN}{22.02}%
\newcommand{\AutoIwiRobustnessValueAO}{14.41}%
\newcommand{\AutoIwiRobustnessValueAP}{2012.1}%
\newcommand{\AutoIwiRobustnessValueAQ}{10,992}%
\newcommand{\AutoIwiRobustnessValueAR}{38}%
\newcommand{\AutoIwiRobustnessValueAS}{31.95}%
\newcommand{\AutoIwiRobustnessValueAT}{18.88}%
\newcommand{\AutoIwiRobustnessValueAU}{2011.2}%
\newcommand{\AutoIwiRobustnessValueAV}{13,079}%
\newcommand{\AutoIwiRobustnessValueAW}{38}%
\newcommand{\AutoIwiRobustnessValueAX}{31.97}%
\newcommand{\AutoIwiRobustnessValueAY}{18.83}%
\newcommand{\AutoIwiRobustnessValueAZ}{2011.2}%
\newcommand{\AutoIwiRobustnessValueBA}{12.96}%
\newcommand{\AutoIwiRobustnessValueBB}{12.92}%
\newcommand{\AutoIwiRobustnessValueBC}{12.02}%
\newcommand{\AutoIwiRobustnessValueBD}{12.75}%
\newcommand{\AutoIwiRobustnessValueBE}{12.66}%
\newcommand{\AutoIwiRobustnessValueBF}{12.64}%
\newcommand{\AutoIwiRobustnessValueBG}{13.02}%
\newcommand{\AutoIwiRobustnessValueBH}{17.27}%
\newcommand{\AutoIwiRobustnessValueBI}{12.32}%
\newcommand{\AutoIwiRobustnessValueBJ}{12.37}%
\newcommand{\AutoIwiRobustnessValueBK}{18.01}%
\newcommand{\AutoIwiRobustnessValueBL}{18.01}%
\newcommand{\AutoIwiRobustnessValueBM}{3,030}%
\newcommand{\AutoIwiRobustnessValueBN}{14.34}%
\newcommand{\AutoIwiRobustnessValueBO}{0.009}%
\newcommand{\AutoIwiRobustnessValueBP}{3,030}%
\newcommand{\AutoIwiRobustnessValueBQ}{14.88}%
\newcommand{\AutoIwiRobustnessValueBR}{-0.067}%
\newcommand{\AutoIwiRobustnessValueBS}{3,004}%
\newcommand{\AutoIwiRobustnessValueBT}{13.09}%
\newcommand{\AutoIwiRobustnessValueBU}{0.175}%
\newcommand{\AutoIwiRobustnessValueBV}{3,030}%
\newcommand{\AutoIwiRobustnessValueBW}{15.98}%
\newcommand{\AutoIwiRobustnessValueBX}{-0.230}%
\newcommand{\AutoIwiRobustnessValueBY}{3,030}%
\newcommand{\AutoIwiRobustnessValueBZ}{15.27}%
\newcommand{\AutoIwiRobustnessValueCA}{-0.123}%
\newcommand{\AutoIwiRobustnessValueCB}{2,900}%
\newcommand{\AutoIwiRobustnessValueCC}{27.09}%
\newcommand{\AutoIwiRobustnessValueCD}{-2.511}%
\newcommand{\AutoIwiRobustnessValueCE}{2,826}%
\newcommand{\AutoIwiRobustnessValueCF}{21.74}%
\newcommand{\AutoIwiRobustnessValueCG}{-1.244}%
\newcommand{\AutoIwiRobustnessValueCH}{3,030}%
\newcommand{\AutoIwiRobustnessValueCI}{17.06}%
\newcommand{\AutoIwiRobustnessValueCJ}{-0.403}%
\newcommand{\AutoIwiRobustnessValueCK}{3,030}%
\newcommand{\AutoIwiRobustnessValueCL}{13.21}%
\newcommand{\AutoIwiRobustnessValueCM}{0.159}%
\newcommand{\AutoIwiRobustnessValueCN}{3,030}%
\newcommand{\AutoIwiRobustnessValueCO}{11.83}%
\newcommand{\AutoIwiRobustnessValueCP}{0.326}%
\newcommand{\AutoIwiRobustnessValueCQ}{3,030}%
\newcommand{\AutoIwiRobustnessValueCR}{11.77}%
\newcommand{\AutoIwiRobustnessValueCS}{0.332}%
\newcommand{\AutoIwiRobustnessValueCT}{3,030}%
\newcommand{\AutoIwiRobustnessValueCU}{11.92}%
\newcommand{\AutoIwiRobustnessValueCV}{0.315}%
\newcommand{\AutoIwiRobustnessValueCW}{3,030}%
\newcommand{\AutoIwiRobustnessValueCX}{11.78}%
\newcommand{\AutoIwiRobustnessValueCY}{0.331}%
\newcommand{\AutoIwiRobustnessValueCZ}{3,030}%
\newcommand{\AutoIwiRobustnessValueDA}{11.79}%
\newcommand{\AutoIwiRobustnessValueDB}{0.330}%
\newcommand{\AutoIwiRobustnessValueDC}{3,030}%
\newcommand{\AutoIwiRobustnessValueDD}{11.80}%
\newcommand{\AutoIwiRobustnessValueDE}{0.329}%

\newcommand{\AutoReasoningResultsValueH}{15.31}%
\newcommand{\AutoReasoningResultsValueI}{14.85}%
\newcommand{\AutoReasoningResultsValueJ}{-0.46}%
\newcommand{\AutoReasoningResultsValueK}{-1.02}%
\newcommand{\AutoReasoningResultsValueL}{0.08}%
\newcommand{\AutoReasoningResultsValueN}{14.13}%
\newcommand{\AutoReasoningResultsValueO}{14.69}%
\newcommand{\AutoReasoningResultsValueP}{0.55}%
\newcommand{\AutoReasoningResultsValueQ}{0.06}%
\newcommand{\AutoReasoningResultsValueR}{1.05}%
\newcommand{\AutoReasoningResultsValueS}{-0.074}%
\newcommand{\AutoReasoningResultsValueT}{14.98}%
\newcommand{\AutoReasoningResultsValueU}{0.033}%
\newcommand{\AutoReasoningResultsValueV}{15.22}%
\newcommand{\AutoReasoningResultsValueW}{0.000}%
\newcommand{\AutoReasoningResultsValueX}{14.45}%
\newcommand{\AutoReasoningResultsValueY}{0.080}%
\newcommand{\AutoReasoningResultsValueZ}{14.83}%
\newcommand{\AutoReasoningResultsValueAA}{0.368}%
\newcommand{\AutoReasoningResultsValueAB}{11.49}%
\newcommand{\AutoReasoningResultsValueAC}{0.401}%
\newcommand{\AutoReasoningResultsValueAD}{12.00}%
\newcommand{\AutoReasoningResultsValueAE}{0.364}%
\newcommand{\AutoReasoningResultsValueAF}{11.53}%
\newcommand{\AutoReasoningResultsValueAG}{0.428}%
\newcommand{\AutoReasoningResultsValueAH}{11.72}%
\newcommand{\AutoReasoningResultsValueAI}{0.339}%
\newcommand{\AutoReasoningResultsValueAJ}{11.75}%
\newcommand{\AutoReasoningResultsValueAK}{0.387}%
\newcommand{\AutoReasoningResultsValueAL}{12.14}%
\newcommand{\AutoReasoningResultsValueAM}{0.389}%
\newcommand{\AutoReasoningResultsValueAN}{11.29}%
\newcommand{\AutoReasoningResultsValueAO}{0.444}%
\newcommand{\AutoReasoningResultsValueAP}{11.56}%
\newcommand{\AutoReasoningResultsValueAQ}{0.117}%
\newcommand{\AutoReasoningResultsValueAR}{13.58}%
\newcommand{\AutoReasoningResultsValueAS}{0.177}%
\newcommand{\AutoReasoningResultsValueAT}{14.03}%
\newcommand{\AutoReasoningResultsValueAU}{0.018}%
\newcommand{\AutoReasoningResultsValueAV}{14.32}%
\newcommand{\AutoReasoningResultsValueAW}{0.107}%
\newcommand{\AutoReasoningResultsValueAX}{14.62}%
\newcommand{\AutoReasoningResultsValueAY}{0.308}%
\newcommand{\AutoReasoningResultsValueAZ}{12.03}%
\newcommand{\AutoReasoningResultsValueBA}{0.397}%
\newcommand{\AutoReasoningResultsValueBB}{12.03}%
\newcommand{\AutoReasoningResultsValueBC}{0.293}%
\newcommand{\AutoReasoningResultsValueBD}{12.15}%
\newcommand{\AutoReasoningResultsValueBE}{0.400}%
\newcommand{\AutoReasoningResultsValueBF}{12.00}%
\newcommand{\AutoReasoningResultsValueBG}{0.342}%
\newcommand{\AutoReasoningResultsValueBH}{11.72}%
\newcommand{\AutoReasoningResultsValueBI}{0.448}%
\newcommand{\AutoReasoningResultsValueBJ}{11.51}%
\newcommand{\AutoReasoningResultsValueBK}{0.339}%
\newcommand{\AutoReasoningResultsValueBL}{11.75}%
\newcommand{\AutoReasoningResultsValueBM}{0.451}%
\newcommand{\AutoReasoningResultsValueBN}{11.48}%
\newcommand{\AutoIwiMechanismsValueA}{0.622}%
\newcommand{\AutoIwiMechanismsValueB}{11.75}%
\newcommand{\AutoIwiMechanismsValueC}{0.275}%
\newcommand{\AutoIwiMechanismsValueD}{12.27}%
\newcommand{\AutoIwiMechanismsValueE}{0.451}%
\newcommand{\AutoIwiMechanismsValueF}{14.15}%
\newcommand{\AutoIwiMechanismsValueG}{0.258}%
\newcommand{\AutoIwiMechanismsValueH}{12.40}%
\newcommand{\AutoIwiMechanismsValueI}{0.471}%
\newcommand{\AutoIwiMechanismsValueJ}{13.90}%
\newcommand{\AutoIwiMechanismsValueK}{0.196}%
\newcommand{\AutoIwiMechanismsValueL}{12.92}%
\newcommand{\AutoIwiMechanismsValueM}{0.492}%
\newcommand{\AutoIwiMechanismsValueN}{13.62}%
\newcommand{\AutoIwiMechanismsValueO}{0.206}%
\newcommand{\AutoIwiMechanismsValueP}{12.84}%
\newcommand{\AutoIwiMechanismsValueQ}{0.633}%
\newcommand{\AutoIwiMechanismsValueR}{11.58}%
\newcommand{\AutoIwiMechanismsValueS}{0.339}%
\newcommand{\AutoIwiMechanismsValueT}{11.72}%
\newcommand{\AutoIwiMechanismsValueU}{0.675}%
\newcommand{\AutoIwiMechanismsValueV}{10.89}%
\newcommand{\AutoIwiMechanismsValueW}{0.390}%
\newcommand{\AutoIwiMechanismsValueX}{11.25}%
\newcommand{\AutoIwiMechanismsValueY}{0.652}%
\newcommand{\AutoIwiMechanismsValueZ}{11.27}%
\newcommand{\AutoIwiMechanismsValueAA}{0.318}%
\newcommand{\AutoIwiMechanismsValueAB}{11.90}%
\newcommand{\AutoIwiMechanismsValueAC}{0.673}%
\newcommand{\AutoIwiMechanismsValueAD}{10.93}%
\newcommand{\AutoIwiMechanismsValueAE}{0.381}%
\newcommand{\AutoIwiMechanismsValueAF}{11.33}%
\newcommand{\AutoIwiMechanismsValueAG}{0.681}%
\newcommand{\AutoIwiMechanismsValueAH}{10.79}%
\newcommand{\AutoIwiMechanismsValueAI}{0.397}%
\newcommand{\AutoIwiMechanismsValueAJ}{11.19}%
\newcommand{\AutoIwiMechanismsValueAK}{0.450}%
\newcommand{\AutoIwiMechanismsValueAL}{14.17}%
\newcommand{\AutoIwiMechanismsValueAM}{0.155}%
\newcommand{\AutoIwiMechanismsValueAN}{13.24}%
\newcommand{\AutoIwiMechanismsValueAO}{0.456}%
\newcommand{\AutoIwiMechanismsValueAP}{14.09}%
\newcommand{\AutoIwiMechanismsValueAQ}{0.111}%
\newcommand{\AutoIwiMechanismsValueAR}{13.59}%
\newcommand{\AutoIwiMechanismsValueAS}{0.467}%
\newcommand{\AutoIwiMechanismsValueAT}{13.94}%
\newcommand{\AutoIwiMechanismsValueAU}{0.117}%
\newcommand{\AutoIwiMechanismsValueAV}{13.54}%
\newcommand{\AutoIwiMechanismsValueAW}{0.618}%
\newcommand{\AutoIwiMechanismsValueAX}{11.81}%
\newcommand{\AutoIwiMechanismsValueAY}{0.273}%
\newcommand{\AutoIwiMechanismsValueAZ}{12.28}%
\newcommand{\AutoIwiMechanismsValueBA}{0.674}%
\newcommand{\AutoIwiMechanismsValueBB}{10.91}%
\newcommand{\AutoIwiMechanismsValueBC}{0.367}%
\newcommand{\AutoIwiMechanismsValueBD}{11.46}%
\newcommand{\AutoIwiMechanismsValueBE}{0.651}%
\newcommand{\AutoIwiMechanismsValueBF}{11.29}%
\newcommand{\AutoIwiMechanismsValueBG}{0.304}%
\newcommand{\AutoIwiMechanismsValueBH}{12.02}%
\newcommand{\AutoIwiMechanismsValueBI}{0.667}%
\newcommand{\AutoIwiMechanismsValueBJ}{11.03}%
\newcommand{\AutoIwiMechanismsValueBK}{0.357}%
\newcommand{\AutoIwiMechanismsValueBL}{11.55}%
\newcommand{\AutoIwiMechanismsValueBM}{0.673}%
\newcommand{\AutoIwiMechanismsValueBN}{10.92}%
\newcommand{\AutoIwiMechanismsValueBO}{0.368}%
\newcommand{\AutoIwiMechanismsValueBP}{11.45}%
\newcommand{\AutoIwiMechanismsValueBQ}{0.451}%
\newcommand{\AutoIwiMechanismsValueBR}{0.492}%
\newcommand{\AutoIwiMechanismsValueBS}{0.633}%
\newcommand{\AutoIwiMechanismsValueBT}{0.675}%
\newcommand{\AutoIwiMechanismsValueBU}{0.681}%
\newcommand{\AutoIwiMechanismsValueBV}{0.390}%
\newcommand{\AutoIwiMechanismsValueBW}{0.397}%
\newcommand{\AutoIwiMechanismsValueBX}{0.673}%
\newcommand{\AutoIwiMechanismsValueBY}{0.381}%
\newcommand{\AutoIwiMechanismsValueBZ}{0.016}%
\newcommand{\AutoIwiMechanismsValueCB}{0.008}%
\newcommand{\AutoIwiMechanismsValueCC}{0.023}%
\newcommand{\AutoIwiMechanismsValueCD}{7,253}%
\newcommand{\AutoIwiMechanismsValueCE}{0.239}%
\newcommand{\AutoIwiMechanismsValueCF}{0.196}%
\newcommand{\AutoIwiMechanismsValueCH}{0.324}%
\newcommand{\AutoIwiMechanismsValueCI}{0.299}%
\newcommand{\AutoIwiMechanismsValueCJ}{38}%
\newcommand{\AutoIwiMechanismsValueCL}{0.216}%
\newcommand{\AutoIwiMechanismsValueCM}{0.304}%
\newcommand{\AutoIwiMechanismsValueCN}{1,367}%
\newcommand{\AutoIwiMechanismsValueCO}{99}%
\newcommand{\AutoIwiMechanismsValueCP}{+0.008}%
\newcommand{\AutoIwiMechanismsValueCQ}{+0.014}%
\newcommand{\AutoIwiMechanismsValueDF}{-0.582}%
\newcommand{\AutoIwiMechanismsValueDG}{-0.563}%
\newcommand{\AutoIwiMechanismsValueDH}{121}%

\newcommand{\AutoIwiMechanismsAppendixValueA}{-0.903}%
\newcommand{\AutoIwiMechanismsAppendixValueB}{13.50}%
\newcommand{\AutoIwiMechanismsAppendixValueC}{0.144}%
\newcommand{\AutoIwiMechanismsAppendixValueD}{13.90}%
\newcommand{\AutoIwiMechanismsAppendixValueE}{-0.596}%
\newcommand{\AutoIwiMechanismsAppendixValueF}{12.40}%
\newcommand{\AutoIwiMechanismsAppendixValueG}{0.292}%
\newcommand{\AutoIwiMechanismsAppendixValueH}{12.64}%
\newcommand{\AutoIwiMechanismsAppendixValueI}{-0.484}%
\newcommand{\AutoIwiMechanismsAppendixValueJ}{12.22}%
\newcommand{\AutoIwiMechanismsAppendixValueK}{0.304}%
\newcommand{\AutoIwiMechanismsAppendixValueL}{12.53}%
\newcommand{\AutoIwiMechanismsAppendixValueM}{-0.670}%
\newcommand{\AutoIwiMechanismsAppendixValueN}{12.72}%
\newcommand{\AutoIwiMechanismsAppendixValueO}{0.241}%
\newcommand{\AutoIwiMechanismsAppendixValueP}{13.09}%
\newcommand{\AutoIwiMechanismsAppendixValueQ}{-0.823}%
\newcommand{\AutoIwiMechanismsAppendixValueR}{12.99}%
\newcommand{\AutoIwiMechanismsAppendixValueS}{0.216}%
\newcommand{\AutoIwiMechanismsAppendixValueT}{13.30}%
\newcommand{\AutoIwiMechanismsAppendixValueU}{-0.464}%
\newcommand{\AutoIwiMechanismsAppendixValueV}{11.94}%
\newcommand{\AutoIwiMechanismsAppendixValueW}{0.334}%
\newcommand{\AutoIwiMechanismsAppendixValueX}{12.26}%
\newcommand{\AutoIwiMechanismsAppendixValueY}{-0.650}%
\newcommand{\AutoIwiMechanismsAppendixValueZ}{12.71}%
\newcommand{\AutoIwiMechanismsAppendixValueAA}{0.242}%
\newcommand{\AutoIwiMechanismsAppendixValueAB}{13.08}%
\newcommand{\AutoIwiMechanismsAppendixValueAC}{-0.771}%
\newcommand{\AutoIwiMechanismsAppendixValueAD}{13.05}%
\newcommand{\AutoIwiMechanismsAppendixValueAE}{0.195}%
\newcommand{\AutoIwiMechanismsAppendixValueAF}{13.47}%
\newcommand{\AutoIwiMechanismsAppendixValueAG}{-0.726}%
\newcommand{\AutoIwiMechanismsAppendixValueAH}{12.80}%
\newcommand{\AutoIwiMechanismsAppendixValueAI}{0.214}%
\newcommand{\AutoIwiMechanismsAppendixValueAJ}{13.32}%
\newcommand{\AutoIwiMechanismsAppendixValueAK}{-0.449}%
\newcommand{\AutoIwiMechanismsAppendixValueAL}{11.93}%
\newcommand{\AutoIwiMechanismsAppendixValueAM}{0.329}%
\newcommand{\AutoIwiMechanismsAppendixValueAN}{12.31}%
\newcommand{\AutoIwiMechanismsAppendixValueAO}{95}%
\newcommand{\AutoIwiMechanismsAppendixValueAP}{2,748}%
\newcommand{\AutoIwiMechanismsAppendixValueAQ}{0.008}%
\newcommand{\AutoIwiMechanismsAppendixValueAR}{0.000}%
\newcommand{\AutoIwiMechanismsAppendixValueAS}{0.015}%
\newcommand{\AutoIwiMechanismsAppendixValueAT}{-0.066}%
\newcommand{\AutoIwiMechanismsAppendixValueAU}{2,748}%
\newcommand{\AutoIwiMechanismsAppendixValueAV}{0.014}%
\newcommand{\AutoIwiMechanismsAppendixValueAW}{0.006}%
\newcommand{\AutoIwiMechanismsAppendixValueAX}{0.021}%
\newcommand{\AutoIwiMechanismsAppendixValueAY}{-0.121}%
\newcommand{\AutoIwiMechanismsAppendixValueAZ}{2,744}%
\newcommand{\AutoIwiMechanismsAppendixValueBA}{0.008}%
\newcommand{\AutoIwiMechanismsAppendixValueBB}{0.000}%
\newcommand{\AutoIwiMechanismsAppendixValueBC}{0.015}%
\newcommand{\AutoIwiMechanismsAppendixValueBD}{-0.066}%
\newcommand{\AutoIwiMechanismsAppendixValueBE}{2,744}%
\newcommand{\AutoIwiMechanismsAppendixValueBF}{0.014}%
\newcommand{\AutoIwiMechanismsAppendixValueBG}{0.006}%
\newcommand{\AutoIwiMechanismsAppendixValueBH}{0.021}%
\newcommand{\AutoIwiMechanismsAppendixValueBI}{-0.121}%
\newcommand{\AutoIwiMechanismsAppendixValueBJ}{2,809}%
\newcommand{\AutoIwiMechanismsAppendixValueBK}{0.004}%
\newcommand{\AutoIwiMechanismsAppendixValueBL}{0.000}%
\newcommand{\AutoIwiMechanismsAppendixValueBM}{0.008}%
\newcommand{\AutoIwiMechanismsAppendixValueBN}{-0.034}%
\newcommand{\AutoIwiMechanismsAppendixValueBO}{2,809}%
\newcommand{\AutoIwiMechanismsAppendixValueBP}{0.006}%
\newcommand{\AutoIwiMechanismsAppendixValueBQ}{0.001}%
\newcommand{\AutoIwiMechanismsAppendixValueBR}{0.010}%
\newcommand{\AutoIwiMechanismsAppendixValueBS}{-0.048}%
\newcommand{\AutoIwiMechanismsAppendixValueBT}{563}%
\newcommand{\AutoIwiMechanismsAppendixValueBU}{0.020}%
\newcommand{\AutoIwiMechanismsAppendixValueBV}{0.000}%
\newcommand{\AutoIwiMechanismsAppendixValueBW}{0.038}%
\newcommand{\AutoIwiMechanismsAppendixValueBX}{-0.159}%
\newcommand{\AutoIwiMechanismsAppendixValueBY}{563}%
\newcommand{\AutoIwiMechanismsAppendixValueBZ}{0.017}%
\newcommand{\AutoIwiMechanismsAppendixValueCA}{-0.004}%
\newcommand{\AutoIwiMechanismsAppendixValueCB}{0.037}%
\newcommand{\AutoIwiMechanismsAppendixValueCC}{-0.138}%
\newcommand{\AutoIwiMechanismsAppendixValueCD}{99}%
\newcommand{\AutoIwiMechanismsAppendixValueCG}{768}%
\newcommand{\AutoIwiMechanismsAppendixValueCH}{256}%
\newcommand{\AutoIwiMechanismsAppendixValueCI}{97.5}%
\newcommand{\AutoIwiMechanismsAppendixValueCJ}{0.854}%
\newcommand{\AutoIwiMechanismsAppendixValueCK}{0.725}%
\newcommand{\AutoIwiMechanismsAppendixValueCL}{0.338}%
\newcommand{\AutoIwiMechanismsAppendixValueCM}{0.355}%
\newcommand{\AutoIwiMechanismsAppendixValueCN}{0.272}%
\newcommand{\AutoIwiMechanismsAppendixValueCO}{0.203}%
\newcommand{\AutoIwiMechanismsAppendixValueCP}{0.159}%
\newcommand{\AutoIwiMechanismsAppendixValueCQ}{0.172}%
\newcommand{\AutoIwiMechanismsAppendixValueCR}{0.822}%
\newcommand{\AutoIwiMechanismsAppendixValueCS}{0.687}%
\newcommand{\AutoIwiMechanismsAppendixValueCT}{0.340}%
\newcommand{\AutoIwiMechanismsAppendixValueCU}{0.352}%
\newcommand{\AutoIwiMechanismsAppendixValueCV}{0.297}%
\newcommand{\AutoIwiMechanismsAppendixValueCW}{0.223}%
\newcommand{\AutoIwiMechanismsAppendixValueCX}{0.173}%
\newcommand{\AutoIwiMechanismsAppendixValueCY}{0.184}%
\newcommand{\AutoIwiMechanismsAppendixValueCZ}{0.700}%
\newcommand{\AutoIwiMechanismsAppendixValueDA}{0.485}%
\newcommand{\AutoIwiMechanismsAppendixValueDB}{0.300}%
\newcommand{\AutoIwiMechanismsAppendixValueDC}{0.310}%
\newcommand{\AutoIwiMechanismsAppendixValueDD}{0.139}%
\newcommand{\AutoIwiMechanismsAppendixValueDE}{0.133}%
\newcommand{\AutoIwiMechanismsAppendixValueDF}{0.105}%
\newcommand{\AutoIwiMechanismsAppendixValueDG}{0.119}%
\newcommand{\AutoIwiMechanismsAppendixValueDH}{0.364}%
\newcommand{\AutoIwiMechanismsAppendixValueDI}{0.303}%
\newcommand{\AutoIwiMechanismsAppendixValueDJ}{12.06}%
\newcommand{\AutoIwiMechanismsAppendixValueDK}{0.293}%
\newcommand{\AutoIwiMechanismsAppendixValueDL}{0.352}%
\newcommand{\AutoIwiMechanismsAppendixValueDM}{11.63}%
\newcommand{\AutoIwiMechanismsAppendixValueDN}{0.339}%
\newcommand{\AutoIwiMechanismsAppendixValueDO}{0.151}%
\newcommand{\AutoIwiMechanismsAppendixValueDP}{13.31}%
\newcommand{\AutoIwiMechanismsAppendixValueDQ}{0.342}%
\newcommand{\AutoIwiMechanismsAppendixValueDR}{0.306}%
\newcommand{\AutoIwiMechanismsAppendixValueDS}{12.04}%
\newcommand{\AutoIwiMechanismsAppendixValueDT}{0.330}%
\newcommand{\AutoIwiMechanismsAppendixValueDU}{0.277}%
\newcommand{\AutoIwiMechanismsAppendixValueDV}{12.29}%
\newcommand{\AutoIwiMechanismsAppendixValueDW}{0.323}%
\newcommand{\AutoIwiMechanismsAppendixValueDX}{0.315}%
\newcommand{\AutoIwiMechanismsAppendixValueDY}{11.96}%
\newcommand{\AutoIwiMechanismsAppendixValueDZ}{0.338}%
\newcommand{\AutoIwiMechanismsAppendixValueEA}{0.150}%
\newcommand{\AutoIwiMechanismsAppendixValueEB}{13.32}%
\newcommand{\AutoIwiMechanismsAppendixValueEC}{0.330}%
\newcommand{\AutoIwiMechanismsAppendixValueED}{0.251}%
\newcommand{\AutoIwiMechanismsAppendixValueEE}{12.51}%
\newcommand{\AutoIwiMechanismsAppendixValueEF}{0.342}%
\newcommand{\AutoIwiMechanismsAppendixValueEG}{0.175}%
\newcommand{\AutoIwiMechanismsAppendixValueEH}{13.13}%
\newcommand{\AutoIwiMechanismsAppendixValueEI}{0.280}%
\newcommand{\AutoIwiMechanismsAppendixValueEJ}{0.326}%
\newcommand{\AutoIwiMechanismsAppendixValueEK}{11.86}%
\newcommand{\AutoIwiMechanismsAppendixValueEL}{0.326}%
\newcommand{\AutoIwiMechanismsAppendixValueEM}{0.203}%
\newcommand{\AutoIwiMechanismsAppendixValueEN}{12.90}%
\newcommand{\AutoIwiMechanismsAppendixValueEO}{0.338}%
\newcommand{\AutoIwiMechanismsAppendixValueEP}{0.191}%
\newcommand{\AutoIwiMechanismsAppendixValueEQ}{13.00}%
\newcommand{\AutoIwiMechanismsAppendixValueER}{0.328}%
\newcommand{\AutoIwiMechanismsAppendixValueES}{0.328}%
\newcommand{\AutoIwiMechanismsAppendixValueET}{0.725}%
\newcommand{\AutoIwiMechanismsAppendixValueEU}{0.322}%
\newcommand{\AutoIwiMechanismsAppendixValueEV}{0.311}%
\newcommand{\AutoIwiMechanismsAppendixValueEW}{0.404}%
\newcommand{\AutoIwiMechanismsAppendixValueEX}{0.340}%
\newcommand{\AutoIwiMechanismsAppendixValueEY}{0.329}%
\newcommand{\AutoIwiMechanismsAppendixValueEZ}{0.699}%
\newcommand{\AutoIwiMechanismsAppendixValueFA}{0.284}%
\newcommand{\AutoIwiMechanismsAppendixValueFB}{0.286}%
\newcommand{\AutoIwiMechanismsAppendixValueFC}{0.386}%
\newcommand{\AutoIwiMechanismsAppendixValueFD}{0.311}%
\newcommand{\AutoIwiMechanismsAppendixValueFE}{0.251}%
\newcommand{\AutoIwiMechanismsAppendixValueFF}{0.485}%
\newcommand{\AutoIwiMechanismsAppendixValueFG}{0.287}%
\newcommand{\AutoIwiMechanismsAppendixValueFH}{0.223}%
\newcommand{\AutoIwiMechanismsAppendixValueFI}{0.240}%
\newcommand{\AutoIwiMechanismsAppendixValueFJ}{0.329}%
\newcommand{\AutoIwiMechanismsAppendixValueFK}{0.278}%
\newcommand{\AutoIwiMechanismsAppendixValueFL}{0.424}%
\newcommand{\AutoIwiMechanismsAppendixValueFM}{0.283}%
\newcommand{\AutoIwiMechanismsAppendixValueFN}{0.237}%
\newcommand{\AutoIwiMechanismsAppendixValueFO}{0.221}%
\newcommand{\AutoIwiMechanismsAppendixValueFP}{0.649}%
\newcommand{\AutoIwiMechanismsAppendixValueFQ}{0.332}%
\newcommand{\AutoIwiMechanismsAppendixValueFR}{11.77}%
\newcommand{\AutoIwiMechanismsAppendixValueFS}{0.637}%
\newcommand{\AutoIwiMechanismsAppendixValueFT}{0.314}%
\newcommand{\AutoIwiMechanismsAppendixValueFU}{11.93}%
\newcommand{\AutoIwiMechanismsAppendixValueFV}{0.628}%
\newcommand{\AutoIwiMechanismsAppendixValueFW}{0.218}%
\newcommand{\AutoIwiMechanismsAppendixValueFX}{12.74}%
\newcommand{\AutoIwiMechanismsAppendixValueFY}{0.639}%
\newcommand{\AutoIwiMechanismsAppendixValueFZ}{0.307}%
\newcommand{\AutoIwiMechanismsAppendixValueGA}{12.00}%
\newcommand{\AutoIwiMechanismsAppendixValueGB}{0.643}%
\newcommand{\AutoIwiMechanismsAppendixValueGC}{0.331}%
\newcommand{\AutoIwiMechanismsAppendixValueGD}{11.78}%
\newcommand{\AutoIwiMechanismsAppendixValueGE}{0.603}%
\newcommand{\AutoIwiMechanismsAppendixValueGF}{0.145}%
\newcommand{\AutoIwiMechanismsAppendixValueGG}{13.32}%
\newcommand{\AutoIwiMechanismsAppendixValueGH}{0.623}%
\newcommand{\AutoIwiMechanismsAppendixValueGI}{0.354}%
\newcommand{\AutoIwiMechanismsAppendixValueGJ}{11.58}%
\newcommand{\AutoIwiMechanismsAppendixValueGK}{0.600}%
\newcommand{\AutoIwiMechanismsAppendixValueGL}{0.342}%
\newcommand{\AutoIwiMechanismsAppendixValueGM}{11.69}%
\newcommand{\AutoIwiMechanismsAppendixValueGN}{0.652}%
\newcommand{\AutoIwiMechanismsAppendixValueGO}{0.329}%
\newcommand{\AutoIwiMechanismsAppendixValueGP}{11.80}%
\newcommand{\AutoIwiMechanismsAppendixValueJV}{-0.333}%
\newcommand{\AutoIwiMechanismsAppendixValueJY}{-0.338}%
\newcommand{\AutoJevTableValueA}{19.3455}%
\newcommand{\AutoJevTableValueB}{18.1701}%
\newcommand{\AutoJevTableValueC}{13.5535}%
\newcommand{\AutoJevTableValueD}{14.4607}%
\newcommand{\AutoJevTableValueE}{15.1131}%
\newcommand{\AutoJevTableValueF}{10.7049}%
\newcommand{\AutoJevTableValueG}{-0.0552}%
\newcommand{\AutoJevTableValueH}{0.0691}%
\newcommand{\AutoJevTableValueI}{0.4821}%
\newcommand{\AutoJevTableValueJ}{-10.4822}%
\newcommand{\AutoJevTableValueK}{-3.1054}%
\newcommand{\AutoJevTableValueL}{0.1471}%
\newcommand{\AutoJevTableValueM}{0.9189}%
\newcommand{\AutoJevTableValueN}{0.8933}%
\newcommand{\AutoJevTableValueO}{2.5831}%
\newcommand{\AutoJevTableValueP}{2.2715}%
\newcommand{\AutoJevTableValueQ}{10}%
\newcommand{\AutoJevTableValueR}{0.1031}%
\newcommand{\AutoJevTableValueS}{0.0011}%
\newcommand{\AutoJevTableValueT}{80}%
\newcommand{\AutoJevTableValueU}{0.6836}%
\newcommand{\AutoJevTableValueV}{0.9108}%
\newcommand{\AutoJevTableValueW}{13,132}%
\newcommand{\AutoJevTableValueZ}{10}%

\newcommand{\AutoJevRidgeSummaryValueD}{-5.79}%
\newcommand{\AutoJevRidgeSummaryValueF}{-6.88}%
\newcommand{\AutoJevRidgeSummaryValueG}{-4.63}%
\newcommand{\AutoJevTemporalTableValueB}{181}%
\newcommand{\AutoJevTemporalTableValueC}{0.182}%
\newcommand{\AutoJevTemporalTableValueD}{0.153}%
\newcommand{\AutoJevTemporalTableValueE}{0.208}%
\newcommand{\AutoJevTemporalTableValueF}{0.133}%
\newcommand{\AutoJevTemporalTableValueG}{181}%
\newcommand{\AutoJevTemporalTableValueH}{0.065}%
\newcommand{\AutoJevTemporalTableValueI}{0.052}%
\newcommand{\AutoJevTemporalTableValueJ}{0.077}%
\newcommand{\AutoJevTemporalTableValueK}{0.057}%
\newcommand{\AutoJevTemporalTableValueL}{181}%
\newcommand{\AutoJevTemporalTableValueM}{0.302}%
\newcommand{\AutoJevTemporalTableValueN}{0.212}%
\newcommand{\AutoJevTemporalTableValueO}{0.375}%
\newcommand{\AutoJevTemporalTableValueP}{0.137}%
\newcommand{\AutoJevTemporalTableValueQ}{181}%
\newcommand{\AutoJevTemporalTableValueR}{0.623}%
\newcommand{\AutoJevTemporalTableValueS}{0.557}%
\newcommand{\AutoJevTemporalTableValueT}{0.686}%
\newcommand{\AutoJevTemporalTableValueU}{0.425}%
\newcommand{\AutoJevTemporalTableValueW}{30}%

\newcommand{\AutoJevRidgeTemporalSummaryValueB}{0.302}%
\newcommand{\AutoJevRidgeTemporalSummaryValueG}{2,138}%
\newcommand{\AutoJevRidgeTemporalSummaryValueI}{11.06}%
\newcommand{\AutoJevRidgeTemporalSummaryValueJ}{10.02}%
\newcommand{\AutoJevRidgeTemporalSummaryValueK}{10.11}%
\newcommand{\AutoJevNearbyComparisonTableValueA}{2}%
\newcommand{\AutoJevNearbyComparisonTableValueB}{1,022}%
\newcommand{\AutoJevNearbyComparisonTableValueC}{10.730}%
\newcommand{\AutoJevNearbyComparisonTableValueD}{0.008}%
\newcommand{\AutoJevNearbyComparisonTableValueE}{2}%
\newcommand{\AutoJevNearbyComparisonTableValueF}{1,022}%
\newcommand{\AutoJevNearbyComparisonTableValueG}{10.796}%
\newcommand{\AutoJevNearbyComparisonTableValueH}{-0.004}%
\newcommand{\AutoJevNearbyComparisonTableValueI}{2}%
\newcommand{\AutoJevNearbyComparisonTableValueJ}{1,022}%
\newcommand{\AutoJevNearbyComparisonTableValueK}{11.878}%
\newcommand{\AutoJevNearbyComparisonTableValueL}{-0.215}%
\newcommand{\AutoJevNearbyComparisonTableValueM}{5}%
\newcommand{\AutoJevNearbyComparisonTableValueN}{1,676}%
\newcommand{\AutoJevNearbyComparisonTableValueO}{10.279}%
\newcommand{\AutoJevNearbyComparisonTableValueP}{0.016}%
\newcommand{\AutoJevNearbyComparisonTableValueQ}{5}%
\newcommand{\AutoJevNearbyComparisonTableValueR}{1,676}%
\newcommand{\AutoJevNearbyComparisonTableValueS}{10.369}%
\newcommand{\AutoJevNearbyComparisonTableValueT}{-0.001}%
\newcommand{\AutoJevNearbyComparisonTableValueU}{5}%
\newcommand{\AutoJevNearbyComparisonTableValueV}{1,676}%
\newcommand{\AutoJevNearbyComparisonTableValueW}{11.356}%
\newcommand{\AutoJevNearbyComparisonTableValueX}{-0.201}%
\newcommand{\AutoJevNearbyComparisonTableValueY}{10}%
\newcommand{\AutoJevNearbyComparisonTableValueZ}{2,138}%
\newcommand{\AutoJevNearbyComparisonTableValueAA}{10.020}%
\newcommand{\AutoJevNearbyComparisonTableValueAB}{0.019}%
\newcommand{\AutoJevNearbyComparisonTableValueAC}{10}%
\newcommand{\AutoJevNearbyComparisonTableValueAD}{2,138}%
\newcommand{\AutoJevNearbyComparisonTableValueAE}{10.110}%
\newcommand{\AutoJevNearbyComparisonTableValueAF}{0.001}%
\newcommand{\AutoJevNearbyComparisonTableValueAG}{10}%
\newcommand{\AutoJevNearbyComparisonTableValueAH}{2,138}%
\newcommand{\AutoJevNearbyComparisonTableValueAI}{11.056}%
\newcommand{\AutoJevNearbyComparisonTableValueAJ}{-0.195}%

\newcommand{\AutoForecastRidgeSummaryValueF}{0.74}%
\newcommand{\AutoForecastRidgeSummaryValueH}{25.58}%

\newcommand{\AutoForecastRidgeTableValueA}{2024}%
\newcommand{\AutoForecastRidgeTableValueB}{21.49}%
\newcommand{\AutoForecastRidgeTableValueC}{29.88}%
\newcommand{\AutoForecastRidgeTableValueD}{29.88}%
\newcommand{\AutoForecastRidgeTableValueE}{2030}%
\newcommand{\AutoForecastRidgeTableValueF}{25.15}%
\newcommand{\AutoForecastRidgeTableValueG}{33.54}%
\newcommand{\AutoForecastRidgeTableValueH}{37.41}%
\newcommand{\AutoForecastRidgeTableValueI}{2040}%
\newcommand{\AutoForecastRidgeTableValueJ}{27.68}%
\newcommand{\AutoForecastRidgeTableValueK}{36.07}%
\newcommand{\AutoForecastRidgeTableValueL}{45.70}%
\newcommand{\AutoForecastRidgeTableValueM}{2050}%
\newcommand{\AutoForecastRidgeTableValueN}{28.40}%
\newcommand{\AutoForecastRidgeTableValueO}{36.79}%
\newcommand{\AutoForecastRidgeTableValueP}{48.13}%
\newcommand{\AutoForecastRidgeTableValueQ}{791,535}%

\newcommand{\AutoForecastRidgeFiguresValueA}{2026}%
\newcommand{\AutoForecastRidgeFiguresValueB}{2024}%
\newcommand{\AutoForecastRidgeFiguresValueD}{20}%
\newcommand{\AutoForecastRidgeFiguresValueF}{2050}%
\newcommand{\AutoForecastRidgeFiguresValueG}{2050}%
\newcommand{\AutoForecastRidgeFiguresValueH}{2024}%

\newcommand{\AutoGeneratedForecastFigureValueA}{2024}%
\newcommand{\AutoGeneratedForecastFigureValueB}{2030}%
\newcommand{\AutoGeneratedForecastFigureValueD}{2050}%
\newcommand{\AutoGeneratedForecastFigureValueE}{2026}%
\newcommand{\AutoGeneratedForecastFigureValueF}{20}%
\newcommand{\AutoGeneratedForecastFigureValueH}{2024}%
\newcommand{\AutoGeneratedForecastFigureValueI}{2024}%

\hypersetup{
  pdftitle={What Do Language Models and Web Agents Reconstruct About Health and Living Conditions? Temporal Provenance and Multimodal Mapping in Africa},
  pdfauthor={Satiyabooshan Murugaboopathy, Connor T. Jerzak, and Adel Daoud},
  pdfkeywords={social computing, poverty mapping, malaria prevalence, large language models, web agents, temporal provenance, multimodal learning, Earth observation, spatial transfer, representation alignment, prospective forecasting}
}

\maintitle{What Do Language Models and Web Agents Reconstruct\\About Health and Living Conditions?}
\subtitle{Temporal Provenance and Multimodal Mapping in Africa}

\shorttitle{What Do Language Models and Web Agents Reconstruct About Health and Living Conditions?}
\shortauthors{Murugaboopathy, Jerzak, and Daoud}

\authorblock{%
  \href{https://orcid.org/0000-0001-9948-8074}{\textcolor{aidInk}{Satiyabooshan Murugaboopathy}}\textsuperscript{1,2}%
  \hspace{2.0em}%
  \href{https://orcid.org/0000-0003-1914-8905}{\textcolor{aidInk}{Connor T. Jerzak}}\textsuperscript{1,3,*}%
  \hspace{2.0em}%
  \href{https://orcid.org/0000-0001-7478-8345}{\textcolor{aidInk}{Adel Daoud}}\textsuperscript{1,2,4}%
}

\affilblock{%
  \textsuperscript{1}AI and Global Development Lab\hspace{1.4em}%
  \textsuperscript{2}Institute for Analytical Sociology, Link{\"o}ping University\\[2pt]
  \textsuperscript{3}Department of Government, The University of Texas at Austin\hspace{1.4em}%
  \textsuperscript{4}Chalmers University of Technology%
}

\correspnote{%
  \textsuperscript{*}Corresponding author: \href{mailto:connor.jerzak@austin.utexas.edu}{\texttt{connor.jerzak@austin.utexas.edu}}. Additional author emails: \href{mailto:satiyabooshan.murugaboopathy@liu.se}{\texttt{satiyabooshan.murugaboopathy@liu.se}} and \href{mailto:adel.daoud@liu.se}{\texttt{adel.daoud@liu.se}}.%
}


\begin{document}

\begin{abstract}
Because household surveys cover Africa sparsely, researchers have started using satellites, language models, and web agents to estimate local health and living conditions. Yet, a model can perform well on held-out locations without actually measuring local conditions: it might simply extrapolate from regional geography, fetch web pages published after the survey is completed, or recite memorized training data. 
To separate these possibilities across \DataN{} wealth clusters and \MalariaUnits{} malaria raster cell--years, we develop a benchmark that compares five broad predictor families: direct language models (with and without reasoning), live web agents, web agents restricted to evidence archived by the end of the target year, a probabilistic forecasting system, and Earth observation models. 
We find strong evidence of post-target-period information leakage when using LLMs in this social computing task. Even without web search, direct reasoning models mention post-target-period dates, surveys, or papers in \IwiPooledReasPostPct{}\% of wealth and \MalPooledReasPostPct{}\% of malaria thinking traces. 
On household wealth, satellites capture local physical signal while language models echo regional trends, as modality permutations confirm; live web agents add only $\EoConditionalAgentR{}$ in spatial $R^2$ beyond imagery, direct descriptions, and geography.
On malaria prevalence, country--year averages lead standard holdouts yet extrapolate poorly to later years or unseen countries, where reasoning models overtake them. Among all predictors, the calibrated live web agent achieves the lowest error in later years, while the uncalibrated live agent leads in unseen countries.
Together, these results show that LLMs and web agents can leak post-target information into wealth and health maps, and that evaluating models on held-out survey years that predate pretraining cutoffs can overstate genuine forecasting accuracy.
To enable prospective evaluation free of temporal leakage, we release retrospective \AutoForecastRidgeTableValueA{} anchor estimates and \AutoForecastRidgeTableValueE{}, \AutoForecastRidgeTableValueI{}, and \AutoForecastRidgeTableValueM{} wealth and malaria forecasts for \SettlementN{} African OpenStreetMap settlements.
\end{abstract}

\maketitle

\section{Introduction}\label{sec:intro}

Household data-collection programs such as the Demographic and Health Surveys (DHS) anchor poverty and health measurement across low- and middle-income countries \citep{croft2023dhs,smits2015}, yet their high fieldwork cost leaves wide spatial and temporal gaps \citep{burke2021satellite,sakamoto2025scoping}. To bridge these gaps, researchers have paired satellite Earth observation (EO) with machine learning \citep{jean2016,yeh2020,chi2022} and, more recently, prompted large language models (LLMs) and web-searching agents to predict local socioeconomic indicators directly from place names, coordinates, and target years \citep{manvi2024,han2024geosee,v1}.

Even when---and precisely when---language models and web agents reach very high held-out predictive $R^2$, analysts still cannot easily tell \emph{what information those systems actually reconstruct}. A predictor can score exceptionally well on held-out $R^2$ without measuring local physical conditions at the target date: it can exploit durable geographic hierarchies and national wealth gradients \citep{roberts2017,ploton2020}, recite post-target-period facts memorized during pretraining, or---for live web agents---retrieve anachronistic pages published after the target survey year. Even models that rank places accurately at one point in time can still fail to track local change over time. That same broad geographic structure also confounds cross-modal representation tests: text and imagery encoders can align in raw embedding space simply because both encode coarse geography, not because they converge on the unified latent geometry that the Platonic Representation Hypothesis predicts \citep{huh2024,balestriero2026jepa}.

To separate localized physical signal from broad geographical signals while analyzing temporal leakage across both living conditions and population health, we investigate four research questions:

\begin{description}
  \item[RQ1 (Spatial Transfer and Multimodal Complementarity):] How well do language models, web agents, and satellite imagery generalize beyond nearby training locations, and what distinct signal does each modality contribute?
  \item[RQ2 (Cross-Domain Generalization to Health):] When predicting malaria prevalence instead of household wealth, do language models, web agents, and satellite imagery follow the same patterns in spatial transfer, temporal provenance, and multimodal fusion?
  \item[RQ3 (Predictive Mechanisms and Cross-Modal Alignment):] Do text-based predictors recover localized conditions and align with satellite representations, or do their gains reflect broad geographic priors and supervised calibration?
  \item[RQ4 (Temporal Provenance and Local Change):] Can language, web-agent, or probabilistic models track local change over time without relying on national trends or leakage from the post-target period?
\end{description}

This article substantially extends our prior benchmark \citep{v1}, which paired Landsat embeddings with static LLM narratives and LangGraph web-agent summaries across roughly \PriorApproxDhsN{} African DHS clusters. We retain that study's International Wealth Index (IWI) prediction task and supervised text-embedding ridge framework while expanding the empirical and methodological program across six dimensions (Table~\ref{tab:prior-scope} in Section~\ref{sec:design}): adding modeled malaria prevalence as a second outcome, limiting archived web evidence to captures through the end of the target year, evaluating modern reasoning models and their exposed thinking traces, calibrating a probabilistic forecaster for settlement-level wealth and malaria projections, running targeted spatial and perturbation mechanism probes, and testing cross-modal alignment across four nuisance-adjusted metrics.

Our evaluation yields four primary findings aligned with RQ1--RQ4. First, on household wealth, satellite imagery lifts spatial $R^2$ by $\AutoIwiMultimodalValueBM{}$ when added to direct descriptions and unrestricted agent text, and the multimodal model loses \EoShuffleLossR{} in spatial $R^2$ when we shuffle images within matched strata. Conversely, unrestricted web-agent text adds only $\EoConditionalAgentR{}$ atop imagery, direct descriptions, and geography, and in a separate test the combined-text model barely shifts in accuracy when we shuffle retrieved passages while holding agent justifications fixed (RQ1). Second, across \MalariaUnits{} modeled malaria cell--years, country--year means lead on country-balanced error in the primary random and spatial tests. By contrast, the calibrated live web agent leads in forward time and the raw live agent leads across held-out countries. In both tests, zero-shot GPT-5.4 mini with reasoning also beats the country--year baseline (RQ2). Third, after we adjust for broad geographical signals, satellite embeddings align weakly with text, while Kimi K3 and GLM-5.2 closely match each other's final justifications for the same locations (RQ3). Fourth, even without web search, direct models mention later information in \IwiPooledReasPostPct{}\% of wealth and \MalPooledReasPostPct{}\% of malaria reasoning traces, while on repeated-area panels country--year means track local change better than the paired web agents on wealth and the probabilistic forecaster on both outcomes (RQ4). Because historical holdouts and archive restriction neither purge pretraining memory nor ensure local change skill, we freeze probabilistic projections of both outcomes across \SettlementN{} African OpenStreetMap (OSM) settlements for prospective evaluation (Section~\ref{sec:prospective}).

Section~\ref{sec:related} reviews related work and formalizes our macro-versus-local decomposition and causal diagram (Figure~\ref{fig:explanatory-dag}); Section~\ref{sec:design} details data, models, and evaluation designs. Sections~\ref{sec:iwi}--\ref{sec:temporal} present our empirical findings on living conditions, malaria transfer reversals, mechanistic and alignment probes, and temporal tracking with 2024--2050 forecasts, and Section~\ref{sec:discussion} concludes with implications, limitations, ethics, and reproducibility.

\section{Related Work and Theoretical Framework}\label{sec:related}

\subsection{Earth Observation for Living Conditions and Malaria Mapping}

To estimate subnational wealth and health across data-sparse regions, researchers pair georeferenced surveys such as DHS \citep{croft2023dhs,smits2015} with satellite imagery. Early researchers started with nighttime luminosity proxies \citep{elvidge2009global} and soon applied transfer learning and deep convolutional neural networks to daytime multispectral imagery \citep{jean2016,yeh2020,babenko2017poverty,burke2021satellite}. Later teams fused satellite imagery with connectivity and administrative records to produce global micro-estimates \citep{chi2022}, and extended these pipelines to multi-year image series and high-resolution settlement maps \citep{pettersson2023time,kakooei2026settlements}. More recently, researchers have quantified predictive uncertainty, audited urban--rural fairness \citep{kakooei2024increasing,aiken2023fairness}, and fused satellite imagery with digital traces such as social media and road proximity \citep{jung2025lastmile}. Yet review authors still flag enduring causal and temporal gaps in these pipelines \citep{sakamoto2025scoping,lamichhane2025exploring}.

Spatial autocorrelation compounds those causal and temporal gaps. As methodologists caution, random observation-level cross-validation inflates the apparent accuracy of satellite-based poverty models because nearby clusters share both predictors and unobserved local structure \citep{roberts2017,ploton2020}. Furthermore, DHS randomly displaces cluster coordinates for privacy---up to 2\,km in urban areas and 5--10\,km in rural areas \citep{burgert2013}---introducing spatial noise that complicates fine-scale matching and repeated-place tracking.

When we move from household wealth surveys to population health, our evaluation target shifts from direct survey clusters to modeled prevalence surfaces. Instead of supplying direct cluster-level observations, the Malaria Atlas Project (MAP) uses spatiotemporal models to synthesize parasite-rate surveys, environmental covariates, and interventions into annual \textit{Plasmodium falciparum} prevalence rasters \citep{bhatt2015malaria,weiss2019malaria,map202608}. Because MAP produces \emph{modeled retrospective estimates} at each pixel instead of observing every cluster directly, our MAP benchmarks test how well AI models reproduce a smoothed geostatistical surface (rather than direct clinical measurements).

\subsection{Geospatial Language Models, Web Agents, and Temporal Provenance}

LLMs encode geographic and socioeconomic priors in their pretrained weights, including linear internal representations of space and time \citep{gurnee2024spacetime}. Geospatial prompting frameworks such as GeoLLM and GeoSEE predict local development directly from place prompts \citep{manvi2024,han2024geosee}, vision--language models rank satellite tiles by perceived poverty \citep{sarmadi2025vision}, and agentic systems pair LLMs with knowledge graphs to infer urban conditions \citep{zhou2024synergizing}. Yet computational social scientists warn that LLM estimates embed systematic regional and socioeconomic biases that analysts must diagnose and correct \citep{arzaghi2024biases,depieuchon2025debiasing}. They also caution that analysts who condition on post-treatment or anachronistic text leak future outcomes into their inferences \citep{daoud2022leakage,grimmer2022text}.

Adding external retrieval intensifies this temporal-leakage risk. To ground static LLM estimates for under-documented areas, developers increasingly equip language models with live web search through retrieval-augmented generation and, increasingly, reasoning--acting loops \citep{lewis2020rag,yao2023react,miehling2025agentic}. By adding live search, however, developers introduce an acute temporal provenance problem: when web agents reconstruct historical survey years, they can retrieve contemporary statistics or post-survey reports. Researchers can limit web agents to archives captured by a specified date, as we do at the end of each target year; even then, pretrained LLM weights can encode post-target information \citep{dhingra2022time}.

\subsection{Representational Alignment, Exposed Reasoning, and Calibration}

Because holdout accuracy and archive restrictions alone cannot reveal what pretrained models encode internally, three diagnostic literatures examine model geometry, deliberation traces, and probability calibration. On representation geometry, \citet{huh2024} built on vision--language contrastive learning to propose the Platonic Representation Hypothesis: that capable models across modalities converge toward aligned representations of reality. \citet{balestriero2026jepa} formalize this hypothesis by establishing conditions under which independently trained encoders converge up to an orthogonal rotation when observing the same latent world state. Extending this alignment question to poverty mapping, \citet{v1} used canonical correlation analysis (CCA; \citealp{hotelling1936cca}) to measure held-out cosine similarity between Landsat and text embeddings. Although they observed moderate cross-modal similarity overall, they found that adding web-agent text improved wealth-prediction accuracy only modestly over static LLM prose. Even that moderate cross-modal similarity can mislead analysts, because shared geographic, temporal, and text-length covariates artificially inflate unadjusted alignment scores. Those shared covariates distort standard alignment metrics: centered kernel alignment (CKA; \citealp{kornblith2019,song2012hsic}), orthogonal Procrustes retrieval, mutual $k$-nearest neighbors \citep{huh2024,balestriero2026jepa}, and CCA \citep{v1}. 

Alongside geometric representation alignment, modern reasoning models expose test-time thinking (deliberation) traces alongside final answers \citep{wei2022chain}, offering an indirect channel to inspect what geographic priors, survey concepts, and post-target-period information sit within pretrained weights. We treat these observable thinking traces strictly as an indirect text channel (not a literal transcript of internal mechanisms), because chain-of-thought explanations can misrepresent underlying computation \citep{turpin2023,lanham2023measuring} and reasoning accuracy can degrade as test-time compute increases \citep{gema2025inverse}.

Beyond representation alignment and exposed reasoning, neural predictors are frequently miscalibrated \citep{guo2017calibration}. To address this miscalibration, we benchmark conversational LLMs against a reinforcement-learned probabilistic forecaster \citep{typesafe} and distinguish two post-hoc operations. Under \emph{supervised regression mapping}, ridge regression maps embeddings or probability bins directly to scalar estimates; under \emph{probabilistic calibration}, temperature scaling adjusts full probability distributions, which we evaluate with Brier score and log loss.

\subsection{Theoretical setup}\label{sec:theory}

\begin{figure}[tbp]
\centering
\includegraphics[width=\linewidth]{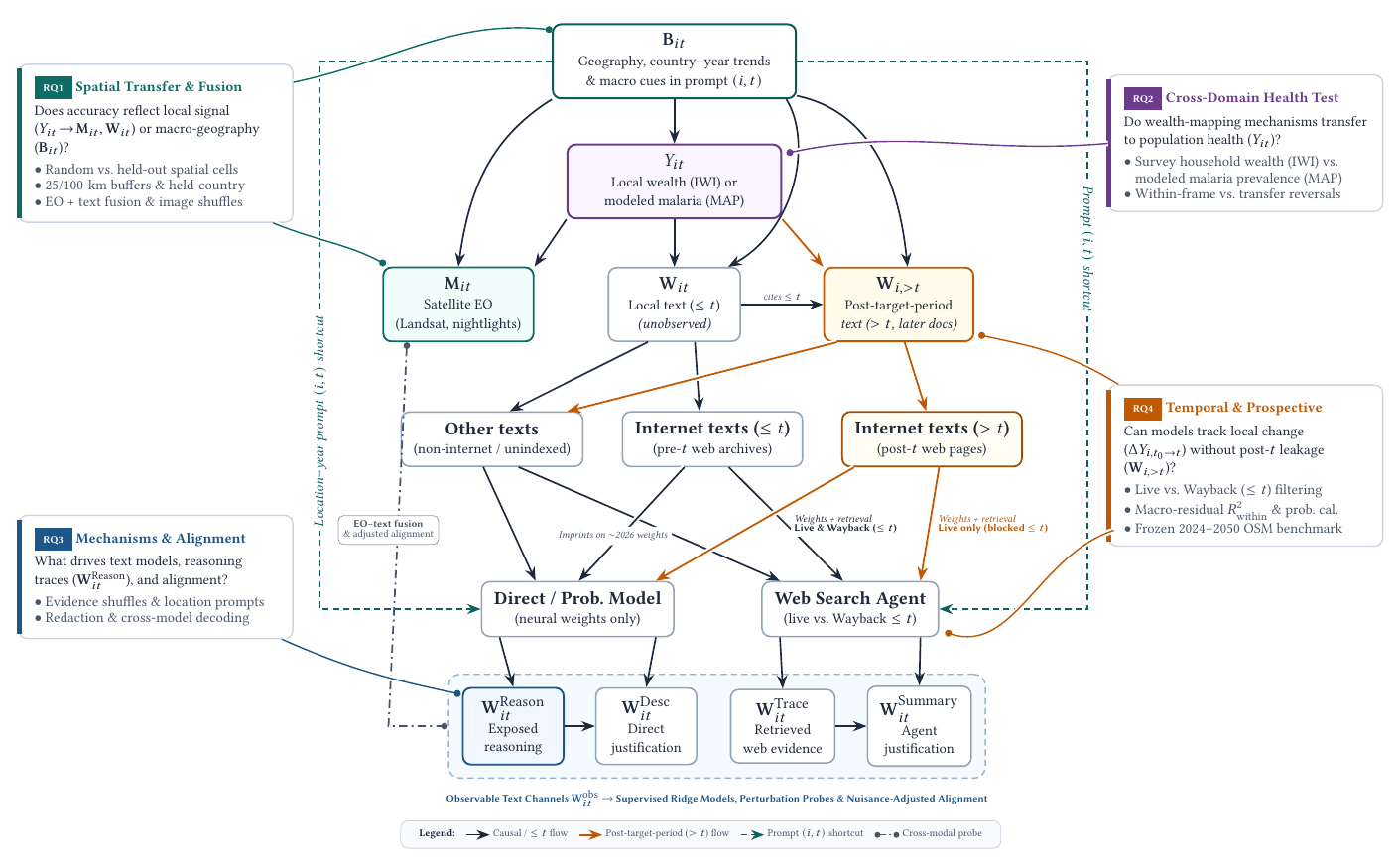}
\caption{Explanatory DAG extending \citet{v1} to map \textbf{RQ1}--\textbf{RQ4}. Macro-geography and national trends ($\mathbf{B}_{it}$) influence wealth or modeled MAP malaria ($Y_{it}$), imagery ($\mathbf{M}_{it}$), unobserved local text ($\mathbf{W}_{it}$), and post-target-period documents ($\mathbf{W}_{i,>t}$, which can also cite $\mathbf{W}_{it}$). Texts enter non-internet repositories alongside pre-$t$ ($\le t$) web archives and post-$t$ ($>t$) web pages: all three imprint on $\sim$2026 weights, whereas web retrieval accesses $\le t$ archives under both live and Wayback modes while Wayback blocks $>t$ web pages. Dashed teal paths carry macro prompt cues $(i,t)$ into exposed reasoning ($\mathbf{W}_{it}^{\text{Reason}}\!\to\!\mathbf{W}_{it}^{\text{Desc}}$) and retrieved evidence ($\mathbf{W}_{it}^{\text{Trace}}\!\to\!\mathbf{W}_{it}^{\text{Summary}}$); the undirected dash-dot probe characterizes EO--text fusion and alignment tests.}
\Description{DAG mapping RQ1--RQ4. Macro-geography B_it points to outcome Y_it, imagery M_it, unobserved local text W_it, and post-target-period text W_{i,>t}, with W_it also citing into W_{i,>t}. Pre-target text W_it feeds non-internet (other) texts and pre-t (<=t) internet archives, while post-target text W_{i,>t} feeds non-internet texts and post-t (>t) internet pages; all three repositories imprint on ~2026 weights of direct/probabilistic models and web agents, while the links from <=t archives and >t web pages into the web search agent carry live and Wayback (<=t) retrieval versus live-only retrieval (blocked <=t). Dashed teal prompt shortcuts link B_it to four observable text channels W_{it}^{obs}, with horizontal arrows from exposed reasoning W_{it}^{Reason} to direct justification W_{it}^{Desc} and from retrieved evidence W_{it}^{Trace} to agent justification W_{it}^{Summary}; an undirected dash-dot probe connects imagery and text for fusion and alignment tests.}
\label{fig:explanatory-dag}
\end{figure}

Extending \citet{v1}, Figure~\ref{fig:explanatory-dag} separates broad geographic and national trends ($\mathbf{B}_{it}$) from local deviations, and distinguishes unobserved local text through year $t$ ($\mathbf{W}_{it}$) from post-target-period documents ($\mathbf{W}_{i,>t}$, which can both reflect post-$t$ outcomes and cite pre-$t$ records $\mathbf{W}_{it}$). Across non-internet repositories and pre-$t$ ($\le t$) versus post-$t$ ($>t$) internet texts, all three corpora can imprint on $\sim$2026 pretrained weights, whereas Internet Archive (Wayback Machine) restriction blocks $>t$ web pages---curbing post-$t$ web leakage at the cost of also dropping pre-$t$ facts preserved only on later pages. When we prompt a direct LLM or run a web-searching agent on location--year cues $(i,t)$, each system exposes two observable text channels: exposed reasoning ($\mathbf{W}_{it}^{\text{Reason}}$) alongside final descriptions ($\mathbf{W}_{it}^{\text{Desc}}$) for direct LLMs, and retrieved web passages ($\mathbf{W}_{it}^{\text{Trace}}$) alongside synthesized justifications ($\mathbf{W}_{it}^{\text{Summary}}$) for web agents.

To distinguish macro priors from localized information across these channels, we decompose $Y_{it} = \mu(\mathbf{B}_{it}) + \delta_{it}$, where $\mu(\mathbf{B}_{it}) \equiv \mathbb{E}[Y_{it}\mid\mathbf{B}_{it}]$ captures macro structure and $\delta_{it}$ captures within-stratum deviations ($\mathbb{E}[\delta_{it}\mid\mathbf{B}_{it}]=0$). 

Under squared-error loss, we say that a modality $\mathbf{X}_{it}$ (e.g., imagery $\mathbf{M}_{it}$ or text $\mathbf{W}_{it}^{\mathrm{obs}}$) adds local signal when observing it changes the conditional mean of $Y_{it}$ beyond what $\mathbf{B}_{it}$ alone predicts on a set of location--year observations with positive probability. This is because the conditional mean minimizes expected squared error, so changing the conditional mean implies that adding $\mathbf{X}_{it}$ to $\mathbf{B}_{it}$ strictly lowers the minimum achievable mean squared prediction error. In particular, adding $\mathbf{X}_{it}$ to the conditioning set reduces the minimum mean squared error by $\operatorname{Var}(\mathbb{E}[\delta_{it}\mid\mathbf{B}_{it},\mathbf{X}_{it}])$ (since, holding $\mathbf{B}_{it}$ fixed, observing $\mathbf{X}_{it}$ updates the squared-error-optimal prediction from $\mathbb{E}[Y_{it}\mid\mathbf{B}_{it}]$ to $\mathbb{E}[Y_{it}\mid\mathbf{B}_{it},\mathbf{X}_{it}]$, a change of exactly $\mathbb{E}[\delta_{it}\mid\mathbf{B}_{it},\mathbf{X}_{it}]$). Any modality $\mathbf{X}_{it}$ is locally uninformative if $\mathbf{X}_{it}\perp\!\!\!\perp\delta_{it}\mid\mathbf{B}_{it}$, whereas it adds local signal when $\operatorname{Var}(\mathbb{E}[\delta_{it}\mid\mathbf{B}_{it},\mathbf{X}_{it}])>0$---that is, whenever $\mathbf{X}_{it}$ shifts expected outcomes beyond what macro context $\mathbf{B}_{it}$ alone predicts. This framework motivates the subsequent empirical sections: we seek to quantify how each modality draws on macro priors versus local signal and examine post-target leakage across text- and image-based AI systems.

\section{Data, Models, and Experimental Design}\label{sec:design}

Section~\ref{sec:design-data} defines our empirical outcomes and holdout partitions (summarized alongside our expansion over \citealp{v1} in Tables~\ref{tab:prior-scope}--\ref{tab:master-cohorts}), Sections~\ref{sec:design-models}--\ref{sec:design-eo} specify the reconstruction systems and multimodal feature pipelines (illustrated in Table~\ref{tab:modality-examples}), and Section~\ref{sec:design-filtering} details our trace-coding and longitudinal estimands.

\subsection{Outcomes, Frames, and Evaluation Partitions}\label{sec:design-data}

\paragraph{Outcomes}
For living conditions, we remove \DataExcludedN{} invalid records from \DataInputN{} DHS clusters to retain \DataN{} clusters across \CountryN{} countries (\DataYearMin{}--\DataYearMax{}), scored by the harmonized 0--100 International Wealth Index (IWI) \citep{smits2015} using unweighted cluster means (sampling weights are unavailable in this compilation). For malaria prevalence, we link survey coordinates to annual Malaria Atlas Project (MAP) Release 202608 estimates for ages 2--10 on a 0--100 percentage-point scale \citep{map202608}. We sample one cluster per valid MAP raster cell each year and drop cells with missing values or fold-boundary crossings, leaving \MalariaUnits{} units across \MalariaCountries{} countries (\MalariaYearMin{}--\MalariaYearMax{}).

\paragraph{Evaluation Designs, Metrics, and Uncertainty}
We evaluate all systems under two co-primary holdout designs paired with explicit chronological and geographic transfer tests (Table~\ref{tab:master-cohorts}). 

First, to maintain continuity with prior benchmarks \citep{v1}, we draw \IwiRandomRepeats{} observation-level 80/20 random splits for IWI and \MalariaRandomRepeats{} for malaria. On each split, we refit supervised estimators on the training observations and rescore saved raw predictions on the test observations. Because random splits ignore geography, adjacent locations can enter opposite folds.

Second, to eliminate direct location overlap \citep{roberts2017,ploton2020}, we divide each country into 0.25$^\circ$ latitude--longitude grid cells ($\approx$28\,km $\times$ 28\,km at the equator; hereafter \emph{spatial cells}). We assign each spatial cell to one of ten folds (six train, one calibration, one validation, two test) and keep every survey year from a cell in the same fold. To guard against prompt-development leakage, we apply \emph{whole-cell exclusion}, dropping every spatial test cell that overlaps any of the \IwiDevelopmentExposedN{} IWI clusters (and matching malaria sites) touched during workflow development; this leaves \IwiPairN{} IWI pairs and \MalariaSpatialTestN{} malaria units. Compared with the \IwiOriginalPairN{}-pair full spatial test and exact-cluster exclusion---which drops only the development clusters while keeping \IwiUnexposedIdPairN{} nearby pairs in the same cells---whole-cell exclusion avoids within-cell development spillover at the cost of narrower test-outcome dispersion (Appendix Tables~\ref{tab:iwi-cohorts}--\ref{tab:iwi-composition}).

Alongside the random and spatial-cell holdouts, we run two transfer tests while holding pretrained LLM weights fixed at their $\sim$2026 knowledge cutoffs: for forward-time transfer, we train supervised predictors strictly on data through 2015; for held-country transfer, we rotate five fixed groups of countries. In each fold, we refit supervised predictors on the original training rows outside the held-out group and tune by country-grouped inner cross-validation (CV). We test each eligible country once on cells without recorded development exposure. We pool these held-out predictions for $R^2$ and root mean squared error (RMSE) and average country-specific MAEs equally for malaria.

Across these designs, we report RMSE, $R^2$, and mean absolute error (MAE) for IWI and prioritize country-balanced MAE (CB-MAE: within-country MAE averaged equally across test countries) alongside pooled errors and $R^2$ for malaria. Because $R^2$ scales with test-set outcome variance, we identify comparisons that use identical test records and report test composition when it changes. To quantify uncertainty, we report 2.5th--97.5th percentile split ranges across random holdouts and 95\% confidence intervals across 1,999 paired spatial-cell bootstrap replicates on fixed splits (clustered by country and then cell for malaria, with a whole-country bootstrap sensitivity check for IWI).

\begin{table}[tbp]
\centering\small
\caption{Scope of the present study relative to prior multimodal poverty-mapping work \citep{v1}.}
\label{tab:prior-scope}
\begin{tabular}{>{\raggedright\arraybackslash}p{0.19\textwidth}>{\raggedright\arraybackslash}p{0.34\textwidth}>{\raggedright\arraybackslash}p{0.40\textwidth}}
\toprule
Dimension & Prior Benchmark \citep{v1} & Present Study \\
\midrule
Living-conditions frame & $\sim$\PriorApproxDhsN{} DHS clusters (1990--2020) & \DataN{} DHS clusters, \CountryN{} African countries (\DataYearMin{}--\DataYearMax{}) \\
Health outcome & None & Malaria Atlas Project (MAP) Release 202608 prevalence (ages 2--10): \MalariaUnits{} units, \MalariaCountries{} countries (\MalariaYearMin{}--\MalariaYearMax{}) \\
Models \& agents & GPT-4.1 Nano (LLM + LangGraph), Llama-4-Maverick, Grok-3-Mini & Paired \texttt{gpt-6-luna} unrestricted vs.\ Wayback-restricted agents (OpenCode); \DirectCohortWords{} direct cohorts (GPT-5.4 mini, GLM-5.2/5.3, Kimi K3, Nemotron 3.5; thinking off/on); probabilistic forecaster + ridge calibration \\
Validation \& transfer & Random 80/20, out-of-country, out-of-time splits; string-search check & Paired \IwiRandomRepeats{}-repeat random \& 0.25$^\circ$ spatial grid-cell holdouts (whole-cell exclusion); 25/100-km buffers; forward-time and five-fold country transfer, plus text-only IWI leave-one-country-out (LOCO) \\
Temporal \& reasoning & Single-frame predictions; residual time plot & Web archive captures through target-year end; within-area $R^2_{\mathrm{within}}$ (grid scales, reciprocal nearest neighbors, macro-residuals); exposed reasoning vs.\ justifications; 12-dimension trace coding \\
Multimodal EO \& alignment & Single-frame Landsat Vision Transformer (ViT) + CCA cosine similarity & Pre-interview vs.\ survey-year Landsat + nightlights; within-stratum image \& evidence shuffles; 4-metric alignment suite with cyclic nulls (IWI \& malaria) \\
Prospective benchmarks & None & \SettlementN{} African OpenStreetMap settlements (\ForecastRowN{} rows/outcome): 2024 retrospective anchor and 2030/2040/2050 wealth and malaria forecasts \\
\bottomrule
\end{tabular}
\end{table}

\subsection{Reconstruction Systems}\label{sec:design-models}

\paragraph{Direct LLMs and Paired Web Agents}
We send every direct LLM an identical location--year prompt requesting a numeric estimate and prose justification, and we record any exposed reasoning trace in a separate channel. Across both direct LLMs and web agents, prompts supply only location, target year, and task instructions, omitting urban/rural flags and cluster identifiers. Across \DirectCohortWords{} configurations of GPT-5.4 mini, GLM-5.2/5.3, Kimi K3, and Nemotron 3.5, we record \DirectRecordN{} direct IWI attempts (of which \DirectValidRecordN{} yield valid outputs) using each model's native thinking toggles, and we detail exact deployment constraints and malaria scopes in Appendix~\ref{app:protocol} and Table~\ref{tab:models}. For every IWI and malaria location, we also run paired \texttt{gpt-6-luna} web agents (hereafter \emph{Luna} agents) in the OpenCode harness \citep{opencode} under a fixed budget of three searches and two page reads: the \emph{unrestricted} arm admits live web pages, whereas the \emph{temporally restricted} arm accepts search excerpts and page passages from verified Wayback Machine snapshots captured by the end of the target year. For malaria, we supplement the archive with an outcome-blind catalog of dated reports, block MAP targets in both arms, and detail routing rules in Appendix~\ref{app:protocol}.

\paragraph{Probabilistic Distribution Forecaster and Historical Archive}
To contrast conversational LLMs with a discrete probabilistic method trained for calibrated decisions, we deploy Jev (\texttt{1.13.0}) \citep{typesafe}. For each outcome, we define ten decile bins, and within-bin means $m_k$ ($k=1,\dots,10$) strictly on the 6-fold spatial training split (\SpatialTrainN{} IWI; \MalariaJevTrainN{} malaria). Given a location--year query, Jev outputs a probability vector $\mathbf{p}_{it} \in \Delta^9$ with raw expectation $e_{it} = \sum_{k=1}^{10} p_{it,k} m_k$. On each domain's \PilotN{}-location validation subset (Appendix~\ref{app:protocol}), place-name queries outperformed raw coordinates on Brier score and RMSE in both domains (IWI Brier \JevPilotNamesBrier{} vs.\ \JevPilotCoordinatesBrier{}, $\Delta=\JevPilotBrierDifference{}$, $[\JevPilotBrierLower{}, \JevPilotBrierUpper{}]$; malaria \MalariaJevValNamesBrier{} vs.\ \MalariaJevValCoordsBrier{}), so we query Jev with place names across all full-frame historical runs. We compare Jev's raw expectations against two post-hoc adjustments, evaluating them primarily on the full spatial test folds (\TestN{} IWI; \MalariaJevOrigTestN{} malaria) and in a fixed-bin sensitivity analysis on malaria transfer splits. First, we fit single-parameter temperature scaling \citep{guo2017calibration} on the spatial calibration fold; second, we train a ridge model on each analysis's training records to map Jev's ten raw probabilities directly to scalar outcomes. To compare Jev against prior-generation web agents longitudinally in Section~\ref{sec:temporal-unified}, we also retain the LangGraph-agent-based point predictions of \citet{v1} (\HistoricalClusterN{} unique clusters).

\subsection{Earth Observation Features, Text Encoding, and Supervised Predictors}\label{sec:design-eo}

\paragraph{Earth Observation Data and Imagery Timing}
To compare these language-based systems against satellite imagery, we match each cluster to precomputed daytime Landsat and nighttime-light embeddings constructed following \citet{yeh2020} and drop rows with missing imagery. Specifically, the dataset supplies \AutoIwiMultimodalValueA{}-d daytime embeddings from a Vision Transformer (ViT-S/16) encoder (MoCo v2 self-supervised on Landsat 5/7 surface-reflectance composites) alongside \AutoIwiMultimodalValueB{}-d nighttime-light embeddings from a ResNet-18 encoder on DMSP-OLS/VIIRS composites. Because these data are built from annual composite years, we adopt an \emph{earlier-label} policy that matches each interview to the latest composite preceding the survey year. In sensitivity checks on identical matched clusters, we also compare exact \emph{survey-year} composites against earlier-label ones and enforce a \emph{3-year recency limit} on imagery lags. We retain the \AutoIwiMultimodalValueC{} IWI clusters that have valid EO features alongside complete outputs from both paired web agents and direct LLMs; on this matched cohort, we use Kimi K3 as our primary direct comparator and test GLM-5.2 and GPT-5.4 mini in sensitivity checks.

\paragraph{Text Encoding and Ridge Estimation}
To turn prose from the language models and web agents into comparable feature vectors, we chunk-embed all four observable text channels from Figure~\ref{fig:explanatory-dag} into normalized 256-d vectors: agent justifications ($\mathbf{W}_{it}^{\text{Summary}}$), retrieved evidence ($\mathbf{W}_{it}^{\text{Trace}}$, following \citealp{v1}), direct descriptions ($\mathbf{W}_{it}^{\text{Desc}}$), and exposed reasoning ($\mathbf{W}_{it}^{\text{Reason}}$). We append a binary empty-evidence indicator to the evidence channel and compute embeddings with OpenAI \citep{openai_embeddings}'s \texttt{text-embedding-3-large}, using \texttt{text-embedding-3-small} in sensitivity checks.  

Across text, imagery, and probabilistic features, we fit all supervised predictors via identical training-only ridge regression with 5-fold spatially grouped (or country-grouped) CV, within-fold standardization, and $[0,100]$ clipping (see Appendix~\ref{app:protocol} for the penalty grid and fallback rules). We benchmark these predictors against four baselines: ridge models on embedded location--year prompts, ridge models on geographic coordinates plus year, scalar ridge calibration of raw numeric model predictions, and training country--year means. To test whether imagery or retrieved web passages contribute localized signal beyond macro context $\mathbf{B}_{it}$, Section~\ref{sec:robustness} further permutes those feature blocks within matched geographic and temporal strata.

\begin{table}[tbp]
\centering\small\setlength{\tabcolsep}{4pt}
\caption{Summary of evaluation subsets, sample sizes, and models. Default text encoders follow Section~\ref{sec:design-eo}. Because test-set outcome variance and training sample sizes differ across rows, we compare $R^2$ only among estimators evaluated on the same test subset and training split.}
\label{tab:master-cohorts}
\begin{tabular}{>{\raggedright\arraybackslash}p{0.23\textwidth}>{\raggedright\arraybackslash}p{0.34\textwidth}>{\raggedright\arraybackslash}p{0.36\textwidth}}
\toprule
Evaluation Subset & Units (Train / Test) & Models \& Modalities \\
\midrule
IWI full frame & \DataN{} clusters (\CountryN{} countries, \DataYearMin{}--\DataYearMax{}) & \DirectCohortWords{} direct cohorts; paired Luna agents; prob.\ model \\
IWI random holdout & \IwiValidPairN{} valid pairs (\IwiRandomTrainN{} / \IwiRandomPairN{}, \IwiRandomRepeats{} splits) & Paired Luna agents; direct LLMs; joint text \\
IWI spatial holdout & Held-out 0.25$^\circ$ cells (\IwiTrainN{} / \IwiPairN{}; whole-cell excl.) & Paired Luna agents; direct LLMs; baselines; probes \\
IWI EO multimodal & \AutoIwiMultimodalValueC{} clusters (\AutoIwiMultimodalValueH{} / \AutoIwiMultimodalValueI{} spatial) & Landsat (\AutoIwiMultimodalValueA{}-d) + nightlights (\AutoIwiMultimodalValueB{}-d) + direct + agents \\
IWI reasoning \& coding & \IwiReasoningSampleN{} locations (\IwiReasoningFixedTrainN{} train, \IwiReasoningCalibrationSampleN{} calibration, \IwiReasoningValidationSampleN{} validation, \IwiReasoningFixedTestN{} test in the spatial split). Random splits use \IwiReasoningRandomTrainN{} train / \IwiReasoningRandomTestN{} test before availability exclusions. & Kimi K3 and GLM-5.2 with thinking off/on, final justifications in both modes and exposed traces when on. Open-weight MPNet sensitivity check. \\
IWI prob.\ spatial & Full 10-fold partition (\JevRidgeTrainN{} train / \SpatialCalibrationN{} cal / \TestN{} test) & Raw, temp.-scaled, \& 10-bin ridge prob.\ models \\
IWI historical archive & \HistoricalClusterN{} clusters (\WithinUnits{} repeated areas) & Archived direct-agent point predictions \citep{v1} \\
IWI agent temporal & \AutoIwiTemporalResultsValueB{} areas (\AutoIwiTemporalResultsValueG{} area-years; exact-cluster excl.\ test) & Paired Luna agents; country--year; macro-residual \\
IWI buffer probe & \AutoIwiMechanismsValueCN{} test / \AutoIwiMechanismsValueCD{} train (25/100-km buffers) & Paired Luna agents; Kimi K3; location prompts \\
Malaria full frame & \MalariaUnits{} units (\MalariaCountries{} countries, \MalariaYearMin{}--\MalariaYearMax{}; \MalariaSpatialTrainN{} / \MalariaSpatialTestN{} spatial; \MalariaJevOrigTestN{} full test) & Paired Luna; GPT-5.4 mini off/on; prob.\ model; EO; country--year \\
Malaria sub-samples & \MalariaComparisonSample{} multi-model (\MalariaSampleTrainN{} / \MalariaSampleTestN{}); \MalariaReasoningSample{} reasoning (\MalariaReasonTrainN{} / \MalariaReasonTestN{}) & GPT-5.4 mini, Kimi K3 off/on, GLM-5.3 on \\
Prospective OSM & \SettlementN{} settlements (\ForecastRowN{} rows/outcome: 2024--2050) & Frozen wealth and malaria distributions + historical ridge \\
\bottomrule
\end{tabular}
\end{table}

\begin{table}[tbp]
\centering\footnotesize\setlength{\tabcolsep}{3.5pt}
\caption{Illustrative examples of the study's data modalities for a spatial-holdout wealth location in Andulo, Bi\'e, Angola (2016), and a malaria test unit in Commune de Yoff, Dakar, Senegal (2021). We abridge the displayed Andulo address and round its coordinates for privacy. MAP estimates prevalence at Yoff at $\MalariaYoffTarget{}\%$.}
\label{tab:modality-examples}
\begin{tabular}{>{\raggedright\arraybackslash}p{0.21\textwidth}>{\raggedright\arraybackslash}p{0.15\textwidth}>{\raggedright\arraybackslash}p{0.58\textwidth}}
\toprule
Modality & Channel & Real Excerpt / Representation \\
\midrule
Location--year prompt & Input JSON (256-d emb.) & \texttt{\{"address\_osm": "Andulo, Bi\'e, Angola", "country": "Angola", "lat": -11.5, "lon": 16.7, "year": 2016\}} \emph{(address abridged, coordinates rounded)} \\
Earth observation (EO) & $\mathbf{M}_{it}$ (384+512-d) & For the 2016 interview, our pipeline selects 2015-labeled daytime Landsat ViT-S/16 and nightlight ResNet-18 composites; the feature cache records composite years only \citep{yeh2020}. \\
Direct LLM justification (IWI) & $\mathbf{W}_{it}^{\text{Desc}}$ (Kimi K3 on) & ``Andulo is a small municipality in Angola's central Bi\'e highlands where household livelihoods in 2016 remained largely based on smallholder agriculture\ldots\ access to reliable electricity, piped water, sanitation, and durable housing were generally limited.'' Kimi predicted \IwiAnduloDirect{} IWI points. \\
Direct LLM reasoning (IWI) & $\mathbf{W}_{it}^{\text{Reason}}$ (Kimi K3 on) & ``Andulo Angola 2016, postwar rural/municipal town, oil price crisis, infrastructure limited. IWI perhaps 35--45. Need factual no post-year evidence. 2011 census? Household electricity/water poor\ldots\ Estimate 38.'' \\
Unrestricted web agent: evidence & $\mathbf{W}_{it}^{\text{Trace}}$ (Luna live) & ``At CSI we continue to expand our commitment\ldots\ selected to provide technical advice on the Master Plans\ldots\ solving the challenges of drinking water supply and sanitation in five localities in Angola: Andulo\ldots'' \emph{(CSI page dated August 2023, opened by the live agent)} \\
Unrestricted web agent: justification & $\mathbf{W}_{it}^{\text{Summary}}$ (Luna live) & ``Angola's 2014 census reports Bi\'e had 2,814 rural localities versus 176 urban localities\ldots\ while a later engineering project identifies Andulo among localities whose drinking-water and sanitation challenges required planned solutions\ldots'' \\
Temporally restricted agent: evidence & $\mathbf{W}_{it}^{\text{Trace}}$ ($\le t$ archive) & ``UNICEF Angola Humanitarian Situation Report -- 30 June 2016 | ReliefWeb\ldots\ Published on 30 Jun 2016\ldots\ An estimated 1.42 million people are affected\ldots'' \emph{(eligible search excerpt from a June 30 report, captured July 10, after the February interview)} \\
Temporally restricted agent: justification & $\mathbf{W}_{it}^{\text{Summary}}$ ($\le t$ archive) & ``Estimate for the rural municipality of Andulo in 2016\ldots\ The retrieved source provides location and population context but no household asset, housing, electricity, water, sanitation, or poverty measures\ldots'' \emph{(the agent opened and cited Wikipedia before writing this summary)} \\
Probabilistic output (IWI) & Expected IWI & Jev predicts a raw expectation of \IwiAnduloRaw{} IWI points, which temperature scaling shifts to \IwiAnduloTemperature{}. \\
Malaria models (Yoff, 2021) & Direct / Live / Restricted & With thinking enabled, direct models predicted $\MalariaYoffGpt{}\%$ (GPT-5.4 mini), $\MalariaYoffGlm{}\%$ (GLM-5.3), and $\MalariaYoffKimi{}\%$ (Kimi K3); the live agent cited a Saraya study ($\MalariaYoffLive{}\%$), while the restricted agent retrieved a Bandafassi abstract ($\MalariaYoffFiltered{}\%$). \\
\bottomrule
\end{tabular}
\end{table}

\subsection{Automated Trace Coding and Within-Area Temporal Estimand}\label{sec:design-filtering}

Evaluating temporal provenance and local change (RQ4) requires two diagnostics beyond cross-sectional holdout error: auditing post-target leakage inside single-year model texts and measuring multi-wave change across displaced survey locations.

\paragraph{Automated Trace Coding}
First, to audit the substantive cues and temporal leakage inside model-generated texts on a shared \IwiReasoningSampleN{}-location sample spanning all four spatial partitions (Table~\ref{tab:master-cohorts}), we deploy an independent GPT-5.4 mini coder to score each text segment on a 0--1 presence scale across 12 dimensions: seven topical themes, uncertainty, source grounding, survey-label references, post-target-period mentions, and post-target-period reliance. We aggregate multi-segment documents by taking each dimension's maximum segment score; the coder receives only the text and target year---remaining blind to model identity and true IWI---and yields \AutoIwiCodingResultsValueA{}/\AutoIwiCodingResultsValueB{} validly parsed documents (see Appendix~\ref{app:protocol} for prompt validation and chunking rules).

\paragraph{Within-Area Temporal Estimand}
Whereas trace coding audits temporal provenance inside individual predictions, evaluating local change over time requires aggregating across survey waves; because DHS draws fresh displaced clusters each wave \citep{burgert2013}, we measure temporal tracking within 0.1$^\circ$ grid cells $u$ across survey years $t \in \mathcal{T}_u$ ($\ge 3$ clusters per cell-year, $|\mathcal{T}_u| \ge 2$; alternative grids in appendices). Let $\bar{y}_{ut}$ and $\overline{\widehat{y}}_{ut}$ denote unweighted cell-year means, and let $\bar{y}_u = |\mathcal{T}_u|^{-1}\sum_{t\in\mathcal{T}_u}\bar{y}_{ut}$ and $\overline{\widehat{y}}_u = |\mathcal{T}_u|^{-1}\sum_{t\in\mathcal{T}_u}\overline{\widehat{y}}_{ut}$ denote unweighted cell means across years. We define demeaned within-area $R^2$ as
\begin{equation}\label{eq:within-r2}
R^2_{\mathrm{within}} = 1 - \frac{\sum_{u}\sum_{t\in\mathcal{T}_u}\left[(\bar{y}_{ut}-\bar{y}_u)-(\overline{\widehat{y}}_{ut}-\overline{\widehat{y}}_u)\right]^2}{\sum_{u}\sum_{t\in\mathcal{T}_u}(\bar{y}_{ut}-\bar{y}_u)^2}.
\end{equation}
Alongside $R^2_{\mathrm{within}}$, we report adjacent-year change skill---$1 - \sum(\Delta y - \Delta\widehat{y})^2 / \sum(\Delta y)^2$, measuring squared-error gain over predicting zero change---changes between rural-matched reciprocal nearest neighbors (mutual closest clusters from consecutive survey waves sharing urban/rural status within 2, 5, and 10\,km), and \emph{macro-residual} $R^2_{\mathrm{within}}$, computed after subtracting training country--year means.

\section{Living Conditions (IWI): Main Predictive Results, Temporal Filtering, and Reasoning}\label{sec:iwi}

\subsection{Random vs.\ Spatial-Cell Prediction and Temporal Filtering}\label{sec:iwi-levels}

\begin{figure}[tbp]
\centering
\includegraphics[width=.92\linewidth]{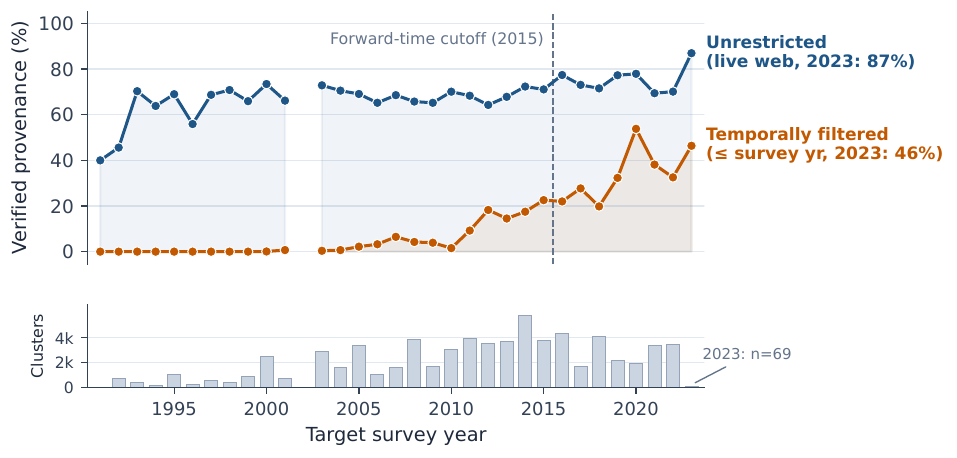}
\caption{Share of attempted IWI agent runs with verified quoted-source provenance by survey year (top) and annual DHS cluster counts (bottom). The dashed rule shows the 2015 forward-time cutoff; right-edge labels show 2023 rates (\IwiLiveEndProvenancePct{}\% unrestricted, \IwiFilteredEndProvenancePct{}\% restricted).}
\Description{Two-panel time-series chart across 1991--2023 showing verified quoted-source provenance (top: \IwiLiveProvenanceMinPct{}--\IwiLiveProvenanceMaxPct{}\% unrestricted vs.\ near zero pre-2005 rising to \IwiFilteredEndProvenancePct{}\% in 2023 when temporally restricted) and annual DHS cluster counts (bottom).}
\label{fig:iwi-evidence}
\end{figure}

\paragraph{Temporal Archive Restriction and Retrieval Provenance}
Across the \DataN{}-cluster frame, \IwiUnrestrictedValidN{} unrestricted and \IwiGatedValidN{} temporally restricted agent runs pass validity checks (\IwiValidPairN{} valid pairs). When we restrict web agents to archive evidence captured by the end of the target year, restricted agents open a page in only \IwiGatedPageN{} runs (down from \IwiUnrestrictedPageN{}), and verified quoted-source provenance drops from \IwiUnrestrictedProvenanceN{} to \IwiGatedProvenanceN{}. Because Internet Archive coverage rises steeply in recent decades (Figure~\ref{fig:iwi-evidence}), our temporally restricted estimates jointly reflect the year-end cutoff and the archive's sparse early coverage.

\paragraph{Observation-Level Random Holdouts}
Despite those retrieval losses under Wayback restriction, supervised text models improve on raw web-agent estimates across \IwiRandomRepeats{} refitted 80/20 splits (Table~\ref{tab:iwi-random}, left). Specifically, the unrestricted combined-text ridge model cuts RMSE from \AutoIwiRandomResultsValueH{} (for raw unrestricted guesses) to \AutoIwiRandomResultsValueAJ{} ($R^2=\AutoIwiRandomResultsValueAF{}$). Its Wayback-restricted counterpart performs nearly as well, attaining RMSE \AutoIwiRandomResultsValueAQ{} ($R^2=\AutoIwiRandomResultsValueAM{}$) and trailing the unrestricted model by a paired $\Delta\text{RMSE}$ of only $\AutoIwiRandomResultsValueAT{}$ (95\% split range $[\AutoIwiRandomResultsValueAU{}, \AutoIwiRandomResultsValueAV{}]$). Crucially, a baseline trained solely on embedded location--year prompts already achieves $R^2=\AutoIwiRandomResultsValueAW{}$ (RMSE \AutoIwiRandomResultsValueAX{}), so unrestricted agent text changes RMSE by only $\AutoIwiRandomResultsValueAY{}$ ($[\AutoIwiRandomResultsValueAZ{}, \AutoIwiRandomResultsValueBA{}]$). Across direct LLMs without web search, supervised models trained on Kimi K3, GLM-5.2, or GPT-5.4 mini descriptions match these agent-text models ($R^2 \approx \IwiRandomDirectMinR{}$--$\IwiRandomDirectMaxR{}$; Appendix~\ref{app:iwi}, Table~\ref{tab:iwi-random-direct}). Combining both text sources improves fit further: a joint ridge model pairing Kimi K3 (thinking-on) descriptions with unrestricted agent text outperforms every single-source text predictor, reaching random $R^2=\AutoIwiRandomResultsValueBB{}$ (RMSE \AutoIwiRandomResultsValueBC{}). These updated pipelines reproduce the observation-level hierarchy of \citet{v1} despite newer generators, \AutoIwiRandomResultsValueDD{}-d embeddings, and CV-selected penalties (Appendix~\ref{app:iwi}, Table~\ref{tab:iwi-prior-comparison}).

\begin{figure}[tbp]
\centering
\includegraphics[width=.96\linewidth]{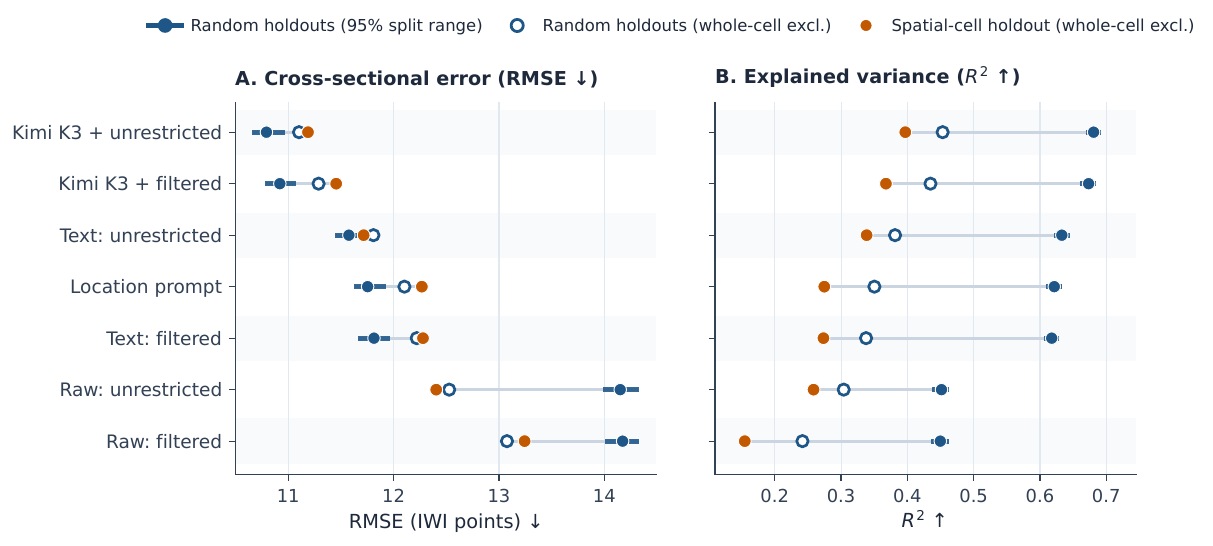}
\caption{IWI accuracy on random test splits (open/closed circles indicating full vs. development-set filtered sets) and the fixed spatial test. Random estimates include 95\% split ranges. The two restricted designs select different test locations.}
\Description{Dots show RMSE and R-squared across the three test designs. The exposure-restricted random tests have narrower outcome dispersion than the ordinary random tests. Open circles and fixed spatial-test dots summarize different locations.}
\label{fig:iwi-random-spatial}
\end{figure}

Across the random splits, \AutoIwiRandomResultsValueBJ{}\% of test clusters share a 0.25$^\circ$ cell with training observations. When we score the random-split combined-text models only on test observations passing whole-cell exclusion, the unrestricted model drops in $R^2$ from \AutoIwiRandomResultsValueAF{} to \AutoIwiRandomResultsValueBM{} (RMSE \AutoIwiRandomResultsValueBO{} IWI points) and the restricted model drops from \AutoIwiRandomResultsValueAM{} to \AutoIwiRandomResultsValueBN{} (RMSE \AutoIwiRandomResultsValueBP{}). These exposure-restricted random tests average \IwiRestrictedRandomMeanN{} locations---sharing only \IwiRestrictedRandomOverlapN{} locations on average with the fixed \IwiPairN{}-location spatial test---so the three designs differ simultaneously in training size, proximity to training sites, and test-outcome dispersion (Figure~\ref{fig:iwi-random-spatial}).

\begin{table}[tbp]
\centering\small\setlength{\tabcolsep}{4pt}
\caption{Co-primary IWI accuracy across \AutoIwiRandomResultsValueAE{} random 80/20 splits (\IwiRandomTrainN{} / \IwiRandomPairN{}) and the spatial-cell holdout (\AutoIwiResultsValueAS{} / \AutoIwiResultsValueAR{}). Spatial $\Delta$RMSE reports restricted minus unrestricted with 95\% cell-bootstrap CIs.}
\label{tab:iwi-random}
\label{tab:iwi-main}
\begin{tabular}{lrrrrrrrrrr}
\toprule
 & \multicolumn{4}{c}{Random Holdouts (\AutoIwiRandomResultsValueAE{} splits)} & \multicolumn{6}{c}{Spatial-Cell Holdout ($n=\AutoIwiResultsValueAR{}$)} \\
\cmidrule(lr){2-5}\cmidrule(lr){6-11}
Estimator & \multicolumn{2}{c}{Unrestricted} & \multicolumn{2}{c}{Restricted} & \multicolumn{2}{c}{Unrestricted} & \multicolumn{2}{c}{Restricted} & \multicolumn{2}{c}{Restricted $-$ Unrestr.} \\
 & $R^2$ & RMSE & $R^2$ & RMSE & $R^2$ & RMSE & $R^2$ & RMSE & $\Delta$RMSE & 95\% CI \\
\midrule
Raw point prediction & $\AutoIwiRandomResultsValueG{}$ & \AutoIwiRandomResultsValueH{} & $\AutoIwiRandomResultsValueI{}$ & \AutoIwiRandomResultsValueJ{} & $\AutoIwiResultsValueB{}$ & \AutoIwiResultsValueC{} & $\AutoIwiResultsValueD{}$ & \AutoIwiResultsValueE{} & $\AutoIwiResultsValueF{}$ & $[\AutoIwiResultsValueG{}, \AutoIwiResultsValueH{}]$ \\
Scalar ridge & $\AutoIwiRandomResultsValueK{}$ & \AutoIwiRandomResultsValueL{} & $\AutoIwiRandomResultsValueM{}$ & \AutoIwiRandomResultsValueN{} & $\AutoIwiResultsValueI{}$ & \AutoIwiResultsValueJ{} & $\AutoIwiResultsValueK{}$ & \AutoIwiResultsValueL{} & $\AutoIwiResultsValueM{}$ & $[\AutoIwiResultsValueN{}, \AutoIwiResultsValueO{}]$ \\
Justification ridge & $\AutoIwiRandomResultsValueO{}$ & \AutoIwiRandomResultsValueP{} & $\AutoIwiRandomResultsValueQ{}$ & \AutoIwiRandomResultsValueR{} & $\AutoIwiResultsValueP{}$ & \AutoIwiResultsValueQ{} & $\AutoIwiResultsValueR{}$ & \AutoIwiResultsValueS{} & $\AutoIwiResultsValueT{}$ & $[\AutoIwiResultsValueU{}, \AutoIwiResultsValueV{}]$ \\
Evidence ridge & $\AutoIwiRandomResultsValueS{}$ & \AutoIwiRandomResultsValueT{} & $\AutoIwiRandomResultsValueU{}$ & \AutoIwiRandomResultsValueV{} & $\AutoIwiResultsValueW{}$ & \AutoIwiResultsValueX{} & $\AutoIwiResultsValueY{}$ & \AutoIwiResultsValueZ{} & $\AutoIwiResultsValueAA{}$ & $[\AutoIwiResultsValueAB{}, \AutoIwiResultsValueAC{}]$ \\
Combined text ridge & $\AutoIwiRandomResultsValueW{}$ & \AutoIwiRandomResultsValueX{} & $\AutoIwiRandomResultsValueY{}$ & \AutoIwiRandomResultsValueZ{} & $\AutoIwiResultsValueAD{}$ & \AutoIwiResultsValueAE{} & $\AutoIwiResultsValueAF{}$ & \AutoIwiResultsValueAG{} & $\AutoIwiResultsValueAH{}$ & $[\AutoIwiResultsValueAI{}, \AutoIwiResultsValueAJ{}]$ \\
Kimi K3 + agent text & $\AutoIwiRandomResultsValueAA{}$ & \AutoIwiRandomResultsValueAB{} & $\AutoIwiRandomResultsValueAC{}$ & \AutoIwiRandomResultsValueAD{} & $\AutoIwiResultsValueAK{}$ & \AutoIwiResultsValueAL{} & $\AutoIwiResultsValueAM{}$ & \AutoIwiResultsValueAN{} & $\AutoIwiResultsValueAO{}$ & $[\AutoIwiResultsValueAP{}, \AutoIwiResultsValueAQ{}]$ \\
\bottomrule
\end{tabular}
\end{table}

\paragraph{Spatial-Cell Holdout and Restriction Contrasts}
On the fixed spatial test (Table~\ref{tab:iwi-main}), unrestricted raw web agents still outperform temporally restricted agents (RMSE \IwiRawUnrestricted{} vs.\ \IwiRawGated{}). Scalar ridge calibration worsens raw predictions in both arms by pulling them upward toward the higher training mean (Appendix~\ref{app:iwi}, Table~\ref{tab:iwi-composition}). By contrast, supervised combined-text ridge models cut spatial error substantially relative to raw web agents under both unrestricted search ($\Delta\text{RMSE}=\AutoIwiResultsValueBF{}$, $R^2=\AutoIwiResultsValueBE{}$) and restricted search ($\Delta\text{RMSE}=\AutoIwiResultsValueBR{}$, $R^2=\AutoIwiResultsValueBQ{}$), and the joint Kimi K3 + unrestricted-text model reaches an RMSE of \AutoIwiResultsValueBW{} ($R^2=\AutoIwiResultsValueBV{}$). Under a stricter sensitivity bootstrap that resamples whole countries rather than spatial cells, however, neither combined-text ridge model beats raw web agents by a statistically significant margin (95\% CIs for $\Delta\text{RMSE}$: $[\AutoIwiResultsValueCJ{}, \AutoIwiResultsValueCK{}]$ unrestricted and $[\AutoIwiResultsValueCL{}, \AutoIwiResultsValueCM{}]$ restricted).

Comparing these supervised models against non-retrieval baselines likewise narrows their apparent gains. Among the baselines, the ridge model on the embedded address, country, coordinates, and year performs best (RMSE \AutoIwiResultsValueCE{}), ahead of country--year means (\AutoIwiResultsValueCB{}), coordinate-plus-year ridge (\AutoIwiResultsValueCC{}), and refitted probabilistic ridge (\AutoIwiResultsValueCD{}). Relative to that prompt baseline, the unrestricted combined-text ridge model lowers spatial RMSE by \AutoIwiResultsValueCF{} points ($\Delta\text{RMSE}=-\AutoIwiResultsValueCF{}$, $[\AutoIwiResultsValueCH{}, \AutoIwiResultsValueCI{}]$)---an edge that holds even under whole-country resampling. By contrast, the restricted combined-text model scores \IwiCombinedGated{} against \AutoIwiResultsValueCE{} for the prompt alone after whole-cell exclusion (paired difference $\IwiFilteredMinusPromptDifference{}$, 95\% interval $[\IwiFilteredMinusPromptLow{},\IwiFilteredMinusPromptHigh{}]$), reversing a narrow lead on the unexcluded \IwiOriginalPairN{}-pair spatial test (\AutoIwiRobustnessValueAB{} vs.\ \AutoIwiRobustnessValueD{}; Appendix Table~\ref{tab:iwi-cohorts}).

\subsection{Multimodal Earth Observation and Text Complementarity}\label{sec:iwi-eo}

\begin{figure}[tbp]
\centering
\includegraphics[width=\linewidth]{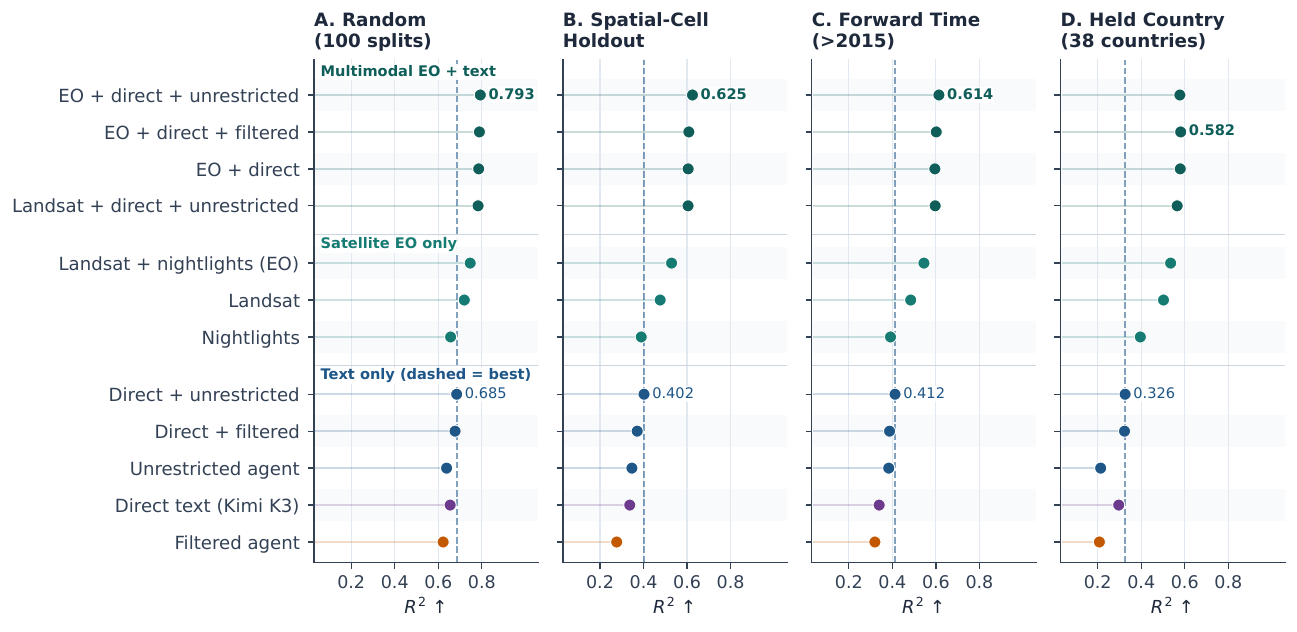}
\caption{Matched multimodal EO and text IWI $R^2$ across random, spatial-cell, forward-time, and five-fold held-country transfer (Appendix~\ref{app:eo}, Table~\ref{tab:iwi-eo-transfer}), ordered by spatial skill.}
\Description{Four-panel dot plot of IWI R-squared for twelve multimodal and text estimators across random, spatial, forward-time, and held-out-country splits. EO-plus-text models achieve the highest displayed R-squared in each design (\EoRandomCombinedR{} random, \EoSpatialCombinedR{} spatial, \AutoIwiMultimodalAppendixValueAO{} forward time, \OocIwiBestR{} across held-out countries).}
\label{fig:iwi-multimodal}
\end{figure}

To test whether satellite imagery supplies local signal that language models and web agents miss, we next evaluate the matched EO cohort (\AutoIwiMultimodalValueC{} clusters; Table~\ref{tab:iwi-multimodal}, Figure~\ref{fig:iwi-multimodal}). On this cohort, a multimodal model combining Landsat, nightlights, direct Kimi K3 descriptions, and unrestricted agent text outperforms every single modality ($R^2=\AutoIwiMultimodalValueAZ{}$ random, \AutoIwiMultimodalValueBB{} spatial; RMSE \AutoIwiMultimodalValueBA{} / \AutoIwiMultimodalValueBC{}).

\begin{table}[tbp]
\centering\small
\caption{Multimodal EO and text IWI accuracy on the matched \AutoIwiMultimodalValueC{}-cluster cohort.
}
\label{tab:iwi-multimodal}
\begin{tabular}{lrrrr}
\toprule
 & \multicolumn{2}{c}{Random} & \multicolumn{2}{c}{Spatial Holdout} \\
\cmidrule(lr){2-3}\cmidrule(lr){4-5}
Estimator & $R^2$ & RMSE & $R^2$ & RMSE \\
\midrule
Landsat & \AutoIwiMultimodalValueL{} & \AutoIwiMultimodalValueM{} & \AutoIwiMultimodalValueN{} & \AutoIwiMultimodalValueO{} \\
Nightlights & \AutoIwiMultimodalValueP{} & \AutoIwiMultimodalValueQ{} & \AutoIwiMultimodalValueR{} & \AutoIwiMultimodalValueS{} \\
Landsat + nightlights (EO) & \AutoIwiMultimodalValueT{} & \AutoIwiMultimodalValueU{} & \AutoIwiMultimodalValueV{} & \AutoIwiMultimodalValueW{} \\
Direct text (Kimi K3) & \AutoIwiMultimodalValueX{} & \AutoIwiMultimodalValueY{} & \AutoIwiMultimodalValueZ{} & \AutoIwiMultimodalValueAA{} \\
Unrestricted agent & \AutoIwiMultimodalValueAB{} & \AutoIwiMultimodalValueAC{} & \AutoIwiMultimodalValueAD{} & \AutoIwiMultimodalValueAE{} \\
Restricted agent & \AutoIwiMultimodalValueAF{} & \AutoIwiMultimodalValueAG{} & \AutoIwiMultimodalValueAH{} & \AutoIwiMultimodalValueAI{} \\
Direct + unrestricted & \AutoIwiMultimodalValueAJ{} & \AutoIwiMultimodalValueAK{} & \AutoIwiMultimodalValueAL{} & \AutoIwiMultimodalValueAM{} \\
Direct + restricted & \AutoIwiMultimodalValueAN{} & \AutoIwiMultimodalValueAO{} & \AutoIwiMultimodalValueAP{} & \AutoIwiMultimodalValueAQ{} \\
Landsat + direct + unrestricted & \AutoIwiMultimodalValueAR{} & \AutoIwiMultimodalValueAS{} & \AutoIwiMultimodalValueAT{} & \AutoIwiMultimodalValueAU{} \\
EO + direct & \AutoIwiMultimodalValueAV{} & \AutoIwiMultimodalValueAW{} & \AutoIwiMultimodalValueAX{} & \AutoIwiMultimodalValueAY{} \\
EO + direct + unrestricted & \AutoIwiMultimodalValueAZ{} & \AutoIwiMultimodalValueBA{} & \AutoIwiMultimodalValueBB{} & \AutoIwiMultimodalValueBC{} \\
EO + direct + restricted & \AutoIwiMultimodalValueBD{} & \AutoIwiMultimodalValueBE{} & \AutoIwiMultimodalValueBF{} & \AutoIwiMultimodalValueBG{} \\
\bottomrule
\end{tabular}
\end{table}

Adding Landsat and nightlights to direct-plus-unrestricted text lifts random $R^2$ by $\Delta R^2=\AutoIwiMultimodalValueBI{}$ ($[\AutoIwiMultimodalValueBK{}, \AutoIwiMultimodalValueBL{}]$) and spatial $R^2$ by $\Delta R^2=\AutoIwiMultimodalValueBM{}$ ($[\AutoIwiMultimodalValueBO{}, \AutoIwiMultimodalValueBP{}]$). Conversely, web-agent text adds only small, fragile gains atop EO and direct descriptions: restricted agent text lifts random $R^2$ by $\AutoIwiMultimodalValueBY{}$ and spatial $R^2$ by $\AutoIwiMultimodalValueCC{}$, while unrestricted agent text lifts them by $\AutoIwiMultimodalValueBQ{}$ and $\AutoIwiMultimodalValueBU{}$. Once we control for explicit geographic and year covariates, even those unrestricted gains shrink to $\AutoIwiMultimodalValueCG{}$ and $\EoConditionalAgentR{}$ (spatial 95\% interval $[\EoConditionalAgentLower{},\EoConditionalAgentUpper{}]$, Appendix~\ref{app:eo}, Table~\ref{tab:iwi-eo-geography}). Across all \OocIwiCountries{} held-out countries, EO + direct scores $R^2=\OocIwiEoDirectR{}$, compared with \OocIwiEoDirectLiveR{} after adding unrestricted agent text and \OocIwiEoDirectFilteredR{} after adding restricted text (Appendix~\ref{app:eo}, Table~\ref{tab:iwi-eo-transfer}). Paired 95\% intervals from resampling countries include zero for both changes.

Satellite imagery keeps this edge over text even when we change how we match composite dates or swap the direct language model. When we substitute exact survey-year composites for earlier-labeled imagery, full-model $R^2$ changes by $\AutoIwiMultimodalValueCV{}$ on random splits, $\AutoIwiMultimodalValueCW{}$ on the spatial split, and $\AutoIwiMultimodalValueCX{}$ on the forward-time split, with spatial and forward-time CIs spanning zero. In the original \EoTimingCountryWords{}-country fold, the same substitution shifts full-model $R^2$ by only $\AutoIwiMultimodalValueCY{}$ (Appendix~\ref{app:eo}, Table~\ref{tab:iwi-eo-timing-contrasts}). Estimator rankings also hold when we restrict imagery to the 3-year recency limit or replace Kimi K3 with GLM-5.2 or GPT-5.4 mini (Appendix~\ref{app:eo}). Beyond these internal checks, our daytime Landsat-plus-text model reproduces the random-split benchmark of \citet{v1} ($R^2=\AutoIwiMultimodalValueCR{}$ vs.\ \AutoIwiMultimodalValueCT{}).

\subsection{Exposed Reasoning and Automated Trace Coding}\label{sec:iwi-reasoning}

We next ask whether test-time reasoning improves direct LLMs' numeric accuracy and which geographic cues or post-target-period references appear in their exposed traces. When we turn on test-time thinking across the shared \IwiReasoningSampleN{}-location reasoning cohort, the two direct LLMs move in opposite directions (Appendix~\ref{app:iwi}, Table~\ref{tab:iwi-reasoning-models}). Kimi K3 lowers its raw RMSE modestly from \AutoReasoningResultsValueH{} to \AutoReasoningResultsValueI{} ($\Delta=\AutoReasoningResultsValueJ{}$, 95\% CI $[\AutoReasoningResultsValueK{}, \AutoReasoningResultsValueL{}]$), whereas GLM-5.2 raises its raw RMSE from \AutoReasoningResultsValueN{} to \AutoReasoningResultsValueO{} ($\Delta=+\AutoReasoningResultsValueP{}$, 95\% CI $[\AutoReasoningResultsValueQ{}, \AutoReasoningResultsValueR{}]$). Supervised justification models perform virtually identically with thinking off or on, though concatenating exposed reasoning traces with justifications modestly lifts spatial $R^2$ (e.g., Kimi K3 from \AutoReasoningResultsValueAE{} to \AutoReasoningResultsValueAM{}).

\paragraph{Automated Trace Coding and Pretraining Leakage in Thinking Traces}
To examine what cues appear inside those thinking traces on the same \IwiReasoningSampleN{} locations, our automated GPT-5.4 mini coder (Section~\ref{sec:design-filtering}) scored \AutoIwiCodingResultsValueA{} of \AutoIwiCodingResultsValueB{} nonempty documents from direct models and web agents on a continuous 0--1 rubric (Table~\ref{tab:iwi-coding}). Even without web search, direct LLMs invoke DHS survey concepts far more often in exposed reasoning than in final justifications (GLM-5.2: \AutoIwiCodingResultsValueAQ{} vs.\ \AutoIwiCodingResultsValueAL{}; Kimi K3: \AutoIwiCodingResultsValueBF{} vs.\ \AutoIwiCodingResultsValueBA{}), and the coder scores their reasoning traces at \AutoIwiCodingResultsValueAO{} (GLM-5.2) and \AutoIwiCodingResultsValueBD{} (Kimi K3) for mentioning later information.

To verify those graded LLM-coder scores deterministically on direct models, we apply rule-based pattern matching---rather than an LLM judge---across all \IwiPooledReasN{} paired reasoning--justification IWI runs (\IwiReasoningSampleN{} each from GLM-5.2 and Kimi K3), flagging any text that names a calendar year, survey wave, or publication dated strictly after the target year. Under this scan, GLM-5.2 and Kimi K3 cite post-target dates, survey waves, or publications---such as \citet{smits2015} for pre-2015 targets---in \IwiPooledReasPostN{} reasoning traces (\IwiPooledReasPostPct{}\% overall: \IwiGlmReasPostPct{}\% for GLM-5.2 and \IwiKimiReasPostPct{}\% for Kimi K3), compared with only \IwiPooledJustPostN{} paired final justifications (\IwiPooledJustPostPct{}\%). On the Asosa validation location, GLM-5.2 reasons as follows:
\begin{quote}\small
\textbf{GLM-5.2 exposed reasoning} (Asosa, Benishangul-Gumuz, Ethiopia; \textbf{target year 2000}, no web search): \emph{``Let's consider typical IWI scores for rural Ethiopia in 2000. Smits (2015) on IWI shows Ethiopia has very low scores, often around 20--30. I will predict a value around 22.''}
\end{quote}
In its final answer for Asosa in 2000, GLM-5.2 omits the 2015 citation; likewise, at U\'ige, Angola (a year-2010 training location), Kimi K3 cites the 2011 Angola DHS in its reasoning trace but omits that survey from its final justification. Analysts inspecting only final answers would miss both references, though we cannot determine from text alone how either reference affected the model's numeric estimate.

By contrast, across the paired web-agent arms on those same \IwiReasoningSampleN{} locations (Table~\ref{tab:iwi-coding}, top four rows), Wayback filtering sharply curbs explicit retrieved anachronisms: coder mean scores drop from \AutoIwiCodingResultsValueU{} (unrestricted) to \AutoIwiCodingResultsValueK{} (restricted) for mentioning later information in retrieved evidence and from \AutoIwiCodingResultsValueZ{} to \AutoIwiCodingResultsValueP{} in justifications, with parallel drops for relying on later information (\AutoIwiCodingResultsValueV{} to \AutoIwiCodingResultsValueL{} in evidence; \AutoIwiCodingResultsValueAA{} to \AutoIwiCodingResultsValueQ{} in justifications). Temporal restriction thus suppresses external web leakage even as internal pretraining leakage persists inside direct reasoning traces.

\begin{table}[tbp]
\centering\small\setlength{\tabcolsep}{4.5pt}
\caption{Automated trace-coding means across \AutoIwiCodingResultsValueA{} coded IWI documents (0--1 presence scale, taking each document's maximum score across segments; Section~\ref{sec:design-filtering}).}
\label{tab:iwi-coding}
\begin{tabular}{lrrrr}
\toprule
Text Channel & Coded / Eligible & Later Mention & Later Reliance & Survey Label \\
\midrule
Agent restricted evidence & \AutoIwiCodingResultsValueI{}/\AutoIwiCodingResultsValueJ{} & \AutoIwiCodingResultsValueK{} & \AutoIwiCodingResultsValueL{} & \AutoIwiCodingResultsValueM{} \\
Agent restricted justification & \AutoIwiCodingResultsValueN{}/\AutoIwiCodingResultsValueO{} & \AutoIwiCodingResultsValueP{} & \AutoIwiCodingResultsValueQ{} & \AutoIwiCodingResultsValueR{} \\
Agent unrestricted evidence & \AutoIwiCodingResultsValueS{}/\AutoIwiCodingResultsValueT{} & \AutoIwiCodingResultsValueU{} & \AutoIwiCodingResultsValueV{} & \AutoIwiCodingResultsValueW{} \\
Agent unrestricted justification & \AutoIwiCodingResultsValueX{}/\AutoIwiCodingResultsValueY{} & \AutoIwiCodingResultsValueZ{} & \AutoIwiCodingResultsValueAA{} & \AutoIwiCodingResultsValueAB{} \\
GLM-5.2 off justification & \AutoIwiCodingResultsValueAC{}/\AutoIwiCodingResultsValueAD{} & \AutoIwiCodingResultsValueAE{} & \AutoIwiCodingResultsValueAF{} & \AutoIwiCodingResultsValueAG{} \\
GLM-5.2 on justification & \AutoIwiCodingResultsValueAH{}/\AutoIwiCodingResultsValueAI{} & \AutoIwiCodingResultsValueAJ{} & \AutoIwiCodingResultsValueAK{} & \AutoIwiCodingResultsValueAL{} \\
GLM-5.2 on reasoning & \AutoIwiCodingResultsValueAM{}/\AutoIwiCodingResultsValueAN{} & \AutoIwiCodingResultsValueAO{} & \AutoIwiCodingResultsValueAP{} & \AutoIwiCodingResultsValueAQ{} \\
Kimi K3 off justification & \AutoIwiCodingResultsValueAR{}/\AutoIwiCodingResultsValueAS{} & \AutoIwiCodingResultsValueAT{} & \AutoIwiCodingResultsValueAU{} & \AutoIwiCodingResultsValueAV{} \\
Kimi K3 on justification & \AutoIwiCodingResultsValueAW{}/\AutoIwiCodingResultsValueAX{} & \AutoIwiCodingResultsValueAY{} & \AutoIwiCodingResultsValueAZ{} & \AutoIwiCodingResultsValueBA{} \\
Kimi K3 on reasoning & \AutoIwiCodingResultsValueBB{}/\AutoIwiCodingResultsValueBC{} & \AutoIwiCodingResultsValueBD{} & \AutoIwiCodingResultsValueBE{} & \AutoIwiCodingResultsValueBF{} \\
\bottomrule
\end{tabular}
\end{table}

\section{Cross-Domain Generalization: Malaria Prevalence}\label{sec:malaria}

We repeat the core experiments across all \MalariaUnits{} Malaria Atlas Project (MAP) Release 202608 prevalence units (\MalariaCountries{} countries, \MalariaYearMin{}--\MalariaYearMax{}) to test whether our living-conditions conclusions carry over to population health (RQ2).

\subsection{Within-Frame Analysis and Temporal Restriction}\label{sec:malaria-main}

On the primary matched GPT cohort, the training country--year baseline achieves the lowest country-balanced MAE in both random and spatial tests (\MalariaMainARandomMae{} and \MalariaMainASpatialMae{} percentage points (pp), ahead of the standalone geography baseline at \MalariaMainBRandomMae{} and \MalariaMainBSpatialMae{} pp; Table~\ref{tab:malaria-main}).

Among AI systems, supervised text and EO models outperform raw web agents and raw probabilistic expectations on CB-MAE while still trailing that national baseline. On the spatial holdout, the 10-bin probabilistic ridge model cuts CB-MAE to \MalariaJevConsRidgeCbMae{} using only ten probabilities (improving over raw probabilistic expectations). Supervised language models perform better still: the unrestricted combined-text ridge model lowers CB-MAE from the raw unrestricted agent's \MalariaMainESpatialMae{} to \MalariaMainGSpatialMae{}, and a multimodal model adding EO features lowers it further to \MalariaMainISpatialMae{} (and when we weight all test units equally via pooled $R^2$ rather than CB-MAE, EO plus unrestricted text edges ahead of country--year means on random splits at \MalariaMainIRandomR{} vs.\ \MalariaMainARandomR{}). On its own, however, EO adds inconclusive signal beyond geography: relative to the standalone geography baseline in Table~\ref{tab:malaria-main}, EO features shift spatial CB-MAE by $\MalariaContrastBMean{}$ (95\% CI $[\MalariaContrastBLow{}, \MalariaContrastBHigh{}]$). Across imagery-timing and encoder checks, multimodal malaria models shift by at most \MalariaTimingMaxMultimodalMae{} pp in absolute CB-MAE when we substitute exact survey-year composites for earlier-label imagery (Appendix~\ref{app:malaria}, Table~\ref{tab:malaria-timing}), and supervised models built on small text embeddings preserve the within-frame ranking.

When we restrict malaria web agents to eligible Web archive evidence through the end of the target year, verified page support drops from \MalariaUPagePercent{}\% to \MalariaGPagePercent{}\% and supervised combined-text models incur higher CB-MAE across both random and spatial splits (Appendix~\ref{app:malaria}, Table~\ref{tab:malaria-coverage}). By contrast, raw restricted and unrestricted agents differ by only $\Delta\text{CB-MAE}=\MalariaContrastAMean{}$ on the spatial test, with a 95\% CI spanning zero ($[\MalariaContrastALow{}, \MalariaContrastAHigh{}]$).

Moving from web retrieval to direct LLMs without search, we find a distinct pattern for test-time reasoning. When we enable test-time thinking, GPT-5.4 mini substantially lowers its raw spatial error ($\Delta\text{CB-MAE}=\MalariaContrastCMean{}$, $[\MalariaContrastCLow{}, \MalariaContrastCHigh{}]$), while its supervised justification model scores similarly under both settings (CB-MAE \MalariaMainMSpatialMae{} off vs.\ \MalariaMainNSpatialMae{} on).

\begin{table}[tbp]
\centering\small\setlength{\tabcolsep}{4.5pt}
\caption{Malaria reference-surface agreement (matched GPT scope, default EO and large embeddings; spatial probabilistic rows on \MalariaJevConsTestN{} units). CB-MAE is country-balanced MAE in percentage points (lower is better). Random averages \MalariaRandomRepeats{} splits (\MalariaRandomTrainN{} / \MalariaRandomTestN{}); spatial uses \MalariaSpatialTrainN{} / \MalariaSpatialTestN{}.}
\label{tab:malaria-main}
\begin{tabular}{lrrrr}
\toprule
 & \multicolumn{2}{c}{Random Holdouts} & \multicolumn{2}{c}{Spatial Holdout} \\
\cmidrule(lr){2-3}\cmidrule(lr){4-5}
Estimator & CB-MAE & $R^2$ & CB-MAE & $R^2$ \\
\midrule
Country--year baseline & \MalariaMainARandomMae{} & $\MalariaMainARandomR{}$ & \MalariaMainASpatialMae{} & $\MalariaMainASpatialR{}$ \\
Geography & \MalariaMainBRandomMae{} & $\MalariaMainBRandomR{}$ & \MalariaMainBSpatialMae{} & $\MalariaMainBSpatialR{}$ \\
EO (Landsat + nightlights) & \MalariaMainCRandomMae{} & $\MalariaMainCRandomR{}$ & \MalariaMainCSpatialMae{} & $\MalariaMainCSpatialR{}$ \\
EO + geography & \MalariaMainDRandomMae{} & $\MalariaMainDRandomR{}$ & \MalariaMainDSpatialMae{} & $\MalariaMainDSpatialR{}$ \\
\addlinespace
Unrestricted agent, raw & \MalariaMainERandomMae{} & $\MalariaMainERandomR{}$ & \MalariaMainESpatialMae{} & $\MalariaMainESpatialR{}$ \\
Restricted agent, raw & \MalariaMainFRandomMae{} & $\MalariaMainFRandomR{}$ & \MalariaMainFSpatialMae{} & $\MalariaMainFSpatialR{}$ \\
Unrestricted agent, combined text & \MalariaMainGRandomMae{} & $\MalariaMainGRandomR{}$ & \MalariaMainGSpatialMae{} & $\MalariaMainGSpatialR{}$ \\
Restricted agent, combined text & \MalariaMainHRandomMae{} & $\MalariaMainHRandomR{}$ & \MalariaMainHSpatialMae{} & $\MalariaMainHSpatialR{}$ \\
EO + unrestricted text & \MalariaMainIRandomMae{} & $\MalariaMainIRandomR{}$ & \MalariaMainISpatialMae{} & $\MalariaMainISpatialR{}$ \\
EO + restricted text & \MalariaMainJRandomMae{} & $\MalariaMainJRandomR{}$ & \MalariaMainJSpatialMae{} & $\MalariaMainJSpatialR{}$ \\
\addlinespace
GPT-5.4 mini off, raw & \MalariaMainKRandomMae{} & $\MalariaMainKRandomR{}$ & \MalariaMainKSpatialMae{} & $\MalariaMainKSpatialR{}$ \\
GPT-5.4 mini on, raw & \MalariaMainLRandomMae{} & $\MalariaMainLRandomR{}$ & \MalariaMainLSpatialMae{} & $\MalariaMainLSpatialR{}$ \\
GPT-5.4 mini off, justification & \MalariaMainMRandomMae{} & $\MalariaMainMRandomR{}$ & \MalariaMainMSpatialMae{} & $\MalariaMainMSpatialR{}$ \\
GPT-5.4 mini on, justification & \MalariaMainNRandomMae{} & $\MalariaMainNRandomR{}$ & \MalariaMainNSpatialMae{} & $\MalariaMainNSpatialR{}$ \\
\addlinespace
Prob.\ model, raw & --- & --- & \MalariaJevConsRawCbMae{} & $\MalariaJevConsRawR{}$ \\
Prob.\ model, 10-bin ridge & --- & --- & \MalariaJevConsRidgeCbMae{} & $\MalariaJevConsRidgeR{}$ \\
\bottomrule
\end{tabular}
\end{table}

\subsection{Chronological and Cross-Country Transfer Reversals}\label{sec:malaria-transfer}

\begin{figure}[tbp]
\centering
\includegraphics[width=\linewidth]{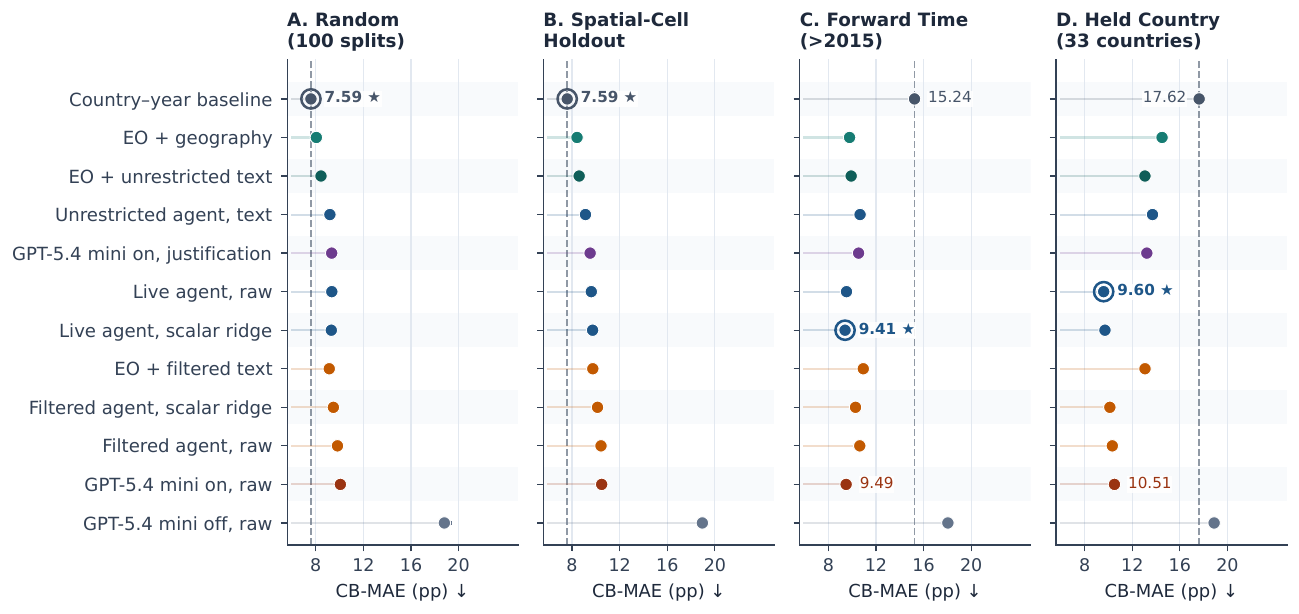}
\caption{Country-balanced malaria MAE in percentage points for selected estimators on the primary earlier-label cohort. Stars mark the lowest observed error among all eligible large-encoder results in each design. Random-split intervals show the central 95\% of split scores.}
\Description{Stars identify the estimator with the lowest observed country-balanced error in each test. Country--year means lead on the random and spatial tests. The calibrated live web agent leads forward in time at \MalariaTransferKForwardMae{} pp and the raw live agent leads across held countries at \OocMalariaLiveRawMae{} pp. Raw GPT with thinking scores \MalariaTransferCForwardMae{} and \OocMalariaGptRawMae{} pp, respectively.}
\label{fig:malaria-transfer}
\end{figure}

Unlike within-frame holdouts, forward-time and held-country transfer tests reverse the malaria ranking between national baselines and AI predictors. In the forward-time test, the country--year baseline extrapolates each country's pre-2016 linear trend (or uses that country's mean when only one training year is available); in held-out countries, it falls back to the global training mean, raising its country-balanced MAE to \MalariaTransferAForwardMae{} pp forward in time and \OocMalariaBaselineMae{} pp across all \OocMalariaCountries{} held-out countries (Table~\ref{tab:malaria-transfer}; Figure~\ref{fig:malaria-transfer}).

As those national baselines degrade on the shared transfer test locations, live web agents overtake them: the scalar-calibrated live web agent achieves the lowest observed error in forward time, while the uncalibrated live agent achieves the lowest error across held-out countries (\OocMalariaLiveRawMae{} pp vs.\ \OocMalariaLiveCalibratedMae{} pp after calibration; calibrated minus raw, \OocMalariaCalMinusRawDiff{} pp, 95\% paired interval $[\OocMalariaCalMinusRawLow{},\OocMalariaCalMinusRawHigh{}]$). When we rank all primary large-encoder estimators by country-balanced MAE, raw GPT-5.4 mini with thinking places \#\MalariaRawGptForwardRank{} in forward time (\MalariaTransferCForwardMae{} pp) and \#\OocMalariaGptRank{} across held countries (\OocMalariaGptRawMae{} pp), beating its own fitted justification model in both regimes (\MalariaTransferFForwardMae{} and \OocMalariaGptTextLargeMae{} pp). Relative to raw GPT-5.4 mini, the scalar-calibrated live agent changes CB-MAE by $\MalariaLiveMinusGptForwardDiff{}$ pp forward in time (95\% paired interval $[\MalariaLiveMinusGptForwardLow{},\MalariaLiveMinusGptForwardHigh{}]$) and $\OocMalariaLiveMinusGptDiff{}$ pp across held countries ($[\OocMalariaLiveMinusGptLow{},\OocMalariaLiveMinusGptHigh{}]$), where we resample countries and then spatial cells with both prediction sets held fixed.

\begin{table}[htbp]
\centering\small\setlength{\tabcolsep}{4pt}
\caption{Malaria transfer on identical training and test IDs (CB-MAE in percentage points). We fit forward-time models on \MalariaForwardTrainN{} training units and score \MalariaForwardTestN{} test units across \MalariaForwardCountries{} countries. The five country folds use \OocMalariaTrainMin{}--\OocMalariaTrainMax{} training units per fold and cover \OocMalariaTestN{} distinct test units in \OocMalariaCountries{} countries. Jev rows hold the original spatial training bins fixed (Appendix~\ref{app:malaria}).}\label{tab:malaria-transfer}
\begin{tabular}{llrrrr}
\toprule
Estimator & Encoder & \multicolumn{2}{c}{Forward time} & \multicolumn{2}{c}{Held countries} \\
 & & CB-MAE & $R^2$ & CB-MAE & $R^2$ \\
\midrule
Country--year & -- & \MalariaTransferAForwardMae{} & $\MalariaTransferAForwardR{}$ & \OocMalariaBaselineMae{} & $\OocMalariaBaselineR{}$ \\
EO + geography & -- & \MalariaTransferBForwardMae{} & $\MalariaTransferBForwardR{}$ & \OocMalariaEoGeographyMae{} & $\OocMalariaEoGeographyR{}$ \\
GPT-5.4 mini on, raw & -- & \MalariaTransferCForwardMae{} & $\MalariaTransferCForwardR{}$ & \OocMalariaGptRawMae{} & $\OocMalariaGptRawR{}$ \\
Live agent, raw & -- & \MalariaTransferJForwardMae{} & $\MalariaTransferJForwardR{}$ & \OocMalariaLiveRawMae{} & $\OocMalariaLiveRawR{}$ \\
Live agent, scalar ridge & -- & \MalariaTransferKForwardMae{} & $\MalariaTransferKForwardR{}$ & \OocMalariaLiveCalibratedMae{} & $\OocMalariaLiveCalibratedR{}$ \\
Filtered agent, raw & -- & \MalariaTransferLForwardMae{} & $\MalariaTransferLForwardR{}$ & \OocMalariaFilteredRawMae{} & $\OocMalariaFilteredRawR{}$ \\
Filtered agent, scalar ridge & -- & \MalariaTransferMForwardMae{} & $\MalariaTransferMForwardR{}$ & \OocMalariaFilteredCalibratedMae{} & $\OocMalariaFilteredCalibratedR{}$ \\
\addlinespace
EO + live text & Large & \MalariaTransferDForwardMae{} & $\MalariaTransferDForwardR{}$ & \OocMalariaEoLiveLargeMae{} & $\OocMalariaEoLiveLargeR{}$ \\
EO + filtered text & Large & \MalariaTransferEForwardMae{} & $\MalariaTransferEForwardR{}$ & \OocMalariaEoFilteredLargeMae{} & $\OocMalariaEoFilteredLargeR{}$ \\
GPT-5.4 mini on, justification & Large & \MalariaTransferFForwardMae{} & $\MalariaTransferFForwardR{}$ & \OocMalariaGptTextLargeMae{} & $\OocMalariaGptTextLargeR{}$ \\
\addlinespace
EO + live text & Small & \MalariaTransferGForwardMae{} & $\MalariaTransferGForwardR{}$ & \OocMalariaEoLiveSmallMae{} & $\OocMalariaEoLiveSmallR{}$ \\
EO + filtered text & Small & \MalariaTransferHForwardMae{} & $\MalariaTransferHForwardR{}$ & \OocMalariaEoFilteredSmallMae{} & $\OocMalariaEoFilteredSmallR{}$ \\
GPT-5.4 mini on, justification & Small & \MalariaTransferIForwardMae{} & $\MalariaTransferIForwardR{}$ & \OocMalariaGptTextSmallMae{} & $\OocMalariaGptTextSmallR{}$ \\
\midrule\multicolumn{6}{l}{\emph{Fixed-bin sensitivity on the same locations}} \\
Jev, raw (fixed bins) & -- & \MalariaMatchedJevForwardRawMae{} & $\MalariaMatchedJevForwardRawR{}$ & \OocMalariaJevRawMae{} & $\OocMalariaJevRawR{}$ \\
Jev, ten-bin ridge (fixed bins) & -- & \MalariaMatchedJevForwardRidgeMae{} & $\MalariaMatchedJevForwardRidgeR{}$ & \OocMalariaJevRidgeMae{} & $\OocMalariaJevRidgeR{}$ \\
\bottomrule
\end{tabular}
\end{table}

\paragraph{Encoder Size and Errors in Held Countries}
Among supervised predictors, replacing the large text encoder with the small encoder raises held-country CB-MAE from \OocMalariaEoLiveLargeMae{} to \OocMalariaEoLiveSmallMae{} pp for EO plus live text and from \OocMalariaGptTextLargeMae{} to \OocMalariaGptTextSmallMae{} pp for GPT justifications. Mean inner-CV RMSE across folds also rises (\OocMalariaEoLiveLargeCv{} to \OocMalariaEoLiveSmallCv{} and \OocMalariaGptTextLargeCv{} to \OocMalariaGptTextSmallCv{}).

When we decompose errors by country, Senegal---where MAP estimates mean prevalence at \MalariaSenegalTarget{}\% across \MalariaSenegalTestN{} test locations---accounts for \OocMalariaSenegalEoLiveShare{}\% of the held-country CB-MAE increase for EO plus live text and \OocMalariaSenegalGptTextShare{}\% for GPT justifications. Under the small encoder, supervised predictors raise their Senegal MAE by \MalariaSenegalEoLiveMaeIncrease{} pp for EO plus live text (\MalariaSenegalEoLiveLargeMae{} to \MalariaSenegalEoLiveSmallMae{}) and by \MalariaSenegalGptTextMaeIncrease{} pp for GPT justifications (\MalariaSenegalGptTextLargeMae{} to \MalariaSenegalGptTextSmallMae{}), whereas zero-shot GPT-5.4 mini predicts \MalariaSenegalRawGptMean{}\% on average (MAE \MalariaSenegalRawGptMae{} pp). Neighboring training countries span both high and low modeled prevalence---from Guinea (\MalariaTrainGuineaTarget{}\%) down to Mauritania (\MalariaTrainMauritaniaTarget{}\%) and The Gambia (\MalariaTrainGambiaTarget{}\%), with Mali also held out---showing that Senegal's held-country error spike does not stem from lacking bordering West African training countries with similarly low malaria transmission, although our design cannot isolate which linguistic or ecological cues drive that error.

\subsection{Model Families and Exposed Reasoning Leakage}\label{sec:malaria-reasoning}

Beyond the full-frame GPT-5.4 mini cohort, we compare direct model families on the matched \MalariaComparisonSample{}-unit multi-model sample and isolate exposed thinking traces on its nested \MalariaReasoningSample{}-unit reasoning subsample (Appendix~\ref{app:malaria}, Tables~\ref{tab:malaria-models}--\ref{tab:malaria-reasoning}; on the \MalariaReasonTestN{}-location spatial test of that reasoning subsample, the geography baseline slightly edges out country--year means at \MalariaReasonSpatialGeographyMae{} vs.\ \MalariaReasonSpatialCountryYearMae{} pp). Across model families on the \MalariaComparisonSample{}-unit sample, GLM-5.3 achieves the lowest raw spatial CB-MAE (\MalariaModelsCRaw{}), whereas supervised justification models compress cross-family gaps (\MalariaModelsBLarge{}--\MalariaModelsALarge{} with large embeddings).

Mirroring our living-conditions trace audit in Section~\ref{sec:iwi-reasoning}, direct reasoning models on malaria frequently surface post-target-period survey knowledge in their deliberation traces while omitting it from their final prose. When we deterministically audit all \MalPooledReasN{} valid malaria reasoning runs pooled across GLM-5.3 and Kimi K3 on the \MalariaReasoningSample{}-unit subsample, we find explicit later dates or citations in \MalPooledReasPostPct{}\% of malaria reasoning traces (\MalGlmReasPostPct{}\% for GLM-5.3 and \MalKimiReasPostPct{}\% for Kimi K3), compared with only \MalPooledJustPostPct{}\% of paired final justifications. For instance, on a 2006 Mali spatial-holdout prompt (Samantara, Koulikoro), Kimi K3 writes:
\begin{itemize}
\item[] \emph{``Need avoid subsequent\ldots\ I recall DHS malaria: 2015 36\%, 2021 18.4''} 
\end{itemize}
inside its exposed reasoning trace yet omits both post-2006 surveys from its final justification; similarly, on a 2008 Nigeria spatial-test prompt (Kaninkon, Kaduna), GLM-5.3 recalls 2010--2021 MIS/DHS surveys and 2010/2015 MAP estimates in reasoning while omitting all post-2008 references from its final justification.

\section{Mechanistic Probes and Representation Alignment}\label{sec:robustness}

Having compared cross-domain accuracy across wealth and malaria, we next probe what drives text and imagery gains and whether the two modalities share a latent geometry. Full mathematical formulations, sub-panel protocols, and sensitivity tables appear in Appendices~\ref{app:multimodal-mechanisms} and~\ref{app:malaria}.

\subsection{Mechanistic Probes: Calibration, Spatial Separation, Permutations, and Redactions}\label{sec:iwi-mechanisms}

To separate local evidence recovery from calibration, spatial proximity, and lexical cues (RQ3), we run calibration, geographic-buffer, cross-country, and text-redaction controls on our primary IWI benchmark alongside matched-stratum modality permutations across both IWI and malaria.

First, calibration, prompt-substitution, and scalar-ensemble controls clarify what supervised text embeddings add on IWI---and where fusion gains saturate (Appendix~\ref{app:mech}, Table~\ref{tab:mechanism-controls}). On random splits, monotone isotonic-regression calibration lifts the raw unrestricted agent's $R^2$ only from \AutoIwiMechanismsValueBQ{} to \AutoIwiMechanismsValueBR{}, whereas the combined-text ridge model boosts $R^2$ to \AutoIwiMechanismsValueBS{}. Replacing direct-model prose with plain location--year prompts alongside agent text already reaches $R^2=\AutoIwiMechanismsValueBT{}$ on random and \AutoIwiMechanismsValueBV{} on spatial splits, nearly matching the joint Kimi + agent text model (\AutoIwiMechanismsValueBU{} / \AutoIwiMechanismsValueBW{}). Similarly, at the prediction level, combining separate direct and agent ridge scores with a simple convex scalar average already achieves $R^2=\AutoIwiMechanismsValueBX{}$ on random splits and \AutoIwiMechanismsValueBY{} on spatial holdouts, so fusing their underlying text embeddings adds only $\Delta R^2=\AutoIwiMechanismsValueBZ{}$ on spatial holdouts (95\% CI $[\AutoIwiMechanismsValueCB{}, \AutoIwiMechanismsValueCC{}]$).

\begin{figure}[tbp]
\centering
\includegraphics[width=.92\linewidth]{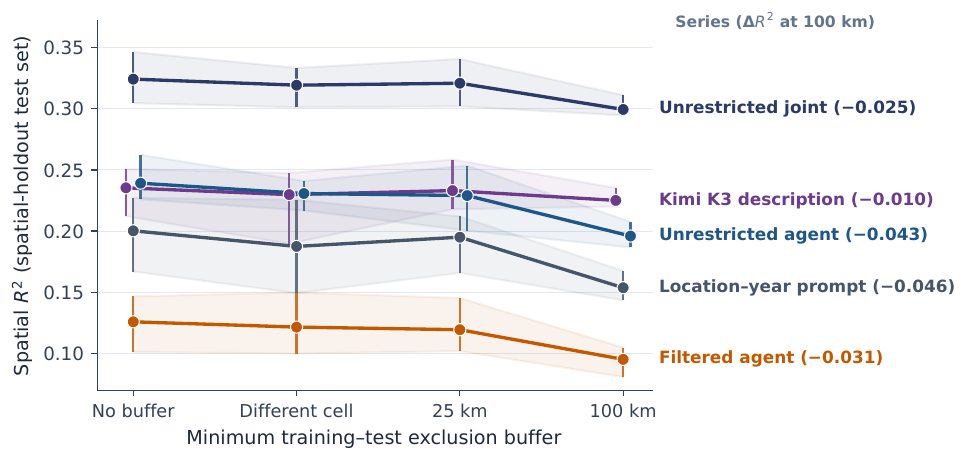}
\caption{Effect of minimum training-to-test geographic buffers at fixed test locations ($n=\AutoIwiMechanismsValueCN{}$) and matched training quotas (\AutoIwiMechanismsValueCD{} rows; means and ranges across ten resamples, endpoint net $\Delta R^2$ at 100\,km).}
\Description{Five text predictors have lower R-squared at the 100-km endpoint than at zero distance. Several curves rise at intermediate buffer distances.}
\label{fig:mechanism-distance}
\end{figure}

Second, we widen the geographic buffer around \AutoIwiMechanismsValueCN{} fixed spatial test sites while holding country--year--rural training quotas at \AutoIwiMechanismsValueCD{} rows. By 100\,km, the unrestricted text model drops in $R^2$ from \AutoIwiMechanismsValueCE{} to \AutoIwiMechanismsValueCF{} and the joint text model drops from \AutoIwiMechanismsValueCH{} to \AutoIwiMechanismsValueCI{}, though several predictors tick upward across intermediate buffers (Figure~\ref{fig:mechanism-distance}). In leave-one-country-out tests across \AutoIwiMechanismsValueCJ{} countries, the fitted unrestricted agent-text model scores \AutoIwiMechanismsValueCL{} on pooled $R^2$---below the raw agent's \AutoIwiMechanismsValueCM{}---while joint direct-plus-agent models reach \AutoIwiMechanismsAppendixValueW{} with unrestricted text and \AutoIwiMechanismsAppendixValueAM{} with restricted text (Appendix Table~\ref{tab:mechanism-country}).

Third, matched-stratum modality permutations show that predictors rely far more heavily on localized satellite imagery than on retrieved web passages across both outcomes. On IWI, when we shuffle paired Landsat and nightlight features across \AutoIwiMultimodalAppendixValueNH{} eligible spatial test locations matched on country, survey, year, rural status, and imagery year, the refitted multimodal model loses \EoShuffleLossR{} in spatial $R^2$ (Appendix Table~\ref{tab:iwi-eo-shuffle}). Conversely, in a separate IWI test across \AutoIwiMechanismsAppendixValueAU{} locations, permuting retrieved evidence over \AutoIwiMechanismsValueCO{} matched shuffles while holding agent justifications fixed shifts the unrestricted combined-text model's $R^2$ by only $\AutoIwiMechanismsValueCP{}$ under frozen weights and $\AutoIwiMechanismsValueCQ{}$ after refitting (Appendix Table~\ref{tab:mechanism-shuffle}). Malaria follows the same pattern when we permute modalities within country and five-year strata (Appendix~\ref{app:malaria}, Table~\ref{tab:malaria-mechanisms}): permuting satellite imagery raises full-scope malaria CB-MAE by $\MalariaShuffleAGptLarge{}$ to $\MalariaShuffleGGptLarge{}$ pp across primary comparisons, whereas permuting retrieved web evidence shifts CB-MAE by only $\MalariaShuffleHGptLarge{}$ to $\MalariaShuffleFGptLarge{}$ pp (rising by just $\MalariaShuffleDGptLarge{}$ pp on the restricted spatial holdout).

Fourth, when we mask the agent's numeric answer on IWI, combined-text predictors retain nearly identical spatial accuracy (Appendix Table~\ref{tab:iwi-sensitivity}). When we redact broader geographic identifiers in direct-model prose, however, supervised predictors lose more signal, dropping from $R^2=\AutoIwiMechanismsAppendixValueER{}$ to $\AutoIwiMechanismsAppendixValueFA{}$ when trained and tested on the same LLM's redacted prose while still reaching $\AutoIwiMechanismsAppendixValueFB{}$ when transferred to another LLM's redacted prose (Appendix Tables~\ref{tab:mechanism-transfer}--\ref{tab:mechanism-full-transfer}).

\subsection{Cross-Modal and Cross-Model Representation Alignment}\label{sec:robustness-align}

We next test whether satellite imagery and language-model text converge toward a shared latent geometry \citep{huh2024,balestriero2026jepa}. 

Across both IWI (the \AutoIwiMultimodalValueC{} locations with complete text inputs and both earlier-label composites, using the prepared eligibility flag to exclude missing imagery stored as zero-filled vectors) and the matched malaria cohorts (Appendix~\ref{app:align}, Tables~\ref{tab:align-v2-eo}--\ref{tab:align-v2-text}), we standardize embedding columns using training-fold means and standard deviations and compare raw and residualized embeddings on held-out records whose stratum contains at least two observations. To compute the residualized embeddings, we fit linear nuisance models on the training fold---using country indicators, survey year, quadratic coordinates, rural status, and text length---and subtract their predictions from the held-out matrices $(\mathbf{X},\mathbf{Y})$.

On these representations, we evaluate four complementary alignment metrics, whose complete mathematical formulations appear in Appendix~\ref{app:align} (Equations~\eqref{eq:align-nuisance}--\eqref{eq:align-cca}). Orthogonal Procrustes retrieval (R@1) fits a semi-orthogonal linear map on training pairs via thin singular value decomposition (SVD) and measures bidirectional top-1 cross-modal matching on held-out units \citep{balestriero2026jepa}. Mutual $k$-nearest neighbors (m$k$-NN, $k=10$) quantifies the average overlap between each unit's top cosine neighborhood in the two embedding spaces \citep{huh2024,balestriero2026jepa}. Unbiased linear centered kernel alignment (uCKA) compares all pairwise similarities across the two embedding spaces by applying the unbiased Hilbert--Schmidt Independence Criterion to centered Gram matrices with zeroed diagonals \citep{song2012hsic,kornblith2019}. Regularized canonical correlation analysis ($\mathrm{CCA}_{\mathrm{med}}$) fits the top $r=32$ canonical variates on training pairs ($\lambda=0.1$) and computes median paired cosine similarity on the test set \citep{hotelling1936cca,v1}. We compare each reported statistic with 99 permutations that assign distinct partners within country, five-year period, rural status, and Landsat year for EO--text pairs, or within country for text--text pairs. For neighborhood and kernel metrics, we exclude strata with only one record in the final metric pool before computing both observed and permuted values (Appendix~\ref{app:align}).

On the IWI spatial test, residualized satellite embeddings align only modestly above permutation baselines with Kimi K3 descriptions and live-agent justifications, reaching \AlignIwiKimiAdjUcka{} and \AlignIwiUnrAdjUcka{} on uCKA (matched null means \AlignIwiKimiAdjUckaNull{} and \AlignIwiUnrAdjUckaNull{}), \AlignIwiKimiAdjMknn{} on Kimi neighbor overlap (null \AlignIwiKimiAdjMknnNull{}), and \AlignIwiKimiAdjCca{} and \AlignIwiUnrAdjCca{} on median CCA cosine (nulls \AlignIwiKimiAdjCcaNull{} and \AlignIwiUnrAdjCcaNull{}). Whereas \citet{v1} reported an unadjusted random-split median CCA cosine near \PriorMedianCcaCosine{}, unresidualized embeddings on our held-out spatial cells already align more weakly (\AutoAlignPrimaryAARawValueJ{} for Kimi K3; \AutoAlignPrimaryABRawValueJ{} for live-agent justifications) under spatial blocking and updated imagery and text encoders. Even on held-out cells, however, unadjusted imagery and LLM prose can align simply because both encode shared macro-geography---country, coordinates, rural status, and survey year---rather than local physical conditions; once we residualize both representations on measured covariates, both channels drop by roughly half in median CCA cosine. Plain location--year prompts exceed LLM prose on all four adjusted metrics in the IWI spatial test. Extending this cross-modal comparison to malaria confirms the same weak adjusted EO--text alignment across domains: plain location--year prompts likewise exceed LLM prose on all four adjusted metrics in the large-encoder malaria spatial test, though on the forward-time malaria test GPT justifications edge out the location prompt on median CCA cosine (\AlignMalGptForwardAdjCca{} vs.\ \AlignMalLocForwardAdjCca{}; Appendix Table~\ref{tab:align-v2-eo}).

Turning from cross-modal (EO--text) to cross-model (text--text) geometry on the shared IWI reasoning cohort ($n=\AlignTxtN{}$), when we prompt Kimi K3 and GLM-5.2 with identical locations, the two models align closely in their final justifications (\AlignTxtJustAdjProcRone{} R@1 vs.\ \AlignTxtJustAdjProcRoneNull{} null; \AlignTxtJustAdjUcka{} uCKA; \AlignTxtJustAdjCca{} CCA), whereas their exposed reasoning traces reach lower retrieval accuracy (\AlignTxtReasAdjProcRone{} R@1; \AlignTxtReasAdjUcka{} uCKA). Both models maintain that strong justification alignment even when we re-embed their outputs with open-weight 768-d MPNet sentence-transformer embeddings \citep{allmpnetv2}. Furthermore, when we substitute standard biased linear CKA (which raises finite-sample null baselines), we recover the same alignment ordering across channels, encoders, and identifier-masking views (Appendix Tables~\ref{tab:mechanism-cka} and~\ref{tab:mechanism-masks}).

\begin{figure}[tbp]
\centering
\includegraphics[width=\linewidth]{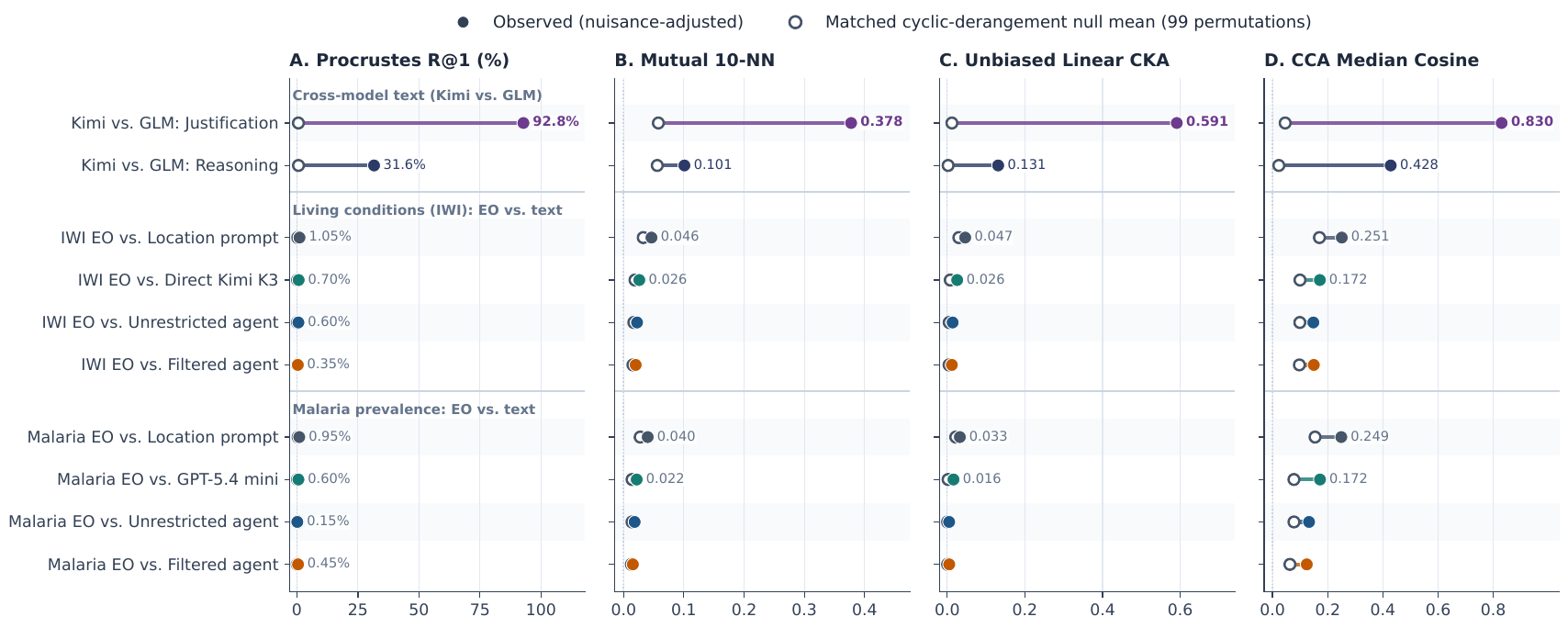}
\caption{Adjusted alignment (filled circles) and matched permutation means (open circles). Top-1 retrieval is the percentage of correct pairs. See Tables~\ref{tab:align-v2-eo}--\ref{tab:align-v2-text} for the metric-specific sample sizes.}
\Description{Four dot plots compare adjusted retrieval, neighbor overlap, unbiased kernel alignment, and median canonical cosine. Kimi and GLM match final justifications at \AlignTxtJustAdjProcRone{} against a \AlignTxtJustAdjProcRoneNull{} null. Spatial satellite--text retrieval ranges from \AlignMalUnrAdjProcRone{} for live-agent malaria justifications to \AlignIwiLocAdjProcRone{} for the IWI location prompt.}
\label{fig:alignment-v2}
\end{figure}

\section{Within-Area Temporal Tracking, Probabilistic Calibration, and Prospective Benchmarking}\label{sec:temporal}

Even when predictors rank places accurately in cross-section, they may fail to track local change over time (RQ4). On repeated-area panels, we test whether agents, temporally restricted agents, and the generalist probabilistic forecaster Jev track local wealth and malaria; we then use the Jev findings to construct settlement forecasts for both outcomes.

\subsection{Within-Area Temporal Tracking and Macro-Trend Confounding}\label{sec:temporal-unified}

We begin our retrospective evaluation by testing whether two generations of web agents---archived direct agents and our paired unrestricted versus Wayback-restricted agents---and the probabilistic forecaster Jev track within-area change over time.

\paragraph{Historical Direct-Agent Archive}
We first test the archived direct-agent predictions of \citet{v1}, whose \HistoricalClusterN{}-cluster panel spans \WithinUnits{} repeated 0.1$^\circ$ areas and \HistoricalAreaYearN{} area-years. Before we subtract any national trend, the raw predictions score $R^2_{\mathrm{within}}=\WithinR{}$ (95\% CI $[\num[round-mode=places,round-precision=3,round-direction=down]{\HistoricalWithinLower}, \num[round-mode=places,round-precision=3]{\HistoricalWithinUpper}]$; $\num[round-mode=places,round-precision=3]{\HistoricalRepeatMeanR}$ when we average duplicate cluster records instead of keeping the first). Across adjacent survey years, these archived direct-agent predictions drop to a change skill of $\num[round-mode=places,round-precision=3,round-direction=down]{\HistoricalChangeSkill}$ (sign agreement \num[round-mode=places,round-precision=3,round-direction=down]{\HistoricalChangeSign}), and across 0.05$^\circ$--0.25$^\circ$ grids they attain $R^2_{\mathrm{within}}$ values of only $\num[round-mode=places,round-precision=3,round-direction=down]{\HistoricalFineR}$ to $\num[round-mode=places,round-precision=3]{\HistoricalCoarseR}$ (Appendix~\ref{app:forecasts}, Figure~\ref{fig:historical-within}).

\paragraph{Paired Web Agents: Temporally Restricted vs. Unrestricted}
Moving to our paired \texttt{gpt-6-luna} IWI web agents, we next test whether restricting web search to archives available by the end of the target year improves within-area tracking. To preserve repeated-area coverage for longitudinal estimation, we evaluate these paired \texttt{gpt-6-luna} web agents under exact-cluster exclusion---dropping only the exact survey clusters used during development while keeping other uninspected clusters in the same 0.25$^\circ$ cells (\AutoIwiTemporalResultsValueB{} areas, \AutoIwiTemporalResultsValueG{} area-years; Table~\ref{tab:iwi-temporal}, Panel A)---because whole-cell exclusion leaves too few multi-wave areas. On this panel, restricted raw predictions lift $R^2_{\mathrm{within}}$ by $\Delta R^2_{\mathrm{within}}=\AutoIwiTemporalResultsValueC{}$ ($[\AutoIwiTemporalResultsValueE{}, \AutoIwiTemporalResultsValueF{}]$; RMSE \AutoIwiTemporalResultsValueH{} to \AutoIwiTemporalResultsValueI{}), and their supervised combined-text model slightly edges out unrestricted combined text (\AutoIwiTemporalResultsValueAH{} vs.\ \AutoIwiTemporalResultsValueAD{}).

\begin{figure}[tbp]
\centering
\includegraphics[width=.98\linewidth]{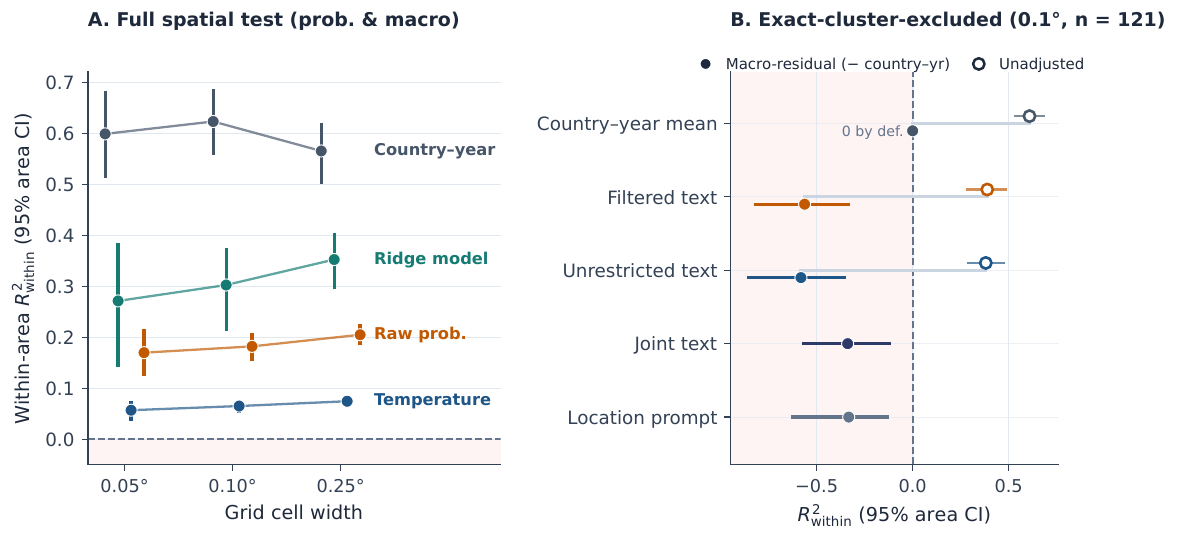}
\caption{Macro-trend confounding in IWI temporal tracking. \textbf{A:} $R^2_{\mathrm{within}}$ across grid widths on the full spatial test for probabilistic variants vs.\ country--year means. \textbf{B:} Paired web agents ($0.1^\circ$, $n=\AutoIwiMechanismsValueDH{}$ repeated areas under exact-cluster exclusion) before (open) and after (solid) subtracting country--year means (95\% area-bootstrap CIs). Panel C of Table~\ref{tab:jev-temporal} gives the malaria probabilistic results.}
\Description{Panel A compares country--year means and probabilistic IWI estimates at several grid widths. Panel B shows negative residual within-area R-squared for all displayed IWI text predictors after subtracting country--year means.}
\label{fig:jev-temporal}
\end{figure}

Rising archive coverage over time, however, confounds that longitudinal improvement: across area-years in the IWI panel, restricted agents retrieve a page far more often in recent eras---averaging \IwiPanelEarlyPagePct{}\% in 1991--2005, \IwiPanelMiddlePagePct{}\% in 2006--2012, and \IwiPanelLatePagePct{}\% in 2013--2023---so within-area page availability tracks target year closely under restricted search ($r=\IwiPanelFilteredYearCorr{}$) but not live search ($r=\IwiPanelLiveYearCorr{}$). Restricted-text predictions correlate with page availability both after we center within areas ($r=\IwiPanelFilteredPredictionCorr{}$) and when we difference consecutive waves ($r=\IwiPanelFilteredChangeCorr{}$). After we center within areas, raw agent predictions also correlate more closely with training country--year means under restricted search ($r=\IwiPanelFilteredRawCountryYearCorr{}$) than under live search ($r=\IwiPanelLiveRawCountryYearCorr{}$); restricted agents may rely more heavily on pretrained estimates when archive queries return no page, though we cannot verify that mechanism from these correlations alone. Even so, the country--year baseline ($R^2_{\mathrm{within}}=\AutoIwiTemporalResultsValueAL{}$) outperforms both unrestricted (\AutoIwiTemporalResultsValueAD{}) and restricted (\AutoIwiTemporalResultsValueAH{}) combined-text models. Once we subtract country--year means, every text predictor scores negatively on residual within-area $R^2$---falling to $\AutoIwiMechanismsValueDF{}$ for unrestricted combined text, $\AutoIwiMechanismsValueDG{}$ for restricted combined text, $\AutoIwiMechanismsAppendixValueJV{}$ for the location prompt, and $\AutoIwiMechanismsAppendixValueJY{}$ for joint direct and unrestricted agent text (Figure~\ref{fig:jev-temporal}B)---meaning each predictor's local deviations raise squared error above the national benchmark.

\begin{table}[tbp]
\centering\footnotesize\setlength{\tabcolsep}{3.5pt}
\caption{Within-area $R^2_{\mathrm{within}}$ (0.1$^\circ$ aggregation; Section~\ref{sec:design-filtering}) for paired IWI \texttt{gpt-6-luna} agents (Panel A, exact-cluster-excluded test), IWI probabilistic models (Panel B, full spatial test), and malaria probabilistic models (Panel C, full spatial test). ``Skill'' reports adjacent-year change skill relative to zero change.}
\label{tab:jev-temporal}
\label{tab:iwi-temporal}
\begin{tabular}{llrrl}
\toprule
Cohort / Holdout & Estimator & Areas & $R^2_{\mathrm{within}}$ & 95\% CI / Notes \\
\midrule
\multicolumn{5}{l}{\textbf{Panel A: IWI Paired Luna Agents (Exact-Cluster-Excluded Test Panel)}} \\
Exact-cluster excl. & Unrestricted raw & \AutoIwiTemporalResultsValueU{} & $\AutoIwiTemporalResultsValueV{}$ & $[\AutoIwiTemporalResultsValueW{}, \AutoIwiTemporalResultsValueX{}]$ \\
Exact-cluster excl. & Restricted raw & \AutoIwiTemporalResultsValueY{} & $\AutoIwiTemporalResultsValueZ{}$ & $[\AutoIwiTemporalResultsValueAA{}, \AutoIwiTemporalResultsValueAB{}]$ \\
Exact-cluster excl. & Unrestricted combined & \AutoIwiTemporalResultsValueAC{} & $\AutoIwiTemporalResultsValueAD{}$ & $[\AutoIwiTemporalResultsValueAE{}, \AutoIwiTemporalResultsValueAF{}]$ \\
Exact-cluster excl. & Restricted combined & \AutoIwiTemporalResultsValueAG{} & $\AutoIwiTemporalResultsValueAH{}$ & $[\AutoIwiTemporalResultsValueAI{}, \AutoIwiTemporalResultsValueAJ{}]$ \\
Exact-cluster excl. & Country--year mean & \AutoIwiTemporalResultsValueAK{} & $\AutoIwiTemporalResultsValueAL{}$ & $[\AutoIwiTemporalResultsValueAM{}, \AutoIwiTemporalResultsValueAN{}]$ \\
\addlinespace
\multicolumn{5}{l}{\textbf{Panel B: IWI Full Spatial Test Partition (Probabilistic \& Macro Baselines)}} \\
Full test & Raw probabilistic & \AutoJevTemporalTableValueB{} & $\AutoJevTemporalTableValueC{}$ & $[\AutoJevTemporalTableValueD{}, \AutoJevTemporalTableValueE{}]$; skill $\AutoJevTemporalTableValueF{}$ \\
Full test & Temperature-scaled & \AutoJevTemporalTableValueG{} & $\AutoJevTemporalTableValueH{}$ & $[\AutoJevTemporalTableValueI{}, \AutoJevTemporalTableValueJ{}]$; skill $\AutoJevTemporalTableValueK{}$ \\
Full test & 10-bin ridge model & \AutoJevTemporalTableValueL{} & $\AutoJevTemporalTableValueM{}$ & $[\AutoJevTemporalTableValueN{}, \AutoJevTemporalTableValueO{}]$; skill $\AutoJevTemporalTableValueP{}$ \\
Full test & Country--year mean & \AutoJevTemporalTableValueQ{} & $\AutoJevTemporalTableValueR{}$ & $[\AutoJevTemporalTableValueS{}, \AutoJevTemporalTableValueT{}]$; skill $\AutoJevTemporalTableValueU{}$ \\
\addlinespace
\multicolumn{5}{l}{\textbf{Panel C: Malaria Full Spatial Test Partition (Probabilistic \& Macro Baselines)}} \\
Full test & Raw probabilistic & \MalariaJevTempAreas{} & $\MalariaJevTempRawWithinR{}$ & $[\MalariaJevTempRawLo{}, \MalariaJevTempRawHi{}]$; skill $\MalariaJevTempRawSkill{}$ \\
Full test & Temperature-scaled & \MalariaJevTempAreas{} & $\MalariaJevTempCalWithinR{}$ & $[\MalariaJevTempCalLo{}, \MalariaJevTempCalHi{}]$; skill $\MalariaJevTempCalSkill{}$ \\
Full test & 10-bin ridge model & \MalariaJevTempAreas{} & $\MalariaJevTempRidgeWithinR{}$ & $[\MalariaJevTempRidgeLo{}, \MalariaJevTempRidgeHi{}]$; skill $\MalariaJevTempRidgeSkill{}$ \\
Full test & Country--year mean & \MalariaJevTempAreas{} & $\MalariaJevTempCyWithinR{}$ & $[\MalariaJevTempCyLo{}, \MalariaJevTempCyHi{}]$; skill $\MalariaJevTempCySkill{}$ \\
\bottomrule
\end{tabular}
\end{table}

\paragraph{Probabilistic Forecaster and Macro-Trend Confounding (IWI and Malaria)}
Turning from text-based web agents to the probabilistic forecaster Jev across both outcomes, raw probabilistic expectations achieve positive $R^2_{\mathrm{within}}$ on held-out spatial-test repeated areas in both domains (\JevSpatialRawWithinR{} for IWI; \MalariaJevTempRawWithinR{} for malaria; Table~\ref{tab:jev-temporal}, Panels B and C; Figure~\ref{fig:jev-temporal}A). Post-hoc adjustments diverge across outcomes: temperature scaling lowers $R^2_{\mathrm{within}}$ in both domains (to \AutoJevTemporalTableValueH{} for IWI and \MalariaJevTempCalWithinR{} for malaria), whereas the 10-bin ridge model lifts IWI $R^2_{\mathrm{within}}$ to \AutoJevRidgeTemporalSummaryValueB{} while lowering malaria $R^2_{\mathrm{within}}$ to \MalariaJevTempRidgeWithinR{}.

Those positive cell-level $R^2_{\mathrm{within}}$ scores, however, mask two local-tracking weaknesses. First, the 10-bin ridge model \emph{worsens} local change RMSE relative to both raw and temperature-scaled expectations when we pair rural-matched reciprocal nearest neighbors across consecutive survey waves (Appendix~\ref{app:forecasts}, Table~\ref{tab:jev-nearby}). At a 10\,km radius, ridge increases IWI change RMSE to \AutoJevRidgeTemporalSummaryValueI{} (versus \AutoJevRidgeTemporalSummaryValueJ{} raw and \AutoJevRidgeTemporalSummaryValueK{} calibrated; $n=\AutoJevRidgeTemporalSummaryValueG{}$) and raises malaria change RMSE to \MalariaJevNearTenRidgeRmse{} (versus \MalariaJevNearTenRawRmse{} raw and \MalariaJevNearTenCalRmse{} calibrated; $n=\MalariaJevNearTenN{}$); identical reversals appear at 2 and 5\,km.

Second, national trends account for most of that apparent longitudinal skill: country--year means alone beat every probabilistic variant on their respective repeated-area panels (\JevTemporalAreaN{} IWI areas and \MalariaJevTempAreas{} malaria areas), reaching $R^2_{\mathrm{within}}=\JevSpatialCountryYearWithinR{}$ for IWI and $\MalariaJevTempCyWithinR{}$ for malaria. On malaria, once we subtract those country--year means, all three probabilistic variants drop to strongly negative macro-residual skill ($\MalariaJevMacroRawR{}$ raw, $\MalariaJevMacroCalR{}$ temperature-calibrated, and $\MalariaJevMacroRidgeR{}$ ridge).

\subsection{Historical Probabilistic Calibration Across IWI and Malaria}\label{sec:jev-cal}

To understand why fitting a 10-bin ridge head improves Jev's cross-sectional error yet degrades its local change tracking---and how to adjust Jev's distributions before projecting to 2050---we examine Jev's place-name runs (Section~\ref{sec:design-models}) on the full spatial test folds: \TestN{} IWI clusters and \MalariaJevOrigTestN{} malaria units (Table~\ref{tab:jev}; Appendix~\ref{app:forecasts}, Figures~\ref{fig:jev-point}, \ref{fig:jev-calibration}, and~\ref{fig:malaria-jev-diagnostics}). Across both domains, Jev's raw expectations err in opposite directions on average levels, while post-hoc adjustments improve probability calibration only by worsening either cross-sectional accuracy or local change tracking.

First, raw probabilistic expectations display opposite level bias across domains while retaining substantial rank signal. They substantially underestimate household wealth (mean error $\JevRawMeanError{}$) while moderately overestimating malaria prevalence ($\MalariaJevOrigRawMe{}$ pp). On IWI, Jev not only underestimates average wealth but also compresses its predicted range, placing $\IwiJevLowMassPct{}\%$ of its average probability mass in the bottom six deciles and just $\IwiJevTopMassPct{}\%$ in the top decile---even though only $\IwiJevBelowCutoffPct{}\%$ of observed clusters fall below that sixth-decile cutoff (IWI $\IwiJevSixthCutoff{}$). Together, that downward bias and compressed spread push Jev's raw expectations to a negative $R^2$ ($\num[round-mode=places,round-precision=3]{\AutoJevTableValueG}$). Yet raw expectations correlate strongly with observed IWI ($r=\IwiJevRawCorr{}$), reaching $R^2=\IwiJevDebiasedR{}$ on those same test clusters once we subtract Jev's test mean error and $R^2=\IwiJevAffineR{}$ once we fit an in-sample intercept and slope.

Second, neither temperature scaling nor supervised ridge regression improves probability calibration, cross-sectional error, and local change tracking simultaneously. Calibration-fold temperature scaling ($T=\IwiJevTemperature{}$ IWI; $T=\MalariaJevTempT{}$ malaria) slashes expected calibration error (ECE) and log loss in both domains, yet pulling mass toward the bin center worsens IWI MAE and malaria CB-MAE. Conversely, the training-only 10-bin ridge model reduces mean error to $\num[round-mode=places,round-precision=2,print-implicit-plus=true]{\AutoJevTableValueL}$ IWI points and $\MalariaJevOrigRidgeMe{}$ percentage points for malaria ($\alpha=\AutoJevTableValueZ{}$ for IWI; $\alpha=\MalariaJevRidgeAlpha{}$ for malaria), reducing IWI RMSE ($\Delta\text{RMSE}=\AutoJevRidgeSummaryValueD{}$, 95\% CI $[\AutoJevRidgeSummaryValueF{}, \AutoJevRidgeSummaryValueG{}]$) and malaria CB-MAE ($\Delta\text{CB-MAE}=\MalariaJevDeltaRidgeRawCbMae{}$, $[\MalariaJevDeltaRidgeRawCbMaeLo{}, \MalariaJevDeltaRidgeRawCbMaeHi{}]$). Yet, as shown on the reciprocal nearest-neighbor pairs in Section~\ref{sec:temporal-unified} (Appendix~\ref{app:forecasts}, Table~\ref{tab:jev-nearby}), this scalar ridge mapping discards full probability distributions and degrades nearby-cluster change accuracy in both domains. Next, we construct our frozen 2024--2050 settlement benchmarks and apply this lesson when projecting their archived probability distributions into scalar trajectories.

\begin{table}[tbp]
\centering\small\setlength{\tabcolsep}{4pt}
\caption{Historical probabilistic distribution evaluation on full spatial test folds for IWI ($n=\AutoJevTableValueW{}$) and malaria ($n=\MalariaJevOrigTestN{}$). All variants share training-fold decile bins; ridge outputs scalar estimates only.}
\label{tab:jev}
\begin{tabular}{lrrrrrr}
\toprule
 & \multicolumn{3}{c}{Living Conditions (IWI, $n=\AutoJevTableValueW{}$)} & \multicolumn{3}{c}{Malaria Prevalence ($n=\MalariaJevOrigTestN{}$)} \\
\cmidrule(lr){2-4}\cmidrule(lr){5-7}
Metric & Raw Prob. & Temp.\ Scal. & Ridge Model & Raw Prob. & Temp.\ Scal. & Ridge Model \\
\midrule
CB-MAE (pp) & --- & --- & --- & \MalariaJevOrigRawCbMae{} & \MalariaJevOrigCalCbMae{} & \MalariaJevOrigRidgeCbMae{} \\
RMSE & \num[round-mode=places,round-precision=2]{\AutoJevTableValueA} & \num[round-mode=places,round-precision=2]{\AutoJevTableValueB} & \num[round-mode=places,round-precision=2]{\AutoJevTableValueC} & \MalariaJevOrigRawRmse{} & \MalariaJevOrigCalRmse{} & \MalariaJevOrigRidgeRmse{} \\
MAE & \num[round-mode=places,round-precision=2]{\AutoJevTableValueD} & \num[round-mode=places,round-precision=2]{\AutoJevTableValueE} & \num[round-mode=places,round-precision=2]{\AutoJevTableValueF} & \MalariaJevOrigRawMae{} & \MalariaJevOrigCalMae{} & \MalariaJevOrigRidgeMae{} \\
$R^2$ & \num[round-mode=places,round-precision=3]{\AutoJevTableValueG} & \num[round-mode=places,round-precision=3]{\AutoJevTableValueH} & \num[round-mode=places,round-precision=3]{\AutoJevTableValueI} & $\MalariaJevOrigRawR{}$ & $\MalariaJevOrigCalR{}$ & $\MalariaJevOrigRidgeR{}$ \\
Mean error & \num[round-mode=places,round-precision=2,print-implicit-plus=true]{\AutoJevTableValueJ} & \num[round-mode=places,round-precision=2,print-implicit-plus=true]{\AutoJevTableValueK} & \num[round-mode=places,round-precision=2,print-implicit-plus=true]{\AutoJevTableValueL} & $\MalariaJevOrigRawMe{}$ & $\MalariaJevOrigCalMe{}$ & $\MalariaJevOrigRidgeMe{}$ \\
Brier score & \AutoJevTableValueM{} & \AutoJevTableValueN{} & --- & \MalariaJevOrigRawBrier{} & \MalariaJevOrigCalBrier{} & --- \\
Log loss & \AutoJevTableValueO{} & \AutoJevTableValueP{} & --- & \MalariaJevOrigRawLogLoss{} & \MalariaJevOrigCalLogLoss{} & --- \\
ECE (\AutoJevTableValueQ{} bins) & \AutoJevTableValueR{} & \AutoJevTableValueS{} & --- & \MalariaJevOrigRawEce{} & \MalariaJevOrigCalEce{} & --- \\
\AutoJevTableValueT{}\% interval cov. & \AutoJevTableValueU{} & \AutoJevTableValueV{} & --- & \MalariaJevOrigRawCov{} & \MalariaJevOrigCalCov{} & --- \\
\bottomrule
\end{tabular}
\end{table}

\subsection{Frozen Prospective African Settlement Benchmarks (2024--2050: IWI and Malaria)}\label{sec:prospective}

To assemble the target frame, we deduplicate \SettlementDuplicateN{} Wikidata matches across \SettlementEntityN{} OpenStreetMap entities \citep{geofabrik,osm} and pair the resulting \SettlementN{} unique African settlements with Natural Earth context \citep{naturalearth}. We query \SettlementNamedN{} unambiguous settlements by place name and \ForecastCoordinateN{} unnamed (\SettlementUnnamedN{}) or ambiguous (\SettlementAmbiguousN{}) settlements by coordinates. For each settlement, we send a single four-horizon request pinned to a $\sim$2026 information cutoff; the forecaster returns raw ten-bin probability distributions for a 2024 retrospective anchor and 2030, 2040, and 2050 prospective horizons (\ForecastRowN{} rows per outcome), which we archive without historical temperature scaling.

\begin{figure}[tbp]
\centering
\includegraphics[width=.94\linewidth,height=.68\textheight,keepaspectratio]{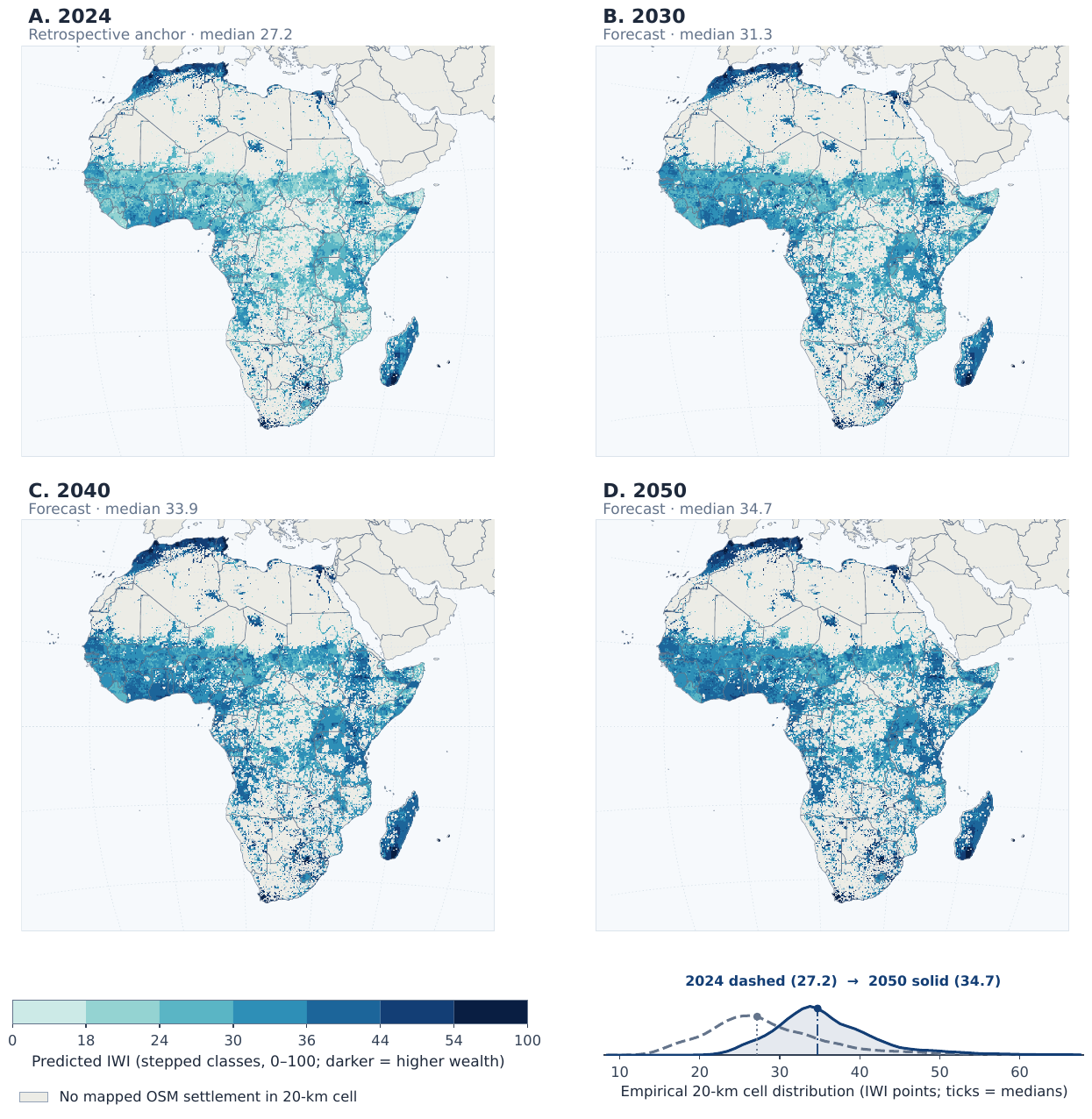}
\caption{Reference-adjusted probabilistic IWI across African settlements (\AutoForecastRidgeFiguresValueD{}-km cells; issued September \AutoForecastRidgeFiguresValueA{}) with 2024 vs.\ 2050 cell densities. \AutoForecastRidgeFiguresValueB{} is a retrospective estimate, not observed survey IWI; malaria maps appear in Appendix~\ref{app:forecasts} (Figure~\ref{fig:malaria-forecast-africa}).}
\Description{Four-panel Africa map of reference-adjusted probabilistic IWI for 2024 (median \IwiMapRefBase{}), 2030 (\IwiMapRefThirty{}), 2040 (\IwiMapRefForty{}), and 2050 (\IwiMapRefFifty{}), paired with 2024 vs.\ 2050 cell density curves.}
\label{fig:forecast-ridge-africa}
\end{figure}

To construct scalar forecast trajectories from the archived probability vectors, we balance the historical trade-off in Section~\ref{sec:jev-cal}: because the ten-bin ridge model reduces average level bias yet worsens change errors between nearby clusters, we apply the frozen ridge predictor $h:\Delta^9\to\mathbb{R}$ only to each settlement's \AutoForecastRidgeTableValueA{} distribution and add the raw projected increment $e_{it}-e_{i,2024}$:
\begin{equation}\label{eq:ref-adjusted}
\widehat{y}^{\mathrm{ref}}_{it} = C\!\left(C\!\left(h(\mathbf{p}_{i,2024})\right) + e_{it} - e_{i,2024}\right), \qquad C(z)=\min(100,\max(0,z)).
\end{equation}
As a sensitivity check, we also compute a \emph{direct ridge} series, $\widehat{y}^{\mathrm{direct}}_{it}=C(h(\mathbf{p}_{it}))$. Across Africa (Table~\ref{tab:forecast-ridge}; Figure~\ref{fig:forecast-ridge-africa}; Appendix~\ref{app:forecasts}, Figure~\ref{fig:malaria-forecast-africa}), our reference-adjusted primary series projects rising mean IWI while projecting mean malaria prevalence to fall from \MalariaJevProspRefA{}\% in 2024 to \MalariaJevProspRefB{}\% in 2030 and \MalariaJevProspRefC{}\% in 2040 before edging up to \MalariaJevProspRefD{}\% in 2050; by contrast, the direct-ridge series shifts both trajectories much more steeply. Analysts must interpret these prospective ridge projections cautiously for two reasons (transfer diagnostics in Appendix~\ref{app:forecasts}, Figures~\ref{fig:forecast-adjustment-sensitivity}--\ref{fig:forecast-transfer}). First, because we query \ForecastCoordinateN{} settlements by coordinates, the ridge model must extrapolate beyond its place-name training domain. Second, between 2024 and 2050, far more settlements fall outside the training 99th-percentile Mahalanobis envelope in probability space---rising from \num[round-mode=places,round-precision=1]{\AutoForecastRidgeSummaryValueF}\% to \num[round-mode=places,round-precision=1]{\AutoForecastRidgeSummaryValueH}\% for IWI and from \MalariaJevProspOodA{}\% to \MalariaJevProspOodD{}\% for malaria. Both Equation~\eqref{eq:ref-adjusted} and our historical temporal tests derive projected changes by differencing separately estimated level distributions ($e_{it}-e_{i,t_0}$), which can compound static level bias and cross-sectional variance across horizons (an implication we revisit in Section~\ref{sec:disc-implications}).

\begin{table}[tbp]
\centering\small\setlength{\tabcolsep}{4pt}
\caption{Unweighted mean IWI and malaria prevalence (\%) across all \AutoForecastRidgeTableValueQ{} African OpenStreetMap settlements (\ForecastRowN{} rows/outcome).}
\label{tab:forecast-ridge}
\begin{tabular}{lrrrrrr}
\toprule
 & \multicolumn{3}{c}{Living Conditions (IWI)} & \multicolumn{3}{c}{Malaria Prevalence (\%)} \\
\cmidrule(lr){2-4}\cmidrule(lr){5-7}
Target Year & Raw Prob. & Ref.-Adj.\ Ridge & Direct Ridge & Raw Prob. & Ref.-Adj.\ Ridge & Direct Ridge \\
\midrule
\AutoForecastRidgeTableValueA{} (retrospective ref.) & \AutoForecastRidgeTableValueB{} & \AutoForecastRidgeTableValueC{} & \AutoForecastRidgeTableValueD{} & \MalariaJevProspRawA{} & \MalariaJevProspRefA{} & \MalariaJevProspDirA{} \\
\AutoForecastRidgeTableValueE{} & \AutoForecastRidgeTableValueF{} & \AutoForecastRidgeTableValueG{} & \AutoForecastRidgeTableValueH{} & \MalariaJevProspRawB{} & \MalariaJevProspRefB{} & \MalariaJevProspDirB{} \\
\AutoForecastRidgeTableValueI{} & \AutoForecastRidgeTableValueJ{} & \AutoForecastRidgeTableValueK{} & \AutoForecastRidgeTableValueL{} & \MalariaJevProspRawC{} & \MalariaJevProspRefC{} & \MalariaJevProspDirC{} \\
\AutoForecastRidgeTableValueM{} & \AutoForecastRidgeTableValueN{} & \AutoForecastRidgeTableValueO{} & \AutoForecastRidgeTableValueP{} & \MalariaJevProspRawD{} & \MalariaJevProspRefD{} & \MalariaJevProspDirD{} \\
\bottomrule
\end{tabular}
\end{table}

\section{Discussion and Limitations}\label{sec:discussion}

\subsection{Synthesis Across Outcomes, Modalities, and Designs}\label{sec:disc-synthesis}

Across household wealth and malaria prevalence, four findings answer RQ1--RQ4 under the decomposition in Section~\ref{sec:theory}. First, malaria estimators reverse their rankings when we move from within-frame splits to out-of-support transfer (RQ1 and RQ2): country--year means minimize country-balanced error in the primary random and spatial tests, whereas when we hold out later years or entire countries, zero-shot GPT-5.4 mini with thinking beats both those means and its own fitted justification head, and the live web agent achieves the lowest observed error with calibration in forward time and without calibration across countries. Evaluation design shapes wealth conclusions as well: because \AutoIwiRandomResultsValueBJ{}\% of ordinary random-test clusters share a spatial cell with training data, switching to the fixed spatial test sharply lowers $R^2$ while simultaneously altering training proximity, training size, and test-outcome dispersion.

Second, when we shuffle imagery within matched strata and refit the multimodal wealth predictor, it loses \EoShuffleLossR{} in spatial $R^2$, whereas in a separate test the combined-text predictor shifts in spatial $R^2$ by $\AutoIwiMechanismsValueCP{}$ when we shuffle retrieved passages while holding the agent's justification and fitted weights fixed (RQ1 and RQ3). Once we include imagery, direct descriptions, and geography, live web text adds \EoConditionalAgentR{} in $R^2$, with a 95\% interval spanning zero. Likewise, residualized satellite and text embeddings align modestly above permutation baselines across several metrics, whereas Kimi and GLM match each other's final justifications far more closely than their reasoning traces.

Third, when we enable test-time thinking on the \IwiReasoningSampleN{}-location wealth cohort, direct models move in opposite directions on raw error (RQ3 and RQ4): Kimi K3 lowers its RMSE from \AutoReasoningResultsValueH{} to \AutoReasoningResultsValueI{} IWI points (with a paired interval spanning zero), GLM-5.2 raises its RMSE from \AutoReasoningResultsValueN{} to \AutoReasoningResultsValueO{}, and ridge models fitted to their final justifications achieve similar accuracy with thinking off and on. Without web access, GLM and Kimi mention post-target information in \IwiPooledReasPostPct{}\% of wealth and \MalPooledReasPostPct{}\% of malaria reasoning traces, compared with only \IwiPooledJustPostPct{}\% and \MalPooledJustPostPct{}\% of paired final answers. Analysts who read both channels catch post-target references that a final-answer audit misses, though we cannot determine from trace counts alone how a reference influenced the numeric estimate.

Fourth, training country--year means outperform the paired web agents on the repeated-area IWI panel and outperform Jev on the wealth and malaria panels, while the archived direct IWI agent already scores negatively on unadjusted within-area $R^2$ with an interval spanning zero (RQ2 and RQ4). Because Jev's historical ten-bin ridge model reduces level bias yet worsens nearby-cluster change errors, we apply that ridge fit only to each settlement's 2024 anchor and carry forward changes in Jev's raw expectations.

\subsection{Implications for Social Computing and AI-Assisted Measurement}\label{sec:disc-implications}

These cross-outcome findings point to four concrete practices for social computing researchers and policy analysts deploying LLMs or web agents for socioeconomic and health mapping. In evaluation design, analysts should report random, spatial-cell, and cross-border or forward-time transfer splits side by side alongside errors in the outcome's units (IWI points for RMSE and malaria percentage points for CB-MAE) and outcome dispersion, because random-split $R^2$ alone conflates local spatial interpolation with out-of-area generalization and masks cohort-variance shifts. Before crediting gains to web retrieval, test-time reasoning, or multimodal fusion, researchers should likewise benchmark supervised text pipelines against inexpensive baselines---embedded location prompts, country--year trends, and zero-shot raw answers---particularly under cross-country shift, where estimator rankings shift across supervised heads and encoders. To verify that retrieved text adds genuine local signal beyond broad geographic priors, analysts should also apply within-stratum modality permutations alongside place-name redactions.

Equally important, analysts must audit temporal provenance and validate models prospectively against future outcomes. Neither web-retrieval strategy ensures clean temporal provenance: live search retrieves anachronistic statistics, whereas strict Wayback restriction admits more pages in later years and allows evidence captured after the interview in the same calendar year. In longitudinal or causal studies \citep{daoud2022leakage}, researchers should therefore inspect exposed reasoning traces alongside final prose to identify references to later information. Finally, no historical split can fully purge contemporary facts retained in pretrained weights. Researchers should accordingly pair retrospective benchmarks with frozen, timestamped prospective forecasts (for 2030, 2040, and 2050) across both wealth and health, allowing future analysts to evaluate genuine forecasting skill cleanly once post-2030 surveys arrive. In these prospective benchmarks, researchers should also elicit predictive distributions directly over temporal changes ($\Delta Y_{i,t_0\to t}$) rather than levels alone, so analysts do not compound static level bias and cross-sectional noise by differencing separate level estimates.

\subsection{Limitations}\label{sec:disc-limitations}

Readers should weigh our wealth and malaria findings against four main limitations. First, reference-data constraints limit spatial and clinical precision: the DHS Program randomly displaces cluster coordinates for privacy \citep{burgert2013}, and our harmonized IWI compilation lacks household sampling weights. For malaria, because MAP Release 202608 is a geostatistically modeled surface \citep{map202608}, our benchmarks test how well AI models reproduce modeled rasters rather than validating them against cluster-level clinical ground truth. Second, we cannot isolate a pure causal effect of web-retrieval leakage simply by comparing unrestricted and temporally restricted web agents: Internet Archive coverage rises steeply in later years, and all models retain $\sim$2026 pretrained knowledge.

Beyond reference data and web-retrieval timing, two further constraints limit our analysis: encoder provenance and sample coverage. Third, our feature pipelines rely on proprietary or precomputed encoders: we embed full text cohorts with OpenAI models (verifying cross-encoder stability with open-weight MPNet only on the IWI reasoning sample). Finally, sample-coverage and transfer constraints affect both our longitudinal agent analysis and our prospective benchmark. In our longitudinal web-agent analysis (Section~\ref{sec:temporal-unified}), whole-cell exclusion leaves insufficient repeated-area coverage, so we apply exact-cluster exclusion, dropping only the exact survey clusters used during development rather than their entire 0.25$^\circ$ grid cells. Meanwhile, beyond omitting unmapped settlements, our \SettlementN{}-place OpenStreetMap frame requires querying \ForecastCoordinateN{} places by coordinates even though we trained the historical model on place names, and researchers will need post-2030 survey waves to validate the prospective forecasts.

\subsection{Ethics, Data Governance, and Reproducibility}\label{sec:disc-ethics}

This study uses only secondary survey aggregates, public Earth observation embeddings, public-domain boundaries, and modeled epidemiological rasters, collecting no new human-subjects data. OpenStreetMap data carry Open Database License (ODbL 1.0) attribution \citep{osm,geofabrik}; MAP Release 202608 carries CC BY 3.0 Unported attribution \citep{map202608}; and Natural Earth boundaries are public domain \citep{naturalearth}.

Beyond data governance and licensing, downstream deployment carries ethical risks. Because LLMs can encode regional stereotypes and socioeconomic biases \citep{arzaghi2024biases,aiken2023fairness}, practitioners should never allocate humanitarian or public-health resources solely from LLM reconstructions or 2024--2050 forecasts without local validation and fairness audits.

In our public repository (\url{https://huggingface.co/datasets/cjerzak/africa-malaria-and-iwi-forecasts}), we release the \MalariaUnits{}-unit malaria benchmark (with public raster-cell centroids and EO features) alongside \MalariaJevProspRows{} malaria settlement--year estimates. For IWI, we publish the matching \ForecastRowN{} settlement--year probability distributions and ridge-adjusted estimates (keyed to the shared \SettlementN{}-settlement OpenStreetMap frame), alongside 20-km cell summaries, decile cutpoints, and frozen ridge weights. Both outcomes span a 2024 retrospective anchor and 2030, 2040, and 2050 forecasts. Because DHS privacy agreements prohibit redistributing raw household or cluster-level IWI survey data, including cluster identifiers and coordinates, researchers seeking the underlying survey files must apply directly to the DHS Program (\url{https://dhsprogram.com}; \citealp{burgert2013}). As new wealth surveys and malaria prevalence estimates become available, researchers can evaluate the prospective forecasts we issued in 2026.

\begin{acks}
The authors thank Jar-Der Luo, Charles Rahal, and Xiaoming Fu for valuable feedback and for inviting this submission. The authors also thank members of the AI and Global Development Lab (\url{https://aidevlab.org}), as well as participants and reviewers at the 7th International Conference on Social Computing (ICSC 2026), for constructive comments on this research program. The authors declare no competing financial or non-financial interests.
\end{acks}

\bibliographystyle{abbrvnat}
\bibliography{references}

\clearpage
\appendix
\section{Living Conditions (IWI): Cohort, Direct-Model, and Encoder Sensitivities}\label{app:iwi}

\begin{figure}[htbp]
\centering
\includegraphics[width=.96\linewidth]{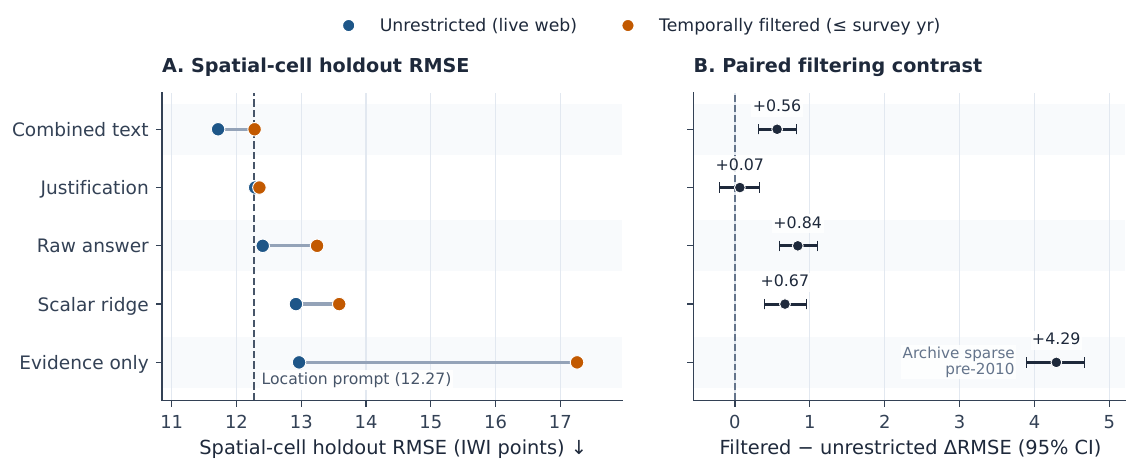}
\caption{Spatial-cell holdout IWI prediction error relative to the location--year prompt baseline (left) and paired temporally restricted minus unrestricted $\Delta$RMSE with 95\% cell-bootstrap CIs (right; positive values favor unrestricted retrieval).}
\Description{Two-panel comparison of unrestricted versus temporally restricted IWI web-agent estimators on the spatial-cell holdout. Left panel plots RMSE against a dashed vertical line for the location-year prompt baseline at \AutoIwiResultsValueCE{}; only unrestricted combined text falls clearly below the baseline. The right panel shows paired restricted-minus-unrestricted RMSE differences with 95 percent intervals. The point estimates are $\num[print-implicit-plus=true]{\AutoIwiResultsValueT}$ for justification alone, $\num[print-implicit-plus=true]{\AutoIwiResultsValueAH}$ for combined text, $\num[print-implicit-plus=true]{\AutoIwiResultsValueF}$ for the raw answer, and $\num[print-implicit-plus=true]{\AutoIwiResultsValueAA}$ for evidence alone. The interval for justification alone spans zero.}
\label{fig:iwi-prediction}
\end{figure}

In this appendix, we test how our living-conditions (IWI) results hold up when we match prior benchmarks, vary spatial exclusions and test-cohort composition, swap text encoders, compare direct language models, and isolate sampled reasoning traces. Specifically, we benchmark random-split accuracy against prior work (Table~\ref{tab:iwi-prior-comparison}; \citealp{v1}) and visualize spatial-cell holdout RMSE alongside paired restriction contrasts from Table~\ref{tab:iwi-main} (Figure~\ref{fig:iwi-prediction}). We then compare RMSE across progressively broader test cohorts and encoder or masking ablations (Tables~\ref{tab:iwi-cohorts}--\ref{tab:iwi-sensitivity}), and report spatial, random-split, and thinking-mode direct-LLM performance (Tables~\ref{tab:iwi-direct}--\ref{tab:iwi-reasoning-models}).

\begin{table}[htbp]
\centering\small\setlength{\tabcolsep}{5pt}
\caption{Observation-level random-split IWI performance in prior benchmark work \citep{v1} versus the present study. \citet{v1} used Llama descriptions, \AutoIwiRandomResultsValueDC{}-dimensional small embeddings, fixed ridge penalty $\alpha=1$, and bootstrap repetitions; the present study uses Kimi K3 (thinking-on) descriptions, \AutoIwiRandomResultsValueDD{}-dimensional embeddings, training-selected penalties, and \IwiRandomRepeats{} refitted holdouts. Multimodal EO fusion is evaluated separately on matched imagery cohorts in Table~\ref{tab:iwi-multimodal}.}
\label{tab:iwi-prior-comparison}
\begin{tabular}{lrrrr}
\toprule
 & \multicolumn{2}{c}{Prior Benchmark \citep{v1}} & \multicolumn{2}{c}{Present Study} \\
\cmidrule(lr){2-3}\cmidrule(lr){4-5}
Representation & $R^2$ & RMSE & $R^2$ & RMSE \\
\midrule
Agent text & \AutoIwiRandomResultsValueCO{} & \AutoIwiRandomResultsValueCP{} & \AutoIwiRandomResultsValueCQ{} & \AutoIwiRandomResultsValueCR{} \\
Direct LLM description & \AutoIwiRandomResultsValueCS{} & \AutoIwiRandomResultsValueCT{} & \AutoIwiRandomResultsValueCU{} & \AutoIwiRandomResultsValueCV{} \\
Direct LLM + agent text & \AutoIwiRandomResultsValueCW{} & \AutoIwiRandomResultsValueCX{} & \AutoIwiRandomResultsValueCY{} & \AutoIwiRandomResultsValueCZ{} \\
Language + agent + imagery & \AutoIwiRandomResultsValueDA{} & \AutoIwiRandomResultsValueDB{} & \multicolumn{2}{c}{\textit{Matched EO cohort: $R^2=\EoRandomCombinedR{}$ (Table~\ref{tab:iwi-multimodal})}} \\
\bottomrule
\end{tabular}
\end{table}

\begin{table}[htbp]
\centering\small\setlength{\tabcolsep}{4pt}
\caption{IWI RMSE across random holdouts (\AutoIwiRobustnessValueAE{} splits), progressively broader spatial test cohorts, forward-time transfer (training through \AutoIwiRobustnessValueAF{}), and five-fold held-country transfer. ``Whole-Cell Excl.'' drops entire 0.25$^\circ$ cells containing any workflow-development cluster, whereas ``Exact-Cluster Excl.'' drops only the exact development clusters while keeping other uninspected clusters in those cells (neither implies absence of pretraining contamination).}
\label{tab:iwi-cohorts}
\begin{tabular}{lrrrrrr}
\toprule
Estimator & Random & Whole-Cell Excl. & Exact-Cluster Excl. & Full Spatial & Forward Time & Held Country \\
\midrule
Location--year input only & \AutoIwiRobustnessValueA{} & \AutoIwiRobustnessValueB{} & \AutoIwiRobustnessValueC{} & \AutoIwiRobustnessValueD{} & \AutoIwiRobustnessValueE{} & \OocIwiTextLocation{} \\
Unrestricted justification & \AutoIwiRobustnessValueG{} & \AutoIwiRobustnessValueH{} & \AutoIwiRobustnessValueI{} & \AutoIwiRobustnessValueJ{} & \AutoIwiRobustnessValueK{} & \OocIwiTextLiveJustification{} \\
Restricted justification & \AutoIwiRobustnessValueM{} & \AutoIwiRobustnessValueN{} & \AutoIwiRobustnessValueO{} & \AutoIwiRobustnessValueP{} & \AutoIwiRobustnessValueQ{} & \OocIwiTextFilteredJustification{} \\
Unrestricted combined & \AutoIwiRobustnessValueS{} & \AutoIwiRobustnessValueT{} & \AutoIwiRobustnessValueU{} & \AutoIwiRobustnessValueV{} & \AutoIwiRobustnessValueW{} & \OocIwiTextLiveCombined{} \\
Restricted combined & \AutoIwiRobustnessValueY{} & \AutoIwiRobustnessValueZ{} & \AutoIwiRobustnessValueAA{} & \AutoIwiRobustnessValueAB{} & \AutoIwiRobustnessValueAC{} & \OocIwiTextFilteredCombined{} \\
\bottomrule
\end{tabular}
\end{table}

\begin{table}[htbp]
\centering\small\setlength{\tabcolsep}{4pt}
\caption{Population shifts across IWI spatial test cohorts induced by excluding workflow-development locations (Section~\ref{sec:design-data}). Because narrower IWI dispersion under whole-cell exclusion shrinks the denominator of $R^2$, differences across rows reflect cohort shifts rather than estimator effects.}
\label{tab:iwi-composition}
\begin{tabular}{lrrrrr}
\toprule
Cohort & $n$ & Countries & Mean IWI & SD IWI & Mean Year \\
\midrule
Common training & \AutoIwiRobustnessValueAG{} & \AutoIwiRobustnessValueAH{} & \AutoIwiRobustnessValueAI{} & \AutoIwiRobustnessValueAJ{} & \AutoIwiRobustnessValueAK{} \\
Test: spatial-cell holdout (whole-cell excluded) & \AutoIwiRobustnessValueAL{} & \AutoIwiRobustnessValueAM{} & \AutoIwiRobustnessValueAN{} & \AutoIwiRobustnessValueAO{} & \AutoIwiRobustnessValueAP{} \\
Test: exact-cluster-excluded spatial test & \AutoIwiRobustnessValueAQ{} & \AutoIwiRobustnessValueAR{} & \AutoIwiRobustnessValueAS{} & \AutoIwiRobustnessValueAT{} & \AutoIwiRobustnessValueAU{} \\
Test: full spatial test partition & \AutoIwiRobustnessValueAV{} & \AutoIwiRobustnessValueAW{} & \AutoIwiRobustnessValueAX{} & \AutoIwiRobustnessValueAY{} & \AutoIwiRobustnessValueAZ{} \\
\bottomrule
\end{tabular}
\end{table}

\begin{table}[htbp]
\centering\small\setlength{\tabcolsep}{4pt}
\caption{Spatial-cell holdout IWI RMSE under small-encoder, literal-identifier redaction, own-prediction masking, and evidence-availability-only ablations.}
\label{tab:iwi-sensitivity}
\begin{tabular}{lrr}
\toprule
Sensitivity & Unrestricted RMSE & Restricted RMSE \\
\midrule
Small encoder: justification & \AutoIwiRobustnessValueBA{} & \AutoIwiRobustnessValueBB{} \\
Small encoder: combined & \AutoIwiRobustnessValueBC{} & \AutoIwiRobustnessValueBD{} \\
Large encoder: redacted justification & \AutoIwiRobustnessValueBE{} & \AutoIwiRobustnessValueBF{} \\
Large encoder: redacted evidence & \AutoIwiRobustnessValueBG{} & \AutoIwiRobustnessValueBH{} \\
Large encoder: masked own prediction & \AutoIwiRobustnessValueBI{} & \AutoIwiRobustnessValueBJ{} \\
Evidence availability indicator only & \AutoIwiRobustnessValueBK{} & \AutoIwiRobustnessValueBL{} \\
\bottomrule
\end{tabular}
\end{table}

\begin{table}[htbp]
\centering\small\setlength{\tabcolsep}{4pt}
\caption{Archived direct LLM IWI reconstructions on the spatial-cell holdout. Invalid outputs are excluded with counts visible. Direct text models use default large embeddings.}
\label{tab:iwi-direct}
\begin{tabular}{lllrrr}
\toprule
Model & Thinking & Estimator & $n$ & RMSE & $R^2$ \\
\midrule
GLM-5.2 & off & Raw & \AutoIwiRobustnessValueBM{} & \AutoIwiRobustnessValueBN{} & $\AutoIwiRobustnessValueBO{}$ \\
GLM-5.2 & on & Raw & \AutoIwiRobustnessValueBP{} & \AutoIwiRobustnessValueBQ{} & $\AutoIwiRobustnessValueBR{}$ \\
GLM-5.3 & on & Raw & \AutoIwiRobustnessValueBS{} & \AutoIwiRobustnessValueBT{} & $\AutoIwiRobustnessValueBU{}$ \\
Kimi K3 & off & Raw & \AutoIwiRobustnessValueBV{} & \AutoIwiRobustnessValueBW{} & $\AutoIwiRobustnessValueBX{}$ \\
Kimi K3 & on & Raw & \AutoIwiRobustnessValueBY{} & \AutoIwiRobustnessValueBZ{} & $\AutoIwiRobustnessValueCA{}$ \\
Nemotron 3.5 & off & Raw & \AutoIwiRobustnessValueCB{} & \AutoIwiRobustnessValueCC{} & $\AutoIwiRobustnessValueCD{}$ \\
Nemotron 3.5 & on & Raw & \AutoIwiRobustnessValueCE{} & \AutoIwiRobustnessValueCF{} & $\AutoIwiRobustnessValueCG{}$ \\
GPT-5.4 mini & off & Raw & \AutoIwiRobustnessValueCH{} & \AutoIwiRobustnessValueCI{} & $\AutoIwiRobustnessValueCJ{}$ \\
GPT-5.4 mini & on & Raw & \AutoIwiRobustnessValueCK{} & \AutoIwiRobustnessValueCL{} & $\AutoIwiRobustnessValueCM{}$ \\
\addlinespace
Kimi K3 & off & Text ridge & \AutoIwiRobustnessValueCN{} & \AutoIwiRobustnessValueCO{} & $\AutoIwiRobustnessValueCP{}$ \\
Kimi K3 & on & Text ridge & \AutoIwiRobustnessValueCQ{} & \AutoIwiRobustnessValueCR{} & $\AutoIwiRobustnessValueCS{}$ \\
GLM-5.2 & off & Text ridge & \AutoIwiRobustnessValueCT{} & \AutoIwiRobustnessValueCU{} & $\AutoIwiRobustnessValueCV{}$ \\
GLM-5.2 & on & Text ridge & \AutoIwiRobustnessValueCW{} & \AutoIwiRobustnessValueCX{} & $\AutoIwiRobustnessValueCY{}$ \\
GPT-5.4 mini & off & Text ridge & \AutoIwiRobustnessValueCZ{} & \AutoIwiRobustnessValueDA{} & $\AutoIwiRobustnessValueDB{}$ \\
GPT-5.4 mini & on & Text ridge & \AutoIwiRobustnessValueDC{} & \AutoIwiRobustnessValueDD{} & $\AutoIwiRobustnessValueDE{}$ \\
\bottomrule
\end{tabular}
\end{table}

\begin{table}[htbp]
\centering\small\setlength{\tabcolsep}{4pt}
\caption{Random-holdout (\IwiRandomRepeats{} splits) IWI direct-description ridge models on identical partitions as Table~\ref{tab:iwi-random}.}
\label{tab:iwi-random-direct}
\begin{tabular}{llrrl}
\toprule
Description Model & Thinking & Mean $R^2$ & Mean RMSE & Central 95\% $R^2$ Split Range \\
\midrule
Kimi K3 & off & \AutoIwiRandomResultsValueBQ{} & \AutoIwiRandomResultsValueBR{} & [\AutoIwiRandomResultsValueBS{}, \AutoIwiRandomResultsValueBT{}] \\
Kimi K3 & on & \AutoIwiRandomResultsValueBU{} & \AutoIwiRandomResultsValueBV{} & [\AutoIwiRandomResultsValueBW{}, \AutoIwiRandomResultsValueBX{}] \\
GLM-5.2 & off & \AutoIwiRandomResultsValueBY{} & \AutoIwiRandomResultsValueBZ{} & [\AutoIwiRandomResultsValueCA{}, \AutoIwiRandomResultsValueCB{}] \\
GLM-5.2 & on & \AutoIwiRandomResultsValueCC{} & \AutoIwiRandomResultsValueCD{} & [\AutoIwiRandomResultsValueCE{}, \AutoIwiRandomResultsValueCF{}] \\
GPT-5.4 mini & off & \AutoIwiRandomResultsValueCG{} & \AutoIwiRandomResultsValueCH{} & [\AutoIwiRandomResultsValueCI{}, \AutoIwiRandomResultsValueCJ{}] \\
GPT-5.4 mini & on & \AutoIwiRandomResultsValueCK{} & \AutoIwiRandomResultsValueCL{} & [\AutoIwiRandomResultsValueCM{}, \AutoIwiRandomResultsValueCN{}] \\
\bottomrule
\end{tabular}
\end{table}

\begin{table}[htbp]
\centering\small\setlength{\tabcolsep}{4.5pt}
\caption{Sampled IWI thinking and text-channel models on the shared \IwiReasoningSampleN{}-location cohort under the spatial-cell split (\IwiReasoningFixedTrainN{} train / \IwiReasoningFixedTestN{} test) and \IwiRandomRepeats{} random splits (\IwiReasoningRandomTrainN{} / \IwiReasoningRandomTestN{} before availability exclusions). Raw rows fit no supervised predictor.}
\label{tab:iwi-reasoning-models}
\begin{tabular}{lllrrrr}
\toprule
 & & & \multicolumn{2}{c}{Spatial Split} & \multicolumn{2}{c}{Random (\IwiRandomRepeats{} splits)} \\
\cmidrule(lr){4-5}\cmidrule(lr){6-7}
Model & Thinking & Text Channel & $R^2$ & RMSE & $R^2$ & RMSE \\
\midrule
Kimi K3 & off & Raw & $\AutoReasoningResultsValueS{}$ & \AutoReasoningResultsValueT{} & $\AutoReasoningResultsValueU{}$ & \AutoReasoningResultsValueV{} \\
Kimi K3 & on & Raw & $\AutoReasoningResultsValueW{}$ & \AutoReasoningResultsValueX{} & $\AutoReasoningResultsValueY{}$ & \AutoReasoningResultsValueZ{} \\
Kimi K3 & off & Justification & $\AutoReasoningResultsValueAA{}$ & \AutoReasoningResultsValueAB{} & $\AutoReasoningResultsValueAC{}$ & \AutoReasoningResultsValueAD{} \\
Kimi K3 & on & Justification & $\AutoReasoningResultsValueAE{}$ & \AutoReasoningResultsValueAF{} & $\AutoReasoningResultsValueAG{}$ & \AutoReasoningResultsValueAH{} \\
Kimi K3 & on & Reasoning & $\AutoReasoningResultsValueAI{}$ & \AutoReasoningResultsValueAJ{} & $\AutoReasoningResultsValueAK{}$ & \AutoReasoningResultsValueAL{} \\
Kimi K3 & on & Reasoning + justification & $\AutoReasoningResultsValueAM{}$ & \AutoReasoningResultsValueAN{} & $\AutoReasoningResultsValueAO{}$ & \AutoReasoningResultsValueAP{} \\
\addlinespace
GLM-5.2 & off & Raw & $\AutoReasoningResultsValueAQ{}$ & \AutoReasoningResultsValueAR{} & $\AutoReasoningResultsValueAS{}$ & \AutoReasoningResultsValueAT{} \\
GLM-5.2 & on & Raw & $\AutoReasoningResultsValueAU{}$ & \AutoReasoningResultsValueAV{} & $\AutoReasoningResultsValueAW{}$ & \AutoReasoningResultsValueAX{} \\
GLM-5.2 & off & Justification & $\AutoReasoningResultsValueAY{}$ & \AutoReasoningResultsValueAZ{} & $\AutoReasoningResultsValueBA{}$ & \AutoReasoningResultsValueBB{} \\
GLM-5.2 & on & Justification & $\AutoReasoningResultsValueBC{}$ & \AutoReasoningResultsValueBD{} & $\AutoReasoningResultsValueBE{}$ & \AutoReasoningResultsValueBF{} \\
GLM-5.2 & on & Reasoning & $\AutoReasoningResultsValueBG{}$ & \AutoReasoningResultsValueBH{} & $\AutoReasoningResultsValueBI{}$ & \AutoReasoningResultsValueBJ{} \\
GLM-5.2 & on & Reasoning + justification & $\AutoReasoningResultsValueBK{}$ & \AutoReasoningResultsValueBL{} & $\AutoReasoningResultsValueBM{}$ & \AutoReasoningResultsValueBN{} \\
\bottomrule
\end{tabular}
\end{table}

\clearpage
\section{Multimodal Earth Observation and Mechanism Diagnostics}\label{app:multimodal-mechanisms}

\subsection{Multimodal EO Transfer, Imagery Timing, and Image Permutations}\label{app:eo}

On the matched EO cohort (Table~\ref{tab:iwi-eo-transfer}), we fit forward-time models on \AutoIwiMultimodalAppendixValueAW{} training rows (\AutoIwiMultimodalAppendixValueAX{} test rows) and held-country models on \OocIwiTrainMin{}--\OocIwiTrainMax{} training rows per fold (\OocIwiTestN{} distinct test rows in total). In Table~\ref{tab:iwi-eo-unexposed}, we also compare random splits restricted to the spatial-holdout cells against the spatial-cell holdout.

To evaluate imagery-timing sensitivities under our earlier-label policy, we first inspect the distribution of composite lags: selected Landsat year-label lags span up to \AutoIwiMultimodalAppendixValueBC{} years (median \AutoIwiMultimodalAppendixValueBA{} year; 95th percentile \AutoIwiMultimodalAppendixValueBB{} years), with \AutoIwiMultimodalAppendixValueBD{}\% exceeding three years. Selected nightlight lags span up to \AutoIwiMultimodalAppendixValueBG{} years (median \AutoIwiMultimodalAppendixValueBE{} year; 95th percentile \AutoIwiMultimodalAppendixValueBF{} year), and the share exceeding three years rounds to \AutoIwiMultimodalAppendixValueBH{}\%. We then compare survey-year composites against earlier-label composites on paired rows and restrict imagery lags to three years (Tables~\ref{tab:iwi-eo-timing-contrasts}--\ref{tab:iwi-eo-recency}). Separately, we test whether these multimodal patterns hold across alternative direct LLMs and stricter geographic controls (Table~\ref{tab:iwi-eo-direct-models}).

To construct matched imagery permutations, we use randomized cyclic shifts without self-donors to permute each Landsat/nightlight pair intact within strata defined by country, survey, interview year, rural status, and selected image year. We apply these shifts separately inside training and test partitions. We exclude singleton strata and run 1 permutation per random split and \AutoIwiMultimodalAppendixValueBI{} spatial permutations (Table~\ref{tab:iwi-eo-shuffle}). Alongside these permutation checks, we report unified multi-metric EO--text alignment results for both IWI and malaria in Appendix~\ref{app:align} (Table~\ref{tab:align-v2-eo}).

\begin{table}[htbp]
\centering\small\setlength{\tabcolsep}{4.5pt}
\caption{Forward-time (\AutoIwiMultimodalAppendixValueAW{} train / \AutoIwiMultimodalAppendixValueAX{} test) and five-fold held-country (\OocIwiCountries{} countries / \OocIwiTestN{} test locations) multimodal EO/text IWI comparisons.}
\label{tab:iwi-eo-transfer}
\begin{tabular}{lrrrr}
\toprule
 & \multicolumn{2}{c}{Forward Time} & \multicolumn{2}{c}{Held Country} \\
\cmidrule(lr){2-3}\cmidrule(lr){4-5}
Estimator & $R^2$ & RMSE & $R^2$ & RMSE \\
\midrule
Landsat & \AutoIwiMultimodalAppendixValueA{} & \AutoIwiMultimodalAppendixValueB{} & \OocIwiLandsatR{} & \OocIwiLandsatRmse{} \\
Nightlights & \AutoIwiMultimodalAppendixValueE{} & \AutoIwiMultimodalAppendixValueF{} & \OocIwiNightlightsR{} & \OocIwiNightlightsRmse{} \\
Landsat + nightlights & \AutoIwiMultimodalAppendixValueI{} & \AutoIwiMultimodalAppendixValueJ{} & \OocIwiEoR{} & \OocIwiEoRmse{} \\
Direct text & \AutoIwiMultimodalAppendixValueM{} & \AutoIwiMultimodalAppendixValueN{} & \OocIwiDirectR{} & \OocIwiDirectRmse{} \\
Unrestricted agent & \AutoIwiMultimodalAppendixValueQ{} & \AutoIwiMultimodalAppendixValueR{} & \OocIwiLiveR{} & \OocIwiLiveRmse{} \\
Restricted agent & \AutoIwiMultimodalAppendixValueU{} & \AutoIwiMultimodalAppendixValueV{} & \OocIwiFilteredR{} & \OocIwiFilteredRmse{} \\
Direct + unrestricted & \AutoIwiMultimodalAppendixValueY{} & \AutoIwiMultimodalAppendixValueZ{} & \OocIwiDirectLiveR{} & \OocIwiDirectLiveRmse{} \\
Direct + restricted & \AutoIwiMultimodalAppendixValueAC{} & \AutoIwiMultimodalAppendixValueAD{} & \OocIwiDirectFilteredR{} & \OocIwiDirectFilteredRmse{} \\
Landsat + direct + unrestricted & \AutoIwiMultimodalAppendixValueAG{} & \AutoIwiMultimodalAppendixValueAH{} & \OocIwiLandsatDirectLiveR{} & \OocIwiLandsatDirectLiveRmse{} \\
EO + direct & \AutoIwiMultimodalAppendixValueAK{} & \AutoIwiMultimodalAppendixValueAL{} & \OocIwiEoDirectR{} & \OocIwiEoDirectRmse{} \\
EO + direct + unrestricted & \AutoIwiMultimodalAppendixValueAO{} & \AutoIwiMultimodalAppendixValueAP{} & \OocIwiEoDirectLiveR{} & \OocIwiEoDirectLiveRmse{} \\
EO + direct + restricted & \AutoIwiMultimodalAppendixValueAS{} & \AutoIwiMultimodalAppendixValueAT{} & \OocIwiEoDirectFilteredR{} & \OocIwiEoDirectFilteredRmse{} \\
\bottomrule
\end{tabular}
\end{table}

\begin{table}[htbp]
\centering\small\setlength{\tabcolsep}{4.5pt}
\caption{IWI multimodal accuracy after whole-cell exposure exclusion. Random tests average \EoRestrictedRandomMeanN{} eligible locations across splits and can have training observations nearby. The fixed spatial test includes \AutoIwiMultimodalValueI{} locations. The designs also differ in training size and test composition.}
\label{tab:iwi-eo-unexposed}
\begin{tabular}{lrrrr}
\toprule
 & \multicolumn{2}{c}{Random (Holdout Cells)} & \multicolumn{2}{c}{Spatial Holdout} \\
\cmidrule(lr){2-3}\cmidrule(lr){4-5}
Estimator & $R^2$ & RMSE & $R^2$ & RMSE \\
\midrule
Landsat + nightlights & \AutoIwiMultimodalAppendixValueBJ{} & \AutoIwiMultimodalAppendixValueBK{} & \AutoIwiMultimodalAppendixValueBL{} & \AutoIwiMultimodalAppendixValueBM{} \\
Direct text & \AutoIwiMultimodalAppendixValueBN{} & \AutoIwiMultimodalAppendixValueBO{} & \AutoIwiMultimodalAppendixValueBP{} & \AutoIwiMultimodalAppendixValueBQ{} \\
Direct + unrestricted & \AutoIwiMultimodalAppendixValueBR{} & \AutoIwiMultimodalAppendixValueBS{} & \AutoIwiMultimodalAppendixValueBT{} & \AutoIwiMultimodalAppendixValueBU{} \\
Direct + restricted & \AutoIwiMultimodalAppendixValueBV{} & \AutoIwiMultimodalAppendixValueBW{} & \AutoIwiMultimodalAppendixValueBX{} & \AutoIwiMultimodalAppendixValueBY{} \\
EO + direct & \AutoIwiMultimodalAppendixValueBZ{} & \AutoIwiMultimodalAppendixValueCA{} & \AutoIwiMultimodalAppendixValueCB{} & \AutoIwiMultimodalAppendixValueCC{} \\
EO + direct + unrestricted & \AutoIwiMultimodalAppendixValueCD{} & \AutoIwiMultimodalAppendixValueCE{} & \AutoIwiMultimodalAppendixValueCF{} & \AutoIwiMultimodalAppendixValueCG{} \\
EO + direct + restricted & \AutoIwiMultimodalAppendixValueCH{} & \AutoIwiMultimodalAppendixValueCI{} & \AutoIwiMultimodalAppendixValueCJ{} & \AutoIwiMultimodalAppendixValueCK{} \\
\bottomrule
\end{tabular}
\end{table}

\begin{table}[htbp]
\centering\small\setlength{\tabcolsep}{4pt}
\caption{Paired survey-year minus earlier-label EO contrasts on identical training and test IDs (positive $\Delta R^2$ and negative $\Delta$RMSE favor survey-year inputs; forward-time intersection: \AutoIwiMultimodalAppendixValueEP{} train / \AutoIwiMultimodalAppendixValueEQ{} test; held-country intersection: \AutoIwiMultimodalAppendixValueFT{} train / \AutoIwiMultimodalAppendixValueFU{} test across \AutoIwiMultimodalAppendixValueKE{} countries in the original fold). Random shows \AutoIwiMultimodalAppendixValueKC{}\% split ranges (\AutoIwiMultimodalAppendixValueKB{} splits); spatial and forward time show \AutoIwiMultimodalAppendixValueKC{}\% cell-bootstrap CIs (omitted for held-country transfer).}
\label{tab:iwi-eo-timing-contrasts}
\begin{tabular}{lrrrr}
\toprule
Estimator & $\Delta R^2$ & \AutoIwiMultimodalAppendixValueGX{}\% Range / CI & $\Delta$RMSE & \AutoIwiMultimodalAppendixValueGY{}\% Range / CI \\
\midrule
\multicolumn{5}{l}{\textbf{Random}} \\
Landsat + nightlights & $\AutoIwiMultimodalAppendixValueGZ{}$ & $[\AutoIwiMultimodalAppendixValueHA{}, \AutoIwiMultimodalAppendixValueHB{}]$ & $\AutoIwiMultimodalAppendixValueHC{}$ & $[\AutoIwiMultimodalAppendixValueHD{}, \AutoIwiMultimodalAppendixValueHE{}]$ \\
EO + direct & $\AutoIwiMultimodalAppendixValueHF{}$ & $[\AutoIwiMultimodalAppendixValueHG{}, \AutoIwiMultimodalAppendixValueHH{}]$ & $\AutoIwiMultimodalAppendixValueHI{}$ & $[\AutoIwiMultimodalAppendixValueHJ{}, \AutoIwiMultimodalAppendixValueHK{}]$ \\
EO + direct + unrestricted & $\AutoIwiMultimodalAppendixValueHL{}$ & $[\AutoIwiMultimodalAppendixValueHM{}, \AutoIwiMultimodalAppendixValueHN{}]$ & $\AutoIwiMultimodalAppendixValueHO{}$ & $[\AutoIwiMultimodalAppendixValueHP{}, \AutoIwiMultimodalAppendixValueHQ{}]$ \\
EO + direct + restricted & $\AutoIwiMultimodalAppendixValueHR{}$ & $[\AutoIwiMultimodalAppendixValueHS{}, \AutoIwiMultimodalAppendixValueHT{}]$ & $\AutoIwiMultimodalAppendixValueHU{}$ & $[\AutoIwiMultimodalAppendixValueHV{}, \AutoIwiMultimodalAppendixValueHW{}]$ \\
\addlinespace
\multicolumn{5}{l}{\textbf{Spatial}} \\
Landsat + nightlights & $\AutoIwiMultimodalAppendixValueHX{}$ & $[\AutoIwiMultimodalAppendixValueHY{}, \AutoIwiMultimodalAppendixValueHZ{}]$ & $\AutoIwiMultimodalAppendixValueIA{}$ & $[\AutoIwiMultimodalAppendixValueIB{}, \AutoIwiMultimodalAppendixValueIC{}]$ \\
EO + direct & $\AutoIwiMultimodalAppendixValueID{}$ & $[\AutoIwiMultimodalAppendixValueIE{}, \AutoIwiMultimodalAppendixValueIF{}]$ & $\AutoIwiMultimodalAppendixValueIG{}$ & $[\AutoIwiMultimodalAppendixValueIH{}, \AutoIwiMultimodalAppendixValueII{}]$ \\
EO + direct + unrestricted & $\AutoIwiMultimodalAppendixValueIJ{}$ & $[\AutoIwiMultimodalAppendixValueIK{}, \AutoIwiMultimodalAppendixValueIL{}]$ & $\AutoIwiMultimodalAppendixValueIM{}$ & $[\AutoIwiMultimodalAppendixValueIN{}, \AutoIwiMultimodalAppendixValueIO{}]$ \\
EO + direct + restricted & $\AutoIwiMultimodalAppendixValueIP{}$ & $[\AutoIwiMultimodalAppendixValueIQ{}, \AutoIwiMultimodalAppendixValueIR{}]$ & $\AutoIwiMultimodalAppendixValueIS{}$ & $[\AutoIwiMultimodalAppendixValueIT{}, \AutoIwiMultimodalAppendixValueIU{}]$ \\
\addlinespace
\multicolumn{5}{l}{\textbf{Forward Time}} \\
Landsat + nightlights & $\AutoIwiMultimodalAppendixValueIV{}$ & $[\AutoIwiMultimodalAppendixValueIW{}, \AutoIwiMultimodalAppendixValueIX{}]$ & $\AutoIwiMultimodalAppendixValueIY{}$ & $[\AutoIwiMultimodalAppendixValueIZ{}, \AutoIwiMultimodalAppendixValueJA{}]$ \\
EO + direct & $\AutoIwiMultimodalAppendixValueJB{}$ & $[\AutoIwiMultimodalAppendixValueJC{}, \AutoIwiMultimodalAppendixValueJD{}]$ & $\AutoIwiMultimodalAppendixValueJE{}$ & $[\AutoIwiMultimodalAppendixValueJF{}, \AutoIwiMultimodalAppendixValueJG{}]$ \\
EO + direct + unrestricted & $\AutoIwiMultimodalAppendixValueJH{}$ & $[\AutoIwiMultimodalAppendixValueJI{}, \AutoIwiMultimodalAppendixValueJJ{}]$ & $\AutoIwiMultimodalAppendixValueJK{}$ & $[\AutoIwiMultimodalAppendixValueJL{}, \AutoIwiMultimodalAppendixValueJM{}]$ \\
EO + direct + restricted & $\AutoIwiMultimodalAppendixValueJN{}$ & $[\AutoIwiMultimodalAppendixValueJO{}, \AutoIwiMultimodalAppendixValueJP{}]$ & $\AutoIwiMultimodalAppendixValueJQ{}$ & $[\AutoIwiMultimodalAppendixValueJR{}, \AutoIwiMultimodalAppendixValueJS{}]$ \\
\addlinespace
\multicolumn{5}{l}{\textbf{Held Country}} \\
Landsat + nightlights & $\AutoIwiMultimodalAppendixValueJT{}$ & --- & $\AutoIwiMultimodalAppendixValueJU{}$ & --- \\
EO + direct & $\AutoIwiMultimodalAppendixValueJV{}$ & --- & $\AutoIwiMultimodalAppendixValueJW{}$ & --- \\
EO + direct + unrestricted & $\AutoIwiMultimodalAppendixValueJX{}$ & --- & $\AutoIwiMultimodalAppendixValueJY{}$ & --- \\
EO + direct + restricted & $\AutoIwiMultimodalAppendixValueJZ{}$ & --- & $\AutoIwiMultimodalAppendixValueKA{}$ & --- \\
\bottomrule
\end{tabular}
\end{table}

\begin{table}[htbp]
\centering\small\setlength{\tabcolsep}{4.5pt}
\caption{Three-year imagery recency sensitivity (lags $\le 3$ years).}
\label{tab:iwi-eo-recency}
\begin{tabular}{lrrrr}
\toprule
 & \multicolumn{2}{c}{Spatial Holdout} & \multicolumn{2}{c}{Forward Time} \\
\cmidrule(lr){2-3}\cmidrule(lr){4-5}
Estimator & $R^2$ & RMSE & $R^2$ & RMSE \\
\midrule
Landsat + nightlights & \AutoIwiMultimodalAppendixValueKG{} & \AutoIwiMultimodalAppendixValueKH{} & \AutoIwiMultimodalAppendixValueKI{} & \AutoIwiMultimodalAppendixValueKJ{} \\
Direct text & \AutoIwiMultimodalAppendixValueKK{} & \AutoIwiMultimodalAppendixValueKL{} & \AutoIwiMultimodalAppendixValueKM{} & \AutoIwiMultimodalAppendixValueKN{} \\
Direct + unrestricted & \AutoIwiMultimodalAppendixValueKO{} & \AutoIwiMultimodalAppendixValueKP{} & \AutoIwiMultimodalAppendixValueKQ{} & \AutoIwiMultimodalAppendixValueKR{} \\
Direct + restricted & \AutoIwiMultimodalAppendixValueKS{} & \AutoIwiMultimodalAppendixValueKT{} & \AutoIwiMultimodalAppendixValueKU{} & \AutoIwiMultimodalAppendixValueKV{} \\
EO + direct & \AutoIwiMultimodalAppendixValueKW{} & \AutoIwiMultimodalAppendixValueKX{} & \AutoIwiMultimodalAppendixValueKY{} & \AutoIwiMultimodalAppendixValueKZ{} \\
EO + direct + unrestricted & \AutoIwiMultimodalAppendixValueLA{} & \AutoIwiMultimodalAppendixValueLB{} & \AutoIwiMultimodalAppendixValueLC{} & \AutoIwiMultimodalAppendixValueLD{} \\
EO + direct + restricted & \AutoIwiMultimodalAppendixValueLE{} & \AutoIwiMultimodalAppendixValueLF{} & \AutoIwiMultimodalAppendixValueLG{} & \AutoIwiMultimodalAppendixValueLH{} \\
\bottomrule
\end{tabular}
\end{table}

\begin{table}[htbp]
\centering\small\setlength{\tabcolsep}{4.5pt}
\caption{Direct-model robustness (GLM-5.2 and GPT-5.4 mini replacing Kimi K3) and explicit geographic/year covariate controls on the matched IWI EO cohort.}
\label{tab:iwi-eo-direct-models}
\label{tab:iwi-eo-geography}
\begin{tabular}{lrrrr}
\toprule
 & \multicolumn{2}{c}{Random} & \multicolumn{2}{c}{Spatial Holdout} \\
\cmidrule(lr){2-3}\cmidrule(lr){4-5}
Estimator & $R^2$ & RMSE & $R^2$ & RMSE \\
\midrule
\multicolumn{5}{l}{\textbf{Alternative Direct-Model Sensitivities}} \\
EO + GLM-5.2 & \AutoIwiMultimodalAppendixValueLI{} & \AutoIwiMultimodalAppendixValueLJ{} & \AutoIwiMultimodalAppendixValueLK{} & \AutoIwiMultimodalAppendixValueLL{} \\
EO + GLM-5.2 + unrestricted & \AutoIwiMultimodalAppendixValueLM{} & \AutoIwiMultimodalAppendixValueLN{} & \AutoIwiMultimodalAppendixValueLO{} & \AutoIwiMultimodalAppendixValueLP{} \\
EO + GLM-5.2 + restricted & \AutoIwiMultimodalAppendixValueLQ{} & \AutoIwiMultimodalAppendixValueLR{} & \AutoIwiMultimodalAppendixValueLS{} & \AutoIwiMultimodalAppendixValueLT{} \\
EO + GPT-5.4 mini & \AutoIwiMultimodalAppendixValueLU{} & \AutoIwiMultimodalAppendixValueLV{} & \AutoIwiMultimodalAppendixValueLW{} & \AutoIwiMultimodalAppendixValueLX{} \\
EO + GPT-5.4 mini + unrestricted & \AutoIwiMultimodalAppendixValueLY{} & \AutoIwiMultimodalAppendixValueLZ{} & \AutoIwiMultimodalAppendixValueMA{} & \AutoIwiMultimodalAppendixValueMB{} \\
EO + GPT-5.4 mini + restricted & \AutoIwiMultimodalAppendixValueMC{} & \AutoIwiMultimodalAppendixValueMD{} & \AutoIwiMultimodalAppendixValueME{} & \AutoIwiMultimodalAppendixValueMF{} \\
\addlinespace
\multicolumn{5}{l}{\textbf{Conditional Agent Increments with Explicit Geography \& Year Covariates}} \\
Geography + EO + direct & \AutoIwiMultimodalAppendixValueMG{} & \AutoIwiMultimodalAppendixValueMH{} & \AutoIwiMultimodalAppendixValueMI{} & \AutoIwiMultimodalAppendixValueMJ{} \\
Geography + EO + direct + unrestricted & \AutoIwiMultimodalAppendixValueMK{} & \AutoIwiMultimodalAppendixValueML{} & \AutoIwiMultimodalAppendixValueMM{} & \AutoIwiMultimodalAppendixValueMN{} \\
Geography + EO + direct + restricted & \AutoIwiMultimodalAppendixValueMO{} & \AutoIwiMultimodalAppendixValueMP{} & \AutoIwiMultimodalAppendixValueMQ{} & \AutoIwiMultimodalAppendixValueMR{} \\
\bottomrule
\end{tabular}
\end{table}

\begin{table}[htbp]
\centering\small\setlength{\tabcolsep}{4.5pt}
\caption{Matched EO imagery permutation drops (shuffled minus correctly matched $R^2$; negative values indicate loss from breaking image--location correspondence). Random averages one permutation across \AutoIwiMultimodalAppendixValueNI{} splits; spatial averages \AutoIwiMultimodalAppendixValueNJ{} cyclic-shift permutations.}
\label{tab:iwi-eo-shuffle}
\begin{tabular}{llrrrr}
\toprule
Evaluation & Intervention & EO + Direct & + Unrestricted & + Restricted & Matched $n$ \\
\midrule
Random & Frozen & $\AutoIwiMultimodalAppendixValueMS{}$ & $\AutoIwiMultimodalAppendixValueMT{}$ & $\AutoIwiMultimodalAppendixValueMU{}$ & \AutoIwiMultimodalAppendixValueMV{} \\
Random & Refit & $\AutoIwiMultimodalAppendixValueMW{}$ & $\AutoIwiMultimodalAppendixValueMX{}$ & $\AutoIwiMultimodalAppendixValueMY{}$ & \AutoIwiMultimodalAppendixValueMZ{} \\
Spatial & Frozen & $\AutoIwiMultimodalAppendixValueNA{}$ & $\AutoIwiMultimodalAppendixValueNB{}$ & $\AutoIwiMultimodalAppendixValueNC{}$ & \AutoIwiMultimodalAppendixValueND{} \\
Spatial & Refit & $\AutoIwiMultimodalAppendixValueNE{}$ & $\AutoIwiMultimodalAppendixValueNF{}$ & $\AutoIwiMultimodalAppendixValueNG{}$ & \AutoIwiMultimodalAppendixValueNH{} \\
\bottomrule
\end{tabular}
\end{table}

\clearpage
\subsection{Mechanism Protocols, Cross-Model Decoding, and Perturbation Sensitivities}\label{app:mech}

In this subsection, we detail our implementation of the mechanistic probes summarized in Section~\ref{sec:iwi-mechanisms}: calibration and ensemble controls, matched evidence permutations, cross-model decoding, and identifier-masking sensitivities. First, for location-residual correction, we use nested spatial cross-fitting: we fit the location predictor and choose its ridge penalty outside each validation fold, then fit the residual text model on the resulting out-of-fold residuals. Second, to construct score ensembles, we fit a convex combination and intercept to training-only out-of-fold direct and agent predictions (Table~\ref{tab:mechanism-controls}). Third, for evidence permutations, we shuffle delivered source embeddings separately within training and test folds inside strata defined by country, year, rural status, availability, and $\log_2$ length bins, and we drop singleton strata; for the ``changed-only'' rows in Table~\ref{tab:mechanism-shuffle}, we also exclude swaps between identical vectors. Fourth, in our cross-model tests (Tables~\ref{tab:mechanism-cka}--\ref{tab:mechanism-full-transfer}), we reuse the \IwiReasoningSampleN{}-location reasoning sample and encode its texts with both OpenAI (\AutoIwiMechanismsAppendixValueCH{}-d) and pinned MPNet (\AutoIwiMechanismsAppendixValueCG{}-d) \citep{allmpnetv2}, applying token-complete chunking and weighted pooling.

\begin{table}[htbp]
\centering\small\setlength{\tabcolsep}{4.5pt}
\caption{Calibration, location-input, residual-correction, and score-ensemble controls on the two main IWI evaluation cohorts (random averages \IwiRandomRepeats{} splits; spatial uses the spatial-cell holdout).}
\label{tab:mechanism-controls}
\begin{tabular}{lrrrr}
\toprule
 & \multicolumn{2}{c}{Random Holdouts} & \multicolumn{2}{c}{Spatial Holdout} \\
\cmidrule(lr){2-3}\cmidrule(lr){4-5}
Estimator & $R^2$ & RMSE & $R^2$ & RMSE \\
\midrule
Location--year text only & \AutoIwiMechanismsValueA{} & \AutoIwiMechanismsValueB{} & \AutoIwiMechanismsValueC{} & \AutoIwiMechanismsValueD{} \\
\addlinespace
Unrestricted raw & \AutoIwiMechanismsValueE{} & \AutoIwiMechanismsValueF{} & \AutoIwiMechanismsValueG{} & \AutoIwiMechanismsValueH{} \\
Unrestricted scalar ridge & \AutoIwiMechanismsValueI{} & \AutoIwiMechanismsValueJ{} & \AutoIwiMechanismsValueK{} & \AutoIwiMechanismsValueL{} \\
Unrestricted isotonic & \AutoIwiMechanismsValueM{} & \AutoIwiMechanismsValueN{} & \AutoIwiMechanismsValueO{} & \AutoIwiMechanismsValueP{} \\
Unrestricted combined text & \AutoIwiMechanismsValueQ{} & \AutoIwiMechanismsValueR{} & \AutoIwiMechanismsValueS{} & \AutoIwiMechanismsValueT{} \\
Unrestricted + location text & \AutoIwiMechanismsValueU{} & \AutoIwiMechanismsValueV{} & \AutoIwiMechanismsValueW{} & \AutoIwiMechanismsValueX{} \\
Unrestricted location-residual correction & \AutoIwiMechanismsValueY{} & \AutoIwiMechanismsValueZ{} & \AutoIwiMechanismsValueAA{} & \AutoIwiMechanismsValueAB{} \\
Unrestricted score ensemble & \AutoIwiMechanismsValueAC{} & \AutoIwiMechanismsValueAD{} & \AutoIwiMechanismsValueAE{} & \AutoIwiMechanismsValueAF{} \\
Unrestricted joint text (Kimi + agent) & \AutoIwiMechanismsValueAG{} & \AutoIwiMechanismsValueAH{} & \AutoIwiMechanismsValueAI{} & \AutoIwiMechanismsValueAJ{} \\
\addlinespace
Restricted raw & \AutoIwiMechanismsValueAK{} & \AutoIwiMechanismsValueAL{} & \AutoIwiMechanismsValueAM{} & \AutoIwiMechanismsValueAN{} \\
Restricted scalar ridge & \AutoIwiMechanismsValueAO{} & \AutoIwiMechanismsValueAP{} & \AutoIwiMechanismsValueAQ{} & \AutoIwiMechanismsValueAR{} \\
Restricted isotonic & \AutoIwiMechanismsValueAS{} & \AutoIwiMechanismsValueAT{} & \AutoIwiMechanismsValueAU{} & \AutoIwiMechanismsValueAV{} \\
Restricted combined text & \AutoIwiMechanismsValueAW{} & \AutoIwiMechanismsValueAX{} & \AutoIwiMechanismsValueAY{} & \AutoIwiMechanismsValueAZ{} \\
Restricted + location text & \AutoIwiMechanismsValueBA{} & \AutoIwiMechanismsValueBB{} & \AutoIwiMechanismsValueBC{} & \AutoIwiMechanismsValueBD{} \\
Restricted location-residual correction & \AutoIwiMechanismsValueBE{} & \AutoIwiMechanismsValueBF{} & \AutoIwiMechanismsValueBG{} & \AutoIwiMechanismsValueBH{} \\
Restricted score ensemble & \AutoIwiMechanismsValueBI{} & \AutoIwiMechanismsValueBJ{} & \AutoIwiMechanismsValueBK{} & \AutoIwiMechanismsValueBL{} \\
Restricted joint text (Kimi + agent) & \AutoIwiMechanismsValueBM{} & \AutoIwiMechanismsValueBN{} & \AutoIwiMechanismsValueBO{} & \AutoIwiMechanismsValueBP{} \\
\bottomrule
\end{tabular}
\end{table}

\begin{table}[htbp]
\centering\small\setlength{\tabcolsep}{4.5pt}
\caption{Text-only leave-one-country-out IWI evaluation across all \AutoIwiMechanismsValueCJ{} countries (training uses the 6-fold spatial training split outside each held country; evaluation includes strict-valid rows in development-unexposed cells across all original partitions).}
\label{tab:mechanism-country}
\begin{tabular}{lrrrr}
\toprule
Estimator & Equal-Country Mean $R^2$ & Mean RMSE & Pooled $R^2$ & Pooled RMSE \\
\midrule
Location text & $\AutoIwiMechanismsAppendixValueA{}$ & \AutoIwiMechanismsAppendixValueB{} & $\AutoIwiMechanismsAppendixValueC{}$ & \AutoIwiMechanismsAppendixValueD{} \\
Kimi K3 description & $\AutoIwiMechanismsAppendixValueE{}$ & \AutoIwiMechanismsAppendixValueF{} & $\AutoIwiMechanismsAppendixValueG{}$ & \AutoIwiMechanismsAppendixValueH{} \\
Unrestricted raw & $\AutoIwiMechanismsAppendixValueI{}$ & \AutoIwiMechanismsAppendixValueJ{} & $\AutoIwiMechanismsAppendixValueK{}$ & \AutoIwiMechanismsAppendixValueL{} \\
Unrestricted scalar ridge & $\AutoIwiMechanismsAppendixValueM{}$ & \AutoIwiMechanismsAppendixValueN{} & $\AutoIwiMechanismsAppendixValueO{}$ & \AutoIwiMechanismsAppendixValueP{} \\
Unrestricted text & $\AutoIwiMechanismsAppendixValueQ{}$ & \AutoIwiMechanismsAppendixValueR{} & $\AutoIwiMechanismsAppendixValueS{}$ & \AutoIwiMechanismsAppendixValueT{} \\
Unrestricted joint text & $\AutoIwiMechanismsAppendixValueU{}$ & \AutoIwiMechanismsAppendixValueV{} & $\AutoIwiMechanismsAppendixValueW{}$ & \AutoIwiMechanismsAppendixValueX{} \\
Restricted raw & $\AutoIwiMechanismsAppendixValueY{}$ & \AutoIwiMechanismsAppendixValueZ{} & $\AutoIwiMechanismsAppendixValueAA{}$ & \AutoIwiMechanismsAppendixValueAB{} \\
Restricted scalar ridge & $\AutoIwiMechanismsAppendixValueAC{}$ & \AutoIwiMechanismsAppendixValueAD{} & $\AutoIwiMechanismsAppendixValueAE{}$ & \AutoIwiMechanismsAppendixValueAF{} \\
Restricted text & $\AutoIwiMechanismsAppendixValueAG{}$ & \AutoIwiMechanismsAppendixValueAH{} & $\AutoIwiMechanismsAppendixValueAI{}$ & \AutoIwiMechanismsAppendixValueAJ{} \\
Restricted joint text & $\AutoIwiMechanismsAppendixValueAK{}$ & \AutoIwiMechanismsAppendixValueAL{} & $\AutoIwiMechanismsAppendixValueAM{}$ & \AutoIwiMechanismsAppendixValueAN{} \\
\bottomrule
\end{tabular}
\end{table}

\begin{table}[htbp]
\centering\small\setlength{\tabcolsep}{4.5pt}
\caption{Matched evidence-shuffling perturbations on spatial-holdout IWI performance (shuffled minus original; positive $\Delta R^2$ favors shuffling; ranges span \AutoIwiMechanismsAppendixValueCD{} permutations while keeping original justifications intact).}
\label{tab:mechanism-shuffle}
\begin{tabular}{lrrrr}
\toprule
Arm / Analysis & $n$ & $\Delta R^2$ & Central \AutoIwiMechanismsAppendixValueAO{}\% Range & $\Delta$RMSE \\
\midrule
Unrestricted / frozen & \AutoIwiMechanismsAppendixValueAP{} & $\AutoIwiMechanismsAppendixValueAQ{}$ & $[\AutoIwiMechanismsAppendixValueAR{}, \AutoIwiMechanismsAppendixValueAS{}]$ & $\AutoIwiMechanismsAppendixValueAT{}$ \\
Unrestricted / refit & \AutoIwiMechanismsAppendixValueAU{} & $\AutoIwiMechanismsAppendixValueAV{}$ & $[\AutoIwiMechanismsAppendixValueAW{}, \AutoIwiMechanismsAppendixValueAX{}]$ & $\AutoIwiMechanismsAppendixValueAY{}$ \\
Unrestricted / frozen changed-only & \AutoIwiMechanismsAppendixValueAZ{} & $\AutoIwiMechanismsAppendixValueBA{}$ & $[\AutoIwiMechanismsAppendixValueBB{}, \AutoIwiMechanismsAppendixValueBC{}]$ & $\AutoIwiMechanismsAppendixValueBD{}$ \\
Unrestricted / refit changed-only & \AutoIwiMechanismsAppendixValueBE{} & $\AutoIwiMechanismsAppendixValueBF{}$ & $[\AutoIwiMechanismsAppendixValueBG{}, \AutoIwiMechanismsAppendixValueBH{}]$ & $\AutoIwiMechanismsAppendixValueBI{}$ \\
Restricted / frozen & \AutoIwiMechanismsAppendixValueBJ{} & $\AutoIwiMechanismsAppendixValueBK{}$ & $[\AutoIwiMechanismsAppendixValueBL{}, \AutoIwiMechanismsAppendixValueBM{}]$ & $\AutoIwiMechanismsAppendixValueBN{}$ \\
Restricted / refit & \AutoIwiMechanismsAppendixValueBO{} & $\AutoIwiMechanismsAppendixValueBP{}$ & $[\AutoIwiMechanismsAppendixValueBQ{}, \AutoIwiMechanismsAppendixValueBR{}]$ & $\AutoIwiMechanismsAppendixValueBS{}$ \\
Restricted / frozen changed-only & \AutoIwiMechanismsAppendixValueBT{} & $\AutoIwiMechanismsAppendixValueBU{}$ & $[\AutoIwiMechanismsAppendixValueBV{}, \AutoIwiMechanismsAppendixValueBW{}]$ & $\AutoIwiMechanismsAppendixValueBX{}$ \\
Restricted / refit changed-only & \AutoIwiMechanismsAppendixValueBY{} & $\AutoIwiMechanismsAppendixValueBZ{}$ & $[\AutoIwiMechanismsAppendixValueCA{}, \AutoIwiMechanismsAppendixValueCB{}]$ & $\AutoIwiMechanismsAppendixValueCC{}$ \\
\bottomrule
\end{tabular}
\end{table}

\begin{table}[htbp]
\centering\small\setlength{\tabcolsep}{4pt}
\caption{Spatial cross-model alignment (Kimi K3 vs.\ GLM-5.2) across OpenAI large, OpenAI small, and independent 768-d MPNet encoders on the \IwiReasoningSampleN{}-location sample. Values report standard (biased) linear CKA with a country-preserving permutation null, yielding higher finite-sample baselines than Eq.~\eqref{eq:align-ucka}'s unbiased uCKA under matched cyclic derangements in Table~\ref{tab:align-v2-text}.}
\label{tab:mechanism-cka}
\begin{tabular}{llrrrr}
\toprule
Encoder & Channel & Raw CKA & Adjusted CKA & Null Mean & Null \AutoIwiMechanismsAppendixValueCI{}\% \\
\midrule
OpenAI large & Description & \AutoIwiMechanismsAppendixValueCJ{} & \AutoIwiMechanismsAppendixValueCK{} & \AutoIwiMechanismsAppendixValueCL{} & \AutoIwiMechanismsAppendixValueCM{} \\
OpenAI large & Reasoning & \AutoIwiMechanismsAppendixValueCN{} & \AutoIwiMechanismsAppendixValueCO{} & \AutoIwiMechanismsAppendixValueCP{} & \AutoIwiMechanismsAppendixValueCQ{} \\
OpenAI small & Description & \AutoIwiMechanismsAppendixValueCR{} & \AutoIwiMechanismsAppendixValueCS{} & \AutoIwiMechanismsAppendixValueCT{} & \AutoIwiMechanismsAppendixValueCU{} \\
OpenAI small & Reasoning & \AutoIwiMechanismsAppendixValueCV{} & \AutoIwiMechanismsAppendixValueCW{} & \AutoIwiMechanismsAppendixValueCX{} & \AutoIwiMechanismsAppendixValueCY{} \\
MPNet & Description & \AutoIwiMechanismsAppendixValueCZ{} & \AutoIwiMechanismsAppendixValueDA{} & \AutoIwiMechanismsAppendixValueDB{} & \AutoIwiMechanismsAppendixValueDC{} \\
MPNet & Reasoning & \AutoIwiMechanismsAppendixValueDD{} & \AutoIwiMechanismsAppendixValueDE{} & \AutoIwiMechanismsAppendixValueDF{} & \AutoIwiMechanismsAppendixValueDG{} \\
\bottomrule
\end{tabular}
\end{table}

\begin{table}[htbp]
\centering\small\setlength{\tabcolsep}{4pt}
\caption{Frozen cross-model decoding on identical sampled spatial observations (own vs.\ cross transfer using the same source predictor).}
\label{tab:mechanism-transfer}
\begin{tabular}{lllrrr}
\toprule
Encoder & Channel & Direction & Own $R^2$ & Cross $R^2$ & Cross RMSE \\
\midrule
OpenAI large & Description & Kimi $\to$ GLM-5.2 & \AutoIwiMechanismsAppendixValueDH{} & \AutoIwiMechanismsAppendixValueDI{} & \AutoIwiMechanismsAppendixValueDJ{} \\
OpenAI large & Description & GLM-5.2 $\to$ Kimi & \AutoIwiMechanismsAppendixValueDK{} & \AutoIwiMechanismsAppendixValueDL{} & \AutoIwiMechanismsAppendixValueDM{} \\
OpenAI large & Reasoning & Kimi $\to$ GLM-5.2 & \AutoIwiMechanismsAppendixValueDN{} & \AutoIwiMechanismsAppendixValueDO{} & \AutoIwiMechanismsAppendixValueDP{} \\
OpenAI large & Reasoning & GLM-5.2 $\to$ Kimi & \AutoIwiMechanismsAppendixValueDQ{} & \AutoIwiMechanismsAppendixValueDR{} & \AutoIwiMechanismsAppendixValueDS{} \\
OpenAI small & Description & Kimi $\to$ GLM-5.2 & \AutoIwiMechanismsAppendixValueDT{} & \AutoIwiMechanismsAppendixValueDU{} & \AutoIwiMechanismsAppendixValueDV{} \\
OpenAI small & Description & GLM-5.2 $\to$ Kimi & \AutoIwiMechanismsAppendixValueDW{} & \AutoIwiMechanismsAppendixValueDX{} & \AutoIwiMechanismsAppendixValueDY{} \\
OpenAI small & Reasoning & Kimi $\to$ GLM-5.2 & \AutoIwiMechanismsAppendixValueDZ{} & \AutoIwiMechanismsAppendixValueEA{} & \AutoIwiMechanismsAppendixValueEB{} \\
OpenAI small & Reasoning & GLM-5.2 $\to$ Kimi & \AutoIwiMechanismsAppendixValueEC{} & \AutoIwiMechanismsAppendixValueED{} & \AutoIwiMechanismsAppendixValueEE{} \\
MPNet & Description & Kimi $\to$ GLM-5.2 & \AutoIwiMechanismsAppendixValueEF{} & \AutoIwiMechanismsAppendixValueEG{} & \AutoIwiMechanismsAppendixValueEH{} \\
MPNet & Description & GLM-5.2 $\to$ Kimi & \AutoIwiMechanismsAppendixValueEI{} & \AutoIwiMechanismsAppendixValueEJ{} & \AutoIwiMechanismsAppendixValueEK{} \\
MPNet & Reasoning & Kimi $\to$ GLM-5.2 & \AutoIwiMechanismsAppendixValueEL{} & \AutoIwiMechanismsAppendixValueEM{} & \AutoIwiMechanismsAppendixValueEN{} \\
MPNet & Reasoning & GLM-5.2 $\to$ Kimi & \AutoIwiMechanismsAppendixValueEO{} & \AutoIwiMechanismsAppendixValueEP{} & \AutoIwiMechanismsAppendixValueEQ{} \\
\bottomrule
\end{tabular}
\end{table}

\begin{table}[htbp]
\centering\small\setlength{\tabcolsep}{4pt}
\caption{Identifier-masking sensitivities on the sampled spatial cohort (averaging the two source-model transfer directions per encoder; Panel A reports standard biased linear CKA as in Table~\ref{tab:mechanism-cka}) and full-cohort cross-model description transfer using shared OpenAI embeddings.}
\label{tab:mechanism-masks}
\label{tab:mechanism-full-transfer}
\begin{tabular}{llrrr}
\toprule
\multicolumn{5}{l}{\textbf{Panel A: Identifier Masking on \IwiReasoningSampleN{}-Location Sample (Kimi K3 $\leftrightarrow$ GLM-5.2)}} \\
Encoder & Description View & Own $R^2$ & Cross $R^2$ & Adjusted CKA \\
\midrule
OpenAI large & Original & \AutoIwiMechanismsAppendixValueER{} & \AutoIwiMechanismsAppendixValueES{} & \AutoIwiMechanismsAppendixValueET{} \\
OpenAI large & Location masked & \AutoIwiMechanismsAppendixValueEU{} & \AutoIwiMechanismsAppendixValueEV{} & \AutoIwiMechanismsAppendixValueEW{} \\
OpenAI large & Year masked & \AutoIwiMechanismsAppendixValueEX{} & \AutoIwiMechanismsAppendixValueEY{} & \AutoIwiMechanismsAppendixValueEZ{} \\
OpenAI large & Broad redaction & \AutoIwiMechanismsAppendixValueFA{} & \AutoIwiMechanismsAppendixValueFB{} & \AutoIwiMechanismsAppendixValueFC{} \\
MPNet & Original & \AutoIwiMechanismsAppendixValueFD{} & \AutoIwiMechanismsAppendixValueFE{} & \AutoIwiMechanismsAppendixValueFF{} \\
MPNet & Location masked & \AutoIwiMechanismsAppendixValueFG{} & \AutoIwiMechanismsAppendixValueFH{} & \AutoIwiMechanismsAppendixValueFI{} \\
MPNet & Year masked & \AutoIwiMechanismsAppendixValueFJ{} & \AutoIwiMechanismsAppendixValueFK{} & \AutoIwiMechanismsAppendixValueFL{} \\
MPNet & Broad redaction & \AutoIwiMechanismsAppendixValueFM{} & \AutoIwiMechanismsAppendixValueFN{} & \AutoIwiMechanismsAppendixValueFO{} \\
\addlinespace
\multicolumn{5}{l}{\textbf{Panel B: Full-Cohort Frozen Description Transfer (Shared OpenAI Embeddings)}} \\
Source Model & Target Text & Random $R^2$ & Spatial $R^2$ & Spatial RMSE \\
\midrule
Kimi K3 & Kimi / GLM-5.2 / GPT-5.4 mini & \AutoIwiMechanismsAppendixValueFP{} / \AutoIwiMechanismsAppendixValueFS{} / \AutoIwiMechanismsAppendixValueFV{} & \AutoIwiMechanismsAppendixValueFQ{} / \AutoIwiMechanismsAppendixValueFT{} / \AutoIwiMechanismsAppendixValueFW{} & \AutoIwiMechanismsAppendixValueFR{} / \AutoIwiMechanismsAppendixValueFU{} / \AutoIwiMechanismsAppendixValueFX{} \\
GLM-5.2 & Kimi / GLM-5.2 / GPT-5.4 mini & \AutoIwiMechanismsAppendixValueFY{} / \AutoIwiMechanismsAppendixValueGB{} / \AutoIwiMechanismsAppendixValueGE{} & \AutoIwiMechanismsAppendixValueFZ{} / \AutoIwiMechanismsAppendixValueGC{} / \AutoIwiMechanismsAppendixValueGF{} & \AutoIwiMechanismsAppendixValueGA{} / \AutoIwiMechanismsAppendixValueGD{} / \AutoIwiMechanismsAppendixValueGG{} \\
GPT-5.4 mini & Kimi / GLM-5.2 / GPT-5.4 mini & \AutoIwiMechanismsAppendixValueGH{} / \AutoIwiMechanismsAppendixValueGK{} / \AutoIwiMechanismsAppendixValueGN{} & \AutoIwiMechanismsAppendixValueGI{} / \AutoIwiMechanismsAppendixValueGL{} / \AutoIwiMechanismsAppendixValueGO{} & \AutoIwiMechanismsAppendixValueGJ{} / \AutoIwiMechanismsAppendixValueGM{} / \AutoIwiMechanismsAppendixValueGP{} \\
\bottomrule
\end{tabular}
\end{table}

\clearpage
\subsection{Multi-Metric Cross-Modal and Cross-Model Alignment}\label{app:align}

Here we document the full mathematical definitions of the four alignment metrics summarized in Section~\ref{sec:robustness-align}. Across matched non-singleton test strata, we assemble held-out embedding matrices $(\mathbf{X},\mathbf{Y}) \in \mathbb{R}^{n\times d_x}\times\mathbb{R}^{n\times d_y}$ alongside their corresponding training-fold embedding matrices $(\mathbf{X}_{\mathrm{tr}},\mathbf{Y}_{\mathrm{tr}})$. We standardize every matrix column using the training-fold means and standard deviations, and we order the two modalities so that $d_x \ge d_y$ without loss of generality. For nuisance-adjusted comparisons, we standardize each non-intercept nuisance covariate on the training fold and add $10^{-6}\mathbf{I}$ to $\mathbf{Z}_{\mathrm{tr}}^\top\mathbf{Z}_{\mathrm{tr}}$ before fitting the coefficients. We use those coefficients to obtain the training and test residuals,
\begin{equation}\label{eq:align-nuisance}
\tilde{\mathbf{X}} = \mathbf{X} - \mathbf{Z}\widehat{\boldsymbol{\Gamma}}_x, \qquad
\tilde{\mathbf{Y}} = \mathbf{Y} - \mathbf{Z}\widehat{\boldsymbol{\Gamma}}_y, \qquad
\tilde{\mathbf{X}}_{\mathrm{tr}} = \mathbf{X}_{\mathrm{tr}} - \mathbf{Z}_{\mathrm{tr}}\widehat{\boldsymbol{\Gamma}}_x, \qquad
\tilde{\mathbf{Y}}_{\mathrm{tr}} = \mathbf{Y}_{\mathrm{tr}} - \mathbf{Z}_{\mathrm{tr}}\widehat{\boldsymbol{\Gamma}}_y.
\end{equation}
Here, the nuisance matrices $\mathbf{Z}$ and $\mathbf{Z}_{\mathrm{tr}}$ encode country indicators, survey year, quadratic coordinates, rural status, and $\log(1+\text{text bytes})$. We average that text-length covariate across paired texts in text-to-text tests and omit it for malaria direct justifications and location prompts. We write $\operatorname{norm}(\cdot)$ for $\ell_2$-row normalization (subscript $\mathrm{u}$) and $\mathcal{M} \subseteq \{1,\dots,n\}$ for a deterministic held-out subset of size $m=\min(n,1{,}000)$, and write $\mathcal{M}^\ast$ for the subset of $\mathcal{M}$ whose stratum contains at least two sampled records; we compute both observed and null neighborhood statistics on $\mathcal{M}^\ast$.
\begin{enumerate}
  \item \textbf{Orthogonal Procrustes cross-modal retrieval (R@$k$) \citep{balestriero2026jepa}.} First, we compute the thin SVD $\mathbf{X}_{\mathrm{tr,u}}^\top \mathbf{Y}_{\mathrm{tr,u}} = \mathbf{P}\mathbf{D}\mathbf{R}^\top$ on the training fold and fit the semi-orthogonal linear map $\widehat{\mathbf{Q}}\in\mathbb{R}^{d_x\times d_y}$ (with $\widehat{\mathbf{Q}}^\top\widehat{\mathbf{Q}}=\mathbf{I}_{d_y}$) that best aligns the two embedding spaces:
  \begin{subequations}\label{eq:align-procrustes}
  \begin{equation}\label{eq:align-procrustes-map}
  \widehat{\mathbf{Q}} = \arg\max_{\mathbf{Q}^\top\mathbf{Q}=\mathbf{I}_{d_y}} \operatorname{tr}\!\bigl((\mathbf{X}_{\mathrm{tr,u}}\mathbf{Q})^\top \mathbf{Y}_{\mathrm{tr,u}}\bigr) = \arg\min_{\mathbf{Q}^\top\mathbf{Q}=\mathbf{I}_{d_y}} \left\|\mathbf{Y}_{\mathrm{tr,u}}\mathbf{Q}^\top - \mathbf{X}_{\mathrm{tr,u}}\right\|_F^2 = \mathbf{P}\mathbf{R}^\top.
  \end{equation}
  Next, we apply $\widehat{\mathbf{Q}}$ (selected from the common optimizer set in Equation~\eqref{eq:align-procrustes-map}) to the held-out subset $\mathcal{M}$ to form the cross-modal similarity matrix $\mathbf{S} = \operatorname{norm}(\mathbf{X}_{\mathcal{M},\mathrm{u}}\widehat{\mathbf{Q}})\mathbf{Y}_{\mathcal{M},\mathrm{u}}^\top \in \mathbb{R}^{m\times m}$. Finally, we compute bidirectional top-$k$ retrieval (where rank~1 denotes the largest similarity) and report top-1 accuracy ($100\,\mathrm{R@}1$, in \%):
  \begin{equation}\label{eq:align-procrustes-rk}
  \mathrm{R@}k = \frac{1}{2m}\sum_{i=1}^{m}\Bigl(\mathbb{I}\bigl[\mathrm{rank}(S_{ii}; \{S_{ij}\}_{j=1}^m) \le k\bigr] + \mathbb{I}\bigl[\mathrm{rank}(S_{ii}; \{S_{ji}\}_{j=1}^m) \le k\bigr]\Bigr).
  \end{equation}
  \end{subequations}

  \item \textbf{Mutual $k$-nearest-neighbor overlap (m$k$-NN) \citep{huh2024,balestriero2026jepa}.} We let $\mathcal{N}_k^{X}(i)$ and $\mathcal{N}_k^{Y}(i)$ denote the $k=10$ cosine nearest neighbors of unit $i \in \mathcal{M}^\ast$ (excluding $i$ itself) within $\mathbf{X}_{\mathcal{M}^\ast}$ and $\mathbf{Y}_{\mathcal{M}^\ast}$, and we compute their average neighborhood overlap as
  \begin{equation}\label{eq:align-mknn}
  \mathrm{m}k\text{-NN}(\mathbf{X}_{\mathcal{M}^\ast},\mathbf{Y}_{\mathcal{M}^\ast}) = \frac{1}{|\mathcal{M}^\ast|}\sum_{i \in \mathcal{M}^\ast}\frac{\left|\mathcal{N}_k^{X}(i) \cap \mathcal{N}_k^{Y}(i)\right|}{k}.
  \end{equation}

  \item \textbf{Unbiased linear centered kernel alignment (uCKA) \citep{song2012hsic,kornblith2019}.} We evaluate uCKA on all $n$ held-out rows when $n \le 3{,}500$, and otherwise use the non-singleton subset $\mathcal{M}^\ast$ (setting $n\leftarrow |\mathcal{M}^\ast|$). Next, we center the matrices as $\mathbf{X}_c = (\mathbf{I}_n - \tfrac{1}{n}\mathbf{1}\mathbf{1}^\top)\mathbf{X}$ and $\mathbf{Y}_c = (\mathbf{I}_n - \tfrac{1}{n}\mathbf{1}\mathbf{1}^\top)\mathbf{Y}$, then form the linear Gram matrices $\mathbf{K}=\mathbf{X}_c\mathbf{X}_c^\top$ and $\mathbf{L}=\mathbf{Y}_c\mathbf{Y}_c^\top$ along with their zero-diagonal counterparts $\mathbf{K}_0 = \mathbf{K}-\operatorname{Diag}(\mathbf{K})$ and $\mathbf{L}_0 = \mathbf{L}-\operatorname{Diag}(\mathbf{L})$. From $\mathbf{K}_0$ and $\mathbf{L}_0$ (requiring $n\ge 4$ and positive self-HSIC terms), we compute the unbiased Hilbert--Schmidt Independence Criterion and their normalized ratio uCKA as
  \begin{equation}\label{eq:align-ucka}
  \begin{aligned}
  \widehat{\mathrm{HSIC}}_u(\mathbf{K},\mathbf{L}) &= \frac{1}{n(n-3)}\!\left[\operatorname{tr}(\mathbf{K}_0\mathbf{L}_0) + \frac{(\mathbf{1}^\top\mathbf{K}_0\mathbf{1})(\mathbf{1}^\top\mathbf{L}_0\mathbf{1})}{(n-1)(n-2)} - \frac{2}{n-2}\,\mathbf{1}^\top\mathbf{K}_0\mathbf{L}_0\mathbf{1}\right], \\
  \mathrm{uCKA}(\mathbf{X},\mathbf{Y}) &= \frac{\widehat{\mathrm{HSIC}}_u(\mathbf{K},\mathbf{L})}{\sqrt{\widehat{\mathrm{HSIC}}_u(\mathbf{K},\mathbf{K})\,\widehat{\mathrm{HSIC}}_u(\mathbf{L},\mathbf{L})}}.
  \end{aligned}
  \end{equation}

  \item \textbf{Regularized CCA median paired cosine similarity \citep{hotelling1936cca,v1}.} We first compute the column-centered training covariances $(\widehat{\boldsymbol{\Sigma}}_{xx},\widehat{\boldsymbol{\Sigma}}_{yy},\widehat{\boldsymbol{\Sigma}}_{xy})$ and regularize the two within-modality blocks as $\widehat{\boldsymbol{\Sigma}}_{xx,\lambda}=\widehat{\boldsymbol{\Sigma}}_{xx}+\lambda\mathbf{I}_{d_x}$ and $\widehat{\boldsymbol{\Sigma}}_{yy,\lambda}=\widehat{\boldsymbol{\Sigma}}_{yy}+\lambda\mathbf{I}_{d_y}$ with $\lambda=0.1$. We then extract the top $r=32$ left and right singular vectors $(\widehat{\mathbf{U}}_r,\widehat{\mathbf{V}}_r)$ of the whitened cross-covariance matrix $\widehat{\boldsymbol{\Sigma}}_{xx,\lambda}^{-1/2}\widehat{\boldsymbol{\Sigma}}_{xy}\widehat{\boldsymbol{\Sigma}}_{yy,\lambda}^{-1/2}$. We form the canonical projections $\widehat{\mathbf{W}}_x=\widehat{\boldsymbol{\Sigma}}_{xx,\lambda}^{-1/2}\widehat{\mathbf{U}}_r$ and $\widehat{\mathbf{W}}_y=\widehat{\boldsymbol{\Sigma}}_{yy,\lambda}^{-1/2}\widehat{\mathbf{V}}_r$, map each centered held-out observation to canonical variates $\mathbf{u}_i = \widehat{\mathbf{W}}_x^\top \mathbf{x}_{i,c}$ and $\mathbf{v}_i = \widehat{\mathbf{W}}_y^\top \mathbf{y}_{i,c}$, and compute the median paired cosine similarity as
  \begin{equation}\label{eq:align-cca}
  \mathrm{CCA}_{\mathrm{med}}(\mathbf{X},\mathbf{Y}) = \operatorname{median}_{i=1,\dots,n}\,\frac{\mathbf{u}_i^\top \mathbf{v}_i}{\|\mathbf{u}_i\|_2\,\|\mathbf{v}_i\|_2}.
  \end{equation}
\end{enumerate}

In Tables~\ref{tab:align-v2-eo}--\ref{tab:align-v2-text}, we report raw and residualized alignment scores alongside each row's final pool sizes. For Procrustes retrieval, we permute donors across the full eligible stratum before scoring the sampled queries; for neighbor overlap and uCKA, we draw 99 distinct-partner permutations strictly within the final metric pool. On forward-time malaria transfer with the large encoder, for example, we retain \AlignMalGptForwardKernelN{} adjusted records for GPT justifications, obtaining $\mathrm{uCKA}=\AlignMalGptForwardKernelObs{}$ against a matched null mean of \AlignMalGptForwardKernelNull{} (add-one upper-tail fraction \AlignMalGptForwardKernelTail{}). For IWI, we fit the alignment maps on \AutoIwiMultimodalValueH{} complete spatial-training locations and retain \AlignIwiSpatialEligible{} of \AutoIwiMultimodalValueI{} spatial-test locations (\AlignIwiForwardEligible{} in forward-time transfer) that share a stratum with another test location; for cross-model text alignment, \AlignTxtN{} test locations share a country with at least one other test location. Finally, we report the separate MPNet sensitivity check using biased linear CKA in Table~\ref{tab:mechanism-cka}.

\begin{table}[htbp]
\centering\footnotesize\setlength{\tabcolsep}{3pt}
\caption{Satellite--text alignment on the primary encoders. We report eligible test, neighbor-pool, and kernel-pool counts ($n/n_{\rm NN}/n_K$), score retrieval on up to 1,000 queries, and show 99-permutation matched null means in parentheses.}\label{tab:align-v2-eo}
\resizebox{\linewidth}{!}{\begin{tabular}{llrrrrr}
\toprule
Channel & Inputs & $n/n_{\rm NN}/n_K$ & R@1 & m10-NN & uCKA & CCA \\
\midrule
\multicolumn{7}{l}{\textbf{IWI, Spatial cells}} \\
Direct Kimi K3 & Raw & \AutoAlignPrimaryAARawValueA{}/\AutoAlignPrimaryAARawValueB{}/\AutoAlignPrimaryAARawValueC{} & \AutoAlignPrimaryAARawValueD{}\% (\AutoAlignPrimaryAARawValueE{}\%) & \AutoAlignPrimaryAARawValueF{} (\AutoAlignPrimaryAARawValueG{}) & \AutoAlignPrimaryAARawValueH{} (\AutoAlignPrimaryAARawValueI{}) & \AutoAlignPrimaryAARawValueJ{} (\AutoAlignPrimaryAARawValueK{}) \\
 & Residualized & \AutoAlignPrimaryAAAdjustedValueA{}/\AutoAlignPrimaryAAAdjustedValueB{}/\AutoAlignPrimaryAAAdjustedValueC{} & \AutoAlignPrimaryAAAdjustedValueD{}\% (\AutoAlignPrimaryAAAdjustedValueE{}\%) & \AutoAlignPrimaryAAAdjustedValueF{} (\AutoAlignPrimaryAAAdjustedValueG{}) & \AutoAlignPrimaryAAAdjustedValueH{} (\AutoAlignPrimaryAAAdjustedValueI{}) & \AutoAlignPrimaryAAAdjustedValueJ{} (\AutoAlignPrimaryAAAdjustedValueK{}) \\
Unrestricted justification & Raw & \AutoAlignPrimaryABRawValueA{}/\AutoAlignPrimaryABRawValueB{}/\AutoAlignPrimaryABRawValueC{} & \AutoAlignPrimaryABRawValueD{}\% (\AutoAlignPrimaryABRawValueE{}\%) & \AutoAlignPrimaryABRawValueF{} (\AutoAlignPrimaryABRawValueG{}) & \AutoAlignPrimaryABRawValueH{} (\AutoAlignPrimaryABRawValueI{}) & \AutoAlignPrimaryABRawValueJ{} (\AutoAlignPrimaryABRawValueK{}) \\
 & Residualized & \AutoAlignPrimaryABAdjustedValueA{}/\AutoAlignPrimaryABAdjustedValueB{}/\AutoAlignPrimaryABAdjustedValueC{} & \AutoAlignPrimaryABAdjustedValueD{}\% (\AutoAlignPrimaryABAdjustedValueE{}\%) & \AutoAlignPrimaryABAdjustedValueF{} (\AutoAlignPrimaryABAdjustedValueG{}) & \AutoAlignPrimaryABAdjustedValueH{} (\AutoAlignPrimaryABAdjustedValueI{}) & \AutoAlignPrimaryABAdjustedValueJ{} (\AutoAlignPrimaryABAdjustedValueK{}) \\
Filtered justification & Raw & \AutoAlignPrimaryACRawValueA{}/\AutoAlignPrimaryACRawValueB{}/\AutoAlignPrimaryACRawValueC{} & \AutoAlignPrimaryACRawValueD{}\% (\AutoAlignPrimaryACRawValueE{}\%) & \AutoAlignPrimaryACRawValueF{} (\AutoAlignPrimaryACRawValueG{}) & \AutoAlignPrimaryACRawValueH{} (\AutoAlignPrimaryACRawValueI{}) & \AutoAlignPrimaryACRawValueJ{} (\AutoAlignPrimaryACRawValueK{}) \\
 & Residualized & \AutoAlignPrimaryACAdjustedValueA{}/\AutoAlignPrimaryACAdjustedValueB{}/\AutoAlignPrimaryACAdjustedValueC{} & \AutoAlignPrimaryACAdjustedValueD{}\% (\AutoAlignPrimaryACAdjustedValueE{}\%) & \AutoAlignPrimaryACAdjustedValueF{} (\AutoAlignPrimaryACAdjustedValueG{}) & \AutoAlignPrimaryACAdjustedValueH{} (\AutoAlignPrimaryACAdjustedValueI{}) & \AutoAlignPrimaryACAdjustedValueJ{} (\AutoAlignPrimaryACAdjustedValueK{}) \\
Location--year prompt & Raw & \AutoAlignPrimaryADRawValueA{}/\AutoAlignPrimaryADRawValueB{}/\AutoAlignPrimaryADRawValueC{} & \AutoAlignPrimaryADRawValueD{}\% (\AutoAlignPrimaryADRawValueE{}\%) & \AutoAlignPrimaryADRawValueF{} (\AutoAlignPrimaryADRawValueG{}) & \AutoAlignPrimaryADRawValueH{} (\AutoAlignPrimaryADRawValueI{}) & \AutoAlignPrimaryADRawValueJ{} (\AutoAlignPrimaryADRawValueK{}) \\
 & Residualized & \AutoAlignPrimaryADAdjustedValueA{}/\AutoAlignPrimaryADAdjustedValueB{}/\AutoAlignPrimaryADAdjustedValueC{} & \AutoAlignPrimaryADAdjustedValueD{}\% (\AutoAlignPrimaryADAdjustedValueE{}\%) & \AutoAlignPrimaryADAdjustedValueF{} (\AutoAlignPrimaryADAdjustedValueG{}) & \AutoAlignPrimaryADAdjustedValueH{} (\AutoAlignPrimaryADAdjustedValueI{}) & \AutoAlignPrimaryADAdjustedValueJ{} (\AutoAlignPrimaryADAdjustedValueK{}) \\
\addlinespace
\multicolumn{7}{l}{\textbf{IWI, Forward years}} \\
Direct Kimi K3 & Raw & \AutoAlignPrimaryBARawValueA{}/\AutoAlignPrimaryBARawValueB{}/\AutoAlignPrimaryBARawValueC{} & \AutoAlignPrimaryBARawValueD{}\% (\AutoAlignPrimaryBARawValueE{}\%) & \AutoAlignPrimaryBARawValueF{} (\AutoAlignPrimaryBARawValueG{}) & \AutoAlignPrimaryBARawValueH{} (\AutoAlignPrimaryBARawValueI{}) & \AutoAlignPrimaryBARawValueJ{} (\AutoAlignPrimaryBARawValueK{}) \\
 & Residualized & \AutoAlignPrimaryBAAdjustedValueA{}/\AutoAlignPrimaryBAAdjustedValueB{}/\AutoAlignPrimaryBAAdjustedValueC{} & \AutoAlignPrimaryBAAdjustedValueD{}\% (\AutoAlignPrimaryBAAdjustedValueE{}\%) & \AutoAlignPrimaryBAAdjustedValueF{} (\AutoAlignPrimaryBAAdjustedValueG{}) & \AutoAlignPrimaryBAAdjustedValueH{} (\AutoAlignPrimaryBAAdjustedValueI{}) & \AutoAlignPrimaryBAAdjustedValueJ{} (\AutoAlignPrimaryBAAdjustedValueK{}) \\
Unrestricted justification & Raw & \AutoAlignPrimaryBBRawValueA{}/\AutoAlignPrimaryBBRawValueB{}/\AutoAlignPrimaryBBRawValueC{} & \AutoAlignPrimaryBBRawValueD{}\% (\AutoAlignPrimaryBBRawValueE{}\%) & \AutoAlignPrimaryBBRawValueF{} (\AutoAlignPrimaryBBRawValueG{}) & \AutoAlignPrimaryBBRawValueH{} (\AutoAlignPrimaryBBRawValueI{}) & \AutoAlignPrimaryBBRawValueJ{} (\AutoAlignPrimaryBBRawValueK{}) \\
 & Residualized & \AutoAlignPrimaryBBAdjustedValueA{}/\AutoAlignPrimaryBBAdjustedValueB{}/\AutoAlignPrimaryBBAdjustedValueC{} & \AutoAlignPrimaryBBAdjustedValueD{}\% (\AutoAlignPrimaryBBAdjustedValueE{}\%) & \AutoAlignPrimaryBBAdjustedValueF{} (\AutoAlignPrimaryBBAdjustedValueG{}) & \AutoAlignPrimaryBBAdjustedValueH{} (\AutoAlignPrimaryBBAdjustedValueI{}) & \AutoAlignPrimaryBBAdjustedValueJ{} (\AutoAlignPrimaryBBAdjustedValueK{}) \\
Filtered justification & Raw & \AutoAlignPrimaryBCRawValueA{}/\AutoAlignPrimaryBCRawValueB{}/\AutoAlignPrimaryBCRawValueC{} & \AutoAlignPrimaryBCRawValueD{}\% (\AutoAlignPrimaryBCRawValueE{}\%) & \AutoAlignPrimaryBCRawValueF{} (\AutoAlignPrimaryBCRawValueG{}) & \AutoAlignPrimaryBCRawValueH{} (\AutoAlignPrimaryBCRawValueI{}) & \AutoAlignPrimaryBCRawValueJ{} (\AutoAlignPrimaryBCRawValueK{}) \\
 & Residualized & \AutoAlignPrimaryBCAdjustedValueA{}/\AutoAlignPrimaryBCAdjustedValueB{}/\AutoAlignPrimaryBCAdjustedValueC{} & \AutoAlignPrimaryBCAdjustedValueD{}\% (\AutoAlignPrimaryBCAdjustedValueE{}\%) & \AutoAlignPrimaryBCAdjustedValueF{} (\AutoAlignPrimaryBCAdjustedValueG{}) & \AutoAlignPrimaryBCAdjustedValueH{} (\AutoAlignPrimaryBCAdjustedValueI{}) & \AutoAlignPrimaryBCAdjustedValueJ{} (\AutoAlignPrimaryBCAdjustedValueK{}) \\
Location--year prompt & Raw & \AutoAlignPrimaryBDRawValueA{}/\AutoAlignPrimaryBDRawValueB{}/\AutoAlignPrimaryBDRawValueC{} & \AutoAlignPrimaryBDRawValueD{}\% (\AutoAlignPrimaryBDRawValueE{}\%) & \AutoAlignPrimaryBDRawValueF{} (\AutoAlignPrimaryBDRawValueG{}) & \AutoAlignPrimaryBDRawValueH{} (\AutoAlignPrimaryBDRawValueI{}) & \AutoAlignPrimaryBDRawValueJ{} (\AutoAlignPrimaryBDRawValueK{}) \\
 & Residualized & \AutoAlignPrimaryBDAdjustedValueA{}/\AutoAlignPrimaryBDAdjustedValueB{}/\AutoAlignPrimaryBDAdjustedValueC{} & \AutoAlignPrimaryBDAdjustedValueD{}\% (\AutoAlignPrimaryBDAdjustedValueE{}\%) & \AutoAlignPrimaryBDAdjustedValueF{} (\AutoAlignPrimaryBDAdjustedValueG{}) & \AutoAlignPrimaryBDAdjustedValueH{} (\AutoAlignPrimaryBDAdjustedValueI{}) & \AutoAlignPrimaryBDAdjustedValueJ{} (\AutoAlignPrimaryBDAdjustedValueK{}) \\
\addlinespace
\multicolumn{7}{l}{\textbf{Malaria, Spatial cells}} \\
GPT-5.4 mini on justification & Raw & \AutoAlignPrimaryCARawValueA{}/\AutoAlignPrimaryCARawValueB{}/\AutoAlignPrimaryCARawValueC{} & \AutoAlignPrimaryCARawValueD{}\% (\AutoAlignPrimaryCARawValueE{}\%) & \AutoAlignPrimaryCARawValueF{} (\AutoAlignPrimaryCARawValueG{}) & \AutoAlignPrimaryCARawValueH{} (\AutoAlignPrimaryCARawValueI{}) & \AutoAlignPrimaryCARawValueJ{} (\AutoAlignPrimaryCARawValueK{}) \\
 & Residualized & \AutoAlignPrimaryCAAdjustedValueA{}/\AutoAlignPrimaryCAAdjustedValueB{}/\AutoAlignPrimaryCAAdjustedValueC{} & \AutoAlignPrimaryCAAdjustedValueD{}\% (\AutoAlignPrimaryCAAdjustedValueE{}\%) & \AutoAlignPrimaryCAAdjustedValueF{} (\AutoAlignPrimaryCAAdjustedValueG{}) & \AutoAlignPrimaryCAAdjustedValueH{} (\AutoAlignPrimaryCAAdjustedValueI{}) & \AutoAlignPrimaryCAAdjustedValueJ{} (\AutoAlignPrimaryCAAdjustedValueK{}) \\
Unrestricted justification & Raw & \AutoAlignPrimaryCBRawValueA{}/\AutoAlignPrimaryCBRawValueB{}/\AutoAlignPrimaryCBRawValueC{} & \AutoAlignPrimaryCBRawValueD{}\% (\AutoAlignPrimaryCBRawValueE{}\%) & \AutoAlignPrimaryCBRawValueF{} (\AutoAlignPrimaryCBRawValueG{}) & \AutoAlignPrimaryCBRawValueH{} (\AutoAlignPrimaryCBRawValueI{}) & \AutoAlignPrimaryCBRawValueJ{} (\AutoAlignPrimaryCBRawValueK{}) \\
 & Residualized & \AutoAlignPrimaryCBAdjustedValueA{}/\AutoAlignPrimaryCBAdjustedValueB{}/\AutoAlignPrimaryCBAdjustedValueC{} & \AutoAlignPrimaryCBAdjustedValueD{}\% (\AutoAlignPrimaryCBAdjustedValueE{}\%) & \AutoAlignPrimaryCBAdjustedValueF{} (\AutoAlignPrimaryCBAdjustedValueG{}) & \AutoAlignPrimaryCBAdjustedValueH{} (\AutoAlignPrimaryCBAdjustedValueI{}) & \AutoAlignPrimaryCBAdjustedValueJ{} (\AutoAlignPrimaryCBAdjustedValueK{}) \\
Filtered justification & Raw & \AutoAlignPrimaryCCRawValueA{}/\AutoAlignPrimaryCCRawValueB{}/\AutoAlignPrimaryCCRawValueC{} & \AutoAlignPrimaryCCRawValueD{}\% (\AutoAlignPrimaryCCRawValueE{}\%) & \AutoAlignPrimaryCCRawValueF{} (\AutoAlignPrimaryCCRawValueG{}) & \AutoAlignPrimaryCCRawValueH{} (\AutoAlignPrimaryCCRawValueI{}) & \AutoAlignPrimaryCCRawValueJ{} (\AutoAlignPrimaryCCRawValueK{}) \\
 & Residualized & \AutoAlignPrimaryCCAdjustedValueA{}/\AutoAlignPrimaryCCAdjustedValueB{}/\AutoAlignPrimaryCCAdjustedValueC{} & \AutoAlignPrimaryCCAdjustedValueD{}\% (\AutoAlignPrimaryCCAdjustedValueE{}\%) & \AutoAlignPrimaryCCAdjustedValueF{} (\AutoAlignPrimaryCCAdjustedValueG{}) & \AutoAlignPrimaryCCAdjustedValueH{} (\AutoAlignPrimaryCCAdjustedValueI{}) & \AutoAlignPrimaryCCAdjustedValueJ{} (\AutoAlignPrimaryCCAdjustedValueK{}) \\
Location--year prompt & Raw & \AutoAlignPrimaryCDRawValueA{}/\AutoAlignPrimaryCDRawValueB{}/\AutoAlignPrimaryCDRawValueC{} & \AutoAlignPrimaryCDRawValueD{}\% (\AutoAlignPrimaryCDRawValueE{}\%) & \AutoAlignPrimaryCDRawValueF{} (\AutoAlignPrimaryCDRawValueG{}) & \AutoAlignPrimaryCDRawValueH{} (\AutoAlignPrimaryCDRawValueI{}) & \AutoAlignPrimaryCDRawValueJ{} (\AutoAlignPrimaryCDRawValueK{}) \\
 & Residualized & \AutoAlignPrimaryCDAdjustedValueA{}/\AutoAlignPrimaryCDAdjustedValueB{}/\AutoAlignPrimaryCDAdjustedValueC{} & \AutoAlignPrimaryCDAdjustedValueD{}\% (\AutoAlignPrimaryCDAdjustedValueE{}\%) & \AutoAlignPrimaryCDAdjustedValueF{} (\AutoAlignPrimaryCDAdjustedValueG{}) & \AutoAlignPrimaryCDAdjustedValueH{} (\AutoAlignPrimaryCDAdjustedValueI{}) & \AutoAlignPrimaryCDAdjustedValueJ{} (\AutoAlignPrimaryCDAdjustedValueK{}) \\
\addlinespace
\multicolumn{7}{l}{\textbf{Malaria, Forward years}} \\
GPT-5.4 mini on justification & Raw & \AutoAlignPrimaryDARawValueA{}/\AutoAlignPrimaryDARawValueB{}/\AutoAlignPrimaryDARawValueC{} & \AutoAlignPrimaryDARawValueD{}\% (\AutoAlignPrimaryDARawValueE{}\%) & \AutoAlignPrimaryDARawValueF{} (\AutoAlignPrimaryDARawValueG{}) & \AutoAlignPrimaryDARawValueH{} (\AutoAlignPrimaryDARawValueI{}) & \AutoAlignPrimaryDARawValueJ{} (\AutoAlignPrimaryDARawValueK{}) \\
 & Residualized & \AutoAlignPrimaryDAAdjustedValueA{}/\AutoAlignPrimaryDAAdjustedValueB{}/\AutoAlignPrimaryDAAdjustedValueC{} & \AutoAlignPrimaryDAAdjustedValueD{}\% (\AutoAlignPrimaryDAAdjustedValueE{}\%) & \AutoAlignPrimaryDAAdjustedValueF{} (\AutoAlignPrimaryDAAdjustedValueG{}) & \AutoAlignPrimaryDAAdjustedValueH{} (\AutoAlignPrimaryDAAdjustedValueI{}) & \AutoAlignPrimaryDAAdjustedValueJ{} (\AutoAlignPrimaryDAAdjustedValueK{}) \\
Unrestricted justification & Raw & \AutoAlignPrimaryDBRawValueA{}/\AutoAlignPrimaryDBRawValueB{}/\AutoAlignPrimaryDBRawValueC{} & \AutoAlignPrimaryDBRawValueD{}\% (\AutoAlignPrimaryDBRawValueE{}\%) & \AutoAlignPrimaryDBRawValueF{} (\AutoAlignPrimaryDBRawValueG{}) & \AutoAlignPrimaryDBRawValueH{} (\AutoAlignPrimaryDBRawValueI{}) & \AutoAlignPrimaryDBRawValueJ{} (\AutoAlignPrimaryDBRawValueK{}) \\
 & Residualized & \AutoAlignPrimaryDBAdjustedValueA{}/\AutoAlignPrimaryDBAdjustedValueB{}/\AutoAlignPrimaryDBAdjustedValueC{} & \AutoAlignPrimaryDBAdjustedValueD{}\% (\AutoAlignPrimaryDBAdjustedValueE{}\%) & \AutoAlignPrimaryDBAdjustedValueF{} (\AutoAlignPrimaryDBAdjustedValueG{}) & \AutoAlignPrimaryDBAdjustedValueH{} (\AutoAlignPrimaryDBAdjustedValueI{}) & \AutoAlignPrimaryDBAdjustedValueJ{} (\AutoAlignPrimaryDBAdjustedValueK{}) \\
Filtered justification & Raw & \AutoAlignPrimaryDCRawValueA{}/\AutoAlignPrimaryDCRawValueB{}/\AutoAlignPrimaryDCRawValueC{} & \AutoAlignPrimaryDCRawValueD{}\% (\AutoAlignPrimaryDCRawValueE{}\%) & \AutoAlignPrimaryDCRawValueF{} (\AutoAlignPrimaryDCRawValueG{}) & \AutoAlignPrimaryDCRawValueH{} (\AutoAlignPrimaryDCRawValueI{}) & \AutoAlignPrimaryDCRawValueJ{} (\AutoAlignPrimaryDCRawValueK{}) \\
 & Residualized & \AutoAlignPrimaryDCAdjustedValueA{}/\AutoAlignPrimaryDCAdjustedValueB{}/\AutoAlignPrimaryDCAdjustedValueC{} & \AutoAlignPrimaryDCAdjustedValueD{}\% (\AutoAlignPrimaryDCAdjustedValueE{}\%) & \AutoAlignPrimaryDCAdjustedValueF{} (\AutoAlignPrimaryDCAdjustedValueG{}) & \AutoAlignPrimaryDCAdjustedValueH{} (\AutoAlignPrimaryDCAdjustedValueI{}) & \AutoAlignPrimaryDCAdjustedValueJ{} (\AutoAlignPrimaryDCAdjustedValueK{}) \\
Location--year prompt & Raw & \AutoAlignPrimaryDDRawValueA{}/\AutoAlignPrimaryDDRawValueB{}/\AutoAlignPrimaryDDRawValueC{} & \AutoAlignPrimaryDDRawValueD{}\% (\AutoAlignPrimaryDDRawValueE{}\%) & \AutoAlignPrimaryDDRawValueF{} (\AutoAlignPrimaryDDRawValueG{}) & \AutoAlignPrimaryDDRawValueH{} (\AutoAlignPrimaryDDRawValueI{}) & \AutoAlignPrimaryDDRawValueJ{} (\AutoAlignPrimaryDDRawValueK{}) \\
 & Residualized & \AutoAlignPrimaryDDAdjustedValueA{}/\AutoAlignPrimaryDDAdjustedValueB{}/\AutoAlignPrimaryDDAdjustedValueC{} & \AutoAlignPrimaryDDAdjustedValueD{}\% (\AutoAlignPrimaryDDAdjustedValueE{}\%) & \AutoAlignPrimaryDDAdjustedValueF{} (\AutoAlignPrimaryDDAdjustedValueG{}) & \AutoAlignPrimaryDDAdjustedValueH{} (\AutoAlignPrimaryDDAdjustedValueI{}) & \AutoAlignPrimaryDDAdjustedValueJ{} (\AutoAlignPrimaryDDAdjustedValueK{}) \\
\bottomrule
\end{tabular}}
\end{table}

\begin{table}[htbp]
\centering\footnotesize\setlength{\tabcolsep}{3pt}
\caption{Cross-model text alignment and malaria encoder sensitivity. We report eligible test, neighbor-pool, and kernel-pool counts ($n/n_{\rm NN}/n_K$), score retrieval on up to 1,000 queries, and show 99-permutation matched null means in parentheses.}\label{tab:align-v2-text}
\resizebox{\linewidth}{!}{\begin{tabular}{llrrrrr}
\toprule
Channel & Inputs & $n/n_{\rm NN}/n_K$ & R@1 & m10-NN & uCKA & CCA \\
\midrule
\multicolumn{7}{l}{\textbf{IWI, Kimi K3 and GLM-5.2}} \\
Large, justification & Raw & \AutoAlignSecondaryAARawValueA{}/\AutoAlignSecondaryAARawValueB{}/\AutoAlignSecondaryAARawValueC{} & \AutoAlignSecondaryAARawValueD{}\% (\AutoAlignSecondaryAARawValueE{}\%) & \AutoAlignSecondaryAARawValueF{} (\AutoAlignSecondaryAARawValueG{}) & \AutoAlignSecondaryAARawValueH{} (\AutoAlignSecondaryAARawValueI{}) & \AutoAlignSecondaryAARawValueJ{} (\AutoAlignSecondaryAARawValueK{}) \\
 & Residualized & \AutoAlignSecondaryAAAdjustedValueA{}/\AutoAlignSecondaryAAAdjustedValueB{}/\AutoAlignSecondaryAAAdjustedValueC{} & \AutoAlignSecondaryAAAdjustedValueD{}\% (\AutoAlignSecondaryAAAdjustedValueE{}\%) & \AutoAlignSecondaryAAAdjustedValueF{} (\AutoAlignSecondaryAAAdjustedValueG{}) & \AutoAlignSecondaryAAAdjustedValueH{} (\AutoAlignSecondaryAAAdjustedValueI{}) & \AutoAlignSecondaryAAAdjustedValueJ{} (\AutoAlignSecondaryAAAdjustedValueK{}) \\
Large, reasoning & Raw & \AutoAlignSecondaryABRawValueA{}/\AutoAlignSecondaryABRawValueB{}/\AutoAlignSecondaryABRawValueC{} & \AutoAlignSecondaryABRawValueD{}\% (\AutoAlignSecondaryABRawValueE{}\%) & \AutoAlignSecondaryABRawValueF{} (\AutoAlignSecondaryABRawValueG{}) & \AutoAlignSecondaryABRawValueH{} (\AutoAlignSecondaryABRawValueI{}) & \AutoAlignSecondaryABRawValueJ{} (\AutoAlignSecondaryABRawValueK{}) \\
 & Residualized & \AutoAlignSecondaryABAdjustedValueA{}/\AutoAlignSecondaryABAdjustedValueB{}/\AutoAlignSecondaryABAdjustedValueC{} & \AutoAlignSecondaryABAdjustedValueD{}\% (\AutoAlignSecondaryABAdjustedValueE{}\%) & \AutoAlignSecondaryABAdjustedValueF{} (\AutoAlignSecondaryABAdjustedValueG{}) & \AutoAlignSecondaryABAdjustedValueH{} (\AutoAlignSecondaryABAdjustedValueI{}) & \AutoAlignSecondaryABAdjustedValueJ{} (\AutoAlignSecondaryABAdjustedValueK{}) \\
Small, justification & Raw & \AutoAlignSecondaryACRawValueA{}/\AutoAlignSecondaryACRawValueB{}/\AutoAlignSecondaryACRawValueC{} & \AutoAlignSecondaryACRawValueD{}\% (\AutoAlignSecondaryACRawValueE{}\%) & \AutoAlignSecondaryACRawValueF{} (\AutoAlignSecondaryACRawValueG{}) & \AutoAlignSecondaryACRawValueH{} (\AutoAlignSecondaryACRawValueI{}) & \AutoAlignSecondaryACRawValueJ{} (\AutoAlignSecondaryACRawValueK{}) \\
 & Residualized & \AutoAlignSecondaryACAdjustedValueA{}/\AutoAlignSecondaryACAdjustedValueB{}/\AutoAlignSecondaryACAdjustedValueC{} & \AutoAlignSecondaryACAdjustedValueD{}\% (\AutoAlignSecondaryACAdjustedValueE{}\%) & \AutoAlignSecondaryACAdjustedValueF{} (\AutoAlignSecondaryACAdjustedValueG{}) & \AutoAlignSecondaryACAdjustedValueH{} (\AutoAlignSecondaryACAdjustedValueI{}) & \AutoAlignSecondaryACAdjustedValueJ{} (\AutoAlignSecondaryACAdjustedValueK{}) \\
Small, reasoning & Raw & \AutoAlignSecondaryADRawValueA{}/\AutoAlignSecondaryADRawValueB{}/\AutoAlignSecondaryADRawValueC{} & \AutoAlignSecondaryADRawValueD{}\% (\AutoAlignSecondaryADRawValueE{}\%) & \AutoAlignSecondaryADRawValueF{} (\AutoAlignSecondaryADRawValueG{}) & \AutoAlignSecondaryADRawValueH{} (\AutoAlignSecondaryADRawValueI{}) & \AutoAlignSecondaryADRawValueJ{} (\AutoAlignSecondaryADRawValueK{}) \\
 & Residualized & \AutoAlignSecondaryADAdjustedValueA{}/\AutoAlignSecondaryADAdjustedValueB{}/\AutoAlignSecondaryADAdjustedValueC{} & \AutoAlignSecondaryADAdjustedValueD{}\% (\AutoAlignSecondaryADAdjustedValueE{}\%) & \AutoAlignSecondaryADAdjustedValueF{} (\AutoAlignSecondaryADAdjustedValueG{}) & \AutoAlignSecondaryADAdjustedValueH{} (\AutoAlignSecondaryADAdjustedValueI{}) & \AutoAlignSecondaryADAdjustedValueJ{} (\AutoAlignSecondaryADAdjustedValueK{}) \\
\addlinespace
\multicolumn{7}{l}{\textbf{Malaria, small encoder, Spatial cells}} \\
GPT-5.4 mini on justification & Raw & \AutoAlignSecondaryBARawValueA{}/\AutoAlignSecondaryBARawValueB{}/\AutoAlignSecondaryBARawValueC{} & \AutoAlignSecondaryBARawValueD{}\% (\AutoAlignSecondaryBARawValueE{}\%) & \AutoAlignSecondaryBARawValueF{} (\AutoAlignSecondaryBARawValueG{}) & \AutoAlignSecondaryBARawValueH{} (\AutoAlignSecondaryBARawValueI{}) & \AutoAlignSecondaryBARawValueJ{} (\AutoAlignSecondaryBARawValueK{}) \\
 & Residualized & \AutoAlignSecondaryBAAdjustedValueA{}/\AutoAlignSecondaryBAAdjustedValueB{}/\AutoAlignSecondaryBAAdjustedValueC{} & \AutoAlignSecondaryBAAdjustedValueD{}\% (\AutoAlignSecondaryBAAdjustedValueE{}\%) & \AutoAlignSecondaryBAAdjustedValueF{} (\AutoAlignSecondaryBAAdjustedValueG{}) & \AutoAlignSecondaryBAAdjustedValueH{} (\AutoAlignSecondaryBAAdjustedValueI{}) & \AutoAlignSecondaryBAAdjustedValueJ{} (\AutoAlignSecondaryBAAdjustedValueK{}) \\
Unrestricted justification & Raw & \AutoAlignSecondaryBBRawValueA{}/\AutoAlignSecondaryBBRawValueB{}/\AutoAlignSecondaryBBRawValueC{} & \AutoAlignSecondaryBBRawValueD{}\% (\AutoAlignSecondaryBBRawValueE{}\%) & \AutoAlignSecondaryBBRawValueF{} (\AutoAlignSecondaryBBRawValueG{}) & \AutoAlignSecondaryBBRawValueH{} (\AutoAlignSecondaryBBRawValueI{}) & \AutoAlignSecondaryBBRawValueJ{} (\AutoAlignSecondaryBBRawValueK{}) \\
 & Residualized & \AutoAlignSecondaryBBAdjustedValueA{}/\AutoAlignSecondaryBBAdjustedValueB{}/\AutoAlignSecondaryBBAdjustedValueC{} & \AutoAlignSecondaryBBAdjustedValueD{}\% (\AutoAlignSecondaryBBAdjustedValueE{}\%) & \AutoAlignSecondaryBBAdjustedValueF{} (\AutoAlignSecondaryBBAdjustedValueG{}) & \AutoAlignSecondaryBBAdjustedValueH{} (\AutoAlignSecondaryBBAdjustedValueI{}) & \AutoAlignSecondaryBBAdjustedValueJ{} (\AutoAlignSecondaryBBAdjustedValueK{}) \\
Filtered justification & Raw & \AutoAlignSecondaryBCRawValueA{}/\AutoAlignSecondaryBCRawValueB{}/\AutoAlignSecondaryBCRawValueC{} & \AutoAlignSecondaryBCRawValueD{}\% (\AutoAlignSecondaryBCRawValueE{}\%) & \AutoAlignSecondaryBCRawValueF{} (\AutoAlignSecondaryBCRawValueG{}) & \AutoAlignSecondaryBCRawValueH{} (\AutoAlignSecondaryBCRawValueI{}) & \AutoAlignSecondaryBCRawValueJ{} (\AutoAlignSecondaryBCRawValueK{}) \\
 & Residualized & \AutoAlignSecondaryBCAdjustedValueA{}/\AutoAlignSecondaryBCAdjustedValueB{}/\AutoAlignSecondaryBCAdjustedValueC{} & \AutoAlignSecondaryBCAdjustedValueD{}\% (\AutoAlignSecondaryBCAdjustedValueE{}\%) & \AutoAlignSecondaryBCAdjustedValueF{} (\AutoAlignSecondaryBCAdjustedValueG{}) & \AutoAlignSecondaryBCAdjustedValueH{} (\AutoAlignSecondaryBCAdjustedValueI{}) & \AutoAlignSecondaryBCAdjustedValueJ{} (\AutoAlignSecondaryBCAdjustedValueK{}) \\
Location--year prompt & Raw & \AutoAlignSecondaryBDRawValueA{}/\AutoAlignSecondaryBDRawValueB{}/\AutoAlignSecondaryBDRawValueC{} & \AutoAlignSecondaryBDRawValueD{}\% (\AutoAlignSecondaryBDRawValueE{}\%) & \AutoAlignSecondaryBDRawValueF{} (\AutoAlignSecondaryBDRawValueG{}) & \AutoAlignSecondaryBDRawValueH{} (\AutoAlignSecondaryBDRawValueI{}) & \AutoAlignSecondaryBDRawValueJ{} (\AutoAlignSecondaryBDRawValueK{}) \\
 & Residualized & \AutoAlignSecondaryBDAdjustedValueA{}/\AutoAlignSecondaryBDAdjustedValueB{}/\AutoAlignSecondaryBDAdjustedValueC{} & \AutoAlignSecondaryBDAdjustedValueD{}\% (\AutoAlignSecondaryBDAdjustedValueE{}\%) & \AutoAlignSecondaryBDAdjustedValueF{} (\AutoAlignSecondaryBDAdjustedValueG{}) & \AutoAlignSecondaryBDAdjustedValueH{} (\AutoAlignSecondaryBDAdjustedValueI{}) & \AutoAlignSecondaryBDAdjustedValueJ{} (\AutoAlignSecondaryBDAdjustedValueK{}) \\
\addlinespace
\multicolumn{7}{l}{\textbf{Malaria, small encoder, Forward years}} \\
GPT-5.4 mini on justification & Raw & \AutoAlignSecondaryCARawValueA{}/\AutoAlignSecondaryCARawValueB{}/\AutoAlignSecondaryCARawValueC{} & \AutoAlignSecondaryCARawValueD{}\% (\AutoAlignSecondaryCARawValueE{}\%) & \AutoAlignSecondaryCARawValueF{} (\AutoAlignSecondaryCARawValueG{}) & \AutoAlignSecondaryCARawValueH{} (\AutoAlignSecondaryCARawValueI{}) & \AutoAlignSecondaryCARawValueJ{} (\AutoAlignSecondaryCARawValueK{}) \\
 & Residualized & \AutoAlignSecondaryCAAdjustedValueA{}/\AutoAlignSecondaryCAAdjustedValueB{}/\AutoAlignSecondaryCAAdjustedValueC{} & \AutoAlignSecondaryCAAdjustedValueD{}\% (\AutoAlignSecondaryCAAdjustedValueE{}\%) & \AutoAlignSecondaryCAAdjustedValueF{} (\AutoAlignSecondaryCAAdjustedValueG{}) & \AutoAlignSecondaryCAAdjustedValueH{} (\AutoAlignSecondaryCAAdjustedValueI{}) & \AutoAlignSecondaryCAAdjustedValueJ{} (\AutoAlignSecondaryCAAdjustedValueK{}) \\
Unrestricted justification & Raw & \AutoAlignSecondaryCBRawValueA{}/\AutoAlignSecondaryCBRawValueB{}/\AutoAlignSecondaryCBRawValueC{} & \AutoAlignSecondaryCBRawValueD{}\% (\AutoAlignSecondaryCBRawValueE{}\%) & \AutoAlignSecondaryCBRawValueF{} (\AutoAlignSecondaryCBRawValueG{}) & \AutoAlignSecondaryCBRawValueH{} (\AutoAlignSecondaryCBRawValueI{}) & \AutoAlignSecondaryCBRawValueJ{} (\AutoAlignSecondaryCBRawValueK{}) \\
 & Residualized & \AutoAlignSecondaryCBAdjustedValueA{}/\AutoAlignSecondaryCBAdjustedValueB{}/\AutoAlignSecondaryCBAdjustedValueC{} & \AutoAlignSecondaryCBAdjustedValueD{}\% (\AutoAlignSecondaryCBAdjustedValueE{}\%) & \AutoAlignSecondaryCBAdjustedValueF{} (\AutoAlignSecondaryCBAdjustedValueG{}) & \AutoAlignSecondaryCBAdjustedValueH{} (\AutoAlignSecondaryCBAdjustedValueI{}) & \AutoAlignSecondaryCBAdjustedValueJ{} (\AutoAlignSecondaryCBAdjustedValueK{}) \\
Filtered justification & Raw & \AutoAlignSecondaryCCRawValueA{}/\AutoAlignSecondaryCCRawValueB{}/\AutoAlignSecondaryCCRawValueC{} & \AutoAlignSecondaryCCRawValueD{}\% (\AutoAlignSecondaryCCRawValueE{}\%) & \AutoAlignSecondaryCCRawValueF{} (\AutoAlignSecondaryCCRawValueG{}) & \AutoAlignSecondaryCCRawValueH{} (\AutoAlignSecondaryCCRawValueI{}) & \AutoAlignSecondaryCCRawValueJ{} (\AutoAlignSecondaryCCRawValueK{}) \\
 & Residualized & \AutoAlignSecondaryCCAdjustedValueA{}/\AutoAlignSecondaryCCAdjustedValueB{}/\AutoAlignSecondaryCCAdjustedValueC{} & \AutoAlignSecondaryCCAdjustedValueD{}\% (\AutoAlignSecondaryCCAdjustedValueE{}\%) & \AutoAlignSecondaryCCAdjustedValueF{} (\AutoAlignSecondaryCCAdjustedValueG{}) & \AutoAlignSecondaryCCAdjustedValueH{} (\AutoAlignSecondaryCCAdjustedValueI{}) & \AutoAlignSecondaryCCAdjustedValueJ{} (\AutoAlignSecondaryCCAdjustedValueK{}) \\
Location--year prompt & Raw & \AutoAlignSecondaryCDRawValueA{}/\AutoAlignSecondaryCDRawValueB{}/\AutoAlignSecondaryCDRawValueC{} & \AutoAlignSecondaryCDRawValueD{}\% (\AutoAlignSecondaryCDRawValueE{}\%) & \AutoAlignSecondaryCDRawValueF{} (\AutoAlignSecondaryCDRawValueG{}) & \AutoAlignSecondaryCDRawValueH{} (\AutoAlignSecondaryCDRawValueI{}) & \AutoAlignSecondaryCDRawValueJ{} (\AutoAlignSecondaryCDRawValueK{}) \\
 & Residualized & \AutoAlignSecondaryCDAdjustedValueA{}/\AutoAlignSecondaryCDAdjustedValueB{}/\AutoAlignSecondaryCDAdjustedValueC{} & \AutoAlignSecondaryCDAdjustedValueD{}\% (\AutoAlignSecondaryCDAdjustedValueE{}\%) & \AutoAlignSecondaryCDAdjustedValueF{} (\AutoAlignSecondaryCDAdjustedValueG{}) & \AutoAlignSecondaryCDAdjustedValueH{} (\AutoAlignSecondaryCDAdjustedValueI{}) & \AutoAlignSecondaryCDAdjustedValueJ{} (\AutoAlignSecondaryCDAdjustedValueK{}) \\
\bottomrule
\end{tabular}}
\end{table}

\clearpage
\section{Malaria Coverage, Multi-Model Scopes, and Perturbation Sensitivities}\label{app:malaria}

In the completed malaria collection (Table~\ref{tab:malaria-coverage}), we retain \MalariaValidPairs{} valid paired agent units, log \MalariaAgentInvalid{} invalid agent outputs across both arms, and log \MalariaDirectInvalid{} invalid core direct attempts. We tally output coverage before filtering for EO availability or sample-specific scopes. Table~\ref{tab:malaria-coverage} also shows why more runs contain nonempty evidence text than qualify for verified page support: web agents often retrieve pages that lack an accepted numeric health quote, and we still embed those unquoted pages into the evidence channel.

Next, we report multi-model, reasoning, and imagery-timing sensitivities across matched malaria scopes. In Tables~\ref{tab:malaria-models} and~\ref{tab:malaria-reasoning}, we compare models on the fixed \MalariaComparisonSample{}-unit multi-model sample and evaluate reasoning versus justifications on the nested \MalariaReasoningSample{}-unit subsample; because these subsamples have smaller training sets, we compare errors strictly within each scope. To check imagery timing and spatial-proximity effects, we compare survey-year against earlier-label composites on matched units (Table~\ref{tab:malaria-timing}) and release our spatial buffer diagnostics and 3-year recency scores in the replication archive.

Finally, we summarize our malaria permutation tests, alignment cross-references, and remaining scope boundaries. For the malaria image and evidence permutations in Table~\ref{tab:malaria-mechanisms}, we permute the target feature block within country and five-year strata separately inside the training and test partitions while retaining singleton strata and allowing self-matches. Alongside these permutations, we report unified multi-metric EO--text alignment results for malaria across large and small encoders in Appendix~\ref{app:align} (Tables~\ref{tab:align-v2-eo}--\ref{tab:align-v2-text}). By contrast, we did not run independent-architecture (MPNet) checks or web-agent longitudinal panels for malaria.

\paragraph{Jev transfer sensitivity}
In Table~\ref{tab:malaria-transfer}, we score Jev on the exact GPT test IDs and fit the ten-bin ridge head on the exact GPT training IDs in each fit while holding Jev's decile bins fixed. Because we originally defined Jev's cutpoints and within-bin means on the \MalariaJevTrainN{} spatial training records---including \MalariaJevBinTrainPostCutoffN{} post-2015 observations and records from countries later held out---we report these transfer rows as a fixed-bin sensitivity check. On Jev's broader cohorts, raw expectations and the ten-bin ridge head achieve CB-MAE of \MalariaJevForwardRawCbMae{} and \MalariaJevForwardRidgeCbMae{} pp in forward time (\MalariaJevBroadForwardTrainN{} training, \MalariaJevBroadForwardTestN{} test; $R^2=\MalariaJevForwardRawR{},\MalariaJevForwardRidgeR{}$) and \MalariaJevHeldCountryRawCbMae{} and \MalariaJevHeldCountryRidgeCbMae{} pp across the original four held countries (\MalariaJevBroadCountryTrainN{} training, \MalariaJevBroadCountryTestN{} test; $R^2=\MalariaJevHeldCountryRawR{},\MalariaJevHeldCountryRidgeR{}$).

\begin{table}[htbp]
\centering\small\setlength{\tabcolsep}{4.5pt}
\caption{Malaria output validity and automated page-support coverage across retrieval arms and direct LLM deployments (preceding EO availability matching).}
\label{tab:malaria-coverage}
\begin{tabular}{lrrr}
\toprule
Condition & Attempted & Valid & Page-Supported \\
\midrule
Unrestricted agent & \MalariaUAttemptN{} & \MalariaUValidN{} & \MalariaUPageN{} \\
Restricted agent & \MalariaGAttemptN{} & \MalariaGValidN{} & \MalariaGPageN{} \\
GPT-5.4 mini off & \MalariaDirectAAttemptN{} & \MalariaDirectAValidN{} & --- \\
GPT-5.4 mini on & \MalariaDirectBAttemptN{} & \MalariaDirectBValidN{} & --- \\
GLM-5.3 on & \MalariaDirectCAttemptN{} & \MalariaDirectCValidN{} & --- \\
Kimi K3 off & \MalariaDirectDAttemptN{} & \MalariaDirectDValidN{} & --- \\
Kimi K3 on & \MalariaDirectEAttemptN{} & \MalariaDirectEValidN{} & --- \\
\bottomrule
\end{tabular}
\end{table}

\begin{table}[htbp]
\centering\small\setlength{\tabcolsep}{4.5pt}
\caption{Direct-model malaria spatial CB-MAE within the fixed \MalariaComparisonSample{}-unit sample (\MalariaSampleTrainN{} train / \MalariaSampleTestN{} test valid EO-eligible units).}
\label{tab:malaria-models}
\begin{tabular}{lrrr}
\toprule
Direct Condition & Raw CB-MAE & Large Justification Model & Small Justification Model \\
\midrule
GPT-5.4 mini off & \MalariaModelsARaw{} & \MalariaModelsALarge{} & \MalariaModelsASmall{} \\
GPT-5.4 mini on & \MalariaModelsBRaw{} & \MalariaModelsBLarge{} & \MalariaModelsBSmall{} \\
GLM-5.3 on & \MalariaModelsCRaw{} & \MalariaModelsCLarge{} & \MalariaModelsCSmall{} \\
Kimi K3 off & \MalariaModelsDRaw{} & \MalariaModelsDLarge{} & \MalariaModelsDSmall{} \\
Kimi K3 on & \MalariaModelsERaw{} & \MalariaModelsELarge{} & \MalariaModelsESmall{} \\
\bottomrule
\end{tabular}
\end{table}

\begin{table}[htbp]
\centering\small\setlength{\tabcolsep}{4.5pt}
\caption{Malaria thinking-on justification versus exposed-reasoning CB-MAE on the nested \MalariaReasoningSample{}-unit reasoning sample (spatial: \MalariaReasonTrainN{} train / \MalariaReasonTestN{} test; random: \MalariaReasonRandomTrainN{} / \MalariaReasonRandomTestN{}).}
\label{tab:malaria-reasoning}
\begin{tabular}{llrrrr}
\toprule
 & & \multicolumn{2}{c}{Random CB-MAE} & \multicolumn{2}{c}{Spatial CB-MAE} \\
\cmidrule(lr){3-4}\cmidrule(lr){5-6}
Model & Text Channel & Large & Small & Large & Small \\
\midrule
Kimi K3 & Justification & \MalariaReasonARandomLarge{} & \MalariaReasonARandomSmall{} & \MalariaReasonASpatialLarge{} & \MalariaReasonASpatialSmall{} \\
Kimi K3 & Reasoning & \MalariaReasonBRandomLarge{} & \MalariaReasonBRandomSmall{} & \MalariaReasonBSpatialLarge{} & \MalariaReasonBSpatialSmall{} \\
GLM-5.3 & Justification & \MalariaReasonCRandomLarge{} & \MalariaReasonCRandomSmall{} & \MalariaReasonCSpatialLarge{} & \MalariaReasonCSpatialSmall{} \\
GLM-5.3 & Reasoning & \MalariaReasonDRandomLarge{} & \MalariaReasonDRandomSmall{} & \MalariaReasonDSpatialLarge{} & \MalariaReasonDSpatialSmall{} \\
\bottomrule
\end{tabular}
\end{table}

\begin{table}[htbp]
\centering\small\setlength{\tabcolsep}{4.5pt}
\caption{Malaria matched imagery-timing sensitivity: survey-year minus earlier-label CB-MAE on identical eligible units (negative values favor survey-year labels).}
\label{tab:malaria-timing}
\begin{tabular}{lrrr}
\toprule
Design & EO Only & EO + Unrestricted (Large) & EO + Unrestricted (Small) \\
\midrule
Random & $\MalariaTimingAEo{}$ & $\MalariaTimingALarge{}$ & $\MalariaTimingASmall{}$ \\
Spatial & $\MalariaTimingBEo{}$ & $\MalariaTimingBLarge{}$ & $\MalariaTimingBSmall{}$ \\
Forward time & $\MalariaTimingCEo{}$ & $\MalariaTimingCLarge{}$ & $\MalariaTimingCSmall{}$ \\
Held country (original fold) & $\MalariaTimingDEo{}$ & $\MalariaTimingDLarge{}$ & $\MalariaTimingDSmall{}$ \\
\bottomrule
\end{tabular}
\end{table}

\begin{table}[htbp]
\centering\small\setlength{\tabcolsep}{4pt}
\caption{Mean increase in malaria CB-MAE after refitting shuffled image (EO + justification) or evidence (evidence + justification) models across 100 permutations within country and five-year groups (positive values indicate accuracy loss from shuffling; justifications remain intact). Here ``GPT'' denotes the full matched GPT scope and ``Sample'' denotes the fixed \MalariaComparisonSample{}-unit multi-model scope.}
\label{tab:malaria-mechanisms}
\begin{tabular}{lllrrrr}
\toprule
Design & Arm & Shuffled Block & GPT Large & GPT Small & Sample Large & Sample Small \\
\midrule
Spatial & Unrestricted & Image & $\MalariaShuffleAGptLarge{}$ & $\MalariaShuffleAGptSmall{}$ & $\MalariaShuffleAFullLarge{}$ & $\MalariaShuffleAFullSmall{}$ \\
Spatial & Unrestricted & Evidence & $\MalariaShuffleBGptLarge{}$ & $\MalariaShuffleBGptSmall{}$ & $\MalariaShuffleBFullLarge{}$ & $\MalariaShuffleBFullSmall{}$ \\
Spatial & Restricted & Image & $\MalariaShuffleCGptLarge{}$ & $\MalariaShuffleCGptSmall{}$ & $\MalariaShuffleCFullLarge{}$ & $\MalariaShuffleCFullSmall{}$ \\
Spatial & Restricted & Evidence & $\MalariaShuffleDGptLarge{}$ & $\MalariaShuffleDGptSmall{}$ & $\MalariaShuffleDFullLarge{}$ & $\MalariaShuffleDFullSmall{}$ \\
\addlinespace
Forward time & Unrestricted & Image & $\MalariaShuffleEGptLarge{}$ & $\MalariaShuffleEGptSmall{}$ & $\MalariaShuffleEFullLarge{}$ & $\MalariaShuffleEFullSmall{}$ \\
Forward time & Unrestricted & Evidence & $\MalariaShuffleFGptLarge{}$ & $\MalariaShuffleFGptSmall{}$ & $\MalariaShuffleFFullLarge{}$ & $\MalariaShuffleFFullSmall{}$ \\
Forward time & Restricted & Image & $\MalariaShuffleGGptLarge{}$ & $\MalariaShuffleGGptSmall{}$ & $\MalariaShuffleGFullLarge{}$ & $\MalariaShuffleGFullSmall{}$ \\
Forward time & Restricted & Evidence & $\MalariaShuffleHGptLarge{}$ & $\MalariaShuffleHGptSmall{}$ & $\MalariaShuffleHFullLarge{}$ & $\MalariaShuffleHFullSmall{}$ \\
\bottomrule
\end{tabular}
\end{table}

\clearpage
\section{Calibration Curves, Prospective Forecast Diagnostics, and Implementation Protocol}\label{app:forecasts}

\begin{figure}[htbp]
\centering
\includegraphics[width=.82\linewidth]{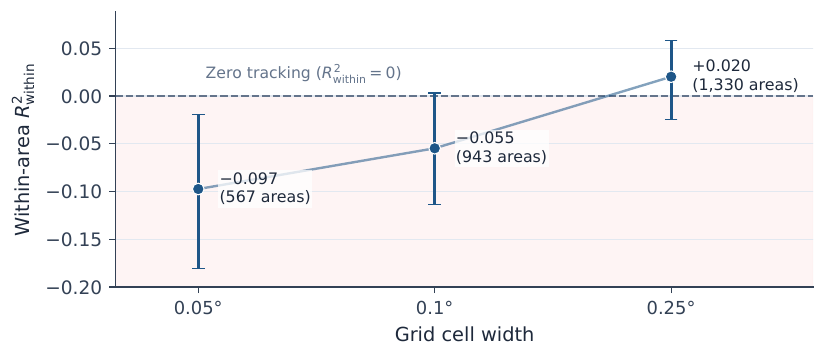}
\caption{Historical direct-agent archive \citep{v1} within-area $R^2_{\mathrm{within}}$ across three grid resolutions (95\% area-bootstrap CIs and repeated-area counts labeled directly).}
\Description{Error-bar plot of historical direct-agent within-area R-squared across three grid widths: \HistoricalFineAreaDisplayR{} at 0.05 degrees (\HistoricalFineAreaN{} areas), \WithinR{} at 0.1 degrees (\WithinUnits{} areas), and \HistoricalCoarseAreaDisplayR{} at 0.25 degrees (\HistoricalCoarseAreaN{} areas), with all 95 percent area-bootstrap intervals near or below the dashed zero-tracking baseline.}
\label{fig:historical-within}
\end{figure}

\begin{figure}[htbp]
\centering
\includegraphics[width=.96\linewidth]{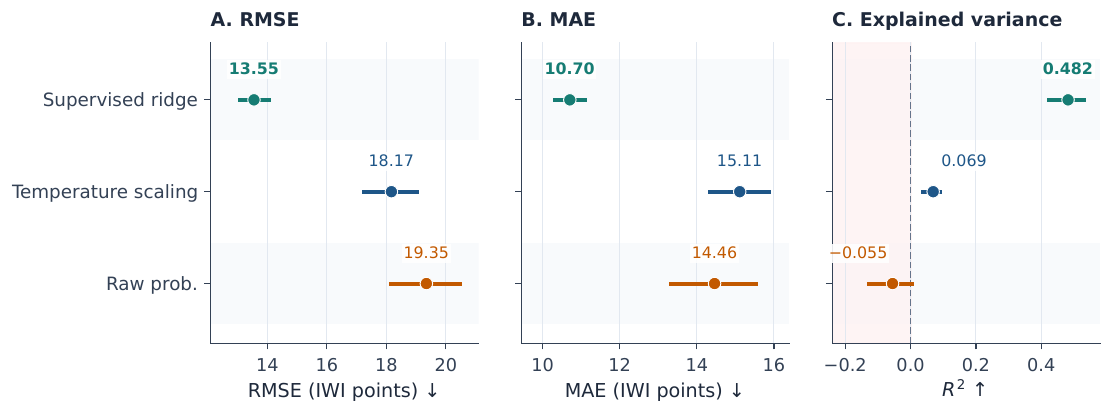}
\caption{Supervised ridge, temperature-calibrated, and raw probabilistic IWI point metrics on the \AutoJevTableValueW{} full spatial test observations (95\% cell-bootstrap CIs; arrows denote improvement direction).}
\Description{Three-panel horizontal error-bar chart comparing supervised ridge, temperature scaling, and raw probabilistic expectations on IWI RMSE, MAE, and R-squared. Supervised ridge substantially outperforms both alternatives (RMSE \JevRidgeRMSE{}, MAE \JevRidgeMAE{}, R-squared \JevRidgeR{}), whereas temperature scaling modestly improves RMSE and R-squared (\JevCalRMSE{} and \JevCalR{}) over raw probabilistic expectations (\JevRawRMSE{} and \JevRawR{}) while worsening MAE (\JevCalMAE{} versus \JevRawMAE{}).}
\label{fig:jev-point}
\end{figure}

\begin{figure}[htbp]
\centering
\includegraphics[width=.82\linewidth]{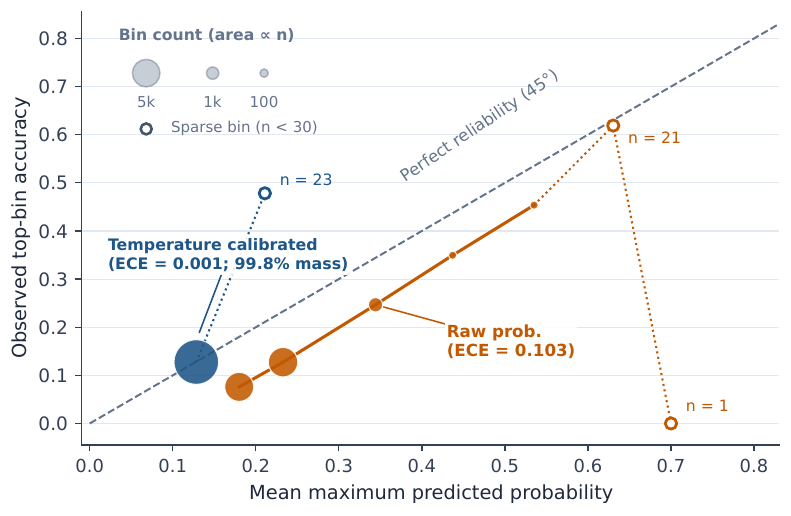}
\caption{IWI spatial-test top-bin reliability of the probabilistic distribution model before and after temperature calibration. Solid marker areas are strictly proportional to bin counts; open rings with explicit counts denote sparse tail bins ($n < 30$). The scalar ridge model does not output probabilities.}
\Description{Reliability diagram plotting observed top-bin accuracy against mean maximum predicted probability on the IWI spatial test partition. Raw probabilistic predictions (orange, ECE \num[round-mode=places,round-precision=3]{\AutoJevTableValueR}) lie below the 45-degree perfect-reliability diagonal indicating overconfidence across mid-to-high probability bins, whereas temperature calibration (blue, ECE \num[round-mode=places,round-precision=3]{\AutoJevTableValueS}) pulls almost all mass onto the diagonal near \IwiJevModalConfidence{} with a single sparse higher-confidence ring (n = \IwiJevHighConfidenceN{}).}
\label{fig:jev-calibration}
\end{figure}

\begin{figure}[htbp]
\centering
\includegraphics[width=.98\linewidth]{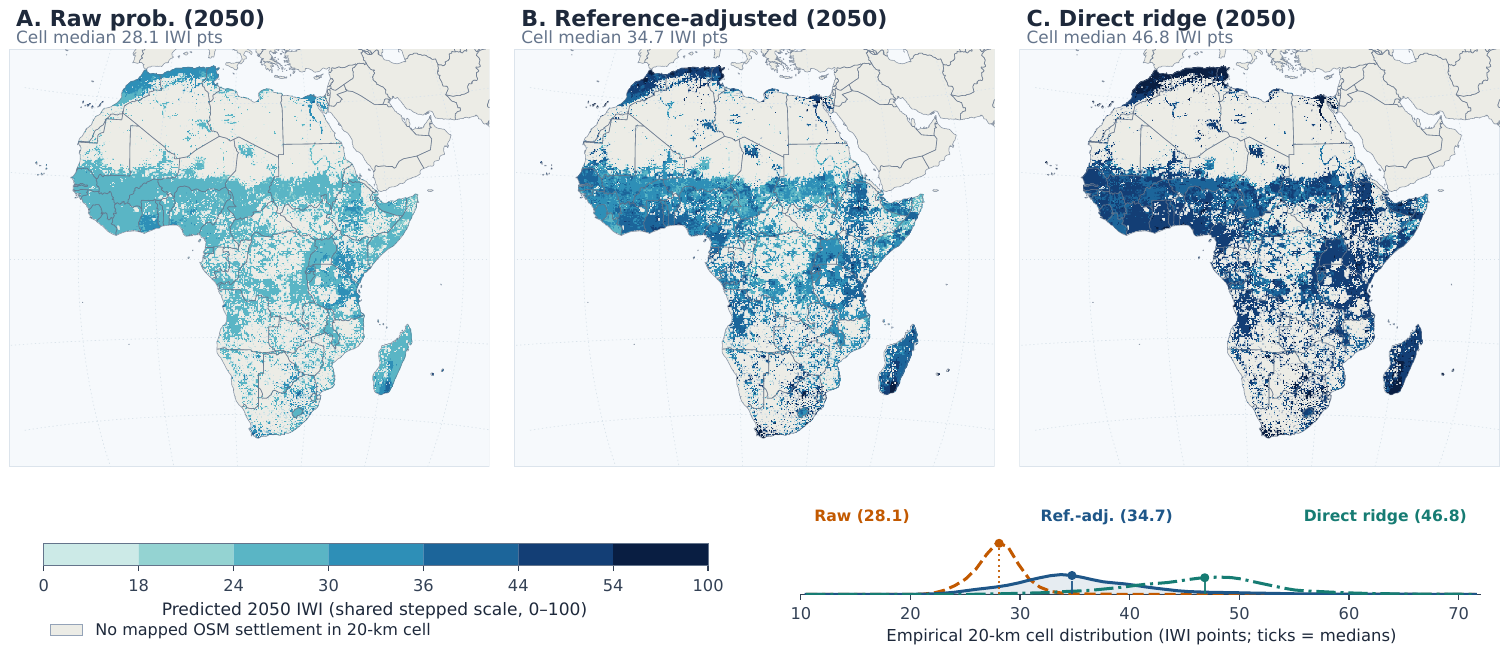}
\caption{Sensitivity of \AutoForecastRidgeFiguresValueF{} IWI point summaries across mapped settlements: raw probabilistic expectation, reference-adjusted ridge (preserving raw increments from adjusted \AutoForecastRidgeFiguresValueH{}), and direct ridge applied independently to \AutoForecastRidgeFiguresValueG{} probability vectors.}
\Description{Three-panel choropleth map of Africa comparing 2050 IWI summaries across three methods: Panel A raw probabilistic expectation (cell median \IwiMapRawFifty{}), Panel B reference-adjusted ridge (median \IwiMapRefFifty{}), and Panel C direct ridge (median \IwiMapDirectFifty{}, visibly darkest across the continent), accompanied by a bottom-right density plot of 20-km cell distributions.}
\label{fig:forecast-adjustment-sensitivity}
\end{figure}

\begin{figure}[htbp]
\centering
\includegraphics[width=.94\linewidth,height=.64\textheight,keepaspectratio]{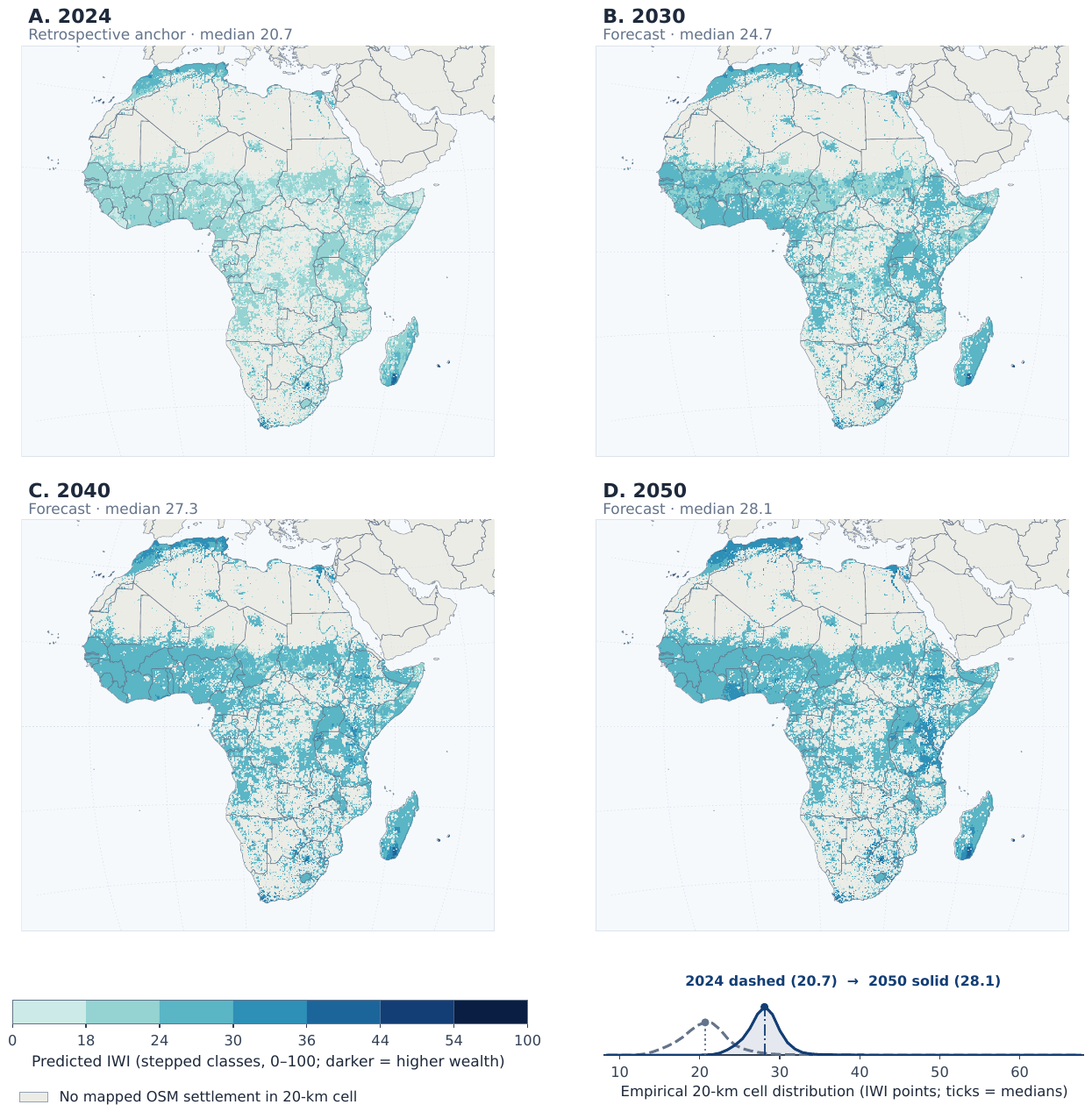}
\caption{Unadjusted raw probabilistic IWI point summaries across \SettlementN{} mapped African settlements (\AutoGeneratedForecastFigureValueA{} retrospective reference; \AutoGeneratedForecastFigureValueB{}--\AutoGeneratedForecastFigureValueD{} forecasts issued in \AutoGeneratedForecastFigureValueE{}; \AutoGeneratedForecastFigureValueF{}-km display cells).}
\Description{Four-panel choropleth map of Africa showing unadjusted raw probabilistic IWI predictions across 20-km settlement cells for 2024 (median \IwiMapRawBase{}), 2030 (\IwiMapRawThirty{}), 2040 (\IwiMapRawForty{}), and 2050 (\IwiMapRawFifty{}), paired with a bottom-right density comparison shifting from 2024 (dashed) to 2050 (solid).}
\label{fig:forecast-raw-africa}
\end{figure}

\begin{figure}[htbp]
\centering
\includegraphics[width=.98\linewidth]{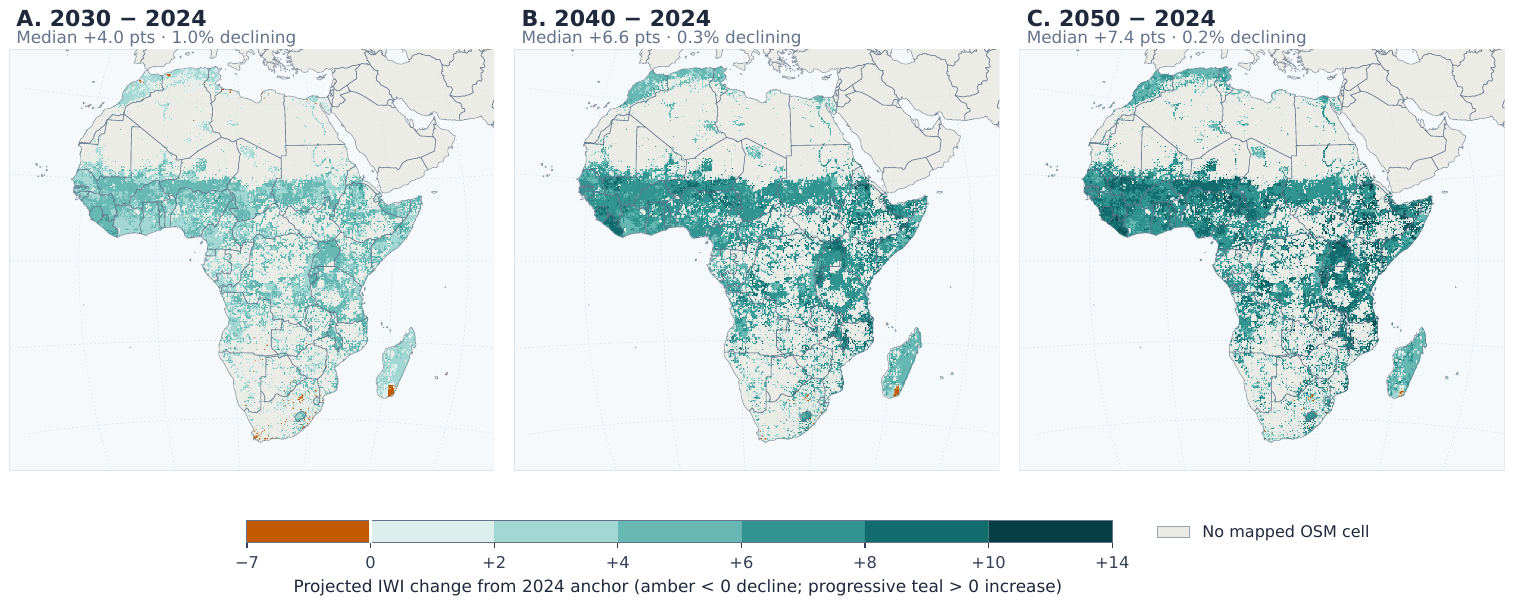}
\caption{Projected changes in reference-adjusted IWI relative to the estimated \AutoGeneratedForecastFigureValueH{} anchor (amber denotes rare declines; teal denotes increases; model estimates, not observed survey changes).}
\Description{Three-panel Africa map showing projected reference-adjusted IWI changes relative to 2024 for 2030 minus 2024 (median \IwiMapChangeThirty{} points, \IwiMapDeclineThirty{} percent declining), 2040 minus 2024 (\IwiMapChangeForty{} points, \IwiMapDeclineForty{} percent declining), and 2050 minus 2024 (\IwiMapChangeFifty{} points, \IwiMapDeclineFifty{} percent declining), shaded mostly in progressively darker teal with rare amber pockets in southern Africa and southern Madagascar.}
\label{fig:forecast-changes}
\end{figure}

\begin{figure}[htbp]
\centering
\includegraphics[width=.96\linewidth]{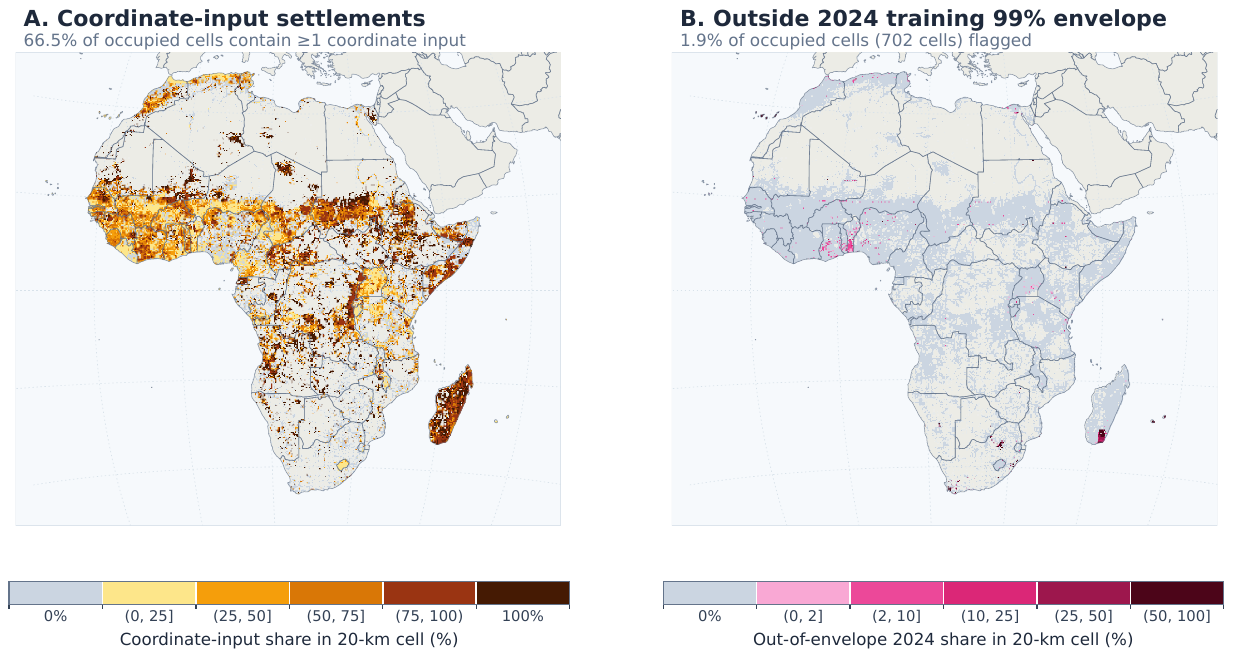}
\caption{Prospective IWI ridge-adjustment transfer diagnostics across mapped settlements. \textbf{A:} Share of coordinate-input settlements (outside the place-name training domain). \textbf{B:} Share whose \AutoGeneratedForecastFigureValueI{} probability vector lies outside the historical training 99th-percentile Mahalanobis envelope (computed via pseudoinverse covariance).}
\Description{Two-panel Africa diagnostic map at 20-km cell resolution. Panel A highlights the share of coordinate-input settlements (\IwiMapCoordinatePct{} percent of occupied cells contain at least one coordinate input, concentrated across West, Central, East Africa, and Madagascar). Panel B highlights cells with 2024 probability vectors outside the historical training 99th-percentile Mahalanobis envelope (\IwiMapOutsidePct{} percent of occupied cells, or \IwiMapOutsideN{} cells flagged, mostly in small pockets of West Africa and southern Madagascar).}
\label{fig:forecast-transfer}
\end{figure}

\begin{figure}[htbp]
\centering
\includegraphics[width=.94\linewidth,height=.64\textheight,keepaspectratio]{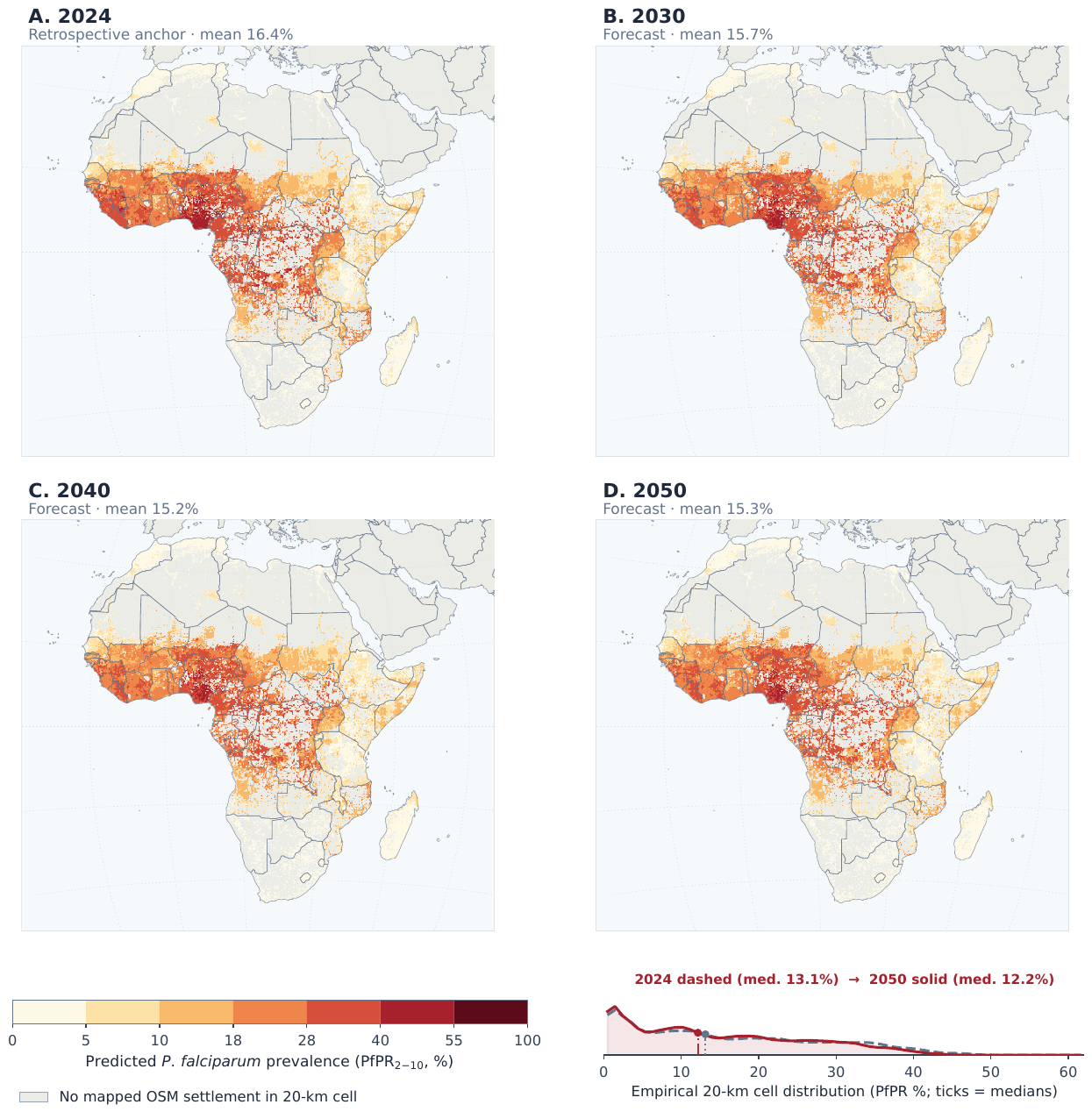}
\caption{Reference-adjusted probabilistic malaria prevalence (percent) point summaries across the \SettlementN{} mapped African OpenStreetMap settlements (\MalariaJevProspYearA{} retrospective anchor and \MalariaJevProspYearB{}--\MalariaJevProspYearD{} prospective forecasts issued in 2026; 20-km display cells). Boundaries: Natural Earth; locations: OpenStreetMap.}
\Description{Four-panel Africa choropleth map of reference-adjusted probabilistic malaria parasite prevalence across 20-km settlement cells for 2024 (settlement mean \num[round-mode=places,round-precision=1]{\MalariaJevProspRefA} percent), 2030 (\num[round-mode=places,round-precision=1]{\MalariaJevProspRefB} percent), 2040 (\num[round-mode=places,round-precision=1]{\MalariaJevProspRefC} percent), and 2050 (\num[round-mode=places,round-precision=1]{\MalariaJevProspRefD} percent), with highest burden concentrated across West and Central Africa and lowest prevalence in North and Southern Africa.}
\label{fig:malaria-forecast-africa}
\end{figure}

\begin{figure}[htbp]
\centering
\includegraphics[width=.96\linewidth]{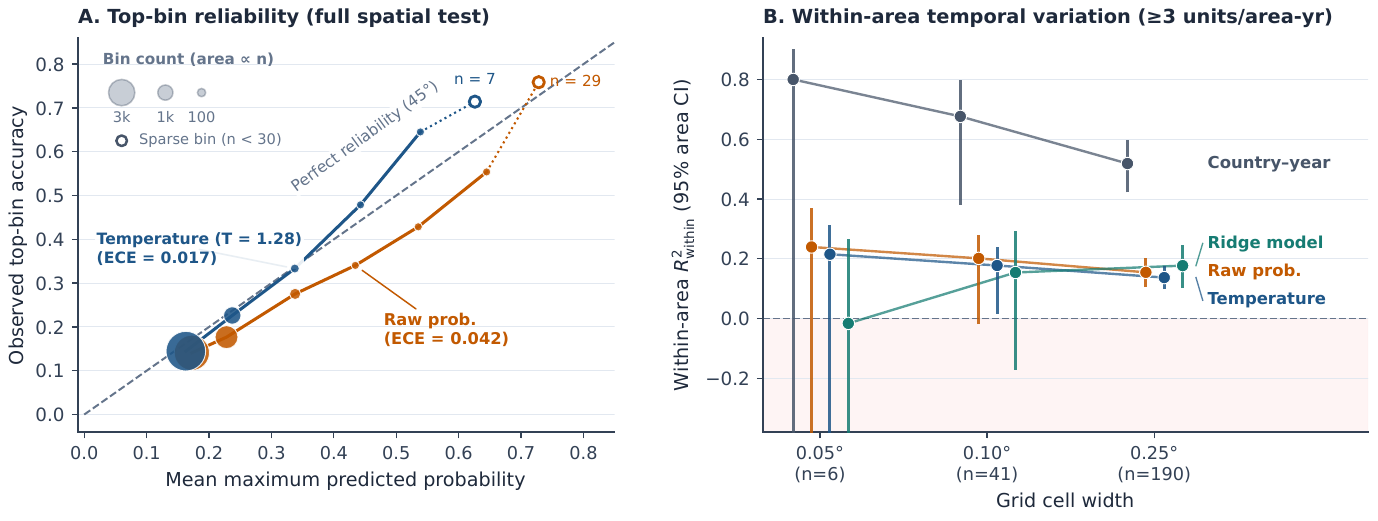}
\caption{Historical malaria probabilistic distribution evaluation on the \MalariaJevOrigTestN{} full spatial test units. \textbf{A:} Top-bin reliability before and after temperature calibration ($T=\MalariaJevTempT{}$); solid marker areas scale with bin counts, and open markers denote sparse high-confidence bins ($n < 30$). \textbf{B:} Within-area $R^2_{\mathrm{within}}$ across three grid resolutions ($\ge 3$ units per area-year) for probabilistic distribution variants versus the training country--year mean baseline.}
\Description{Two-panel diagnostic chart for historical malaria probabilistic predictions on the full spatial test partition. Panel A plots top-bin reliability with solid marker areas proportional to bin counts and open markers for sparse tail bins (n < 30): raw probabilistic predictions (orange circles) lie below the 45-degree diagonal across mid-probabilities (indicating overconfidence) before rising in their sparse highest bin, whereas temperature scaling (T = \MalariaJevTempT{}, blue squares) tracks closely along the diagonal at low-to-mid probabilities and rises modestly above the diagonal at predicted probabilities above 0.5. Panel B plots within-area R-squared across 0.05-, 0.10-, and 0.25-degree grids: the country-year baseline dominates (\MalariaJevCountryYearFineR{} down to \MalariaJevCountryYearCoarseR{}), well above raw, temperature-scaled, and ridge-calibrated probabilistic predictions (maximum \MalariaJevGridMaxModelR{} across the three grids).}
\label{fig:malaria-jev-diagnostics}
\end{figure}

This appendix presents supplementary temporal tracking diagnostics, probability-calibration curves, prospective 2024--2050 settlement forecast maps, and implementation protocols supporting Sections~\ref{sec:design} and~\ref{sec:temporal}. For historical temporal tracking, we evaluate the archived direct-agent predictions across grid scales in Figure~\ref{fig:historical-within} and compare 2-, 5-, and 10-km reciprocal nearest-neighbor changes in Table~\ref{tab:jev-nearby}. For historical probabilistic calibration, we compare IWI point errors in Figure~\ref{fig:jev-point}, plot IWI top-bin reliability in Figure~\ref{fig:jev-calibration}, and present the corresponding malaria calibration and within-area tracking diagnostics in Figure~\ref{fig:malaria-jev-diagnostics}. For the prospective 2024--2050 forecasts, we compare 2050 ridge-adjustment methods in Figure~\ref{fig:forecast-adjustment-sensitivity} and map raw IWI forecasts, projected 2024--2050 IWI changes, transfer diagnostics, and reference-adjusted malaria forecasts in Figures~\ref{fig:forecast-raw-africa}--\ref{fig:malaria-forecast-africa}. Finally, for implementation and replication, we specify how we configure direct LLMs, route web searches, chunk and isolate text embeddings across providers, tune ridge penalties, validate automated trace coding, and archive prospective forecasts (Subsection~\ref{app:protocol}; Table~\ref{tab:models}).

\begin{table}[htbp]
\centering\small\setlength{\tabcolsep}{4pt}
\caption{Nearby-cluster change evaluation on rural-matched reciprocal nearest neighbors across consecutive country survey years (both units in the full spatial test partition) for both IWI and malaria probabilistic distribution variants.}
\label{tab:jev-nearby}
\begin{tabular}{lrrrrrrr}
\toprule
 & & \multicolumn{3}{c}{Living Conditions (IWI)} & \multicolumn{3}{c}{Malaria Prevalence (pp)} \\
\cmidrule(lr){3-5}\cmidrule(lr){6-8}
Method & Dist.\ (km) & Pairs & Change RMSE & Skill & Pairs & Change RMSE & Skill \\
\midrule
Raw expectation & \AutoJevNearbyComparisonTableValueA{} & \AutoJevNearbyComparisonTableValueB{} & \num[round-mode=places,round-precision=2]{\AutoJevNearbyComparisonTableValueC} & $\AutoJevNearbyComparisonTableValueD{}$ & \MalariaJevNearTwoN{} & \MalariaJevNearTwoRawRmse{} & $\MalariaJevNearTwoRawSkill{}$ \\
Temperature & \AutoJevNearbyComparisonTableValueE{} & \AutoJevNearbyComparisonTableValueF{} & \num[round-mode=places,round-precision=2]{\AutoJevNearbyComparisonTableValueG} & $\AutoJevNearbyComparisonTableValueH{}$ & \MalariaJevNearTwoN{} & \MalariaJevNearTwoCalRmse{} & $\MalariaJevNearTwoCalSkill{}$ \\
Ridge model & \AutoJevNearbyComparisonTableValueI{} & \AutoJevNearbyComparisonTableValueJ{} & \num[round-mode=places,round-precision=2]{\AutoJevNearbyComparisonTableValueK} & $\AutoJevNearbyComparisonTableValueL{}$ & \MalariaJevNearTwoN{} & \MalariaJevNearTwoRidgeRmse{} & $\MalariaJevNearTwoRidgeSkill{}$ \\
\addlinespace
Raw expectation & \AutoJevNearbyComparisonTableValueM{} & \AutoJevNearbyComparisonTableValueN{} & \num[round-mode=places,round-precision=2]{\AutoJevNearbyComparisonTableValueO} & $\AutoJevNearbyComparisonTableValueP{}$ & \MalariaJevNearFiveN{} & \MalariaJevNearFiveRawRmse{} & $\MalariaJevNearFiveRawSkill{}$ \\
Temperature & \AutoJevNearbyComparisonTableValueQ{} & \AutoJevNearbyComparisonTableValueR{} & \num[round-mode=places,round-precision=2]{\AutoJevNearbyComparisonTableValueS} & $\AutoJevNearbyComparisonTableValueT{}$ & \MalariaJevNearFiveN{} & \MalariaJevNearFiveCalRmse{} & $\MalariaJevNearFiveCalSkill{}$ \\
Ridge model & \AutoJevNearbyComparisonTableValueU{} & \AutoJevNearbyComparisonTableValueV{} & \num[round-mode=places,round-precision=2]{\AutoJevNearbyComparisonTableValueW} & $\AutoJevNearbyComparisonTableValueX{}$ & \MalariaJevNearFiveN{} & \MalariaJevNearFiveRidgeRmse{} & $\MalariaJevNearFiveRidgeSkill{}$ \\
\addlinespace
Raw expectation & \AutoJevNearbyComparisonTableValueY{} & \AutoJevNearbyComparisonTableValueZ{} & \num[round-mode=places,round-precision=2]{\AutoJevNearbyComparisonTableValueAA} & $\AutoJevNearbyComparisonTableValueAB{}$ & \MalariaJevNearTenN{} & \MalariaJevNearTenRawRmse{} & $\MalariaJevNearTenRawSkill{}$ \\
Temperature & \AutoJevNearbyComparisonTableValueAC{} & \AutoJevNearbyComparisonTableValueAD{} & \num[round-mode=places,round-precision=2]{\AutoJevNearbyComparisonTableValueAE} & $\AutoJevNearbyComparisonTableValueAF{}$ & \MalariaJevNearTenN{} & \MalariaJevNearTenCalRmse{} & $\MalariaJevNearTenCalSkill{}$ \\
Ridge model & \AutoJevNearbyComparisonTableValueAG{} & \AutoJevNearbyComparisonTableValueAH{} & \num[round-mode=places,round-precision=2]{\AutoJevNearbyComparisonTableValueAI} & $\AutoJevNearbyComparisonTableValueAJ{}$ & \MalariaJevNearTenN{} & \MalariaJevNearTenRidgeRmse{} & $\MalariaJevNearTenRidgeSkill{}$ \\
\bottomrule
\end{tabular}
\end{table}

\clearpage
\subsection{Pipeline Execution and Inference Configuration}\label{app:protocol}

\begin{itemize}
  \item \textbf{Direct-model inference settings and malaria scope.} Table~\ref{tab:models} summarizes direct-model configurations and reasoning-mode availability: GLM-5.3 runs only with thinking enabled, whereas GPT-5.4 mini does not expose readable reasoning text. For malaria, we evaluate GPT-5.4 mini (thinking off/on) across all \MalariaUnits{} units and add Kimi K3 (off/on) and GLM-5.3 (on) on the fixed outcome-blind \MalariaComparisonSample{}-unit sample, comparing exposed reasoning traces against final justifications on the nested \MalariaReasoningSample{}-unit subsample (omitting GLM-5.2, which was unavailable during malaria collection, and Nemotron 3.5 due to high invalid-output rates).
  \item \textbf{Web-agent search and evidence restriction.} We run the paired \texttt{gpt-6-luna} agents in the OpenCode agent harness \citep{opencode}, routing all web searches and page reads through one tool interface so that orchestration logic and call budgets remain identical across the unrestricted and temporally restricted arms. Across both IWI and malaria, these agents query DuckDuckGo web search and retrieve web and archive pages directly; for malaria, they additionally consult an outcome-blind catalog of dated reports. Across both malaria arms, the harness blocks MAP target downloads and derived-label sources. When assembling the evidence channel, we retain deduplicated search excerpts and opened-page passages while excluding rejected results and restriction logs. Among \IwiDatedFilteredPageN{} successful restricted IWI page reads with known capture and interview months, restricted agents opened a snapshot from a later month of the interview year in \IwiLaterInterviewYearPageN{} cases---though an archive capture date shows when the Wayback Machine saved a page, so individual facts on that page may predate the interview.
  \item \textbf{Probabilistic modality validation and historical archive rules.} For probabilistic validation, we use each outcome's deterministic, country-balanced \PilotN{}-location spatial-validation subset to select the Jev input modality (place name vs.\ coordinates) that minimizes multiclass Brier score, breaking ties by RMSE. For the historical direct-agent archive \citep{v1}, we deduplicate \HistoricalRecordN{} records across \HistoricalClusterN{} unique clusters by keeping each cluster's first entry and verifying stability with repeat-cluster averages.
  \item \textbf{Text chunking and cross-provider embedding isolation.} Long texts are split into bounded chunks, embedded into 256 dimensions, and combined via length-weighted, unit-normalized averaging; empty evidence channels receive a zero vector plus an explicit binary availability indicator. We embed IWI agent texts and location prompts via OpenAI \texttt{text-embedding-3-large} (and \texttt{text-embedding-3-small} in sensitivity checks), and embed direct IWI descriptions and malaria text channels via the corresponding Azure endpoints. Because minor numerical differences can arise across API providers, we isolate OpenAI and Azure embeddings in separate feature blocks inside joint models and use a single provider for all cross-model alignment comparisons.
  \item \textbf{Ridge penalty grid and country--year baseline fallback.} For every supervised ridge predictor, we retain an unpenalized intercept, clip predictions to $[0,100]$, and select the regularization penalty $\alpha$ from 21 log-spaced values in $[10^{-4}, 10^6]$ by minimizing pooled clipped squared error. For the non-ridge country--year mean baseline, predictions fall back to fitted linear national trends when a country--year cell has fewer than \AutoJevTemporalTableValueW{} training units, and to the global training mean for unseen countries.
  \item \textbf{Trace-coding protocol and prompt validation.} Long documents are divided into sequential chunks scored by the automated coder across 12 dimensions: seven topical themes (economic, infrastructure, cultural, geopolitical, environmental, demographic, and health/education) plus uncertainty, source grounding, survey-label references, post-target-period mentions, and post-target-period reliance. Document scores take the maximum across chunks, retaining \AutoIwiCodingResultsValueA{} of \AutoIwiCodingResultsValueB{} validly parsed nonempty documents (excluding \AutoIwiCodingResultsValueC{} truncated segments). Before scoring the full corpus, we verified the structured target-year prompt against \IwiCodingFixtureN{} dated synthetic test cases covering mentions, rejected evidence, forecasts, and post-target-period reliance (\IwiCodingFixturePassN{}/\IwiCodingFixtureN{} passed), and retained all validly parsed outputs without imposing an exact-substring quote restriction that would disproportionately drop clean reasoning traces.
  \item \textbf{Forecast validation and access.} In September 2026, we verified one IWI estimate per settlement and target year across \SettlementN{} settlements (\ForecastRowN{} estimates). In the public release, we publish \MalariaJevProspRows{} unique settlement--year malaria probability records alongside 20-km IWI forecast summaries, decile cutpoints, and validation records, and we stage the settlement-level IWI probabilities and ridge-adjusted estimates for upload. Across both outcomes, 2024 serves as a retrospective anchor while 2030, 2040, and 2050 represent forecast horizons; we exclude all raw IWI survey records and DHS cluster coordinates from the release.
\end{itemize}

\begin{table}[htbp]
\centering\small
\caption{Direct LLM configurations and reasoning-mode availability for IWI collection (all \DataN{} requested locations per condition; Nemotron 3.5 yields \NemotronOffValidN{} valid off and \NemotronOnValidN{} valid on outputs). Malaria uses the narrower roster described in Section~\ref{sec:design-models}; exact deployment identifiers are archived with the replication metadata.}
\label{tab:models}
\begin{tabular}{lllll}
\toprule
Model & Hosting & Thinking Off & Thinking On & Readable Reasoning \\
\midrule
GPT-5.4 mini & Azure OpenAI & Yes & Yes & No \\
GLM-5.2 & Azure (Fireworks) & Yes & Yes & Yes \\
GLM-5.3 & Azure (Fireworks) & Unsupported & Yes & Yes \\
Kimi K3 & Azure (Fireworks) & Yes & Yes & Yes \\
Nemotron 3.5 & Azure (Fireworks) & Yes & Yes & Yes \\
\bottomrule
\end{tabular}
\end{table}

\end{document}